\PassOptionsToPackage{table}{xcolor}
\documentclass{article}
\usepackage{preprint,times}

\usepackage[utf8]{inputenc}
\usepackage[T1]{fontenc}
\usepackage{amsmath,amssymb,amsthm,mathtools}
\usepackage{microtype}
\usepackage{bm}
\usepackage{booktabs}
\usepackage{amsfonts}
\usepackage{nicefrac}
\usepackage{multirow}
\usepackage{rotating}
\usepackage{graphicx}
\usepackage[font=scriptsize,labelfont=bf]{caption}
\usepackage[font=scriptsize]{subcaption}
\usepackage[table]{xcolor}
\usepackage{float}
\usepackage{placeins}
\usepackage{algorithm}
\usepackage{algpseudocode}
\usepackage{tikz}
\usetikzlibrary{arrows.meta,positioning,calc}
\usepackage{xurl}
\usepackage{hyperref}
\hypersetup{colorlinks=true, linkcolor=blue!55!black,
            citecolor=blue!55!black, urlcolor=blue!60!black}

\graphicspath{{figs/}{./}{paper_results/}}

\definecolor{rankone}{HTML}{FFE08A}
\definecolor{ranktwo}{HTML}{D7E3F4}
\definecolor{rankthree}{HTML}{F5D5C0}

\providecommand{\citep}[1]{{\small[#1]}}
\providecommand{\citet}[1]{{\small#1}}

\newcommand{\figorbox}[2][\linewidth]{%
  \IfFileExists{figs/#2}%
    {\includegraphics[width=#1]{#2}}%
    {\fbox{\begin{minipage}{0.92\linewidth}\centering\vspace{1.2cm}%
       \itshape figure to be produced: \texttt{#2}\vspace{1.2cm}\end{minipage}}}}

\theoremstyle{plain}
\newtheorem{theorem}{Theorem}
\newtheorem{lemma}{Lemma}
\newtheorem{proposition}{Proposition}

\theoremstyle{definition}
\newtheorem{assumption}{Assumption}
\newtheorem{definition}{Definition}
\theoremstyle{remark}
\newtheorem{remark}{Remark}
\newcommand{\R}{\mathbb{R}}

\newcommand{\simplex}{\Delta_{m-1}}
\newcommand{\Pareto}{\mathcal{PF}}
\newcommand{\norm}[1]{\left\|#1\right\|}
\newcommand{\abs}[1]{\left|#1\right|}
\newcommand{\cl}{\mathrm{clip}}
\newcommand{\stat}{\mathrm{stat}}
\newcommand{\rhat}{\hat r}
\algnewcommand{\IfThen}[2]{\State \textbf{if} #1 \textbf{then} #2}
\DeclareMathOperator*{\argmin}{arg\,min}

\DeclareMathOperator{\diag}{diag}

\title{Two-Time-Scale Weight Adaptation and\\Evolutionary Genome Search for\\Pareto Front Coverage}

\author{Rafael Athanasiades, \quad Andrew B.~Duncan\\
Imperial College London}

\hypersetup{
  pdftitle={Two-Time-Scale Weight Adaptation and Evolutionary Genome Search for Pareto Front Coverage},
  pdfauthor={Rafael Athanasiades, Andrew B. Duncan}}

\begin{document}
\maketitle

\begin{abstract}
Many problems in science and engineering require minimising several conflicting objectives at once. Where gradients are available, as in multi-task learning, preference alignment and adjoint-based design, scalarisation reduces the vector problem to a family of weighted sub-problems that gradient methods can solve. The difficulty then moves to the weights: the distribution that spreads solutions evenly over the Pareto front is induced by a solution map that is non-injective and often discontinuous. We propose TWARD (Two-time-scale Weight Adaptation and Repulsion Descent), a gradient-based method for multi-objective optimisation. Placing the weights so that their solutions cover the front is a bilevel problem. Two time scales replace it with one loop, in which the weights move slowly enough for the decision variables to track them. On the fast scale, the decision variables descend an entropic reference-point scalarisation: a smoothed Tchebycheff achievement function whose reference point is set by the logarithm of the weights, with sharpness controlled by a parameter $\tau$. On the slow scale, entropic mirror descent moves the weights on the simplex under a repulsion measured between solutions in objective space. Inverting the scalarisation, rather than the solution map, turns that repulsion into a closed-form weight update. Where a single gradient flow stays on one connected piece of the front, an evolutionary outer loop searches the $m$-dimensional scalarisation genome $(\lambda,\tau)$. At a matched budget of Jacobian evaluations, TWARD or its inner solver attains the best IGD on most of the synthetic benchmarks we compare with gradient-based baselines, with the largest margins on disconnected and degenerate fronts, and it remains competitive on two neural-network tasks.

\end{abstract}

\section{Introduction}
\label{sec:intro}

Multi-objective optimisation (MOO) asks for the simultaneous minimisation of
$m$ conflicting objectives $f=(f_1,\dots,f_m):\R^d\to\R^m$. No single point
minimises all of them, so the goal is the \emph{Pareto front} $\Pareto$, the
image of the non-dominated set, and in practice a finite set of solutions that
\emph{covers} it evenly.\footnote{By ``evenly'' we mean a controlled spread in
objective space where uniformity is one target among others.} A standard approach is
\emph{scalarisation} \citep{miettinen1999}, which replaces the vector problem by
a parametrized family of scalar sub-problems $\min_x S_\lambda(x)$ indexed by a
weight $\lambda\in\simplex$
(Section~\ref{sec:background}), known as a preference. When the objectives are differentiable this is
fast and amenable to gradient-based methods.

Selecting the weights is nevertheless difficult. Sampling $\lambda\sim q$ and pushing it through the solution map
$\Phi(\lambda)=\argmin_x S_\lambda(x)$ induces a front density
$P(y)=q(\lambda)\,\abs{\det\nabla_\lambda\Phi(\lambda)}^{-1}$, so a uniform
covering requires sampling weights from
\begin{equation}
  \label{eq:rho-star}
  q^*(\lambda)\ \propto\ \abs{\det\nabla_\lambda\Phi(\lambda)}
  \ =\ \sqrt{\det\!\big(J(\lambda)^\top J(\lambda)\big)},
\end{equation}
the Jacobian determinant of the solution map. The difficulty is that the
solution-map Jacobian $J = -H_{\lambda}^{-1}(x^*)\partial_{\lambda}\nabla_x S_{\lambda}(x^*)$ requires computing
Hessian and gradients {at the unknown optimum} $x^*$, and assumes invertibility of $H_{\lambda}$. Moreover, the choice of scalarisation affects what is reachable, e.g., a linear scalarisation $\sum_i\lambda_i f_i$ reaches only the convex hull
of the front, missing every concave or disconnected piece at any weight
\citep{miettinen1999}.

Due to such issues, practitioners often resort to \emph{population-based
evolutionary} methods (NSGA-II/III \citealp{Deb2002,DebJain2014}, MOEA/D
\citealp{ZhangLi2007} and its weight-adapting descendants
\citealp{Li2019AdaW}), which handle disconnected fronts without gradients but
scale poorly in the decision dimension $d$. Our objective in our proposed approach is to retain the advantages of
gradient-based optimisation while enjoying the enhanced coverage characteristic of evolutionary methods.
Choosing the weights is a bilevel problem, since every weight update needs the
solutions $x^*(\lambda)\in\argmin_x S_\lambda(x)$ of the current weights. Two time
scales replace it with a single loop. If the weights move slowly, $x$ follows
$x^*(\lambda)$ up to an error of order $\eta_\lambda/\eta_x$
\citep{Borkar1997,Borkar2009} (Appendix~\ref{app:tracking}). To this end, we couple two sets of dynamics. {First}, the weights are dynamically evolved via mirror descent on a \emph{slow} time-scale,
while particles minimise an associated soft achievement scalarisation function (ASF) \citep{Wierzbicki1980,BeckTeboulle2012} at a
faster time-scale. The weight enters the ASF as an adaptive reference
$\bar z_i=z_i-\tau s_i\log\lambda_i$, thus coupling the two systems.  This guarantees that every $\lambda$ defines a Pareto point. To spread the solutions, a repulsion is computed between the particles' objective
vectors and applied to their weights (in contrast to decision-space Stein repulsion
\citep{LiuWang2016,Liu2021MOSVGD}), so particles that converge to nearby points are
pushed apart and distant ones are left alone. Closeness is measured in objective
space because evenly spaced weights generally give unevenly spaced points
\eqref{eq:rho-star}. This recovers the structure of $\rho^*$ without forming
$J(\lambda)$ of \eqref{eq:rho-star}, by inverting the soft ASF
(Section~\ref{sec:method-tts}). {Second}, an evolutionary outer loop searches
the genome $(\lambda,\tau)$ with convergence and spacing tests, so that particles can reach disconnected patches of the Pareto front.

Across DTLZ \citep{Deb2005DTLZ}, WFG \citep{Huband2006WFG}, ZCAT
\citep{ZapotecasMartinez2023ZCAT} and ZDT3 \citep{Zitzler2000ZDT}, at a matched
Jacobian budget, one of our two variants has the best IGD against LibMOON
\citep{Zhang2024LibMOON} baselines on 27 of 33 problems, and is significantly better
on 25 and worse on two (Appendix~\ref{app:stats}), with the largest margins on
disconnected, degenerate and curved-Pareto-set geometries.

\section{Related work}
\label{sec:related}

Scalarization reduces a multi-objective problem to a family of single-objective
sub-problems \citep{miettinen1999}. The weighted sum is differentiable and cheap
but only recovers points on the convex hull of the front, so it misses concave and
disconnected regions. The classical weighted Tchebycheff and $\ell_\infty$
scalarisations, also standard in \citet{miettinen1999}, are Pareto-complete for
arbitrary fronts, yet they are non-smooth, so not easily amenable to gradient-based optimisation.
The modified Tchebycheff variant \citep{Ma2018mTche} improves the spread of
solutions but keeps the same non-smoothness. \citet{Wierzbicki1980} generalised these into the \emph{ASF}, whose minima are weakly Pareto optimal for \emph{any} reference point, attainable or not.  A differentiable surrogate is obtained
by replacing the inner $\max$ with its log-sum-exp soft-max, which
\citet{BoydVandenberghe2004} already present as a classical differentiable
approximation of the pointwise maximum. The same construction sits inside the
nonsmooth-optimization smoothing framework of
\citet{Nesterov2005,BeckTeboulle2012}. Applied with the preference \emph{outside}
the exponent, this yields the soft achievement form we use, whose front normal is
the bare softmax $\pi$ and whose $\lambda$ is an adaptive shift of the reference
point. \citet{Lin2024STCH} apply a similar smoothing to the \emph{weighted}
Tchebycheff (preference inside the exponent instead and the normal $\pi\odot\lambda$) and prove
Pareto and complexity properties for gradient-based MOO.

The MGDA \citep{Desideri2012} finds a common
descent direction and provably converges to a Pareto-stationary point, and
\citet{SenerKoltun2018} cast multi-task learning as MOO with a scalable MGDA upper
bound. A large family of gradient-manipulation methods follows this line, including
PCGrad \citep{Yu2020PCGrad}, CAGrad \citep{Liu2021CAGrad}, Nash-MTL
\citep{Navon2022NashMTL} and SDMGrad \citep{Xiao2023SDMGrad}.  All of these
target a {single} balanced solution per run, whereas we aim to cover the
whole front. A second family attaches a {preference} to each run so that a
set of preferences yields a set of solutions. EPO \citep{Mahapatra2020EPO}
descends with controlled ascent to hit an exact preference ray, Pareto MTL
\citep{Lin2019PMTL} partitions objective space into cones and solves a constrained
sub-problem per cone, PMGDA \citep{Zhang2024PMGDA} enforces a preference as an
equality constraint on the MGDA direction, and hypervolume-gradient ascent
\citep{Deist2021HVGrad} moves a population along the gradient of the hypervolume
indicator. These are the closest gradient baselines to our setting, and we compare
against them through the LibMOON library \citep{Zhang2024LibMOON}. The distinction
is that their preferences are supplied and held fixed, while ours are optimised.

A common mechanism for spreading solutions across the Pareto front is repulsion. MOO-SVGD \citep{Liu2021MOSVGD} repels particles in decision space and adds the force to the MGDA update, so it needs pairwise RBF kernels in $\R^d$ and couples repulsion to the descent. Repulsion
dynamics for uniform front approximation \citep{Borghi2022} and its consensus-based
extension \citep{BorghiHertyPareschi2023} instead make the scalarisation
parameters interact through a repulsive energy, minimised with gradient-free methods. We compute the same kind of force in objective space, with an RBF kernel on $F_k\in\R^m$, and apply it to the weights. Translating an objective-space force into a weight step would ordinarily require the solution-map Jacobian $\partial F/\partial\lambda$ at the unknown optimum. In our reference-point scalarisation the weights enter only as a shift of the reference, so a displacement of $F$ corresponds to a displacement of $\log\lambda$ and the step is available in closed form. Related approaches include MOEA/D \citep{ZhangLi2007}, NSGA-II/III \citep{Deb2002,DebJain2014} and the
weight-adaptation methods MOEA/D-AWA \citep{Qi2014AWA}, AdaW \citep{Li2019AdaW} and
ATM-MOEA/D \citep{Han2025ATM}, which evolve $x$ under fixed or adapted weights and do
well on irregular fronts (compared in Appendix~\ref{app:emo}). We include the
associated fixed-weight aggregations from LibMOON as gradient baselines to our experiments. Quality-diversity methods
\citep{Mouret2015,Pierrot2022} again vary $x$. Our outer loop varies the genome
$(\lambda,\tau)$ and keeps particles that are nearly stationary and well spaced.

\section{Background}
\label{sec:background}

\subsection{Multi-objective optimisation and Pareto optimality}
\label{sec:bg-moo}

We minimise $m$ objectives jointly over a compact decision set,
\begin{equation}
  \label{eq:moo}
  \min_{x\in\mathcal D}\ f(x)=\big(f_1(x),\dots,f_m(x)\big),
  \qquad \mathcal D\subseteq\R^d,\quad f:\mathcal D\to\R^m,
\end{equation}
and write $F=f(x)\in\R^m$ for the image of a point in objective space. Because
there is no total order on $\R^m$, optimality is defined through \emph{dominance}.
For $x,y\in\mathcal D$ we say $x$ \emph{dominates} $y$ if $f_i(x)\le f_i(y)$ for all
$i$ with at least one strict inequality, and $x$ \emph{strictly dominates} $y$ if
$f_i(x)<f_i(y)$ for all $i$ \citep{miettinen1999,Ehrgott2005}.

\begin{definition}[Pareto optimality]
\label{def:pareto}
A point $x^*\in\mathcal D$ is \emph{Pareto optimal} (efficient) if no
$x\in\mathcal D$ dominates it, and \emph{weakly Pareto optimal} if no
$x\in\mathcal D$ strictly dominates it. Every Pareto optimal point is weakly Pareto
optimal, but not conversely. The \emph{Pareto set}
$\mathcal{PS}=\{x^*\in\mathcal D:x^*\text{ is Pareto optimal}\}$ maps under $f$ to
the \emph{Pareto front} $\Pareto=f(\mathcal{PS})\subset\R^m$.
\end{definition}

For differentiable objectives, a first-order necessary condition for weak Pareto
optimality is \emph{Pareto stationarity}:
\begin{equation}
  \label{eq:pareto-stat}
  \exists\,\lambda\in\simplex:\ \sum_{i=1}^m\lambda_i\nabla f_i(x^*)=0,
  \qquad \simplex=\Big\{\lambda\in\R^m_{\ge0}:\textstyle\sum_i\lambda_i=1\Big\},
\end{equation}
equivalently $\min_{\lambda\in\simplex}\lVert\sum_i\lambda_i\nabla f_i(x^*)\rVert=0$
\citep{Fliege2000,Desideri2012}. Our convergence tests check this condition
(Section~\ref{sec:evo_gate}). It is sufficient for Pareto optimality when every
$f_i$ is convex on a convex $\mathcal D$ \citep{BoydVandenberghe2004} and only
necessary otherwise, i.e.\ for the concave, disconnected and degenerate fronts.

\subsection{Scalarisation and Soft Achievement Scalarising Function}
\label{sec:bg-stch}

Scalarisation reduces \eqref{eq:moo} to a family of single-objective problems
$\lbrace \min_{x\in\mathcal D}S_\lambda(x) \, : \lambda\in\simplex \rbrace$
\citep{miettinen1999}. The \emph{weighted sum} is smooth but reaches only the
convex hull of the front \citep{DasDennis1997,Ehrgott2005}. The \emph{weighted
Tchebycheff} form against a reference $z$ is Pareto-complete (i.e. every Pareto-optimal point of \eqref{eq:moo} is a global minimiser of $S_{\theta}$ for some $\theta$), but non-smooth in
$x$ \citep{miettinen1999}. We use the \emph{ASF} of \citet{Wierzbicki1980} with
log-sum-exp smoothing \citep{BeckTeboulle2012}: for reference $z\in\R^m$, scale
$s\in\R^m_{>0}$, sharpness $\tau>0$, and $\lambda\in\simplex$,
\noindent
\begin{minipage}{\linewidth}
\begin{equation}
    \label{eq:stch}
    S_{\lambda,\tau}(x) = \tau\log\!\Big(\textstyle\sum_{i=1}^m
  \lambda_i\,e^{(f_i(x)-z_i)/(\tau s_i)}\Big)\,.
\end{equation}
This soft ASF smooths $\max_i(f_i-\overline{z}_i)/s_i$, with
$\overline{z}_i = z_i - \tau s_i \log \lambda_i$, so that steering
$\lambda$ moves an \emph{adaptive reference} $\bar z(\lambda)$.
\end{minipage}
Its gradient is a softmax-weighted combination of objective gradients,
\begin{equation}
  \label{eq:stch-grad}
  \nabla_x S_{\lambda,\tau}(x)=\sum_{i=1}^m\frac{\pi_i(x)}{s_i}\,\nabla f_i(x),
  \qquad
  \pi_i=\frac{\lambda_i e^{(f_i-z_i)/(\tau s_i)}}
             {\sum_j\lambda_j e^{(f_j-z_j)/(\tau s_j)}},
\end{equation}

with $\pi(x)\in\simplex$. As $\tau\downarrow0$,
\eqref{eq:stch} epi-converges to the hard ASF, and as $\tau\to\infty$ it tends to a
linear scalarisation. Since every $\lambda_i>0$, $S_{\lambda,\tau}$ is strictly increasing in each $f_i$, so every
global minimiser of~\eqref{eq:stch} is Pareto optimal for any $\lambda$ in the interior of
$\Delta^{m-1}$ and any $\tau>0$; local minimisers are Pareto-stationary with multiplier
$\pi$. The hard ASF, by contrast, guarantees only weak Pareto
optimality \citep{Wierzbicki1980}. The same monotonicity argument applies to the smooth
weighted Tchebycheff of \citet{Lin2024STCH}. The two differ in the role of $\lambda$
(Section~\ref{sec:method-tts}), while local minimisers of either remain Pareto-stationary
\eqref{eq:pareto-stat}.

The scalarisation \eqref{eq:stch} falls within a larger family. Indeed, setting
$g_i=(f_i-z_i)/s_i$, we can define
\begin{equation}
  \label{eq:umbrella}
  S(x)=\sup_{p\in\simplex}\Big(\langle p,\,A_\lambda\,g\rangle-\tau\,\Omega(p)\Big)
       \;+\;\rho\,\langle w,\,g\rangle,
\end{equation}
for $\rho \geq 0$, $\tau > 0$ and $A_{\lambda} \in \mathbb{R}^{m\times m}$, and $\Omega:\Delta_{m-1}\rightarrow \mathbb{R}$.   Different selections of $A_\lambda$, and $\Omega$ yield familiar choices. For example, taking $A_\lambda=I$ and $\Omega=D_{\mathrm{KL}}(\cdot\|\lambda)$
with $\rho=0$ recovers our form \eqref{eq:stch}, where the preference $\lambda$
enters as the KL prior. Placing the weights inside the map, $A_\lambda=\diag(\lambda)$ with $\Omega$ the negative entropy, gives the smooth
(weighted) Tchebycheff scalarization of \citet{Lin2024STCH}, which letting $\tau\downarrow0$ epi-converges to the hard Tchebycheff. Taking $\rho>0$ adds the linear term that yields the \emph{augmented}
ASF of \citet{Wierzbicki1980}. The gradient of $S$ can be expressed as $\nabla_x S=\sum_i (w_i/s_i)\,\nabla f_i$ where the weights $w\in\simplex$ are known as the
\emph{front normal}: at a stationary point $\nabla_x S=0$ it is the multiplier of
Pareto stationarity \eqref{eq:pareto-stat}, the supporting direction of the front.
\begin{equation}
  \label{eq:grad-rho}
  \nabla_x S_{\lambda,\tau,\rho}
  =\sum_{i=1}^m\frac{\pi_i+\rho\lambda_i}{s_i}\,\nabla f_i.
\end{equation}

\section{Method}
\label{sec:method}

We maintain $N$ particles $(x_k,\lambda_k)\in\R^d\times\simplex$ and write
$F_k=f(x_k)$, $f_{k,i}=f_i(x_k)$, with $\odot$ the element-wise product.
\textbf{TWARD-S} is the inner two-time-scale solver
(Algorithm~\ref{alg:tts}).
\textbf{TWARD} wraps it in an outer evolutionary search over genomes
$(\lambda,\tau)$ (Algorithm~\ref{alg:evo}).

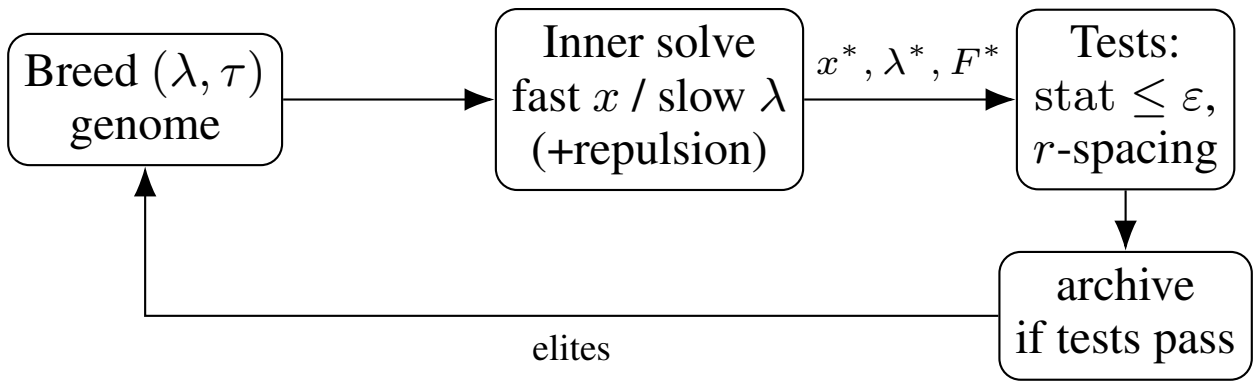
\begin{figure}[H]
\centering
\begin{tikzpicture}[
  scale=1,
  transform shape,
  node distance=6mm and 14mm,
  box/.style={draw, rounded corners, align=center, inner sep=3pt,
              font=\footnotesize, minimum height=3mm},
  >={Latex[length=2mm]}]
  \node[box] (breed) {Breed $(\lambda,\tau)$\\ genome};
  \node[box, right=of breed] (inner) {Inner solve\\ fast $x$ / slow $\lambda$\\ (+repulsion)};
  \node[box, right=of inner] (gate) {Tests:\\ $\stat\le\varepsilon$,\\ $r$-spacing};
  \node[box, below=4mm of gate] (arch) {archive \\ if tests pass};
  \draw[->] (breed) -- (inner);
  \draw[->] (inner) -- node[above,font=\scriptsize]{$x^*,\lambda^*,F^*$} (gate);
  \draw[->] (gate) -- (arch);
  \draw[->] (arch.west) -| node[below,font=\scriptsize,pos=.25]{elites} (breed.south);
\end{tikzpicture}
\caption{One generation of TWARD. A genome is bred, solved on the two time scales, and archived only if it passes the stationarity and spacing tests.}
\label{fig:loop}
\end{figure}

\subsection{Fast time-scale dynamics}
\label{sec:method-fast}

For a frozen $\lambda$ the inner loop follows the gradient flow
$\dot x(t)=-\nabla_x S_{\lambda,\tau}\big(x(t)\big)$,
with stationary point $x^*(\lambda)$. In practice this is discretised by forward Euler with step size
$\eta_x$, so $x_k^{t+1}=x_k^t-\eta_x\nabla_x S_{\lambda_k,\tau}(x_k^t)$. Along these trajectories $S_{\lambda,\tau}$ decreases, and its equilibria are Pareto-stationary points \eqref{eq:pareto-stat} with multiplier proportional to $\pi(x^*)/s$. Each weight therefore selects a front point through the solution map $\lambda\mapsto x^*(\lambda)$, with image $F^*(\lambda)=f(x^*(\lambda))$.

With $g_i=(f_i-z_i)/s_i$, differentiating~\eqref{eq:stch-grad} once more gives
\begin{equation}\label{eq:hess}
  \nabla_x^2S_{\lambda,\tau}
  =\mathbb E_\pi\big[\nabla^2g_I\big]+\tfrac1\tau\,\mathrm{Cov}_\pi\big(\nabla g_I\big),
  \qquad I\sim\pi,
\end{equation}
The first term is the average curvature of the objectives. The second arises from the soft-max, which vanishes when one objective dominates and is largest when $\pi$ is
split between objectives whose gradients disagree. This term determines the Lipschitz
constant, and hence the admissible step $\eta_x$, and on $\tau$ as shown in Lemma~\ref{lem:Lprime}.

\begin{assumption}[Smooth, bounded-gradient objectives]
\label{ass:smooth}
Each $f_i\in C^2$ on a compact convex set $\mathcal D$ with
$\norm{\nabla f_i(x)-\nabla f_i(y)}\le L_i\norm{x-y}$ and
$\norm{\nabla f_i(x)}\le G_i$. Set $L_f=\max_i L_i$, $G_f=\max_i G_i$.
\end{assumption}

\begin{lemma}[$\tau$-dependent smoothness]
\label{lem:Lprime}
Under Assumption~\ref{ass:smooth}, $\nabla_x S_{\lambda,\tau}$ is Lipschitz on
$\mathcal D$ with constant at most
$L'(\tau)=L_f+G_f^2/\tau$.
\end{lemma}
The proof (Appendix~\ref{app:proofs}) splits the Hessian into a convex combination
of objective Hessians, bounded by $L_f$, and $\tfrac1\tau$ times the covariance of
the gradients under the softmax, bounded by $G_f^2$. This is the same smoothing
bound as in \citet{BeckTeboulle2012,Lin2024STCH}. With $\eta_x=1/L'(\tau)$ the descent lemma
gives $S(x^{t+1})\le S(x^t)-\tfrac{\eta_x}{2}\norm{\nabla_x S(x^t)}^2$, so the
admissible step shrinks like $\tau/G_f^2$ as $\tau\downarrow0$.

\begin{theorem}[$\varepsilon$-stationarity, uniformly in $\lambda$]
\label{thm:iter}
Under Assumption~\ref{ass:smooth}, let $g_i=(f_i-z_i)/s_i$ and
$B=\max_{i,\,x\in\mathcal D} g_i(x)-\min_{i,\,x\in\mathcal D} g_i(x)$.
For every $\lambda\in\Delta^{m-1}$, gradient descent on $S_{\lambda,\tau}$ with
$\eta_x=1/L'(\tau)$ reaches $\norm{\nabla_x S_{\lambda,\tau}(x^t)}<\varepsilon$ for some $t<T$, where
\begin{equation}
  T\le\Big\lceil \frac{2B\,(L_f+G_f^2/\tau)}{\varepsilon^2}\Big\rceil .
\end{equation}
For $S_{\lambda,\tau,\rho}$, the same bound holds with $L_f$ replaced by $(1+\rho)L_f$ and $B$ by $(1+\rho)B$ (see Lemma~\ref{lem:wlog-rho}).
\end{theorem}
The proof is in Appendix \ref{app:proof_theorem1}.  The key observation is that the bound depends on $\tau$ but not on $\lambda$. Moreover, since $\pi\in\Delta^{m-1}$,
$\norm{\nabla_x S_{\lambda,\tau}(x)}<\varepsilon$ certifies the Pareto-stationarity
residual~\eqref{eq:pareto-stat} of the scaled objectives with multiplier $\pi(x)$,
so the tolerance $\varepsilon$ has the same meaning for every particle.  While this exposition and the theory assumes gradient descent, in practice we use Adam \citep{kingma2015adam} for robustness to the stiffness of small-$\tau$ blocks.
Appendix~\ref{app:tracking} treats moving weights, for gradient descent only.

\subsection{Slow time-scale dynamics}
\label{sec:method-tts}

The weights $\lambda$ enter the ASF $S_{\lambda, \tau}$ as $\log \lambda$, so we require positive weights.  Moreover, the objective $S_{\lambda, \tau}$ is invariant under multiplicative scaling of $\lambda$ (up to a additive constant). Based on this,  we impose that the weights $\lambda$ lies on the unit simplex $\simplex$, and are evolved under entropic mirror descent \citep{Beck2017Book} with its
KL-proximal step (see Appendix~\ref{app:entropic} for construction). By separating the rates, so that $\eta_\lambda\ll\eta_x$
\citep{Borkar2009} the slow update treats $x$ as equilibrated, while the fast updates treat $\lambda$ as frozen.

This yields a weight update defined through the  entropic mirror step
\begin{equation}
  \label{eq:lambda-update}
  \lambda_{k}^{+}
  = \frac{\lambda_{k}\odot\exp(-\eta_\lambda\,\tilde g_k)}
         {\big\langle \lambda_k,\ \exp(-\eta_\lambda\,\tilde g_k)\big\rangle},
  \qquad\text{equivalently}\qquad
  \log\lambda_k^{+} = \log\lambda_k - \eta_\lambda\,\tilde g_k - c_k\mathbf 1,
\end{equation}
where the scalar $c_k$ is the renormalisation onto $\Delta^{m-1}$. It removes
only the gauge direction $\mathbf 1$, which leaves $S_{\lambda,\tau}$ unchanged. The
exponent is
\begin{equation}
  \label{eq:gtilde}
  \tilde g_k
  = \underbrace{\gamma\,\frac{\hat r_k/(\tau s)}{\bar r}}_{\text{repulsion}}
  + \underbrace{\kappa\big(\log\lambda_k-\overline{\log\lambda_k}\,\mathbf 1\big)}_{\text{centering}},
  \qquad
  \overline{\log\lambda_k}=\tfrac1m\textstyle\sum_i\log\lambda_{k,i},\quad
  \bar r=\tfrac1N\textstyle\sum_k\norm{\hat r_k/(\tau s)},
\end{equation}
where $\gamma,\kappa\ge 0$ are tuning parameters.  The update direction $\tilde{g}_k$ must balance two competing pressures:  \emph{repulsion}, which encourages even coverage of the front, and \emph{centering}, a quadratic restoring force which pulls the reference point $\overline{z}$ back towards the ray emerging from $z$.

\paragraph{Repulsion.} The slow scale must adapt the weights so that the points $F^*(\lambda_k)$ spread over the front.  A naive direct approach would use the Jacobian $\partial F^*/\partial \lambda$, the same object that determines the ideal density \eqref{eq:rho-star}, but this would require computing $H_{\lambda}^{-1}$, the inverse Hessian of $S$ at an optimum that is not yet known, which is ill-conditioned on the fronts we target. We avoid that Jacobian by inverting the scalarisation rather than the solution map.

More specifically, with
$\tilde F_k=(F_k-\mu_F)/(\sigma_F+\epsilon)$ and RBF weights
$\omega_{kj}=\exp(-\norm{\tilde F_k-\tilde F_j}^2/h^2)$,
\begin{equation}
  \label{eq:repulse}
  \rhat_k=\frac1{N-1}\sum_{j\neq k}\frac{2}{h^2}\,\omega_{kj}\,
  (\tilde F_k-\tilde F_j)\ \in\R^m,
\end{equation}
defines the (normalized) negative gradient of the local repulsion energy
$\sum_{j\neq k}\omega_{kj}$ w.r.t.\ $\tilde F_k$, which discourages crowding in objective space. The weight update should move the particle's objective vector
$F_k$ by the repulsion force $\hat r_k$.  To this end,  we use the fact that at a stationary point, the
softmax weights $\pi_k$ of~\eqref{eq:stch-grad} are the normal to the front, i.e. they are
determined by where $F_k$ sits on the front, not directly by $\lambda_k$.   The
softmax relates the three quantities explicitly,
\begin{equation}
  \label{eq:softmax-inverse}
  \pi_{k,i}=\frac{\lambda_{k,i}\,e^{u_{k,i}}}{Z_k},
  \qquad u_{k,i}=\frac{f_{k,i}-z_i}{\tau s_i},
  \qquad Z_k=\sum_l\lambda_{k,l}e^{u_{k,l}},
\end{equation}
and taking logarithms and solving for $f_{k,i}$ gives $f_{k,i} = z_i + \tau s_i\big(\log\pi_{k,i}-\log\lambda_{k,i}+\log Z_k\big)$.

Holding the normal $\pi_k$ fixed and differentiating gives
$\delta f_{k,i}=-\tau s_i\,(\delta\log\lambda_{k,i}-\delta\log Z_k)$. Since
$\delta\log Z_k$ is common to all $i$, inverting yields, up to an additive constant
that is removed by renormalisation onto $\Delta^{m-1}$,
\begin{equation}
  \label{eq:dlamdF}
  \delta\log\lambda_{k,i} = -\frac{\delta f_{k,i}}{\tau s_i}.
\end{equation}
Applying the log-weight step $-v/\tau$ with $v=\hat r_k/s$ does not in
general move $F_k$ by $\hat r_k$: the particle must stay on the front. On a locally flat
patch with $\pi_k$ fixed, \eqref{eq:dlamdF} and $\pi_k^\top\delta g_k=0$ give
$\delta g_k=(I-\mathbf 1\pi_k^\top)v$ with $g=(F-z)/s$, so the component of $v$ along the
front normal is discarded and the particle moves by the projection of $v$ onto the
tangent space, taken along the ray direction $\mathbf 1$. On curved fronts $\pi_k$
changes. Writing~\eqref{eq:softmax-inverse} as
$g=-\tau\log\lambda+\tau\log\pi+\tau\log Z\,\mathbf 1$ at the old and the new
converged point and subtracting gives, to first order in $v$,
\begin{equation}
\label{eq:move}
g'-g=Pv+\tau P(\log\pi'-\log\pi),\qquad P=I-\mathbf 1\pi^\top,
\end{equation}
so the whole error comes from the turn of the normal. If the normal turns at rate
$\alpha$ and $\tau\alpha<1$, the relative error $\norm{g'-g-Pv}/\norm{Pv}$ is at most
$\tau\alpha/(1-\tau\alpha)$ for any step $v$. Over all 33 problems the median cosine between the actual and the
predicted move is 0.97 (Appendix~\ref{app:lift-error}).

\paragraph{Coupled dynamics.} Theorem~\ref{thm:iter} holds with $\lambda$ frozen.
Placing the weights is a bilevel problem. The outer problem spreads the solutions
over the front through~\eqref{eq:repulse}, and the inner problem finds them,
$x^*(\lambda)\in\argmin_x S_{\lambda,\tau}(x)$. Two time scales replace the bilevel
loop with a single loop, which follows it as $\eta_\lambda/\eta_x\to0$
\citep{Borkar1997}, \citep[Ch.~6]{Borkar2009}. At the fixed ratio we use, if the
inner minimiser is non-degenerate ($\nabla^2_xS_{\lambda,\tau}\succeq\mu I$) and the
weight step is bounded (\eqref{eq:gtilde} divides the repulsion by $\bar r$), each
$x$-step contracts the distance to $x^*(\lambda)$ while this target moves by at most
$c\,\eta_\lambda$ per step, so
\begin{equation}
\label{eq:lag}
\norm{x_n-x^*(\lambda_n)}\ \le\ \frac{c}{\mu}\,\frac{\eta_\lambda}{\eta_x}.
\end{equation}
This result is local. It says nothing where $x^*(\lambda)$ jumps, which is where the
outer loop acts, it does not show that the weights converge, and it holds for
gradient descent, not for Adam. The measured lag grows with $\eta_\lambda/\eta_x$ for
both (Appendix~\ref{app:tracking}).

\paragraph{Why this scalarisation?}
The lift~\eqref{eq:dlamdF} inverts the softmax weights $\pi$ of~\eqref{eq:stch-grad} at
fixed $\pi$, because $\pi$ is the front normal at a stationary point, i.e.
for the $A_\lambda=I$, $\rho=0$ member of~\eqref{eq:umbrella}, the coefficients $n$ in
$\nabla_xS=\sum_in_i\nabla f_i/s_i$ are exactly $\pi$. Rescaling $\lambda$ changes $S$
only by a constant, so the inverse is diagonal in $\log\lambda$ up to a constant that
renormalisation removes. The smooth weighted Tchebycheff of \citet{Lin2024STCH},
$\tau\log\sum_ie^{\lambda_ig_i/\tau}$ with softmax weights $p$, has normal
$n\propto p\odot\lambda$. Holding this normal fixed gives $\delta\log\lambda_i=(\tau c-\lambda_i\,\delta g_i)/(\tau+\lambda_ig_i)$, where the scalar $c$ is fixed by the simplex constraint. The feedback therefore depends on each particle's position through
$\lambda_ig_i/\tau$. As $\tau\to0$ the step approaches $-\delta g_i/g_i$, which is ill-conditioned near the reference point. More importantly, the coefficients $p\odot\lambda$ sum
to $\sum_ip_i\lambda_i\le1$: particles with small weights descend more slowly under a
common $\eta_x$, and $\norm{\nabla_xS}\le\varepsilon$ certifies only a Pareto-stationarity
residual of $\varepsilon/\sum_ip_i\lambda_i$, whereas for~\eqref{eq:stch} it certifies
$\varepsilon$ for every particle (Theorem~\ref{thm:iter}), which makes the evolutionary approach feasible.

\subsection{Outer Evolutionary Loop}
\label{sec:evo_gate}
The outer loop promotes exploration across disconnected fronts with
fresh restarts. It searches over the scalarisation genome
$(\lambda,\tau)\in\Delta^{m-1}\times\mathcal T$, an $m$-dimensional space
independent of $d$, and keeps an archive $\mathcal A$ of converged,
well-separated solutions, generated after $G$ generations.

\paragraph{One generation.}
\begin{enumerate}
  \item \emph{Breed.} Draw $C$ child genomes from $\mathcal A$, uniformly at random in the first generation.
  \item \emph{Restart and solve.} Initialise each child at a fresh
    $x_0\sim\mathrm{Unif}(D)$ with its genome's $(\lambda,\tau)$, and run
    Algorithm~\ref{alg:tts} for $T_{\mathrm{in}}$ steps on the $C$ children
    jointly, so that repulsion acts among siblings.  Each child returns $(x^*,\lambda^*,F^*)$, and its final weights $\lambda^*$
    become its genome in the archive.
  \item \emph{Convergence test.} Discard the child unless
    $\mathrm{stat}(x^*)\le\varepsilon$, where $\mathrm{stat}$ is the gradient
    norm $\norm{\nabla_x S_{\lambda^*,\tau}(x^*)}$ on the interior of $D$ and
    the projected (KKT) residual at active box constraints (Appendix \ref{app:evo-defs}). Every archived point is approximately Pareto-stationary.
  \item \emph{Spacing test.} Let
    $\mathcal N=\{a\in\mathcal A: d_s(F^*,F_a)<r\}$ with
    $d_s(F_a,F_b)=\norm{(F_a-F_b)/s}$ and $s$ fixed after the first generation.
    If $\mathcal N=\emptyset$, add the child. If the child is more stationary
    than every member of $\mathcal N$, it replaces all of $\mathcal N$.
    Otherwise discard it. In particular, $r$ controls the maximum size of $\mathcal A$: a larger
    radius keeps fewer, more spaced particles (Appendix~\ref{app:spacing-gate}).
\end{enumerate}
Archived points are always at least $r$ apart, so the archive holds of order
$(1/r)^{m-1}$ points. Because replacement is decided by stationarity, a child can
replace a point that dominates it. This affects 0.9\% of the returned points, and an
optional dominance guard removes it at no cost in IGD (Appendix~\ref{app:archive}).

\begin{figure}[t]
\centering
\captionsetup[algorithm]{font=scriptsize,labelfont={bf,scriptsize},skip=1pt}
\begin{minipage}[t]{0.49\linewidth}
\begin{algorithm}[H]
\caption{TWARD-S (inner)}
\label{alg:tts}
\scriptsize
\begin{algorithmic}[1]
\Require $f,N,T,\eta_x,\eta_\lambda,\tau,\gamma,\kappa,h$
\State init $x_k\in\mathcal{D}$, $\lambda_k$ on $\Delta_{m-1}$
\For{$t=1,\dots,T$}
  \State $F_k\gets f(x_k)$,\ $\pi_k\gets$ softmax \eqref{eq:stch-grad}
  \State $x_k\gets x_k-\eta_x\sum_i(\pi_{k,i}/s_i)\nabla f_i$ \Comment{fast}
  \State $\hat r_k\gets$ \eqref{eq:repulse},\ $\tilde g_k\gets$ \eqref{eq:gtilde}
  \State $\lambda_k\gets\mathrm{normalize}(\lambda_k\odot e^{-\eta_\lambda\tilde g_k})$ \Comment{slow}
\EndFor
\State \Return $\{(x_k,\lambda_k,F_k)\}$
\end{algorithmic}
\end{algorithm}
\end{minipage}\hfill
\begin{minipage}[t]{0.49\linewidth}
\begin{algorithm}[H]
\caption{TWARD (outer)}
\label{alg:evo}
\scriptsize
\begin{algorithmic}[1]
\Require $f,\mathcal{T},C,r,\varepsilon,T_{\mathrm{in}},G$
\State $A\gets\emptyset$
\For{$g=1,\dots,G$ (in parallel)}
  \State breed $C$ genomes from $A$ (random if $A=\emptyset$)
  \For{each genome}
    \State restart $x_0$, run Alg.~\ref{alg:tts} $\to(x^*,\lambda^*,F^*)$
    \If{$\mathrm{stat}(x^*)>\varepsilon$} reject
    \Else\ add, replace or reject by $r$-spacing on $d_s$
    \EndIf
  \EndFor
\EndFor
\State \Return $A$
\end{algorithmic}
\end{algorithm}
\end{minipage}
\end{figure}

\section{Experiments}
\label{sec:exp}

We evaluate  \textbf{TWARD-S} (solver
alone) and \textbf{TWARD} (outer search over $(\lambda,\tau)$). Baselines are
LibMOON preference methods (EPO, PMGDA, MGDA-UB, PMTL), MOO-SVGD, HVGrad and four
aggregations \citep{Zhang2024LibMOON}. Benchmarks are ZDT
\citep{Zitzler2000ZDT}, DTLZ \citep{Deb2005DTLZ}, WFG \citep{Huband2006WFG} and
ZCAT \citep{ZapotecasMartinez2023ZCAT}, scored by IGD~$\downarrow$ and HV~$\uparrow$
against the pymoo true fronts \citep{Blank2020pymoo}.

Fairness is counted in Jacobian evaluations of $F$. TWARD-S and every LibMOON
baseline return $N{=}100$ solutions over $T{=}1600$ steps ($N\times T$
Jacobians). TWARD uses short inner trajectories of length $T=400$ and matches that
budget at $G{=}4$ with $n_{\mathrm{init}}{=}n_{\mathrm{children}}{=}100$.
This assumes that evaluating $f$ and its Jacobian is the main cost per step. The
repulsion, the weight update and the archive tests do not evaluate $f$, and their
cost does not depend on $d$. On the same machine a full TWARD run takes a median of
19\,s per problem, against 10 to 19 minutes for the LibMOON baselines, but the
implementations differ (JAX vs.\ PyTorch), so this is a practical cost and not an
algorithmic speed-up (Appendix~\ref{app:scaling}).
Most problems are $m{=}3$ in decision dimension $d{\in}\{12,22,30\}$
(ZDT3 is $m{=}2$, $d{=}30$). Full $(d,m)$ and position/distance splits are in
Table~\ref{tab:problem-dims} with geometries ZDT3 (disconnected),
DTLZ5/6 (degenerate), DTLZ7 (patches), WFG7 (concave), and
ZCAT1/14/15 (irregular).

\subsection{Repulsion and weight adaptation are necessary}
\label{sec:exp:ablation}
Without objective-space repulsion the scalarisation collapses onto a small part of the front, even at the same budget. Freezing every hyper-parameter except $\gamma$, at identical cost ($N{=}100$, $T{=}1600$, TWARD-S), shows that the repulsion is what spreads the solutions.
Figure~\ref{fig:ablation} compares WFG7 and ZDT3 with $\gamma=0$ and $\gamma>0$. Further problems are in Appendix~\ref{app:ablation-all}.

\begin{figure}[h!]
  \centering
  \begin{subfigure}[t]{0.24\linewidth}\centering
    \includegraphics[width=\linewidth,height=0.2\textheight,keepaspectratio]{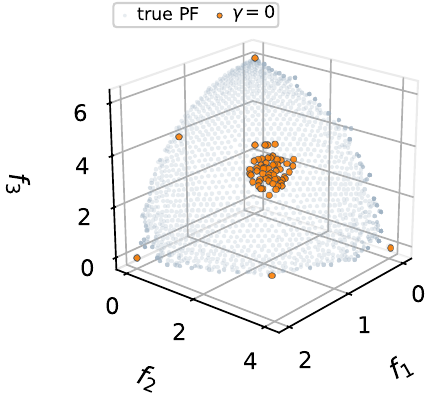}
    \caption{WFG7, $\gamma{=}0$}\label{fig:ablation-wfg7-g0}
  \end{subfigure}\hfill
  \begin{subfigure}[t]{0.24\linewidth}\centering
    \includegraphics[width=\linewidth,height=0.2\textheight,keepaspectratio]{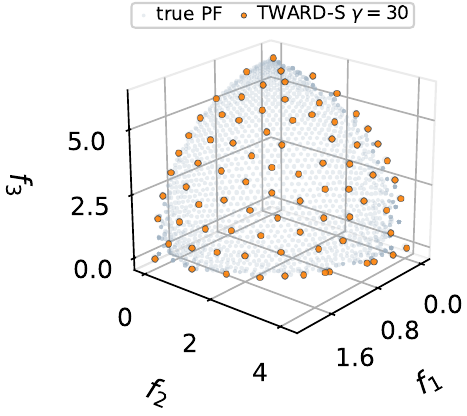}
    \caption{WFG7, $\gamma{>}0$}\label{fig:ablation-wfg7-tuned}
  \end{subfigure}\hfill
  \begin{subfigure}[t]{0.24\linewidth}\centering
    \includegraphics[width=\linewidth,height=0.2\textheight,keepaspectratio]{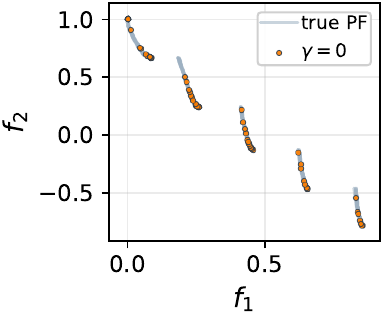}
    \caption{ZDT3, $\gamma{=}0$}\label{fig:ablation-zdt3-g0}
  \end{subfigure}\hfill
  \begin{subfigure}[t]{0.24\linewidth}\centering
    \includegraphics[width=\linewidth,height=0.2\textheight,keepaspectratio]{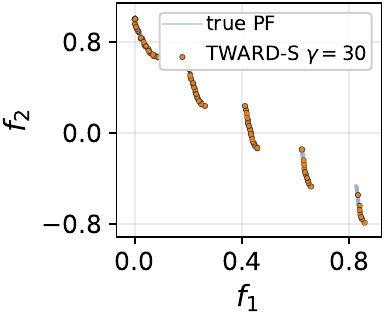}
    \caption{ZDT3, $\gamma{>}0$}\label{fig:ablation-zdt3-tuned}
  \end{subfigure}
  \caption{TWARD-S with repulsion off ($\gamma{=}0$) and on ($\gamma{>}0$).}
  \label{fig:ablation}
\end{figure}
TWARD uses many short trajectories with restarts. Table~\ref{tab:ablation-cost}
separates the restarts from the weight adaptation by changing one component at a
time (33 problems, 5 seeds, 160k Jacobians). Removing the repulsion or freezing the
weights raises the median IGD by 43\% and 30\%. Random restarts with the same solver
and archive change little, while random restarts with frozen weights are far worse,
so the gain comes from the weight adaptation. A single $\tau$ fails on some problems
(ZDT3, IGD $0.010\to0.256$). Removing the archive tests lowers IGD by 7\%, mostly
because IGD does not penalise the extra non-stationary points
(Appendix~\ref{app:ablation-cost}).

\subsection{Coverage against baselines}
\label{sec:exp:fronts}

\begin{figure}[h!]
  \centering
  \begin{subfigure}[t]{0.24\linewidth}\centering
    \includegraphics[width=\linewidth,height=0.16\textheight,keepaspectratio]{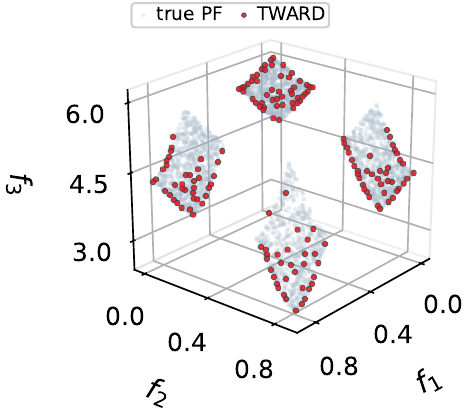}
    \caption{\#1 TWARD}\label{fig:front-dtlz7-ours-evo}
  \end{subfigure}\hfill
  \begin{subfigure}[t]{0.24\linewidth}\centering
    \includegraphics[width=\linewidth,height=0.16\textheight,keepaspectratio]{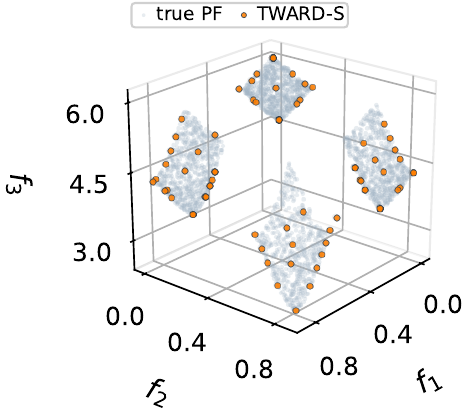}
    \caption{\#2 TWARD-S}\label{fig:front-dtlz7-ours-solver}
  \end{subfigure}\hfill
  \begin{subfigure}[t]{0.24\linewidth}\centering
    \includegraphics[width=\linewidth,height=0.16\textheight,keepaspectratio]{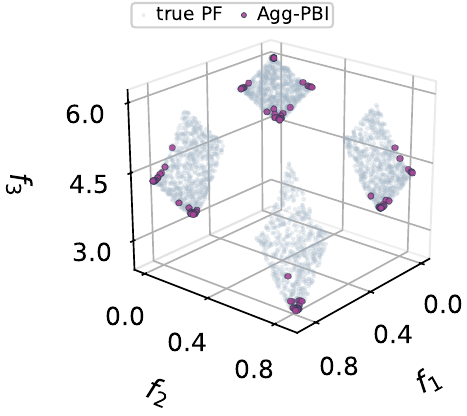}
    \caption{\#3 PBI}\label{fig:front-dtlz7-PBI}
  \end{subfigure}\hfill
  \begin{subfigure}[t]{0.24\linewidth}\centering
    \includegraphics[width=\linewidth,height=0.16\textheight,keepaspectratio]{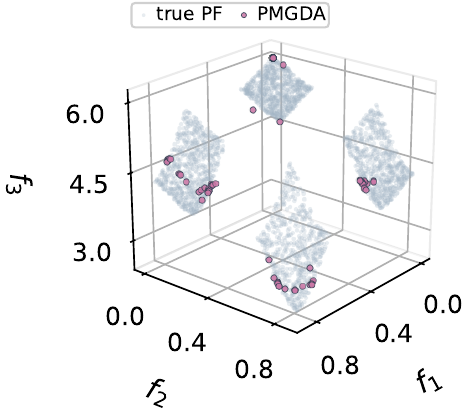}
    \caption{\#4 PMGDA}\label{fig:front-dtlz7-PMGDA}
  \end{subfigure}
  \caption{DTLZ7: both of ours plus the two best baselines (IGD rank).}
  \label{fig:fronts-dtlz7}
\end{figure}

Figure~\ref{fig:fronts-dtlz7} shows DTLZ7, a heavily non-convex disconnected
benchmark with $m{=}3$ objectives and $d{=}22$ decision variables
(Table~\ref{tab:problem-dims}).
The panels are the IGD top four of all twelve methods.
TWARD and TWARD-S take ranks~1--2 and cover the patches.
PBI and PMGDA are next and leave gaps.
Full twelve-method fronts and tables are in
Appendices~\ref{app:fronts-all} and~\ref{app:full-tables}.

\subsection{Running TWARD for more generations}
\label{sec:exp:more}
Every method in the tables is tuned and run at one matched cost, which for TWARD
means only $G{=}4$ generations. We see that more steps only refine the region discovered
but do not open new ones (see Appendix~\ref{app:ladder}). TWARD therefore spends extra budget on fresh genomes and restarts rather than longer trajectories.

We run the outer loop to $G{=}100$ at the same inner horizon
$T_{\mathrm{in}}{=}400$ ($25\times$ the matched cost).
IGD falls monotonically on every problem, and most of the gain arrives by
$G{=}25$. For $G{=}0$ (TWARD-S), $25$ and $100$, IGD is
$0.235\to0.089\to0.053$ on WFG7,
$0.096\to0.036\to0.024$ on DTLZ7,
$0.142\to0.047\to0.035$ on ZCAT2 and
$0.297\to0.096\to0.069$ on ZCAT18.
The $G{=}100$ values are two to four times smaller than the matched $G{=}4$ entries of
Tables~\ref{tab:res_zdt_dtlz}--\ref{tab:res_zcat} (held-out seeds).

\begin{figure}[h!]
  \centering
  \begin{subfigure}[t]{0.24\linewidth}\centering
    \includegraphics[width=\linewidth,height=0.18\textheight,keepaspectratio]{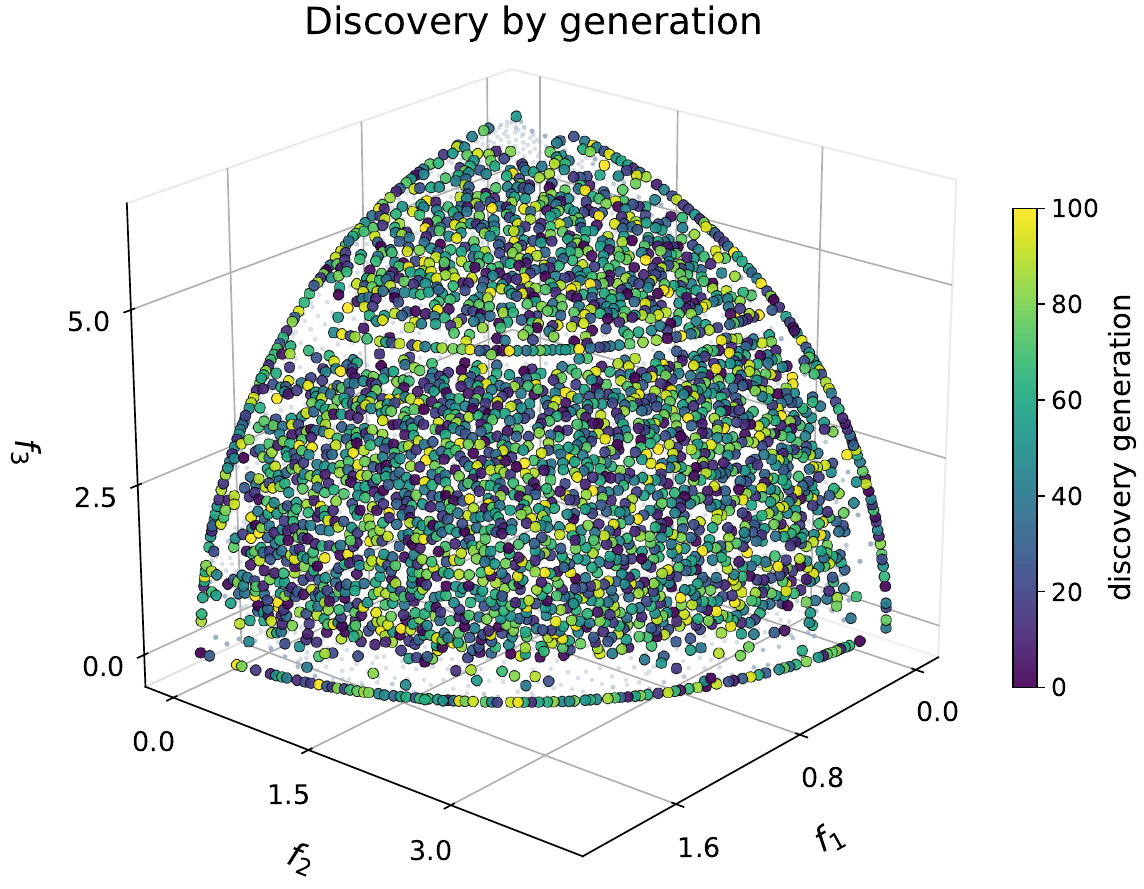}
    \caption{WFG7}\label{fig:more-archive-wfg7}
  \end{subfigure}\hfill
  \begin{subfigure}[t]{0.24\linewidth}\centering
    \includegraphics[width=\linewidth,height=0.18\textheight,keepaspectratio]{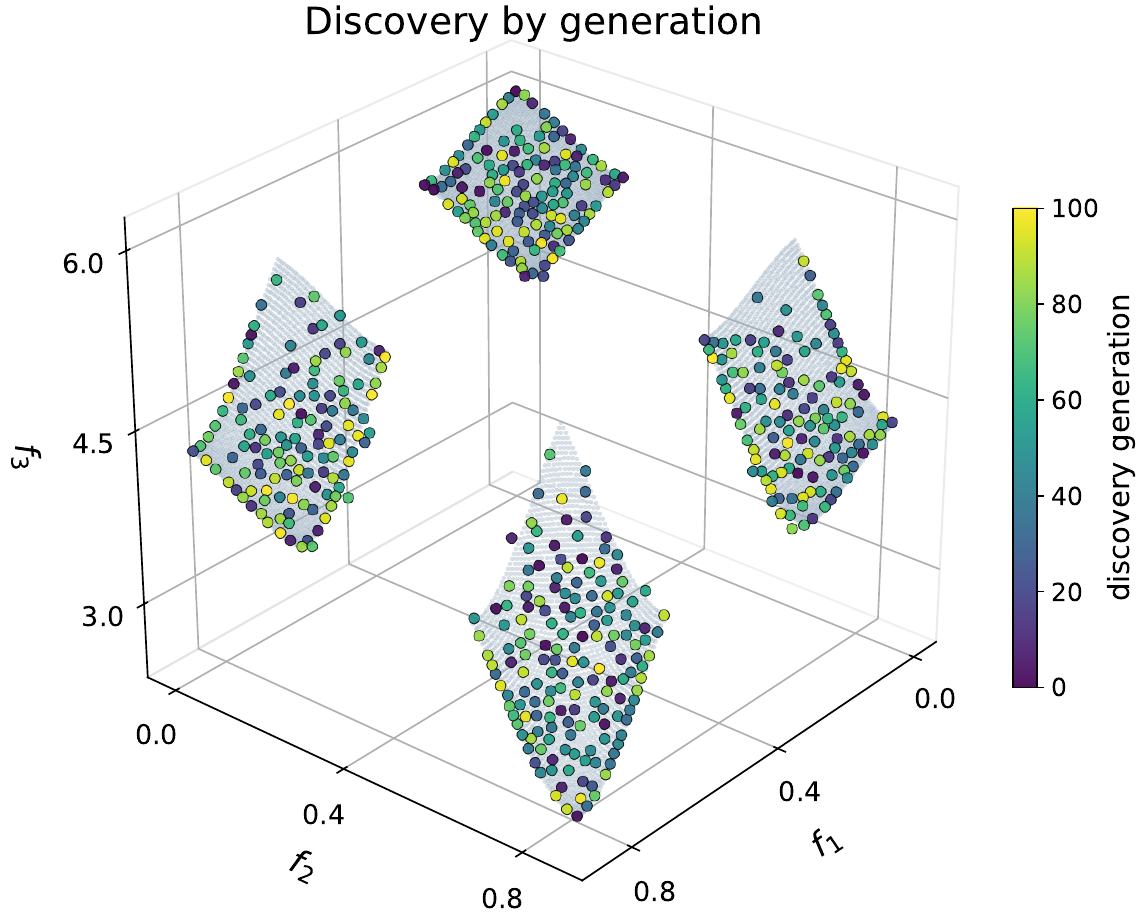}
    \caption{DTLZ7}\label{fig:more-archive-dtlz7}
  \end{subfigure}\hfill
  \begin{subfigure}[t]{0.24\linewidth}\centering
    \includegraphics[width=\linewidth,height=0.18\textheight,keepaspectratio]{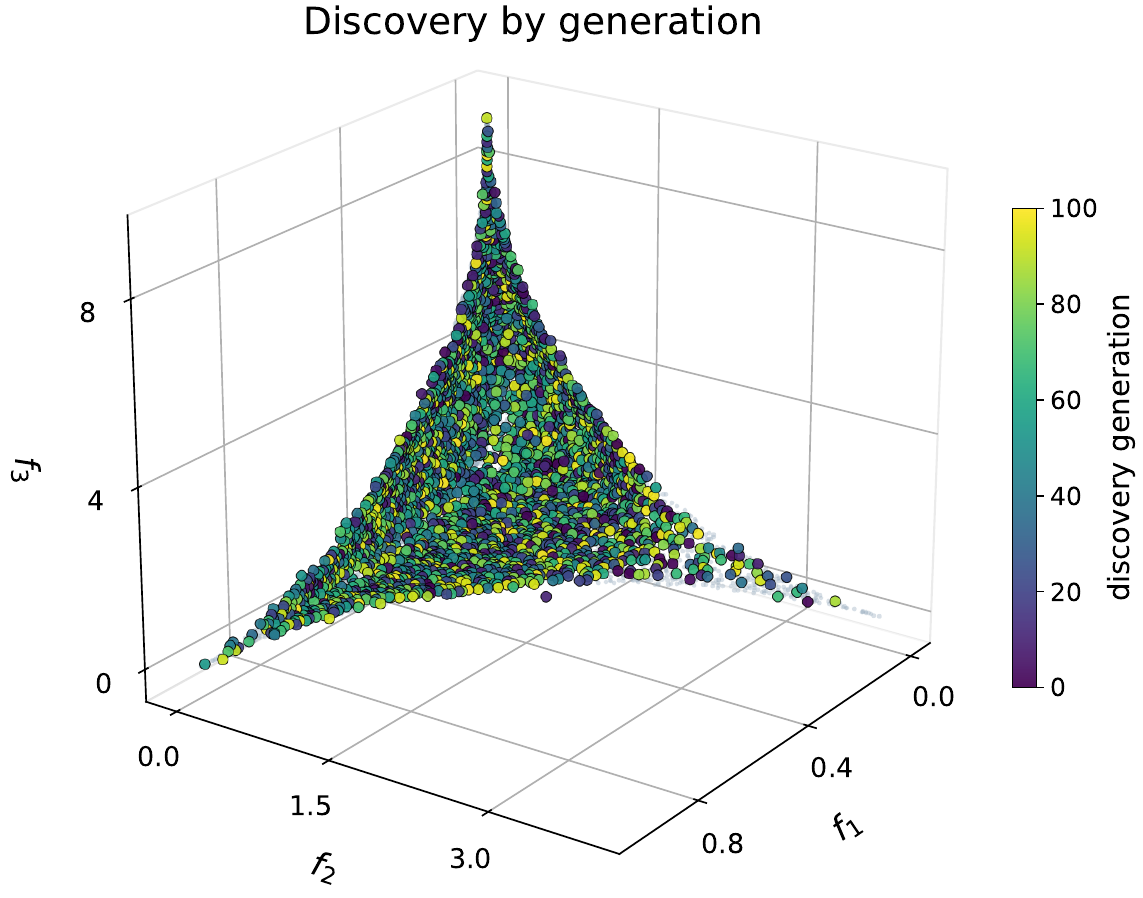}
    \caption{ZCAT2}\label{fig:more-archive-zcat2}
  \end{subfigure}\hfill
  \begin{subfigure}[t]{0.24\linewidth}\centering
    \includegraphics[width=\linewidth,height=0.18\textheight,keepaspectratio]{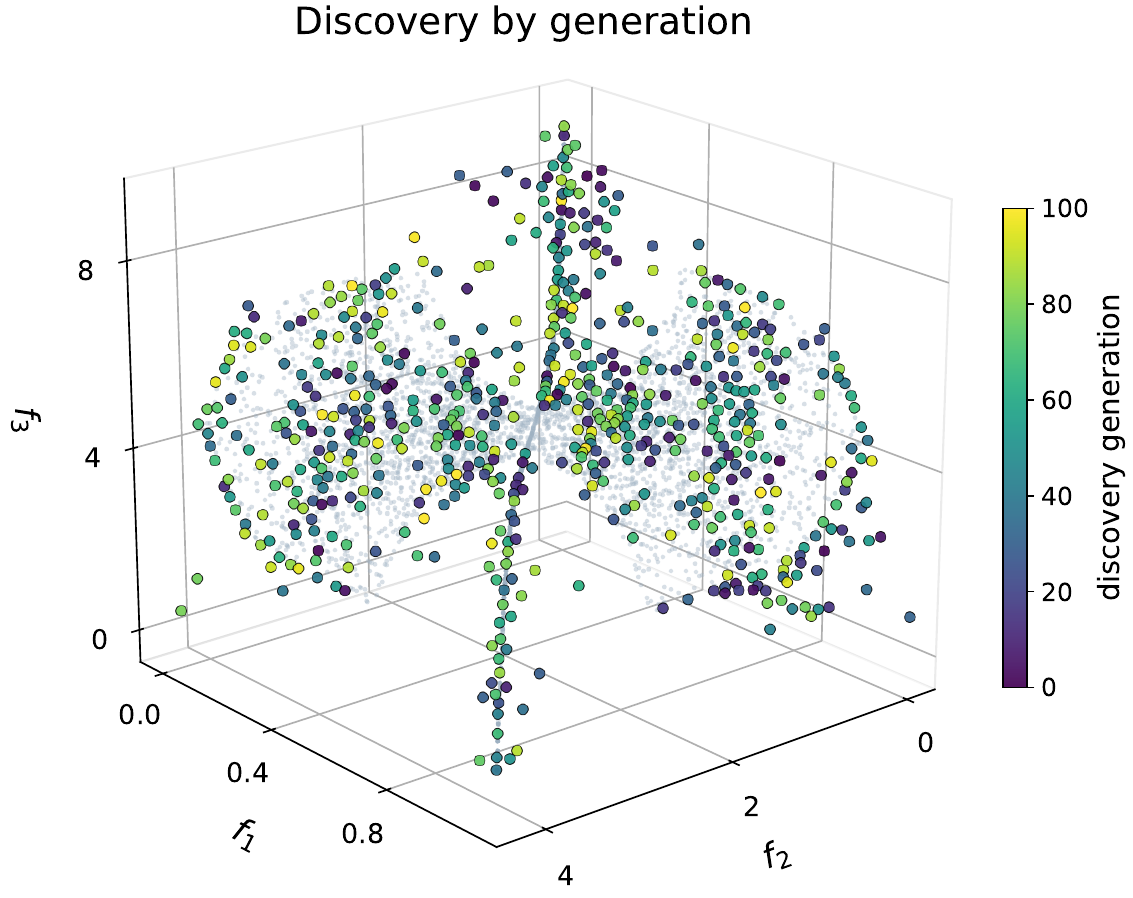}
    \caption{ZCAT18}\label{fig:more-archive-zcat18}
  \end{subfigure}
  \caption{TWARD tuned at $G=4$ run for $G{=}100$.}
  \label{fig:more-archive}
\end{figure}

Figure~\ref{fig:more-archive} shows where the gain comes from. Early generations
already touch every component of the front, and with TWARD-S all four DTLZ7
patches are hit (Appendix~\ref{app:more}). Later generations (yellow) sit between
earlier ones across the whole front rather than in new regions. Extra
generations fill the gaps between existing particles and replace less stationary
ones through the spacing contest. Each problem defeats a single gradient flow for a
different reason. WFG7 has a bias that crowds uniform weights into part of the front,
DTLZ7 has four patches that a descent path cannot cross between, and the ZCAT
problems ($d{=}30$, objectives scaled $1{:}4{:}9$) have curved Pareto sets, with long
thin arms on ZCAT2 that are covered to their tips and a switch between 2-D wings and
a 1-D curve on ZCAT18.

\subsection{Quantitative comparison}
\label{sec:exp:tables}
Tables~\ref{tab:res_zdt_dtlz}--\ref{tab:res_zcat} report IGD/HV (mean$\pm$std).  Twelve-method fronts for every tabulated problem are in
Appendix~\ref{app:fronts-all}. TWARD and
TWARD-S dominate disconnected and degenerate DTLZ fronts (DTLZ5--7), while HVGrad
still edges smooth ZDT3. DTLZ6 is the harder twin of DTLZ5 (a steeper $g$), and every other gradient baseline stays off the front. Only TWARD-S and TWARD reach it. On WFG and ZCAT,
TWARD is first on most rows by IGD. The runner-up is often HVGrad or TWARD-S, not always the solver alone. Robustness across seeds is discussed in Appendix~\ref{app:tuning}.

By a two-sided Wilcoxon rank-sum test over the 5 seeds, the better of our variants
is significantly better than the best baseline on 25 of 33 problems and worse on two
(ZDT3 against HVGrad, WFG4 against MOO-SVGD, Appendix~\ref{app:stats}). The outer
loop helps most where finding new regions is the bottleneck (ZCAT, DTLZ7) and least
on DTLZ6 and WFG3, where convergence is (Appendix~\ref{app:outer-loop}). A single
default configuration raises the median IGD by 18\% (Appendix~\ref{app:default}).
Against EMO weight adaptation (MOEA/D-AWA, NSGA-III, RVEA), our IGD is
1.5--7.7$\times$ lower on all 20 ZCAT problems, while the EMO methods are best on 7
of 35 problems, mostly WFG (Appendix~\ref{app:emo}).

\begin{table}[htbp!]
  \centering
  \footnotesize
  \setlength{\tabcolsep}{2.5pt}
  \renewcommand{\arraystretch}{1.15}
  \makebox[\textwidth][c]{\resizebox{1.18\textwidth}{!}{%
  \begin{tabular}{lcccccccccccc}
    \toprule
    Problem & \multicolumn{2}{c}{TWARD-S} & \multicolumn{2}{c}{TWARD} & \multicolumn{2}{c}{HVGrad} & \multicolumn{2}{c}{MOO-SVGD} & \multicolumn{2}{c}{soft-Tche} & \multicolumn{2}{c}{EPO} \\
    \cmidrule(lr){2-3} \cmidrule(lr){4-5} \cmidrule(lr){6-7} \cmidrule(lr){8-9} \cmidrule(lr){10-11} \cmidrule(lr){12-13}
     & IGD & HV & IGD & HV & IGD & HV & IGD & HV & IGD & HV & IGD & HV \\
    \midrule
    ZDT3 & \cellcolor[HTML]{C5CDD6}$0.010{\scriptstyle\,\pm0.000}$ & \cellcolor[HTML]{C5CDD6}$1.094{\scriptstyle\,\pm0.000}$ & \cellcolor[HTML]{E0B089}$0.010{\scriptstyle\,\pm0.001}$ & \cellcolor[HTML]{E0B089}$1.093{\scriptstyle\,\pm0.000}$ & \cellcolor[HTML]{F4D35E}$\mathbf{0.005}{\scriptstyle\,\pm0.000}$ & \cellcolor[HTML]{F4D35E}$\mathbf{1.096}{\scriptstyle\,\pm0.000}$ & $0.088{\scriptstyle\,\pm0.013}$ & $1.031{\scriptstyle\,\pm0.033}$ & $0.033{\scriptstyle\,\pm0.003}$ & $1.084{\scriptstyle\,\pm0.002}$ & $0.046{\scriptstyle\,\pm0.005}$ & $1.060{\scriptstyle\,\pm0.010}$ \\
    DTLZ2 & \cellcolor[HTML]{E0B089}$0.055{\scriptstyle\,\pm0.001}$ & \cellcolor[HTML]{C5CDD6}$0.751{\scriptstyle\,\pm0.001}$ & \cellcolor[HTML]{F4D35E}$\mathbf{0.029}{\scriptstyle\,\pm0.001}$ & \cellcolor[HTML]{F4D35E}$\mathbf{0.779}{\scriptstyle\,\pm0.000}$ & $0.089{\scriptstyle\,\pm0.004}$ & $0.711{\scriptstyle\,\pm0.003}$ & $0.065{\scriptstyle\,\pm0.002}$ & \cellcolor[HTML]{E0B089}$0.735{\scriptstyle\,\pm0.002}$ & $0.060{\scriptstyle\,\pm0.001}$ & $0.715{\scriptstyle\,\pm0.002}$ & \cellcolor[HTML]{C5CDD6}$0.055{\scriptstyle\,\pm0.000}$ & $0.682{\scriptstyle\,\pm0.001}$ \\
    DTLZ5 & \cellcolor[HTML]{F4D35E}$\mathbf{0.007}{\scriptstyle\,\pm0.000}$ & \cellcolor[HTML]{C5CDD6}$0.133{\scriptstyle\,\pm0.000}$ & \cellcolor[HTML]{C5CDD6}$0.007{\scriptstyle\,\pm0.001}$ & \cellcolor[HTML]{F4D35E}$\mathbf{0.133}{\scriptstyle\,\pm0.000}$ & $0.233{\scriptstyle\,\pm0.174}$ & $0.091{\scriptstyle\,\pm0.031}$ & $0.016{\scriptstyle\,\pm0.000}$ & $0.128{\scriptstyle\,\pm0.000}$ & \cellcolor[HTML]{E0B089}$0.009{\scriptstyle\,\pm0.001}$ & \cellcolor[HTML]{E0B089}$0.132{\scriptstyle\,\pm0.000}$ & $0.010{\scriptstyle\,\pm0.001}$ & $0.124{\scriptstyle\,\pm0.001}$ \\
    DTLZ6 & \cellcolor[HTML]{F4D35E}$\mathbf{0.008}{\scriptstyle\,\pm0.001}$ & \cellcolor[HTML]{F4D35E}$\mathbf{0.133}{\scriptstyle\,\pm0.000}$ & \cellcolor[HTML]{C5CDD6}$0.022{\scriptstyle\,\pm0.011}$ & \cellcolor[HTML]{C5CDD6}$0.125{\scriptstyle\,\pm0.006}$ & $3.234{\scriptstyle\,\pm0.003}$ & \cellcolor[HTML]{E0B089}$0.000{\scriptstyle\,\pm0.000}$ & $3.228{\scriptstyle\,\pm0.001}$ & \cellcolor[HTML]{E0B089}$0.000{\scriptstyle\,\pm0.000}$ & \cellcolor[HTML]{E0B089}$3.165{\scriptstyle\,\pm0.000}$ & \cellcolor[HTML]{E0B089}$0.000{\scriptstyle\,\pm0.000}$ & $3.174{\scriptstyle\,\pm0.003}$ & \cellcolor[HTML]{E0B089}$0.000{\scriptstyle\,\pm0.000}$ \\
    DTLZ7 & \cellcolor[HTML]{C5CDD6}$0.092{\scriptstyle\,\pm0.004}$ & \cellcolor[HTML]{C5CDD6}$1.402{\scriptstyle\,\pm0.004}$ & \cellcolor[HTML]{F4D35E}$\mathbf{0.090}{\scriptstyle\,\pm0.014}$ & \cellcolor[HTML]{F4D35E}$\mathbf{1.416}{\scriptstyle\,\pm0.009}$ & $0.296{\scriptstyle\,\pm0.034}$ & $1.010{\scriptstyle\,\pm0.079}$ & $0.281{\scriptstyle\,\pm0.028}$ & $0.995{\scriptstyle\,\pm0.017}$ & \cellcolor[HTML]{E0B089}$0.235{\scriptstyle\,\pm0.019}$ & \cellcolor[HTML]{E0B089}$1.248{\scriptstyle\,\pm0.024}$ & $0.360{\scriptstyle\,\pm0.035}$ & $0.871{\scriptstyle\,\pm0.027}$ \\
    WFG1 & \cellcolor[HTML]{F4D35E}$\mathbf{1.514}{\scriptstyle\,\pm0.233}$ & \cellcolor[HTML]{F4D35E}$\mathbf{17.265}{\scriptstyle\,\pm4.082}$ & \cellcolor[HTML]{C5CDD6}$1.525{\scriptstyle\,\pm0.163}$ & \cellcolor[HTML]{C5CDD6}$17.083{\scriptstyle\,\pm2.960}$ & $1.704{\scriptstyle\,\pm0.003}$ & $10.167{\scriptstyle\,\pm0.080}$ & $2.086{\scriptstyle\,\pm0.414}$ & $5.357{\scriptstyle\,\pm4.374}$ & $1.709{\scriptstyle\,\pm0.004}$ & $9.969{\scriptstyle\,\pm0.087}$ & \cellcolor[HTML]{E0B089}$1.693{\scriptstyle\,\pm0.002}$ & \cellcolor[HTML]{E0B089}$10.625{\scriptstyle\,\pm0.064}$ \\
    WFG2 & $0.467{\scriptstyle\,\pm0.082}$ & $54.982{\scriptstyle\,\pm3.365}$ & \cellcolor[HTML]{F4D35E}$\mathbf{0.287}{\scriptstyle\,\pm0.034}$ & \cellcolor[HTML]{C5CDD6}$59.011{\scriptstyle\,\pm0.265}$ & \cellcolor[HTML]{C5CDD6}$0.304{\scriptstyle\,\pm0.009}$ & \cellcolor[HTML]{F4D35E}$\mathbf{59.494}{\scriptstyle\,\pm0.057}$ & \cellcolor[HTML]{E0B089}$0.329{\scriptstyle\,\pm0.018}$ & \cellcolor[HTML]{E0B089}$58.539{\scriptstyle\,\pm0.208}$ & $0.373{\scriptstyle\,\pm0.044}$ & $58.174{\scriptstyle\,\pm0.390}$ & $0.486{\scriptstyle\,\pm0.072}$ & $55.860{\scriptstyle\,\pm0.472}$ \\
    WFG3 & \cellcolor[HTML]{F4D35E}$\mathbf{0.022}{\scriptstyle\,\pm0.001}$ & \cellcolor[HTML]{F4D35E}$\mathbf{6.646}{\scriptstyle\,\pm0.004}$ & \cellcolor[HTML]{C5CDD6}$0.035{\scriptstyle\,\pm0.006}$ & \cellcolor[HTML]{C5CDD6}$6.571{\scriptstyle\,\pm0.020}$ & \cellcolor[HTML]{E0B089}$0.043{\scriptstyle\,\pm0.003}$ & \cellcolor[HTML]{E0B089}$6.534{\scriptstyle\,\pm0.014}$ & $0.092{\scriptstyle\,\pm0.026}$ & $6.237{\scriptstyle\,\pm0.163}$ & $0.052{\scriptstyle\,\pm0.001}$ & $6.202{\scriptstyle\,\pm0.002}$ & $0.066{\scriptstyle\,\pm0.005}$ & $5.985{\scriptstyle\,\pm0.056}$ \\
    WFG4 & $0.640{\scriptstyle\,\pm0.092}$ & $21.245{\scriptstyle\,\pm0.536}$ & \cellcolor[HTML]{C5CDD6}$0.482{\scriptstyle\,\pm0.026}$ & \cellcolor[HTML]{C5CDD6}$24.529{\scriptstyle\,\pm0.417}$ & \cellcolor[HTML]{E0B089}$0.492{\scriptstyle\,\pm0.021}$ & \cellcolor[HTML]{E0B089}$23.648{\scriptstyle\,\pm0.703}$ & \cellcolor[HTML]{F4D35E}$\mathbf{0.459}{\scriptstyle\,\pm0.022}$ & \cellcolor[HTML]{F4D35E}$\mathbf{25.418}{\scriptstyle\,\pm0.733}$ & $0.580{\scriptstyle\,\pm0.026}$ & $22.305{\scriptstyle\,\pm0.819}$ & $0.597{\scriptstyle\,\pm0.034}$ & $21.460{\scriptstyle\,\pm0.768}$ \\
    WFG5 & \cellcolor[HTML]{C5CDD6}$0.236{\scriptstyle\,\pm0.012}$ & \cellcolor[HTML]{C5CDD6}$30.240{\scriptstyle\,\pm0.200}$ & \cellcolor[HTML]{F4D35E}$\mathbf{0.215}{\scriptstyle\,\pm0.012}$ & \cellcolor[HTML]{F4D35E}$\mathbf{30.578}{\scriptstyle\,\pm0.466}$ & $0.310{\scriptstyle\,\pm0.017}$ & \cellcolor[HTML]{E0B089}$29.017{\scriptstyle\,\pm0.023}$ & $0.418{\scriptstyle\,\pm0.056}$ & $26.685{\scriptstyle\,\pm0.746}$ & $0.245{\scriptstyle\,\pm0.005}$ & $29.012{\scriptstyle\,\pm0.411}$ & \cellcolor[HTML]{E0B089}$0.240{\scriptstyle\,\pm0.006}$ & $28.552{\scriptstyle\,\pm0.350}$ \\
    WFG6 & \cellcolor[HTML]{E0B089}$0.220{\scriptstyle\,\pm0.004}$ & \cellcolor[HTML]{E0B089}$35.744{\scriptstyle\,\pm0.063}$ & \cellcolor[HTML]{F4D35E}$\mathbf{0.168}{\scriptstyle\,\pm0.001}$ & $34.907{\scriptstyle\,\pm0.079}$ & $0.293{\scriptstyle\,\pm0.009}$ & \cellcolor[HTML]{F4D35E}$\mathbf{36.094}{\scriptstyle\,\pm0.057}$ & \cellcolor[HTML]{C5CDD6}$0.202{\scriptstyle\,\pm0.003}$ & \cellcolor[HTML]{C5CDD6}$35.764{\scriptstyle\,\pm0.020}$ & $0.265{\scriptstyle\,\pm0.002}$ & $32.949{\scriptstyle\,\pm0.277}$ & $0.247{\scriptstyle\,\pm0.004}$ & $32.207{\scriptstyle\,\pm0.131}$ \\
    WFG7 & \cellcolor[HTML]{E0B089}$0.232{\scriptstyle\,\pm0.003}$ & \cellcolor[HTML]{E0B089}$35.908{\scriptstyle\,\pm0.054}$ & \cellcolor[HTML]{F4D35E}$\mathbf{0.160}{\scriptstyle\,\pm0.006}$ & \cellcolor[HTML]{F4D35E}$\mathbf{37.000}{\scriptstyle\,\pm0.057}$ & $0.317{\scriptstyle\,\pm0.008}$ & \cellcolor[HTML]{C5CDD6}$36.064{\scriptstyle\,\pm0.050}$ & \cellcolor[HTML]{C5CDD6}$0.211{\scriptstyle\,\pm0.002}$ & $35.717{\scriptstyle\,\pm0.080}$ & $0.260{\scriptstyle\,\pm0.004}$ & $32.726{\scriptstyle\,\pm0.305}$ & $0.249{\scriptstyle\,\pm0.007}$ & $32.187{\scriptstyle\,\pm0.178}$ \\
    WFG8 & $0.438{\scriptstyle\,\pm0.012}$ & \cellcolor[HTML]{E0B089}$27.863{\scriptstyle\,\pm0.450}$ & \cellcolor[HTML]{F4D35E}$\mathbf{0.313}{\scriptstyle\,\pm0.008}$ & \cellcolor[HTML]{F4D35E}$\mathbf{29.959}{\scriptstyle\,\pm0.156}$ & \cellcolor[HTML]{C5CDD6}$0.425{\scriptstyle\,\pm0.024}$ & \cellcolor[HTML]{C5CDD6}$29.066{\scriptstyle\,\pm0.526}$ & $0.439{\scriptstyle\,\pm0.039}$ & $26.273{\scriptstyle\,\pm0.784}$ & $0.462{\scriptstyle\,\pm0.013}$ & $24.472{\scriptstyle\,\pm0.487}$ & \cellcolor[HTML]{E0B089}$0.426{\scriptstyle\,\pm0.017}$ & $25.321{\scriptstyle\,\pm0.303}$ \\
    \bottomrule
  \end{tabular}}}
  \caption{ZDT3/DTLZ and WFG: IGD$\downarrow$/HV$\uparrow$. Gold/silver/bronze $=$ 1st/2nd/3rd.}
  \label{tab:res_zdt_dtlz}
  \label{tab:res_wfg}
\end{table}

\begin{table}[htbp!]
  \centering
  \footnotesize
  \setlength{\tabcolsep}{2.5pt}
  \renewcommand{\arraystretch}{1.15}
  \makebox[\textwidth][c]{\resizebox{1.18\textwidth}{!}{%
  \begin{tabular}{lcccccccccccc}
    \toprule
    Problem & \multicolumn{2}{c}{TWARD-S} & \multicolumn{2}{c}{TWARD} & \multicolumn{2}{c}{HVGrad} & \multicolumn{2}{c}{MOO-SVGD} & \multicolumn{2}{c}{soft-Tche} & \multicolumn{2}{c}{EPO} \\
    \cmidrule(lr){2-3} \cmidrule(lr){4-5} \cmidrule(lr){6-7} \cmidrule(lr){8-9} \cmidrule(lr){10-11} \cmidrule(lr){12-13}
     & IGD & HV & IGD & HV & IGD & HV & IGD & HV & IGD & HV & IGD & HV \\
    \midrule
    ZCAT1 & \cellcolor[HTML]{E0B089}$0.243{\scriptstyle\,\pm0.013}$ & \cellcolor[HTML]{E0B089}$36.003{\scriptstyle\,\pm0.212}$ & \cellcolor[HTML]{F4D35E}$\mathbf{0.178}{\scriptstyle\,\pm0.010}$ & \cellcolor[HTML]{F4D35E}$\mathbf{36.991}{\scriptstyle\,\pm0.099}$ & \cellcolor[HTML]{C5CDD6}$0.239{\scriptstyle\,\pm0.012}$ & \cellcolor[HTML]{C5CDD6}$36.767{\scriptstyle\,\pm0.122}$ & $0.581{\scriptstyle\,\pm0.052}$ & $31.968{\scriptstyle\,\pm0.673}$ & $0.280{\scriptstyle\,\pm0.010}$ & $35.600{\scriptstyle\,\pm0.176}$ & $0.687{\scriptstyle\,\pm0.071}$ & $24.539{\scriptstyle\,\pm0.875}$ \\
    ZCAT2 & \cellcolor[HTML]{E0B089}$0.180{\scriptstyle\,\pm0.006}$ & \cellcolor[HTML]{E0B089}$45.653{\scriptstyle\,\pm0.064}$ & \cellcolor[HTML]{F4D35E}$\mathbf{0.086}{\scriptstyle\,\pm0.003}$ & \cellcolor[HTML]{F4D35E}$\mathbf{45.863}{\scriptstyle\,\pm0.039}$ & \cellcolor[HTML]{C5CDD6}$0.162{\scriptstyle\,\pm0.012}$ & \cellcolor[HTML]{C5CDD6}$45.801{\scriptstyle\,\pm0.018}$ & $0.234{\scriptstyle\,\pm0.038}$ & $45.271{\scriptstyle\,\pm0.079}$ & $0.397{\scriptstyle\,\pm0.049}$ & $45.075{\scriptstyle\,\pm0.089}$ & $1.058{\scriptstyle\,\pm0.224}$ & $41.394{\scriptstyle\,\pm0.391}$ \\
    ZCAT3 & \cellcolor[HTML]{E0B089}$0.204{\scriptstyle\,\pm0.004}$ & \cellcolor[HTML]{E0B089}$23.657{\scriptstyle\,\pm0.025}$ & \cellcolor[HTML]{F4D35E}$\mathbf{0.130}{\scriptstyle\,\pm0.002}$ & \cellcolor[HTML]{F4D35E}$\mathbf{24.183}{\scriptstyle\,\pm0.029}$ & \cellcolor[HTML]{C5CDD6}$0.200{\scriptstyle\,\pm0.003}$ & \cellcolor[HTML]{C5CDD6}$23.722{\scriptstyle\,\pm0.079}$ & $0.284{\scriptstyle\,\pm0.025}$ & $22.196{\scriptstyle\,\pm0.266}$ & $0.349{\scriptstyle\,\pm0.024}$ & $18.846{\scriptstyle\,\pm0.535}$ & $0.448{\scriptstyle\,\pm0.002}$ & $18.527{\scriptstyle\,\pm0.154}$ \\
    ZCAT4 & \cellcolor[HTML]{E0B089}$0.252{\scriptstyle\,\pm0.008}$ & \cellcolor[HTML]{E0B089}$24.469{\scriptstyle\,\pm0.256}$ & \cellcolor[HTML]{F4D35E}$\mathbf{0.149}{\scriptstyle\,\pm0.004}$ & \cellcolor[HTML]{F4D35E}$\mathbf{25.904}{\scriptstyle\,\pm0.062}$ & \cellcolor[HTML]{C5CDD6}$0.213{\scriptstyle\,\pm0.010}$ & \cellcolor[HTML]{C5CDD6}$25.444{\scriptstyle\,\pm0.085}$ & $0.348{\scriptstyle\,\pm0.028}$ & $23.665{\scriptstyle\,\pm0.340}$ & $0.319{\scriptstyle\,\pm0.017}$ & $23.647{\scriptstyle\,\pm0.322}$ & $0.431{\scriptstyle\,\pm0.012}$ & $20.336{\scriptstyle\,\pm0.440}$ \\
    ZCAT5 & \cellcolor[HTML]{E0B089}$0.169{\scriptstyle\,\pm0.003}$ & $42.891{\scriptstyle\,\pm0.045}$ & \cellcolor[HTML]{F4D35E}$\mathbf{0.110}{\scriptstyle\,\pm0.005}$ & \cellcolor[HTML]{C5CDD6}$43.173{\scriptstyle\,\pm0.035}$ & \cellcolor[HTML]{C5CDD6}$0.154{\scriptstyle\,\pm0.007}$ & \cellcolor[HTML]{F4D35E}$\mathbf{43.208}{\scriptstyle\,\pm0.045}$ & $0.196{\scriptstyle\,\pm0.017}$ & \cellcolor[HTML]{E0B089}$43.063{\scriptstyle\,\pm0.081}$ & $0.257{\scriptstyle\,\pm0.020}$ & $42.146{\scriptstyle\,\pm0.230}$ & $0.495{\scriptstyle\,\pm0.050}$ & $37.774{\scriptstyle\,\pm0.538}$ \\
    ZCAT6 & \cellcolor[HTML]{C5CDD6}$0.235{\scriptstyle\,\pm0.014}$ & \cellcolor[HTML]{E0B089}$26.759{\scriptstyle\,\pm0.091}$ & \cellcolor[HTML]{F4D35E}$\mathbf{0.160}{\scriptstyle\,\pm0.011}$ & \cellcolor[HTML]{F4D35E}$\mathbf{27.747}{\scriptstyle\,\pm0.049}$ & \cellcolor[HTML]{E0B089}$0.247{\scriptstyle\,\pm0.028}$ & \cellcolor[HTML]{C5CDD6}$27.166{\scriptstyle\,\pm0.084}$ & $0.312{\scriptstyle\,\pm0.026}$ & $23.025{\scriptstyle\,\pm1.112}$ & $0.356{\scriptstyle\,\pm0.028}$ & $25.318{\scriptstyle\,\pm0.186}$ & $0.368{\scriptstyle\,\pm0.003}$ & $23.681{\scriptstyle\,\pm0.485}$ \\
    ZCAT7 & \cellcolor[HTML]{C5CDD6}$0.231{\scriptstyle\,\pm0.008}$ & \cellcolor[HTML]{E0B089}$25.044{\scriptstyle\,\pm0.260}$ & \cellcolor[HTML]{F4D35E}$\mathbf{0.148}{\scriptstyle\,\pm0.005}$ & \cellcolor[HTML]{C5CDD6}$25.898{\scriptstyle\,\pm0.068}$ & $0.378{\scriptstyle\,\pm0.017}$ & \cellcolor[HTML]{F4D35E}$\mathbf{25.911}{\scriptstyle\,\pm0.039}$ & \cellcolor[HTML]{E0B089}$0.322{\scriptstyle\,\pm0.010}$ & $24.655{\scriptstyle\,\pm0.279}$ & $0.386{\scriptstyle\,\pm0.029}$ & $22.413{\scriptstyle\,\pm0.101}$ & $0.372{\scriptstyle\,\pm0.017}$ & $19.727{\scriptstyle\,\pm0.304}$ \\
    ZCAT8 & \cellcolor[HTML]{C5CDD6}$0.235{\scriptstyle\,\pm0.017}$ & \cellcolor[HTML]{E0B089}$2.980{\scriptstyle\,\pm0.090}$ & \cellcolor[HTML]{F4D35E}$\mathbf{0.143}{\scriptstyle\,\pm0.013}$ & \cellcolor[HTML]{F4D35E}$\mathbf{3.298}{\scriptstyle\,\pm0.060}$ & $0.410{\scriptstyle\,\pm0.032}$ & $2.441{\scriptstyle\,\pm0.035}$ & \cellcolor[HTML]{E0B089}$0.240{\scriptstyle\,\pm0.030}$ & \cellcolor[HTML]{C5CDD6}$2.996{\scriptstyle\,\pm0.074}$ & $0.383{\scriptstyle\,\pm0.023}$ & $2.460{\scriptstyle\,\pm0.024}$ & $0.383{\scriptstyle\,\pm0.016}$ & $2.196{\scriptstyle\,\pm0.123}$ \\
    ZCAT9 & \cellcolor[HTML]{E0B089}$0.284{\scriptstyle\,\pm0.015}$ & \cellcolor[HTML]{E0B089}$13.144{\scriptstyle\,\pm0.150}$ & \cellcolor[HTML]{F4D35E}$\mathbf{0.209}{\scriptstyle\,\pm0.008}$ & \cellcolor[HTML]{C5CDD6}$13.187{\scriptstyle\,\pm0.081}$ & \cellcolor[HTML]{C5CDD6}$0.280{\scriptstyle\,\pm0.008}$ & \cellcolor[HTML]{F4D35E}$\mathbf{13.260}{\scriptstyle\,\pm0.070}$ & $0.429{\scriptstyle\,\pm0.062}$ & $11.335{\scriptstyle\,\pm0.459}$ & $0.416{\scriptstyle\,\pm0.023}$ & $12.353{\scriptstyle\,\pm0.191}$ & $0.501{\scriptstyle\,\pm0.041}$ & $10.364{\scriptstyle\,\pm0.596}$ \\
    ZCAT10 & \cellcolor[HTML]{C5CDD6}$0.119{\scriptstyle\,\pm0.003}$ & \cellcolor[HTML]{F4D35E}$\mathbf{6.041}{\scriptstyle\,\pm0.042}$ & \cellcolor[HTML]{F4D35E}$\mathbf{0.093}{\scriptstyle\,\pm0.002}$ & \cellcolor[HTML]{C5CDD6}$6.007{\scriptstyle\,\pm0.032}$ & \cellcolor[HTML]{E0B089}$0.143{\scriptstyle\,\pm0.005}$ & \cellcolor[HTML]{E0B089}$5.994{\scriptstyle\,\pm0.033}$ & $0.229{\scriptstyle\,\pm0.020}$ & $5.440{\scriptstyle\,\pm0.191}$ & $0.323{\scriptstyle\,\pm0.029}$ & $5.520{\scriptstyle\,\pm0.076}$ & $0.237{\scriptstyle\,\pm0.006}$ & $5.291{\scriptstyle\,\pm0.249}$ \\
    ZCAT11 & \cellcolor[HTML]{E0B089}$0.264{\scriptstyle\,\pm0.014}$ & \cellcolor[HTML]{E0B089}$23.436{\scriptstyle\,\pm0.150}$ & \cellcolor[HTML]{F4D35E}$\mathbf{0.186}{\scriptstyle\,\pm0.006}$ & \cellcolor[HTML]{F4D35E}$\mathbf{24.055}{\scriptstyle\,\pm0.106}$ & \cellcolor[HTML]{C5CDD6}$0.236{\scriptstyle\,\pm0.016}$ & \cellcolor[HTML]{C5CDD6}$24.051{\scriptstyle\,\pm0.313}$ & $0.329{\scriptstyle\,\pm0.035}$ & $22.767{\scriptstyle\,\pm0.573}$ & $0.431{\scriptstyle\,\pm0.023}$ & $21.898{\scriptstyle\,\pm0.384}$ & $0.532{\scriptstyle\,\pm0.030}$ & $19.277{\scriptstyle\,\pm0.988}$ \\
    ZCAT12 & \cellcolor[HTML]{E0B089}$0.236{\scriptstyle\,\pm0.005}$ & \cellcolor[HTML]{E0B089}$11.125{\scriptstyle\,\pm0.091}$ & \cellcolor[HTML]{F4D35E}$\mathbf{0.140}{\scriptstyle\,\pm0.006}$ & \cellcolor[HTML]{F4D35E}$\mathbf{11.724}{\scriptstyle\,\pm0.044}$ & \cellcolor[HTML]{C5CDD6}$0.213{\scriptstyle\,\pm0.006}$ & \cellcolor[HTML]{C5CDD6}$11.253{\scriptstyle\,\pm0.111}$ & $0.272{\scriptstyle\,\pm0.006}$ & $10.414{\scriptstyle\,\pm0.151}$ & $0.388{\scriptstyle\,\pm0.023}$ & $9.727{\scriptstyle\,\pm0.132}$ & $0.451{\scriptstyle\,\pm0.038}$ & $7.779{\scriptstyle\,\pm0.389}$ \\
    ZCAT13 & $0.353{\scriptstyle\,\pm0.053}$ & $29.336{\scriptstyle\,\pm0.797}$ & \cellcolor[HTML]{F4D35E}$\mathbf{0.157}{\scriptstyle\,\pm0.005}$ & \cellcolor[HTML]{C5CDD6}$31.366{\scriptstyle\,\pm0.072}$ & \cellcolor[HTML]{C5CDD6}$0.230{\scriptstyle\,\pm0.010}$ & \cellcolor[HTML]{F4D35E}$\mathbf{31.427}{\scriptstyle\,\pm0.042}$ & \cellcolor[HTML]{E0B089}$0.333{\scriptstyle\,\pm0.035}$ & \cellcolor[HTML]{E0B089}$29.625{\scriptstyle\,\pm0.479}$ & $0.511{\scriptstyle\,\pm0.081}$ & $26.466{\scriptstyle\,\pm0.653}$ & $0.834{\scriptstyle\,\pm0.036}$ & $25.544{\scriptstyle\,\pm0.734}$ \\
    ZCAT14 & $0.162{\scriptstyle\,\pm0.021}$ & \cellcolor[HTML]{E0B089}$17.406{\scriptstyle\,\pm0.078}$ & \cellcolor[HTML]{C5CDD6}$0.103{\scriptstyle\,\pm0.004}$ & $17.332{\scriptstyle\,\pm0.070}$ & \cellcolor[HTML]{F4D35E}$\mathbf{0.102}{\scriptstyle\,\pm0.015}$ & \cellcolor[HTML]{F4D35E}$\mathbf{17.636}{\scriptstyle\,\pm0.050}$ & $0.288{\scriptstyle\,\pm0.037}$ & $16.432{\scriptstyle\,\pm0.268}$ & \cellcolor[HTML]{E0B089}$0.126{\scriptstyle\,\pm0.009}$ & \cellcolor[HTML]{C5CDD6}$17.422{\scriptstyle\,\pm0.092}$ & $0.258{\scriptstyle\,\pm0.022}$ & $16.158{\scriptstyle\,\pm0.196}$ \\
    ZCAT15 & \cellcolor[HTML]{C5CDD6}$0.066{\scriptstyle\,\pm0.007}$ & \cellcolor[HTML]{F4D35E}$\mathbf{21.521}{\scriptstyle\,\pm0.102}$ & \cellcolor[HTML]{F4D35E}$\mathbf{0.062}{\scriptstyle\,\pm0.006}$ & \cellcolor[HTML]{C5CDD6}$21.449{\scriptstyle\,\pm0.047}$ & \cellcolor[HTML]{E0B089}$0.111{\scriptstyle\,\pm0.020}$ & \cellcolor[HTML]{E0B089}$21.348{\scriptstyle\,\pm0.286}$ & $0.237{\scriptstyle\,\pm0.048}$ & $20.382{\scriptstyle\,\pm0.247}$ & $0.143{\scriptstyle\,\pm0.022}$ & $21.116{\scriptstyle\,\pm0.110}$ & $0.263{\scriptstyle\,\pm0.037}$ & $19.449{\scriptstyle\,\pm0.397}$ \\
    ZCAT16 & \cellcolor[HTML]{C5CDD6}$0.201{\scriptstyle\,\pm0.032}$ & \cellcolor[HTML]{C5CDD6}$20.305{\scriptstyle\,\pm0.109}$ & \cellcolor[HTML]{F4D35E}$\mathbf{0.130}{\scriptstyle\,\pm0.015}$ & \cellcolor[HTML]{F4D35E}$\mathbf{20.583}{\scriptstyle\,\pm0.022}$ & \cellcolor[HTML]{E0B089}$0.238{\scriptstyle\,\pm0.080}$ & \cellcolor[HTML]{E0B089}$20.144{\scriptstyle\,\pm0.410}$ & $0.317{\scriptstyle\,\pm0.055}$ & $19.935{\scriptstyle\,\pm0.144}$ & $0.316{\scriptstyle\,\pm0.034}$ & $19.466{\scriptstyle\,\pm0.283}$ & $0.413{\scriptstyle\,\pm0.026}$ & $18.135{\scriptstyle\,\pm0.190}$ \\
    ZCAT17 & $0.242{\scriptstyle\,\pm0.023}$ & $42.506{\scriptstyle\,\pm0.081}$ & \cellcolor[HTML]{E0B089}$0.229{\scriptstyle\,\pm0.142}$ & \cellcolor[HTML]{F4D35E}$\mathbf{43.215}{\scriptstyle\,\pm0.339}$ & \cellcolor[HTML]{F4D35E}$\mathbf{0.203}{\scriptstyle\,\pm0.019}$ & \cellcolor[HTML]{C5CDD6}$42.806{\scriptstyle\,\pm0.201}$ & \cellcolor[HTML]{C5CDD6}$0.213{\scriptstyle\,\pm0.021}$ & $42.410{\scriptstyle\,\pm0.420}$ & $0.259{\scriptstyle\,\pm0.019}$ & \cellcolor[HTML]{E0B089}$42.805{\scriptstyle\,\pm0.125}$ & $0.382{\scriptstyle\,\pm0.036}$ & $40.867{\scriptstyle\,\pm0.458}$ \\
    ZCAT18 & $0.268{\scriptstyle\,\pm0.032}$ & $23.938{\scriptstyle\,\pm0.780}$ & \cellcolor[HTML]{F4D35E}$\mathbf{0.126}{\scriptstyle\,\pm0.005}$ & \cellcolor[HTML]{C5CDD6}$26.223{\scriptstyle\,\pm0.045}$ & \cellcolor[HTML]{C5CDD6}$0.172{\scriptstyle\,\pm0.009}$ & \cellcolor[HTML]{F4D35E}$\mathbf{26.238}{\scriptstyle\,\pm0.094}$ & \cellcolor[HTML]{E0B089}$0.239{\scriptstyle\,\pm0.015}$ & \cellcolor[HTML]{E0B089}$25.568{\scriptstyle\,\pm0.215}$ & $0.288{\scriptstyle\,\pm0.026}$ & $24.884{\scriptstyle\,\pm0.184}$ & $0.345{\scriptstyle\,\pm0.045}$ & $21.712{\scriptstyle\,\pm1.025}$ \\
    ZCAT19 & \cellcolor[HTML]{E0B089}$0.197{\scriptstyle\,\pm0.015}$ & $23.054{\scriptstyle\,\pm0.132}$ & \cellcolor[HTML]{F4D35E}$\mathbf{0.127}{\scriptstyle\,\pm0.006}$ & \cellcolor[HTML]{F4D35E}$\mathbf{24.004}{\scriptstyle\,\pm0.097}$ & \cellcolor[HTML]{C5CDD6}$0.180{\scriptstyle\,\pm0.027}$ & \cellcolor[HTML]{C5CDD6}$23.667{\scriptstyle\,\pm0.208}$ & $0.353{\scriptstyle\,\pm0.039}$ & $21.824{\scriptstyle\,\pm0.195}$ & $0.204{\scriptstyle\,\pm0.018}$ & \cellcolor[HTML]{E0B089}$23.090{\scriptstyle\,\pm0.165}$ & $0.316{\scriptstyle\,\pm0.035}$ & $19.618{\scriptstyle\,\pm0.630}$ \\
    ZCAT20 & $0.326{\scriptstyle\,\pm0.132}$ & $23.440{\scriptstyle\,\pm0.128}$ & \cellcolor[HTML]{F4D35E}$\mathbf{0.161}{\scriptstyle\,\pm0.008}$ & \cellcolor[HTML]{E0B089}$24.400{\scriptstyle\,\pm0.181}$ & \cellcolor[HTML]{C5CDD6}$0.191{\scriptstyle\,\pm0.010}$ & \cellcolor[HTML]{F4D35E}$\mathbf{24.495}{\scriptstyle\,\pm0.161}$ & \cellcolor[HTML]{E0B089}$0.227{\scriptstyle\,\pm0.036}$ & \cellcolor[HTML]{C5CDD6}$24.473{\scriptstyle\,\pm0.299}$ & $0.456{\scriptstyle\,\pm0.086}$ & $23.873{\scriptstyle\,\pm0.177}$ & $0.403{\scriptstyle\,\pm0.024}$ & $18.741{\scriptstyle\,\pm0.821}$ \\
    \bottomrule
  \end{tabular}}}
  \caption{ZCAT: IGD$\downarrow$/HV$\uparrow$. Gold/silver/bronze $=$ 1st/2nd/3rd.}
  \label{tab:res_zcat}
\end{table}

\FloatBarrier
\subsection{Neural-network tasks}
\label{sec:exp:fair}
We also test the method on neural-network weights, where no true front is known. On UCI Adult we train a small MLP
($47{\to}64{\to}32{\to}1$, GELU, $D{=}5185$ weights) and minimise three smooth
objectives on a fixed training subsample: cross-entropy (accuracy proxy),
demographic-parity gap on \texttt{sex}, and equalized-odds gap. Every returned
network is re-scored on the held-out test split (Table~\ref{tab:fairness}). TWARD-S attains the highest test HV with the densest front ($n{=}30$), HVGrad is the
closest baseline. TWARD packs a more uniform archive at slightly lower HV
(Appendix~\ref{app:adult}).

\begin{table}[H]
\centering
\footnotesize
\caption{\textbf{UCI Adult, $m{=}3$ (CE, DP, EO).} Test HV, number of non-dominated points, IGD to the pooled front.}
\label{tab:fairness}
\begin{tabular}{lccccc}
\toprule
 & \textbf{TWARD-S} & \textbf{TWARD} & HVGrad & Agg-LS & MOO-SVGD\\
\midrule
HV\,$\uparrow$ & 1.634 & 1.604 & 1.627 & 1.627 & 1.614\\
$n$ & 30 & 11 & 28 & 17 & 14\\
IGD$_{\mathrm{pool}}$\,$\downarrow$ & 0.013 & 0.016 & 0.010 & 0.013 & 0.024\\
\bottomrule
\end{tabular}
\end{table}

\subsection{Language-model preference alignment}
\label{sec:exp:llm}
\begin{figure}[H]
  \centering
  \includegraphics[width=0.8\linewidth]{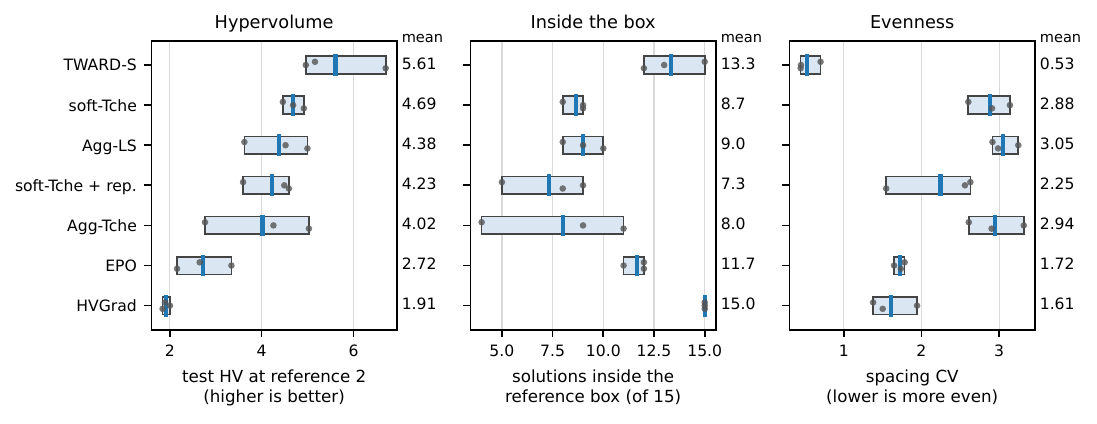}
  \caption{HelpSteer2, $N{=}15$, three seeds. Dots are seeds, the box is their range, and the bar is the mean. Higher hypervolume is better; lower spacing CV is more even.}
  \label{fig:llm-indicators}
\end{figure}

On a larger model we train $N{=}15$ LoRA adapters \citep{Hu2022LoRA}
($d\approx2.2\times10^{6}$ each) on a frozen Qwen2.5-0.5B-Instruct \citep{Qwen2025}
with preference losses on five HelpSteer2 attributes \citep{Wang2024HelpSteer2}
($m{=}5$) at 72k backward passes (Appendix~\ref{app:llm}). TWARD-S has the highest
test HV, significantly above Agg-LS, EPO and HVGrad but not the Tchebycheff family
(Table~\ref{tab:llm-main}). The scalarisation baselines spend several adapters outside
the reference box on extreme verbosity or complexity, and their answers are judged much less
helpful (Appendix~\ref{app:llm-behaviour}).
Figure~\ref{fig:llm-indicators} shows the test hypervolume, the number of solutions inside the reference box, and the spacing per seed.

\begin{table}[H]
\centering\footnotesize
\caption{\textbf{Qwen2.5-0.5B on HelpSteer2, $m{=}5$, $N{=}15$}, test split, mean$\pm$std over 3
seeds. In box and ND out of 15. Last column: $95\%$ paired-bootstrap interval of
HV(TWARD-S)$-$HV(method), $^*$ if it excludes zero.}
\label{tab:llm-main}
\setlength{\tabcolsep}{4pt}
\begin{tabular}{lcccccc}
\toprule
Method & HV\,$\uparrow$ & In box\,$\uparrow$ & Spacing CV\,$\downarrow$ & IGD$^+$\,$\downarrow$ & ND & HV difference\\
\midrule
TWARD-S & $\mathbf{5.61}\pm0.78$ & 13.3 & $\mathbf{0.53}$ & $\mathbf{0.192}\pm0.052$ & 14.0 & --\\
soft-Tche & $4.69\pm0.19$ & 8.7 & 2.88 & $0.232\pm0.041$ & 12.3 & $[-0.42,\,2.53]$\\
Agg-LS & $4.38\pm0.57$ & 9.0 & 3.05 & $0.225\pm0.040$ & 14.0 & $[0.07,\,2.50]^*$\\
soft-Tche + rep. & $4.23\pm0.45$ & 7.3 & 2.25 & $0.274\pm0.068$ & 12.3 & $[-0.11,\,3.11]$\\
Agg-Tche & $4.02\pm0.94$ & 8.0 & 2.94 & $0.274\pm0.083$ & 12.0 & $[-0.20,\,3.25]$\\
EPO & $2.72\pm0.49$ & 11.7 & 1.72 & $0.553\pm0.101$ & 12.7 & $[0.67,\,6.01]^*$\\
HVGrad & $1.91\pm0.07$ & $\mathbf{15.0}$ & 1.61 & $0.726\pm0.026$ & 13.0 & $[1.72,\,6.51]^*$\\
\bottomrule
\end{tabular}
\end{table}

\FloatBarrier
\section{Conclusion}
\label{sec:conclusion}

We introduced TWARD, which performs gradient descent in the decision variables and global optimisation over scalarisation parameters. In its entropic reference-point scalarisation the weights only shift the reference point, which gives closed-form weight updates without solution-map Jacobians. The resulting two-time-scale solver spreads a
population across the front by descent alone, and an evolutionary outer loop
over $(\lambda,\tau)$ with stationarity and spacing tests covers disconnected fronts. At a matched budget of Jacobian evaluations, one of our two variants attains the best IGD on 27 of 33 ZDT, DTLZ,
WFG and ZCAT problems against gradient-based baselines, and it remains competitive on two neural-network tasks. The method has clear limitations. The closed-form lift is exact only on locally flat fronts, our analysis of the coupled dynamics is local and covers gradient descent only, and a single default configuration raises the median IGD by 18\%. Hypervolume
gradient ascent remains stronger on smooth low-dimensional fronts, EMO weight adaptation on several WFG problems, and multi-modal fronts such as DTLZ1/3 defeat every gradient method we tested, including ours.

\section*{Acknowledgements}
R.~A.\ is supported by the EPSRC through the Modern Statistics and
Statistical Machine Learning (StatML) CDT programme, grant no.\ EP/S023151/1.

\FloatBarrier

\bibliographystyle{preprint}
\bibliography{references}

\appendix
\section{Proofs}
\label{app:proofs}

Throughout this appendix we absorb the per-objective scale into the objectives,
i.e.\ we write $f_i$ for $f_i/s_i$ with $s\in\R^m_{>0}$ fixed. This is without loss
of generality. A fixed positive scale replaces the constants of
Assumption~\ref{ass:smooth} by $L_i/s_i$ and $G_i/s_i$ and changes nothing else.
The proofs are written for $\rho=0$. Lemma~\ref{lem:wlog-rho} puts a frozen
augmentation back. With $u_i=(f_i-z_i)/\tau$,
\begin{equation}
  \label{eq:Srho}
  S_{\lambda,\tau,\rho}(x)
  =\tau\log\sum_{j=1}^m\lambda_j\,e^{u_j(x)}
   \;+\;\rho\sum_{j=1}^m\lambda_j\,g_j(x),
  \qquad g_j=f_j-z_j,
\end{equation}
and $\pi_i=\lambda_i e^{u_i}/\sum_j\lambda_j e^{u_j}$. On the fast scale $\lambda$ is
held fixed. The $\rho=0$ member is $S_{\lambda,\tau}$.

\subsection{\texorpdfstring{Reducing $\rho>0$ to $\rho=0$}{Reducing rho greater than 0 to rho = 0}}
\label{app:wlog}

\begin{lemma}[Augmentation at frozen $\lambda$]
\label{lem:wlog-rho}
Fix $\lambda\in\simplex$ and $\rho\ge0$. As a function of $x$,
\begin{equation}
  \label{eq:wlog-split}
  S_{\lambda,\tau,\rho}(x)=S_{\lambda,\tau,0}(x)+\rho\sum_{j=1}^m\lambda_j\,g_j(x),
\end{equation}
so
\begin{align}
  \nabla_x S_{\lambda,\tau,\rho}
  &=\nabla_x S_{\lambda,\tau,0}
    +\rho\sum_{j=1}^m\lambda_j\,\nabla g_j, \label{eq:wlog-grad}\\
  \nabla_x^2 S_{\lambda,\tau,\rho}
  &=\nabla_x^2 S_{\lambda,\tau,0}
    +\rho\sum_{j=1}^m\lambda_j\,\nabla^2 g_j. \label{eq:wlog-hess}
\end{align}
Under Assumption~\ref{ass:smooth},
$\lVert\sum_j\lambda_j\nabla^2 g_j\rVert\le L_f$. Hence if $\nabla_x S_{\lambda,\tau,0}$
is $L'(\tau)$-Lipschitz then $\nabla_x S_{\lambda,\tau,\rho}$ is
$L'(\tau)+\rho L_f$ Lipschitz, i.e.\ replace $L_f$ by $(1+\rho)L_f$ in
$L_f+G_f^2/\tau$. Differentiating \eqref{eq:Srho} in the weight gives
\begin{equation}
  \label{eq:wlog-dlam}
  \frac{\partial S_{\lambda,\tau,\rho}}{\partial\lambda_i}
  =\frac{\tau\,\pi_i}{\lambda_i}+\rho\,g_i.
\end{equation}
\end{lemma}

\begin{proof}
Equation \eqref{eq:wlog-split} is \eqref{eq:Srho} with the $\rho=0$ term named.
Differentiating in $x$ once, then again, yields \eqref{eq:wlog-grad} and
\eqref{eq:wlog-hess}. For the norm, $\lambda\in\simplex$ and
$\lVert\nabla^2 g_j\rVert\le L_j$, so
$\lVert\sum_j\lambda_j\nabla^2 g_j\rVert\le\sum_j\lambda_j L_j\le L_f$.
Multiply by $\rho$ and apply the triangle inequality. For \eqref{eq:wlog-dlam},
$\partial_{\lambda_i}$ of the log-sum-exp is
$\tau\cdot e^{u_i}/\sum_j\lambda_j e^{u_j}=\tau\pi_i/\lambda_i$. The linear term
contributes $\rho g_i$.
\end{proof}

\subsection{\texorpdfstring{Proof of Lemma~\ref{lem:Lprime} ($\tau$-dependent smoothness)}{Proof of Lemma 1 (tau-dependent smoothness)}}

\begin{proof}
Differentiating $S_{\lambda,\tau}$ once gives
$\nabla_x S=\sum_i\pi_i\nabla f_i$, as in \eqref{eq:stch-grad}. From
$\log\pi_i=\log\lambda_i+u_i-S/\tau$ and $\partial u_i/\partial x=\nabla f_i/\tau$,
\begin{equation}
  \label{eq:dpi}
  \nabla_x\pi_i
  =\pi_i\,\nabla_x\log\pi_i
  =\frac{\pi_i}{\tau}\big(\nabla f_i-\nabla_x S\big).
\end{equation}
Differentiating $\nabla_x S=\sum_i\pi_i\nabla f_i$ with the product rule and
substituting \eqref{eq:dpi} gives
\begin{equation}
  \label{eq:hessS}
  \nabla_x^2S_{\lambda,\tau}
  =\underbrace{\sum_{i=1}^m\pi_i\,\nabla^2f_i}_{\text{(a)}}
  +\frac1\tau\underbrace{\Big(\sum_{i=1}^m\pi_i\nabla f_i\nabla f_i^\top
   -\nabla_x S\,(\nabla_x S)^\top\Big)}
   _{\text{(b) }=\mathrm{Cov}_\pi(\nabla f)\succeq0}.
\end{equation}
Form~(b) is also
$\sum_i\pi_i(\nabla f_i-\nabla_x S)(\nabla f_i)^\top$, using
$\nabla_x S=\sum_j\pi_j\nabla f_j$.

For (a), $\pi\in\simplex$ and $\norm{\nabla^2f_i}\le L_i$ give
$\norm{\sum_i\pi_i\nabla^2f_i}\le\sum_i\pi_i L_i\le L_f$. For (b),
$0\preceq\mathrm{Cov}_\pi(\nabla f)\preceq\sum_i\pi_i\nabla f_i\nabla f_i^\top$ in the
PSD order, and the second-moment matrix has spectral norm at most
$\sum_i\pi_i\norm{\nabla f_i}^2\le G_f^2$, since
$\norm{\nabla f_i}\le G_f$ implies $\norm{\nabla f_i}^2\le G_f^2$. By the triangle
inequality,
$\norm{\nabla_x^2S_{\lambda,\tau}}\le L_f+G_f^2/\tau=L'(\tau)$ on the compact convex
set $\mathcal D$. A uniform Hessian-norm bound on a convex set is Lipschitz
continuity of the gradient with that constant.
\end{proof}

\subsection{\texorpdfstring{Proof of Theorem~\ref{thm:iter} ($\varepsilon$-stationarity)}{Proof of Theorem 1 (epsilon-stationarity)}}
\label{app:proof_theorem1}

\begin{proof}
Write $S=S_{\lambda,\tau}$ and $L'=L'(\tau)$. By Lemma~\ref{lem:Lprime} and the
descent lemma for $L'$-smooth functions \citep{Nesterov2004}, the step
$x^{t+1}=x^t-\eta_x\nabla S(x^t)$ with $0<\eta_x\le1/L'$ satisfies
\begin{equation}
  S(x^{t+1})\le S(x^t)-\eta_x\Big(1-\tfrac{\eta_xL'}{2}\Big)\norm{\nabla S(x^t)}^2
  \le S(x^t)-\frac{\eta_x}{2}\norm{\nabla S(x^t)}^2 .
\end{equation}
The decrease coefficient is largest at $\eta_x=1/L'$. Summing over
$t=0,\dots,T-1$ and telescoping,
$\tfrac{\eta_x}{2}\sum_{t<T}\norm{\nabla S(x^t)}^2\le S(x^0)-S(x^T)\le V^0$ with
$V^0=S(x^0)-\min_xS$. Hence
$\min_{t<T}\norm{\nabla S(x^t)}^2\le 2V^0/(\eta_xT)$, so
$\min_{t<T}\norm{\nabla S(x^t)}<\varepsilon$ as soon as
$T>2V^0/(\eta_x\varepsilon^2)$.  Since $\sum_i\lambda_i=1$,
$\sum_i\lambda_i g_i\le S_{\lambda,\tau}\le\max_i g_i$ pointwise, so
$V^0\le\max_i g_i(x^0)-\min_{i,x}g_i(x)\le B$.
Therefore, taking $\eta_x=1/L'$ gives
$T\le\lceil2V^0L'/\varepsilon^2\rceil
\leq \lceil2B(L_f+G_f^2/\tau)/\varepsilon^2\rceil$, as required.

For $S_{\lambda,\tau,\rho}$ the same proof applies with $L'$ replaced by
$L'+\rho L_f$ (Lemma~\ref{lem:wlog-rho}).
\end{proof}

\begin{remark}[Projected steps]
With box constraints the fast scale uses projected gradients. The same descent
argument applies to the residual $\stat$ of \eqref{eq:stat}, which vanishes iff
$x$ is a KKT point of $\min_{x\in[x_{\min},x_{\max}]}S_{\lambda,\tau}$
(Def.~\ref{def:stat}).
\end{remark}

\subsection{The solution map}
\label{app:flow}

Let $x^*(\lambda)$ be a local minimizer of $x\mapsto S_{\lambda,\tau,\rho}(x)$ at
which $H_\lambda=\nabla_x^2 S_{\lambda,\tau,\rho}(x^*)$ is invertible, and write
$S$ for $S_{\lambda,\tau,\rho}$.

\begin{proposition}[Solution-map Jacobian]
\label{prop:solmap}
\begin{equation}
  \label{eq:solmap-jac}
  \frac{\partial x^*}{\partial\lambda_i}
  =-H_\lambda^{-1}\frac{\partial}{\partial\lambda_i}\nabla_x S\Big|_{x^*}.
\end{equation}
Every sensitivity therefore passes through $H_\lambda^{-1}$ at an unknown
optimum, so the method never forms $J(\lambda)$.
\end{proposition}

\begin{proof}
Stationarity says $\nabla_x S(x^*(\lambda),\lambda)=0$ for all $\lambda$ near the
point of interest. Differentiating in $\lambda_i$ by the chain rule,
\begin{equation}
  \label{eq:ift-step}
  H_\lambda\,\frac{\partial x^*}{\partial\lambda_i}
  +\frac{\partial}{\partial\lambda_i}\nabla_x S\Big|_{x^*}
  =0,
\end{equation}
which rearranges to \eqref{eq:solmap-jac}. Invertibility of $H_\lambda$ is the
step that fails on non-convex fronts. At $\rho=0$ one has
$\nabla_x S=\sum_j\pi_j\nabla g_j$ with $\pi=\mathrm{softmax}(u+\log\lambda)$, so
$\partial\pi_j/\partial\lambda_i=(\pi_j/\lambda_i)(\delta_{ij}-\pi_i)$ and
\begin{equation}
  \label{eq:solmap-col}
  \frac{\partial}{\partial\lambda_i}\nabla_x S
  =\frac{\pi_i}{\lambda_i}\Big(\nabla g_i-\sum_{j=1}^m\pi_j\nabla g_j\Big).
\end{equation}
At a stationary point this collapses to $(\pi_i/\lambda_i)\nabla g_i$, still
premultiplied by $H_\lambda^{-1}$. For $\rho>0$, Lemma~\ref{lem:wlog-rho} adds
$\rho\nabla g_i$ to the column. The $H_\lambda^{-1}$ obstruction remains.
\end{proof}

\subsection{Entropic mirror descent}
\label{app:entropic}
The weights lie in $\simplex$. Given $\tilde g_k\in\R^m$ and $\eta_\lambda>0$,
entropic mirror descent is the KL-proximal step
\begin{equation}
  \label{eq:md-prob}
  \lambda^{+}
  =\argmin_{\lambda\in\simplex}
   \Big\{\langle\tilde g_k,\lambda\rangle
        +\frac1{\eta_\lambda}D_{\mathrm{KL}}(\lambda\|\lambda_k)\Big\},
\end{equation}
with $D_{\mathrm{KL}}(\lambda\|\lambda_k)=\sum_i\lambda_i\log(\lambda_i/\lambda_{k,i})$.

\begin{proposition}[Closed form]
\label{prop:md}
The minimizer of \eqref{eq:md-prob} is
\begin{equation}
  \label{eq:md}
  \lambda^{+}_{i}
  =\frac{\lambda_{k,i}\exp(-\eta_\lambda[\tilde g_k]_i)}
        {\sum_{j=1}^m\lambda_{k,j}\exp(-\eta_\lambda[\tilde g_k]_j)}.
\end{equation}
If $\lambda_k$ is in the relative interior, so is $\lambda^{+}$.
\end{proposition}

\begin{proof}
Up to a $\lambda$-independent constant the objective is
$\sum_i\lambda_i[\tilde g_k]_i
+(1/\eta_\lambda)\sum_i\lambda_i\log(\lambda_i/\lambda_{k,i})$ over
$\lambda\in\simplex$. A multiplier $\nu$ for $\sum_i\lambda_i=1$ gives the
stationarity condition
$[\tilde g_k]_i+(1/\eta_\lambda)(1+\log\lambda_i-\log\lambda_{k,i})+\nu=0$, hence
$\lambda_i\propto\lambda_{k,i}\exp(-\eta_\lambda[\tilde g_k]_i)$. Normalizing onto
the simplex is \eqref{eq:md}. The exponential keeps every coordinate positive.
\end{proof}

\section{Experimental details}
\label{app:details}

\subsection{Objective transcriptions and their verification}
Every benchmark is re-implemented as a differentiable JAX function so that the
same objective is seen by our solver and, through a shared wrapper, by the
gradient baselines. Each transcription is checked against the reference
implementation (\texttt{pymoo} for ZDT/DTLZ and WFG, the published definition for
ZCAT) on uniformly random points in the box. The maximum absolute deviation is
$\le5\times10^{-5}$ in float32 and $\sim\!10^{-14}$ in float64, the float32 figure
being consistent with round-off on objectives of magnitude up to $10^3$. True
fronts are taken from the reference implementation, so all methods are scored
against identical $\Pareto$ and identical hypervolume reference points.
Table~\ref{tab:problem-dims} records the $(d,m)$ and position/distance split used
throughout. ZDT/DTLZ follow the standard pymoo defaults
\citep{Zitzler2000ZDT,Deb2005DTLZ}; every WFG instance uses
$(k,\ell)=(4,8)$ at $(d,m)=(12,3)$ \citep{Huband2006WFG}; every ZCAT instance
uses $d=10m=30$ with $m=3$, complicated PS and level~$1$
\citep{ZapotecasMartinez2023ZCAT}. The difficulty tags follow those sources
(bias, multimodality, non-separability, degeneracy, disconnection).

\begin{table}[h]
\caption{Problem dimensions used in all reported runs.}
\label{tab:problem-dims}
\begin{center}\small
\setlength{\tabcolsep}{3pt}
\begin{tabular}{llclp{0.30\linewidth}}
\toprule
Problem & $d$ & $m$ & Position / distance & Difficulty (source) \\
\midrule
ZDT3 & $30$ & $2$ & pos.\ $x_1$; dist.\ $29$ & disconnected \\
DTLZ2 & $12$ & $3$ & $k{=}d{-}m{+}1{=}10$ & concave sphere \\
DTLZ5, DTLZ6 & $12$ & $3$ & $k{=}10$ & degenerate curve (DTLZ6: biased $g$) \\
DTLZ7 & $22$ & $3$ & $k{=}20$ & disconnected patches \\
DTLZ1, DTLZ3$^\dagger$ & $12$ & $3$ & $k{=}10$ & multimodal $g$ (Appendix~\ref{app:multimodal}) \\
WFG1--9 & $12$ & $3$ & $(k,\ell){=}(4,8)$ & bias, disc., deg., multi., deceptive, nonsep. \\
ZCAT1--20 & $30$ & $3$ & PS dim.\ $m{-}1$ ($1$ on ZCAT14--16) & complicated PS; varied PF shapes \\
\bottomrule
\end{tabular}
\end{center}
\vspace{-0.4em}
{\footnotesize $^\dagger$Excluded from the main comparison tables.}
\end{table}

\subsection{Dominance Testing}
\label{app:ndom}
Every reported indicator is computed on the non-dominated subset of an attained
set. The dominance test therefore affects the scores, and it is worth stating precisely. Objectives are
evaluated in float32, whose relative resolution is $\approx1.2\times10^{-7}$, and
on problems whose objectives reach $10^3$ away from the front (DTLZ1, DTLZ3) that
puts the rounding error at $\sim\!10^{-4}$ in absolute terms. An exact comparison
then lets a point that is worse by $10^3$ in one objective survive on a
$10^{-5}$ advantage in another, purely because the two values were rounded
differently: we observed attained sets in which points at
$\lVert F\rVert=1.8\times10^{3}$ were retained next to points at
$\lVert F\rVert=53$ whose first two objectives agreed to five decimals. We
therefore treat differences below $10^{-6}$ times the largest objective magnitude
in the set as ties, one order above the float32 resolution.

The scale is taken over the whole set rather than per objective, which matters for
exactly the problems that provoke the issue. On DTLZ2/3/5/6 and the WFG and ZCAT
families every objective carries a shared factor such as $1+g$, so the absolute
rounding error of an objective whose own value is near zero is still governed by
that factor: DTLZ3 attained sets contain $f_1=-7.7\times10^{-5}$, negative where
the objective is non-negative by construction. A per-objective tolerance would
measure $f_1$ against its own magnitude, miss that error, and keep the outlier.

Fortunately, this choice is robust.  Indeed, varying the tolerance from $10^{-7}$ to $10^{-4}$
leaves IGD and HV unchanged to four decimals on every problem while removing the
inflation from GD (on DTLZ6, $0.658\to0.001$, and on DTLZ3, $80.8\to37.0$), and only
at $10^{-3}$ do genuine trade-offs start to merge. IGD and HV are insensitive
because a numerically tied outlier neither covers a new part of the front nor
dominates any region a retained point does not already dominate. Then GD is sensitive
precisely because it averages distances over the retained set.

\subsection{Budget and scoring}
\label{app:cost-detail}
Every method in the main comparison is run at the same budget in terms of Jacobian calculations. TWARD matches the budget through 4 generations and $T{=}400$ and initializing $N_{i}=100$ for each generation $i$, similarly every other method uses $N{=}100$ returned
solutions and $T{=}1600$ inner iterations. Each LibMOON baseline is given $K{=}N$
preference rays stepped $T$ times, so both families return the same number of
solutions and take the same number of gradient steps. Our fast scale is a single fused JAX step over the whole
population, whereas the LibMOON solvers loop once per ray, so wall-clock measures
the implementation and the matched step count is what the comparison rests on.
Every indicator is computed on the non-dominated subset of each attained set
(Appendix~\ref{app:ndom}), scored against the true front for IGD and a fixed
reference point per problem for HV.

\subsection{Protocol for Experiments}
\label{app:protocol}
The {ablation}
(Section~\ref{sec:exp:ablation}) fixes all hyper-parameters except the repulsion strength
$\gamma$, using one population of $N{=}100$ particles with no evolutionary layer
and the same temperature ladder, learning rates and seeds, so the
difference between $\gamma{=}0$ and the tuned $\gamma^\star$ cannot be attributed
to other confounding factors. The {tables}
(Section~\ref{sec:exp}) fix the returned count and the step budget across
methods at $N{=}100$ and $T{=}1600$, so every row is a like-for-like comparison at
fixed budget. The \emph{fronts} (Section~\ref{sec:exp:fronts}) use that same budget
and show the attained set itself
(Appendix~\ref{app:fronts-rank2}--\ref{app:fronts-all}).

\subsection{Role of $\tau$}
\label{sec:method-tau}
For any fixed \(\tau>0\), the construction below represents Pareto points admitting strictly positive stationarity multipliers for the scaled objectives as stationary points of the scalarisation.

\begin{definition}[$\tau$-reachable set]
\label{def:reach}
$R(\tau)=\overline{\{f(x^*):x^*\text{ stationary for }S_{\lambda,\tau},\ \lambda\in
\simplex\}}\cap\Pareto$.
\end{definition}
 For a fixed temperature $\tau > 0$, every Pareto point with an interior
normal is a stationary point of $S_{\lambda,\tau}$ for some $\lambda$: given
multipliers $\pi$, set
$\lambda_i\propto\pi_i\,e^{-(f_i-z_i)/(\tau s_i)}$ and the softmax recovers
$\pi$, so $\nabla_x S=0$
(Section~\ref{sec:bg-stch}; \citealp{miettinen1999,Wierzbicki1980}).
Hence $R(\tau)=\Pareto$ up to closure for every $\tau$.
Thus a single $\tau$ is sufficient to ensure completeness.

However, there is no guarantee that these stationary points are local minima or reachable by gradient descent.  This is where several values of $\tau$ help. Changing the scalarisation changes the location, stability and basins of the stationary points, so a point that descent cannot reach under one configuration may become reachable under another.
Lemma~\ref{lem:Lprime} gives $L'(\tau)=L_f+G_f^2/\tau$.
Large $\tau$ descends easily but softens toward linear scalarisation; small
$\tau$ is sharper and stiffer.
With only $N$ weights and $T$ steps, which front points you actually hit depends
on $\tau$.  Thus, the same $\lambda$ can lead descent to different places, and some
regions are easy at one $\tau$ and hard at another.
Running $\{\tau_1,\ldots,\tau_K\}$ (one $\lambda$-block each) mixes those
conditionings in one population.

\begin{center}\tiny
\setlength{\tabcolsep}{2.5pt}
\begin{table}[h]
\caption{Selected TWARD-S / TWARD configurations for ZDT, DTLZ and WFG (train seed~$0$).
Columns: temperature ladder, repulsion $(\gamma,h)$, restoring force $\kappa$,
augmentation $\rho$, and Adam rates. ZCAT is continued in the next table.}
\label{tab:tuned-configs}
\centering
\scriptsize
\renewcommand{\arraystretch}{0.98}
\setlength{\tabcolsep}{3pt}
\resizebox{\linewidth}{!}{%
\begin{tabular}{@{}ll ccccccc@{}}
\toprule
Problem & Method & $\tau$ & $\gamma$ & $h$ & $\kappa$ & $\rho$ & $\eta_x$ & $\eta_\lambda$ \\
\midrule
ZDT3 & TWARD-S & $[0.15,0.2,0.7]$ & 7.5 & 0.08 & 0.5 & 0.2 & 8.0e-3 & 1.0e-4 \\
ZDT3 & TWARD & $[0.08,0.5]$ & 10 & 0.1 & 0.5 & 0.01 & 8.0e-3 & 5.0e-4 \\
DTLZ2 & TWARD-S & $[0.05]$ & 12.5 & 0.3 & 0.5 & 0 & 1.0e-3 & 1.0e-3 \\
DTLZ2 & TWARD & $[0.05,0.08]$ & 12.5 & 0.4 & 0 & 0 & 5.0e-3 & 2.0e-3 \\
DTLZ4 & TWARD & $[0.05,0.5]$ & 15 & 0.12 & 0 & 0 & 5.0e-3 & 2.0e-3 \\
DTLZ5 & TWARD-S & $[0.05]$ & 50 & 0.2 & 0 & 0 & 2.0e-3 & 2.0e-4 \\
DTLZ5 & TWARD & $[0.05,0.1]$ & 50 & 0.6 & 0.5 & 0 & 5.0e-3 & 2.0e-4 \\
DTLZ6 & TWARD-S & $[0.05]$ & 5 & 0.12 & 0 & 0 & 0.02 & 1.0e-3 \\
DTLZ6 & TWARD & $[0.03,0.15]$ & 5 & 0.1 & 0 & 0 & 3.0e-3 & 2.0e-3 \\
DTLZ7 & TWARD-S & $[0.15]$ & 7.5 & 0.2 & 0.5 & 0.1 & 2.0e-3 & 2.0e-3 \\
DTLZ7 & TWARD & $[0.08,0.1,0.7]$ & 3 & 0.08 & 0 & 0.1 & 3.0e-3 & 2.0e-3 \\
WFG1 & TWARD-S & $[0.3,0.9]$ & 3 & 0.25 & 2 & 0.2 & 8.0e-3 & 5.0e-4 \\
WFG1 & TWARD & $[0.7]$ & 15 & 0.2 & 0 & 0 & 0.02 & 5.0e-3 \\
WFG2 & TWARD-S & $[0.15,0.4,1.2]$ & 40 & 0.4 & 0 & 0.01 & 0.02 & 2.0e-3 \\
WFG2 & TWARD & $[0.3,1.2]$ & 15 & 0.4 & 0.5 & 0.05 & 0.05 & 1.0e-3 \\
WFG3 & TWARD-S & $[0.05,0.5]$ & 1 & 0.08 & 0 & 0.05 & 0.05 & 2.0e-3 \\
WFG3 & TWARD & $[0.3]$ & 20 & 0.12 & 1 & 0.01 & 0.05 & 5.0e-4 \\
WFG4 & TWARD-S & $[0.7]$ & 40 & 0.03 & 2 & 0.05 & 0.05 & 5.0e-3 \\
WFG4 & TWARD & $[0.4,0.7]$ & 5 & 1 & 2 & 0.05 & 0.05 & 0.01 \\
WFG5 & TWARD-S & $[0.05]$ & 30 & 0.35 & 0.5 & 0 & 0.01 & 2.0e-4 \\
WFG5 & TWARD & $[0.2,0.3]$ & 4 & 0.6 & 2 & 0.05 & 0.03 & 2.0e-3 \\
WFG6 & TWARD-S & $[0.05]$ & 30 & 0.3 & 1 & 0.01 & 0.03 & 1.0e-3 \\
WFG6 & TWARD & $[0.05]$ & 7.5 & 0.35 & 0 & 0 & 0.05 & 5.0e-3 \\
WFG7 & TWARD-S & $[0.05]$ & 20 & 0.3 & 0.5 & 0 & 0.02 & 2.0e-3 \\
WFG7 & TWARD & $[0.05]$ & 10 & 0.3 & 0 & 0 & 0.05 & 5.0e-3 \\
WFG8 & TWARD-S & $[0.05]$ & 5 & 0.35 & 0 & 0.01 & 0.03 & 2.0e-3 \\
WFG8 & TWARD & $[0.1]$ & 12.5 & 0.15 & 0 & 0 & 0.05 & 0.01 \\
WFG9 & TWARD-S & $[0.08]$ & 12.5 & 0.5 & 0 & 0.05 & 0.05 & 5.0e-4 \\
WFG9 & TWARD & $[0.1,0.2]$ & 4 & 0.08 & 0 & 0 & 0.05 & 0.01 \\
\bottomrule
\end{tabular}%
}
\end{table}

\begin{table}[ht]
\caption{Selected TWARD-S / TWARD configurations, continued (ZCAT, train seed~$0$). Columns as in Table~\ref{tab:tuned-configs}.}
\centering
\scriptsize
\renewcommand{\arraystretch}{0.98}
\setlength{\tabcolsep}{3pt}
\resizebox{\linewidth}{!}{%
\begin{tabular}{@{}ll ccccccc@{}}
\toprule
Problem & Method & $\tau$ & $\gamma$ & $h$ & $\kappa$ & $\rho$ & $\eta_x$ & $\eta_\lambda$ \\
\midrule
ZCAT1 & TWARD-S & $[0.03,0.05,0.2]$ & 15 & 0.2 & 0 & 0.01 & 0.05 & 5.0e-3 \\
ZCAT1 & TWARD & $[0.08,0.5]$ & 20 & 0.35 & 2 & 0 & 0.05 & 1.0e-3 \\
ZCAT2 & TWARD-S & $[0.2,0.9,1.2]$ & 5 & 0.15 & 1 & 0.2 & 0.03 & 1.0e-3 \\
ZCAT2 & TWARD & $[0.5,0.9]$ & 5 & 0.1 & 0.5 & 0.1 & 0.05 & 2.0e-3 \\
ZCAT3 & TWARD-S & $[0.05,0.15]$ & 3 & 0.2 & 0 & 0.1 & 0.05 & 5.0e-3 \\
ZCAT3 & TWARD & $[0.4]$ & 2 & 0.4 & 0.5 & 0.05 & 0.05 & 0.01 \\
ZCAT4 & TWARD-S & $[0.05,0.2]$ & 1.5 & 0.25 & 0 & 0.05 & 0.05 & 0.01 \\
ZCAT4 & TWARD & $[0.3,0.4,1.2]$ & 1.5 & 0.3 & 0.5 & 0.01 & 0.05 & 0.01 \\
ZCAT5 & TWARD-S & $[0.08]$ & 10 & 0.3 & 0 & 0 & 0.05 & 5.0e-3 \\
ZCAT5 & TWARD & $[0.7,0.9,1.2]$ & 5 & 0.4 & 0.5 & 0.2 & 0.05 & 0.01 \\
ZCAT6 & TWARD-S & $[0.03,0.05,0.08]$ & 30 & 0.2 & 0 & 0.01 & 0.05 & 5.0e-3 \\
ZCAT6 & TWARD & $[0.1]$ & 40 & 0.35 & 0.5 & 0.01 & 0.05 & 1.0e-3 \\
ZCAT7 & TWARD-S & $[0.03,0.4]$ & 40 & 0.4 & 1 & 0.2 & 0.02 & 5.0e-3 \\
ZCAT7 & TWARD & $[0.08,1.2]$ & 10 & 0.35 & 0.5 & 0.01 & 0.05 & 5.0e-3 \\
ZCAT8 & TWARD-S & $[0.4]$ & 1 & 0.4 & 2 & 0.05 & 0.01 & 5.0e-3 \\
ZCAT8 & TWARD & $[0.02,0.05,0.3]$ & 3 & 0.25 & 0.5 & 0.05 & 0.05 & 0.01 \\
ZCAT9 & TWARD-S & $[0.2,0.5]$ & 5 & 0.4 & 2 & 0.01 & 0.05 & 0.01 \\
ZCAT9 & TWARD & $[0.03,0.1,0.4]$ & 7.5 & 0.4 & 1 & 0.05 & 0.05 & 0.01 \\
ZCAT10 & TWARD-S & $[0.1,0.15,0.2]$ & 7.5 & 0.25 & 2 & 0.05 & 0.05 & 0.01 \\
ZCAT10 & TWARD & $[0.15,0.2,0.3]$ & 20 & 0.2 & 2 & 0.05 & 0.05 & 2.0e-4 \\
ZCAT11 & TWARD-S & $[0.7,0.9,1.2]$ & 1 & 0.35 & 0.5 & 0.1 & 0.03 & 0.01 \\
ZCAT11 & TWARD & $[0.2,0.7,0.9]$ & 4 & 0.5 & 1 & 0.1 & 0.05 & 0.01 \\
ZCAT12 & TWARD-S & $[0.2,1.2]$ & 2 & 0.4 & 0.5 & 0.2 & 0.05 & 0.01 \\
ZCAT12 & TWARD & $[0.4,0.9,1.2]$ & 2 & 0.4 & 0.5 & 0 & 0.05 & 0.01 \\
ZCAT13 & TWARD-S & $[0.05,0.15,0.2]$ & 2 & 0.25 & 0 & 0.01 & 0.03 & 5.0e-3 \\
ZCAT13 & TWARD & $[0.4,0.9,1.2]$ & 10 & 0.35 & 1 & 0 & 0.05 & 5.0e-3 \\
ZCAT14 & TWARD-S & $[0.5,1.2]$ & 2 & 0.9 & 1 & 0.1 & 0.02 & 0.01 \\
ZCAT14 & TWARD & $[0.4,1.2]$ & 20 & 0.01 & 0.5 & 0.01 & 0.05 & 0.01 \\
ZCAT15 & TWARD-S & $[0.9]$ & 1.5 & 0.08 & 1 & 0.2 & 0.03 & 0.01 \\
ZCAT15 & TWARD & $[0.7,0.9,1.2]$ & 3 & 0.01 & 1 & 0.01 & 0.05 & 0.01 \\
ZCAT16 & TWARD-S & $[0.01,0.08,0.7]$ & 20 & 0.35 & 1 & 0.1 & 0.03 & 5.0e-3 \\
ZCAT16 & TWARD & $[1.2]$ & 4 & 0.8 & 0.5 & 0.01 & 0.05 & 2.0e-3 \\
ZCAT17 & TWARD-S & $[0.2,0.4,0.5]$ & 15 & 0.9 & 1 & 0.05 & 0.05 & 5.0e-4 \\
ZCAT17 & TWARD & $[0.7]$ & 1 & 0.6 & 0.5 & 0.05 & 0.05 & 0.01 \\
ZCAT18 & TWARD-S & $[0.03,0.05,0.15]$ & 50 & 0.35 & 1 & 0 & 0.03 & 1.0e-3 \\
ZCAT18 & TWARD & $[0.9]$ & 12.5 & 0.25 & 2 & 0.1 & 0.05 & 5.0e-3 \\
ZCAT19 & TWARD-S & $[0.7,0.9,1.2]$ & 0.5 & 0.25 & 1 & 0.2 & 0.01 & 0.01 \\
ZCAT19 & TWARD & $[1.2]$ & 7.5 & 0.02 & 1 & 0.1 & 0.05 & 0.01 \\
ZCAT20 & TWARD-S & $[0.9]$ & 4 & 0.07 & 0.5 & 0.01 & 0.03 & 0.01 \\
ZCAT20 & TWARD & $[0.2,1.2]$ & 4 & 0.7 & 1 & 0.2 & 0.05 & 0.01 \\
\bottomrule
\end{tabular}%
}
\end{table}

\end{center}

\subsection{Kernel metric alternatives}
The repulsion \eqref{eq:repulse} uses a Euclidean RBF kernel in standardized
objective space. Two alternatives are natural. A Mahalanobis or local-$k$NN
covariance adapts to anisotropic fronts and avoids mixing the geometry of
different segments of a disconnected front \citep{Wang2019MatrixSVGD}. A
Jacobian-pullback metric $d_J^2=(F_k-F_j)^\top(J_fJ_f^\top)^+(F_k-F_j)$ measures
distance along the tangent space of the front, which is the geometrically correct
notion but costs a pseudo-inverse per particle. Only the Euclidean kernel was
evaluated in this work.

\subsection{Where Gradient methods fail: Multimodal distance terms}
\label{app:multimodal}
DTLZ1 and DTLZ3 deserve a separate note, because their scores look like a failure
of the method when they are in fact a property of the landscape. Both multiply the
front geometry by $1+g$ with a distance term
$g=100\big(k+\sum_{j\ge m}[(x_j-0.5)^2-\cos(20\pi(x_j-0.5))]\big)$, $k=d-m+1$.
Each tail coordinate therefore has $11$ local basins spaced $0.1$ apart in $x$,
and only the central one, $x_j=0.5$ for every $j\ge m$, lies on the front. A
descent started from a uniform draw converges to the \emph{nearest} basin, whose
image sits at radius $1+\sum_j j_i^2$ where $j_i$ indexes the basin coordinate
$i$ started in: a median of about $85$ for $k=10$, against a front at radius $1$.
Reaching the front requires all $k$ coordinates to start in the central basin, an
event of probability $10^{-k}$.

Three consequences follow, and they apply to every gradient method in our
comparison, ours included. First, the score on these problems measures the best
basin among the restarts a method can afford rather than convergence, and it
improves only logarithmically in that number: on DTLZ3 we measure IGD $22.5$ from
$1008$ restarts and $12.6$ from $3888$, against a combinatorial floor (the best
$\sum_i j_i^2$ among $N$ uniform draws) of $22$ and $9$ respectively. Spending the
same budget as one larger population instead of more restarts changes nothing
($512$ particles in a single pass score the same $25.5$ as $128$), because what is
being sampled is the basin, not the descent. Second, the baselines draw $x_0$
uniformly from the same box and consequently sit at a comparable distance, which
is why every gradient method lands within a factor of two of the others there. Third, the step size must be small enough for a descent to
settle \emph{inside} a basin: with an Adam step larger than the $0.05$ basin
half-width the iterate steps across basins indefinitely and ends worse than the
basin it started in (median $g$ of $125$ at $\eta_x=0.02$ against $87$ at
$\eta_x=0.002$, the latter matching the nearest-basin prediction exactly), and at
$\eta_x=0.05$ it simply saturates against the box bounds. The temperature ladder
matters as much as the step size here: a single warm $\tau$ scores IGD $50.5$
where the cold ladder scores $25.5$ at an identical budget. Starting the same
solver inside the global basin reaches the true front to numerical accuracy
(median $\lVert F\rVert = 1.0000$, IGD $0.29$), which confirms that the machinery
is intact and the obstruction is the landscape.

\clearpage
\section{Supplementary material}
\label{app:overflow}
\subsection{Why a weighted sum cannot cover a concave front}
\label{app:intuition}
\begin{figure}[ht]
    \centering
    \includegraphics[width=0.62\linewidth]{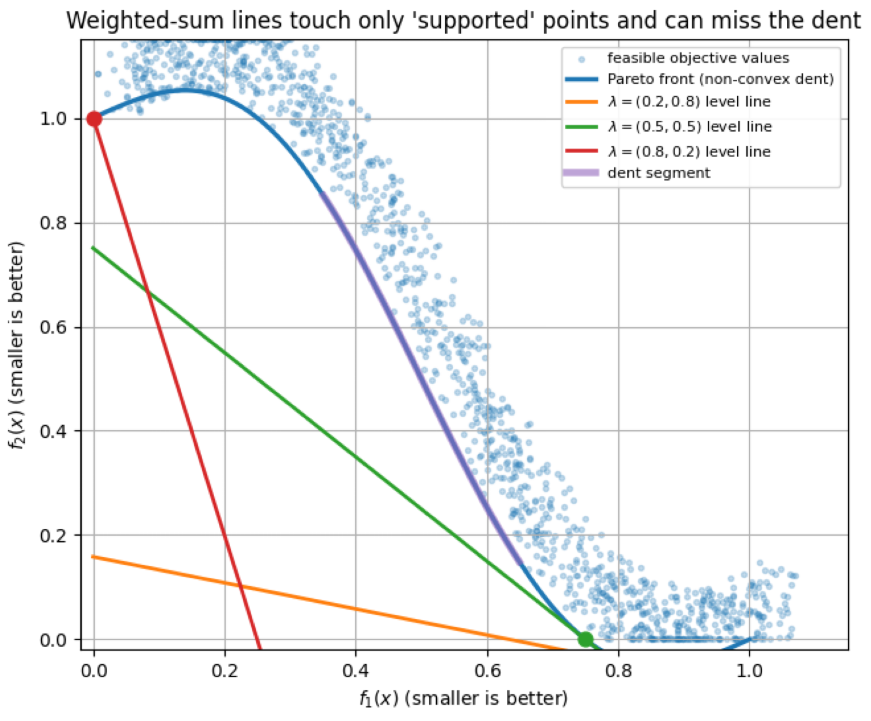}
    \caption{A weighted sum can only touch the front where a supporting hyperplane
    does, so concave and disconnected pieces are unreachable at any weight. This is
    the obstruction that \eqref{eq:rho-star} quantifies and that the
    soft-Tchebycheff scalarization of Section~\ref{sec:bg-stch} removes.}
    \label{fig:linear-fail}
\end{figure}

\subsection{Further related work}
\label{app:positioning}
Unlike \citet{Borghi2022} and \citet{BorghiHertyPareschi2023}, which are
gradient-free and diffuse the scalarization parameters, we keep gradient descent on
$x$ and a principled mirror descent on $\lambda$, and our outer search evolves the
\emph{pair} $(\lambda,\tau)$, while restarting $x$ to cross basins. Unlike NSGA-II/III, MOEA/D and
MAP-Elites, the genome is the scalarization itself rather than the decision vector,
so the search space is $m$-dimensional regardless of $d$, and acceptance is decided
by the gradient-based certificates of Def.~\ref{def:stat} and
Def.~\ref{def:spacing} rather than by dominance ranking. Compared with the
preference-based gradient solvers (EPO, Pareto MTL, PMGDA), the preference is not
supplied: it is a state variable with its own dynamics, and the temperature is
searched alongside it. \citet{Wang2019MatrixSVGD} is the closest work on the metric
question, and the kernel alternatives it suggests are discussed in
Appendix~\ref{app:details}.

\section{Additional results}
\label{app:results}

\subsection{Archive geometry and the two time scales}
\label{app:diag}
\begin{figure}[h!]
  \centering
  \begin{subfigure}[t]{0.19\linewidth}\centering
    \includegraphics[width=\linewidth]{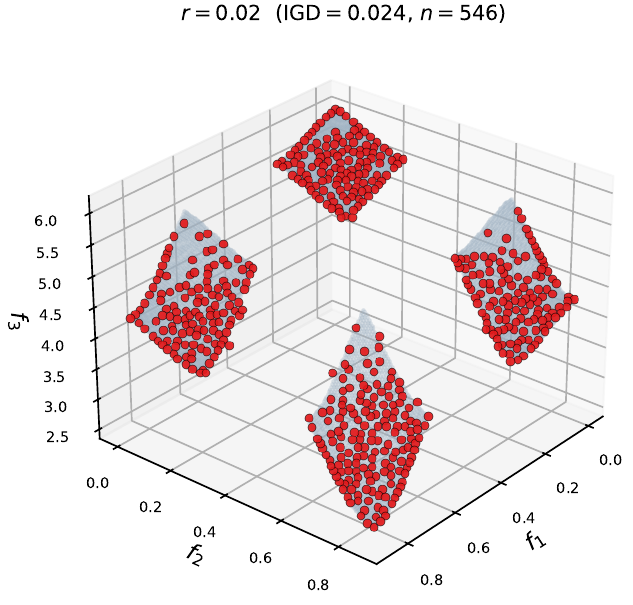}
    \caption{$r{=0.02}$\\IGD~$0.024$}
    \label{fig:r-dtlz7-front-020}
  \end{subfigure}\hfill
  \begin{subfigure}[t]{0.19\linewidth}\centering
    \includegraphics[width=\linewidth]{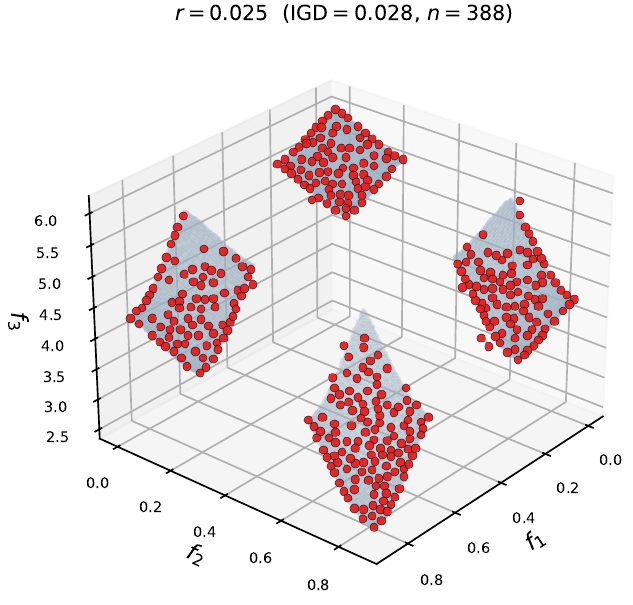}
    \caption{$r{=0.025}$\\IGD~$0.028$}
    \label{fig:r-dtlz7-front-025}
  \end{subfigure}\hfill
  \begin{subfigure}[t]{0.19\linewidth}\centering
    \includegraphics[width=\linewidth]{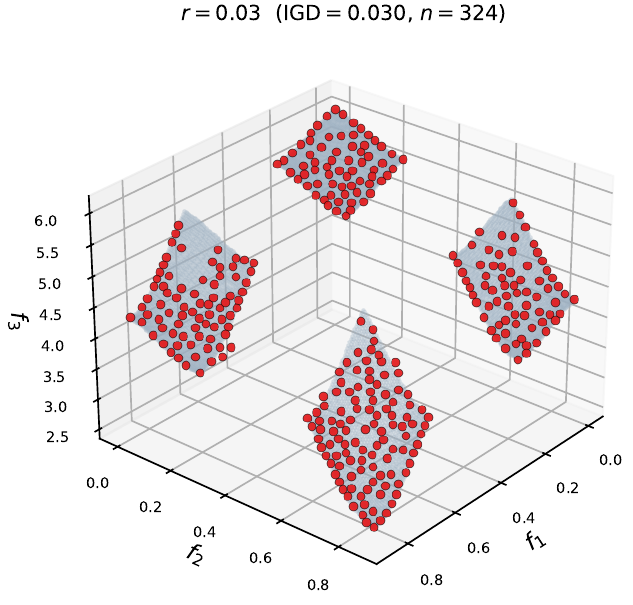}
    \caption{$r{=0.03}$\\IGD~$0.030$}
    \label{fig:r-dtlz7-front-030}
  \end{subfigure}\hfill
  \begin{subfigure}[t]{0.19\linewidth}\centering
    \includegraphics[width=\linewidth]{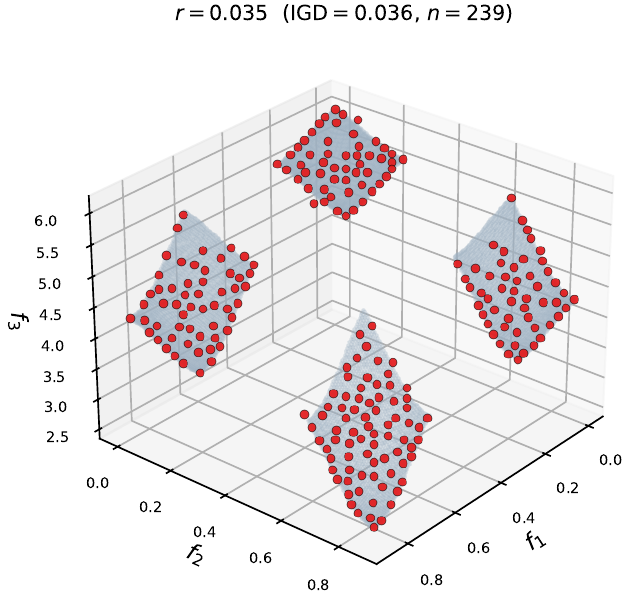}
    \caption{$r{=0.035}$\\IGD~$0.036$}
    \label{fig:r-dtlz7-front-035}
  \end{subfigure}\hfill
  \begin{subfigure}[t]{0.19\linewidth}\centering
    \includegraphics[width=\linewidth]{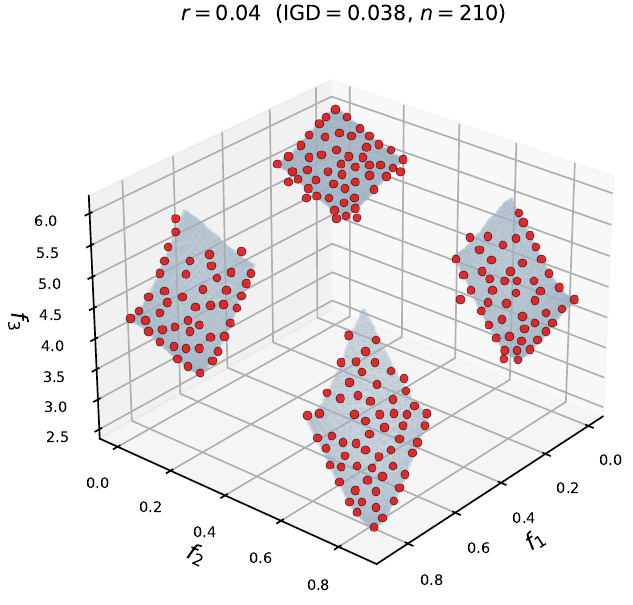}
    \caption{$r{=0.04}$\\IGD~$0.038$}
    \label{fig:r-dtlz7-front-040}
  \end{subfigure}
  \caption{DTLZ7: attained front across the spacing-radius sweep.}
  \label{fig:r-front-dtlz7}
\end{figure}

\begin{figure}[h!]
  \centering
  \begin{subfigure}[t]{0.19\linewidth}\centering
    \includegraphics[width=\linewidth]{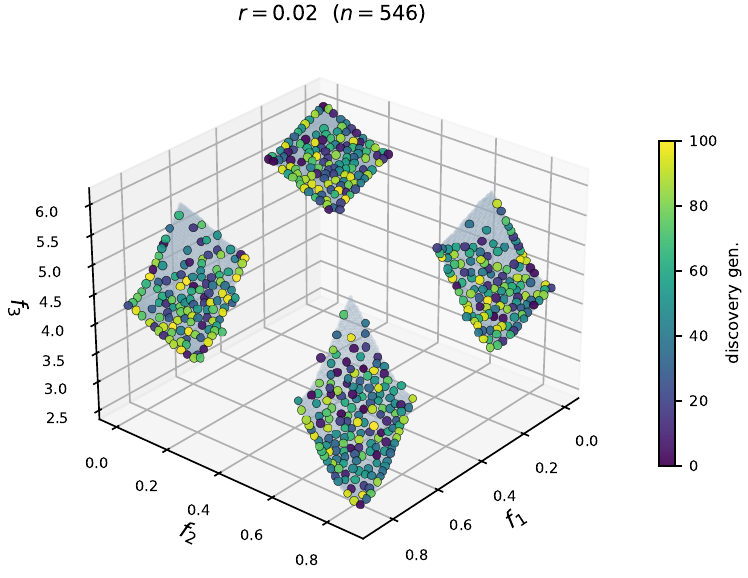}
    \caption{$r{=0.02}$\\$n{=546}$}
    \label{fig:r-dtlz7-archive-020}
  \end{subfigure}\hfill
  \begin{subfigure}[t]{0.19\linewidth}\centering
    \includegraphics[width=\linewidth]{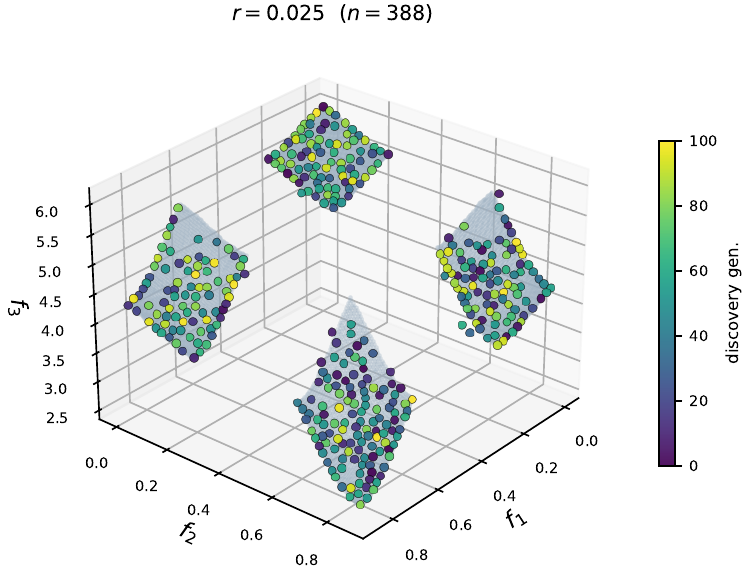}
    \caption{$r{=0.025}$\\$n{=388}$}
    \label{fig:r-dtlz7-archive-025}
  \end{subfigure}\hfill
  \begin{subfigure}[t]{0.19\linewidth}\centering
    \includegraphics[width=\linewidth]{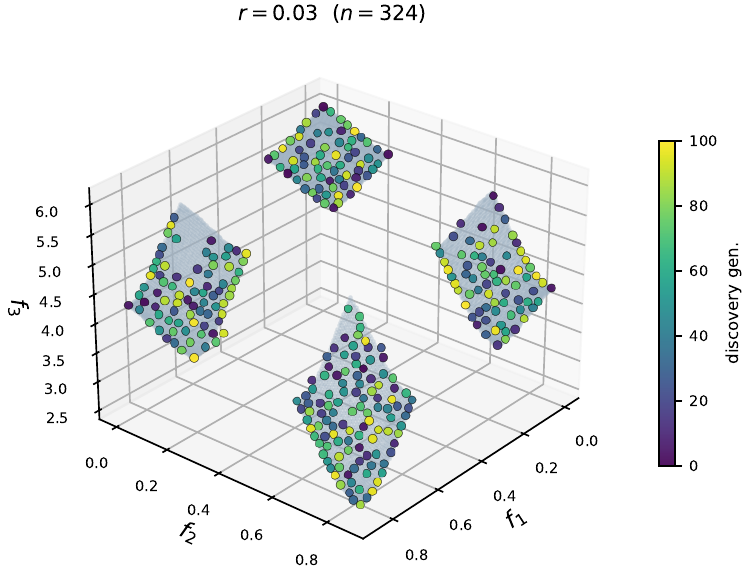}
    \caption{$r{=0.03}$\\$n{=324}$}
    \label{fig:r-dtlz7-archive-030}
  \end{subfigure}\hfill
  \begin{subfigure}[t]{0.19\linewidth}\centering
    \includegraphics[width=\linewidth]{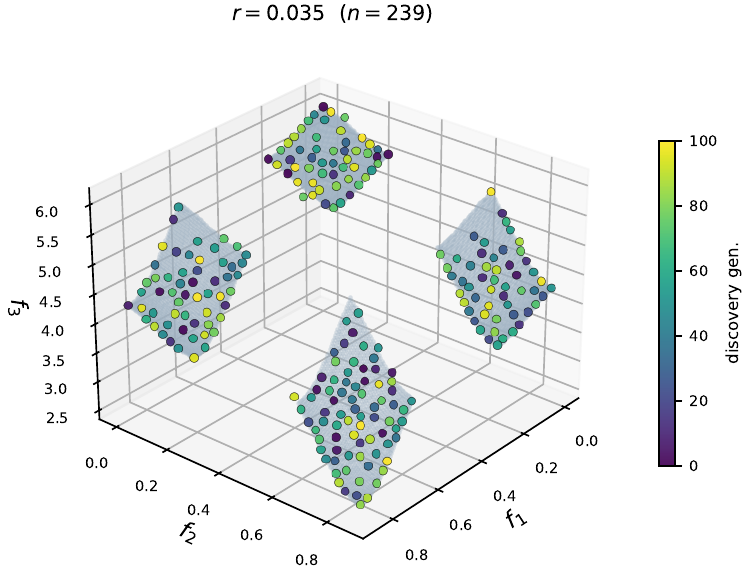}
    \caption{$r{=0.035}$\\$n{=239}$}
    \label{fig:r-dtlz7-archive-035}
  \end{subfigure}\hfill
  \begin{subfigure}[t]{0.19\linewidth}\centering
    \includegraphics[width=\linewidth]{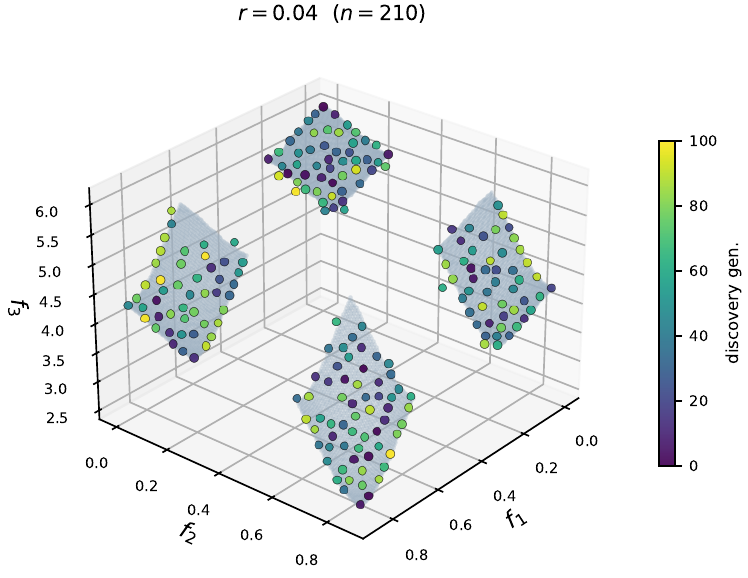}
    \caption{$r{=0.04}$\\$n{=210}$}
    \label{fig:r-dtlz7-archive-040}
  \end{subfigure}
  \caption{DTLZ7: discovery by generation across the same radii (colour $=$ entry generation).}
  \label{fig:r-sweep-dtlz7}
\end{figure}

\begin{figure}[h!]
  \centering
  \begin{subfigure}[t]{0.19\linewidth}\centering
    \includegraphics[width=\linewidth]{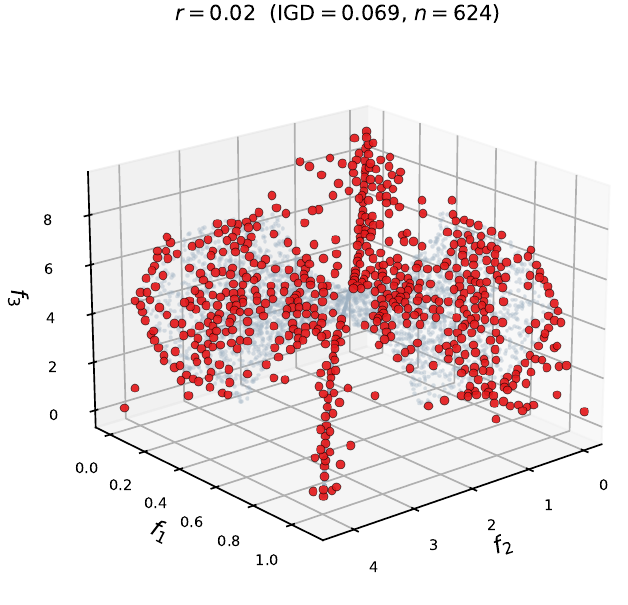}
    \caption{$r{=0.02}$\\IGD~$0.069$}
    \label{fig:r-zcat18-front-020}
  \end{subfigure}\hfill
  \begin{subfigure}[t]{0.19\linewidth}\centering
    \includegraphics[width=\linewidth]{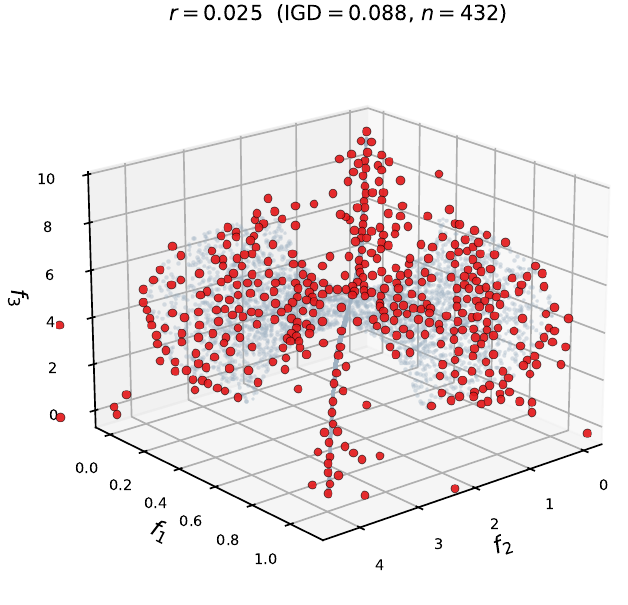}
    \caption{$r{=0.025}$\\IGD~$0.088$}
    \label{fig:r-zcat18-front-025}
  \end{subfigure}\hfill
  \begin{subfigure}[t]{0.19\linewidth}\centering
    \includegraphics[width=\linewidth]{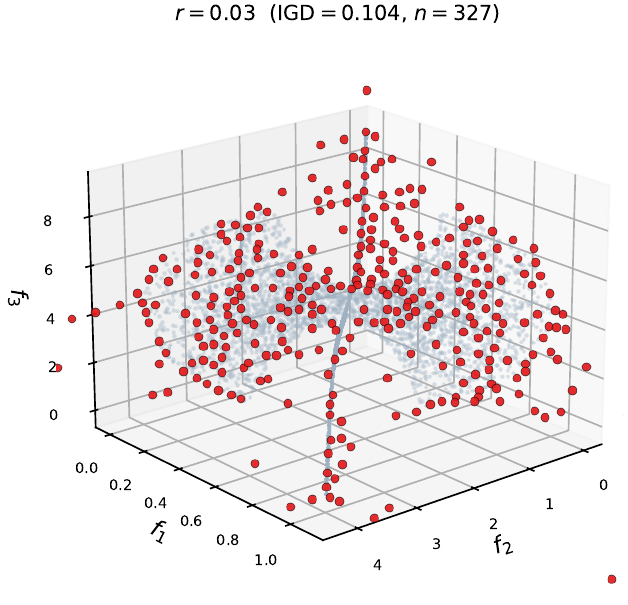}
    \caption{$r{=0.03}$\\IGD~$0.104$}
    \label{fig:r-zcat18-front-030}
  \end{subfigure}\hfill
  \begin{subfigure}[t]{0.19\linewidth}\centering
    \includegraphics[width=\linewidth]{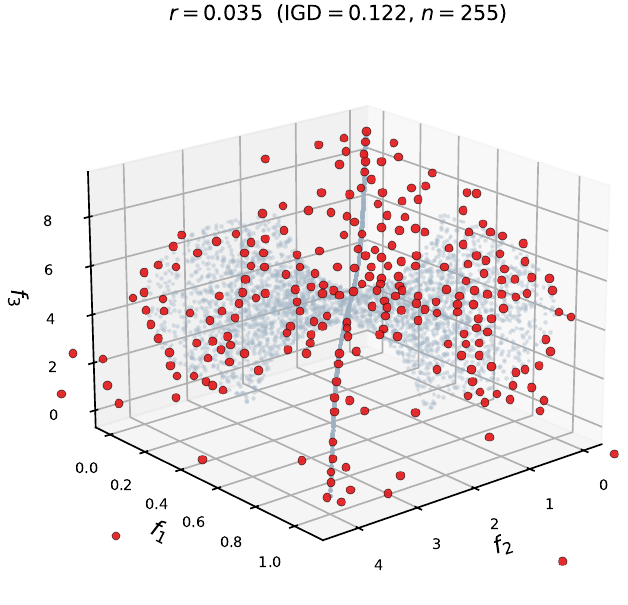}
    \caption{$r{=0.035}$\\IGD~$0.122$}
    \label{fig:r-zcat18-front-035}
  \end{subfigure}\hfill
  \begin{subfigure}[t]{0.19\linewidth}\centering
    \includegraphics[width=\linewidth]{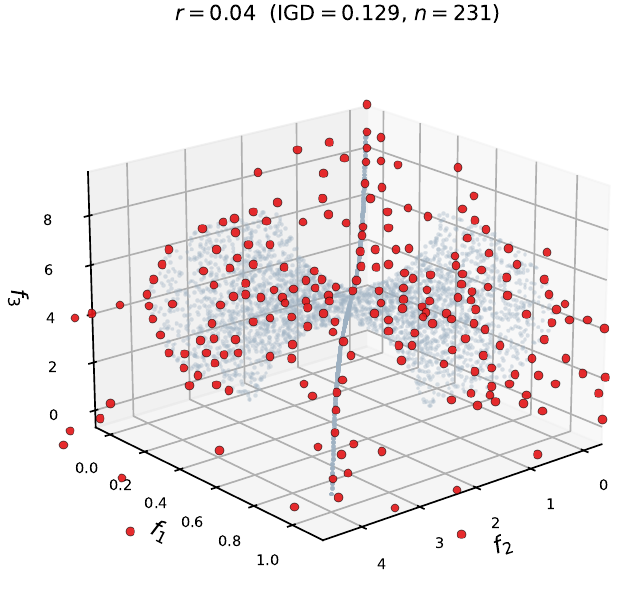}
    \caption{$r{=0.04}$\\IGD~$0.129$}
    \label{fig:r-zcat18-front-040}
  \end{subfigure}
  \caption{ZCAT18: attained front across the spacing-radius sweep.}
  \label{fig:r-front-zcat18}
\end{figure}

\begin{figure}[h!]
  \centering
  \begin{subfigure}[t]{0.19\linewidth}\centering
    \includegraphics[width=\linewidth]{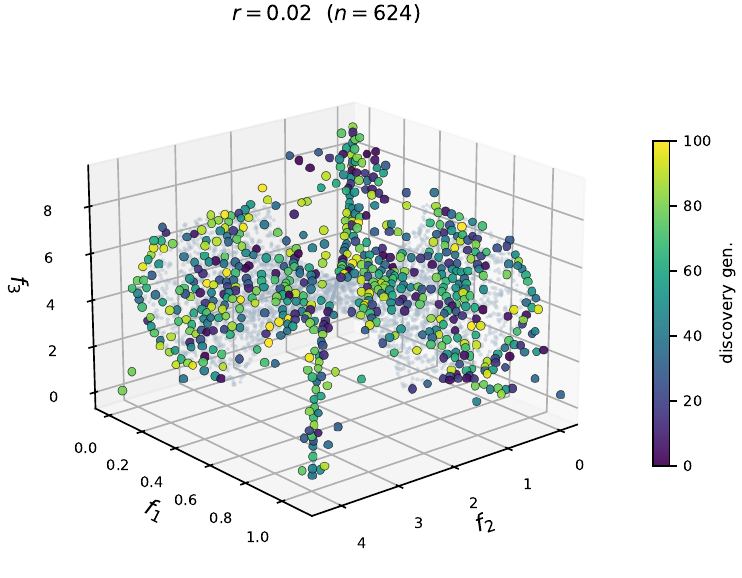}
    \caption{$r{=0.02}$\\$n{=624}$}
    \label{fig:r-zcat18-archive-020}
  \end{subfigure}\hfill
  \begin{subfigure}[t]{0.19\linewidth}\centering
    \includegraphics[width=\linewidth]{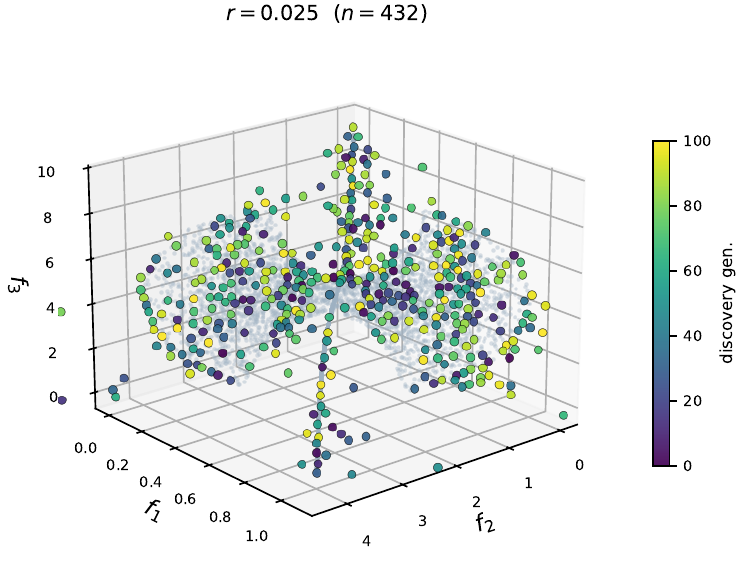}
    \caption{$r{=0.025}$\\$n{=432}$}
    \label{fig:r-zcat18-archive-025}
  \end{subfigure}\hfill
  \begin{subfigure}[t]{0.19\linewidth}\centering
    \includegraphics[width=\linewidth]{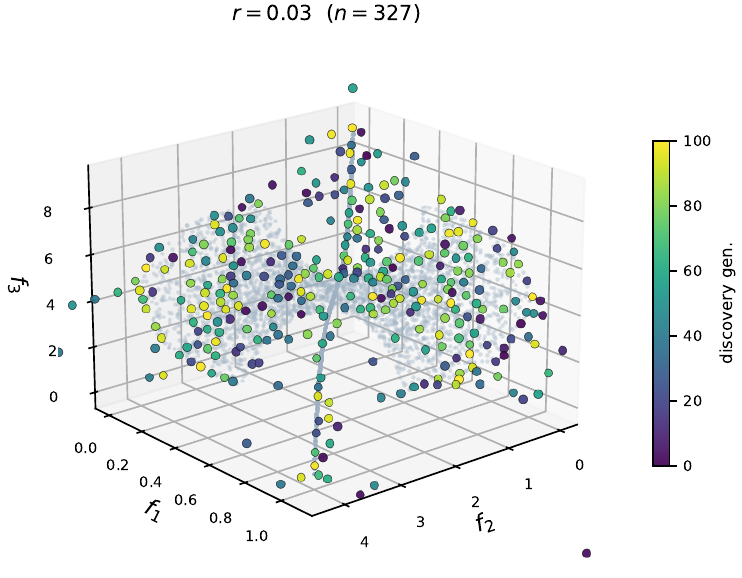}
    \caption{$r{=0.03}$\\$n{=327}$}
    \label{fig:r-zcat18-archive-030}
  \end{subfigure}\hfill
  \begin{subfigure}[t]{0.19\linewidth}\centering
    \includegraphics[width=\linewidth]{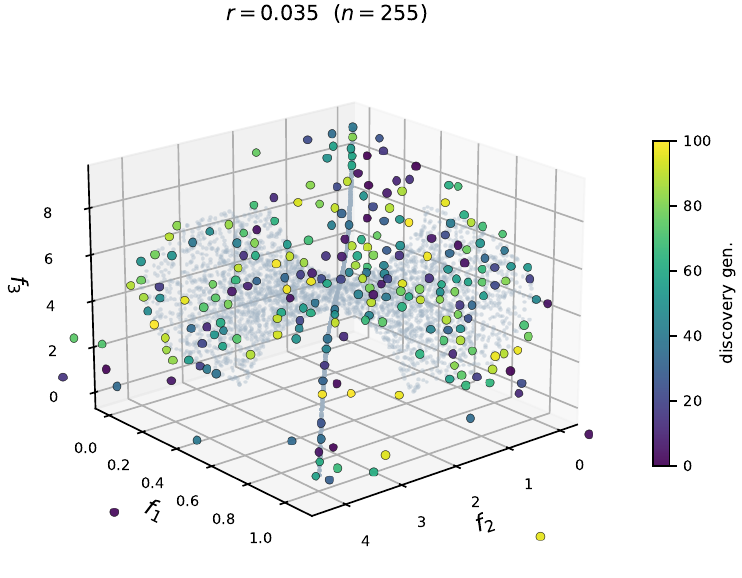}
    \caption{$r{=0.035}$\\$n{=255}$}
    \label{fig:r-zcat18-archive-035}
  \end{subfigure}\hfill
  \begin{subfigure}[t]{0.19\linewidth}\centering
    \includegraphics[width=\linewidth]{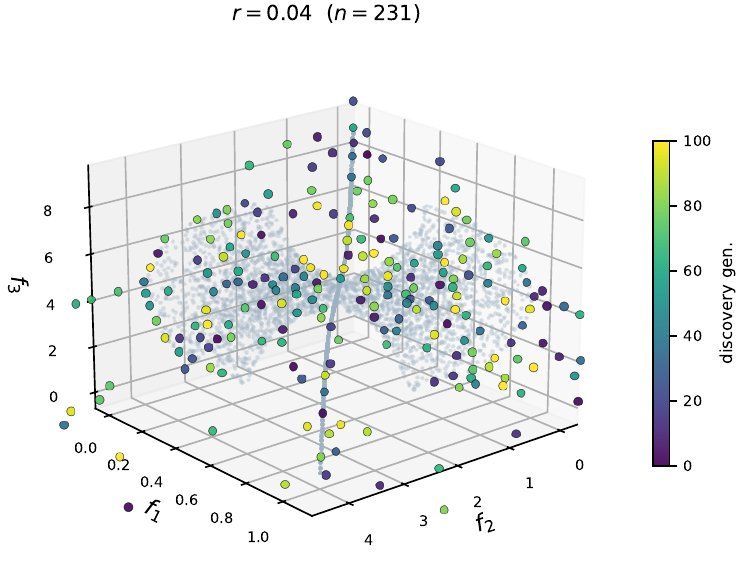}
    \caption{$r{=0.04}$\\$n{=231}$}
    \label{fig:r-zcat18-archive-040}
  \end{subfigure}
  \caption{ZCAT18: discovery by generation across the same radii (colour $=$ entry generation).}
  \label{fig:r-sweep-zcat18}
\end{figure}

\begin{figure}[h!]
  \centering
  \begin{subfigure}[t]{0.19\linewidth}\centering
    \includegraphics[width=\linewidth]{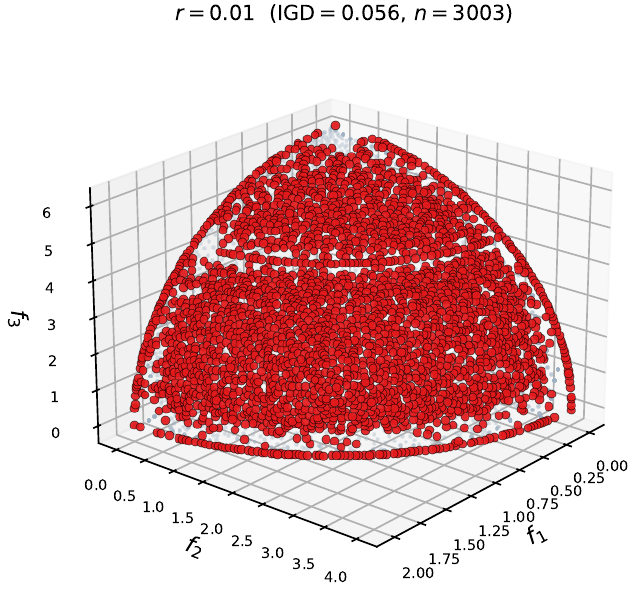}
    \caption{$r{=0.01}$\\IGD~$0.056$}
    \label{fig:r-wfg7-front-010}
  \end{subfigure}\hfill
  \begin{subfigure}[t]{0.19\linewidth}\centering
    \includegraphics[width=\linewidth]{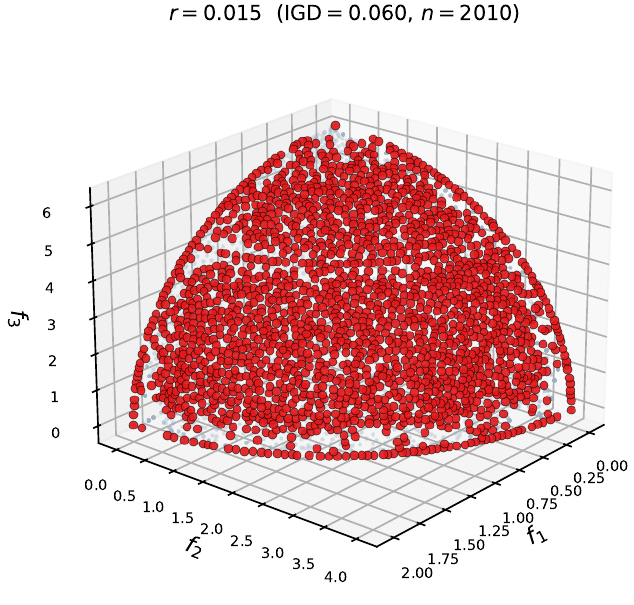}
    \caption{$r{=0.015}$\\IGD~$0.060$}
    \label{fig:r-wfg7-front-015}
  \end{subfigure}\hfill
  \begin{subfigure}[t]{0.19\linewidth}\centering
    \includegraphics[width=\linewidth]{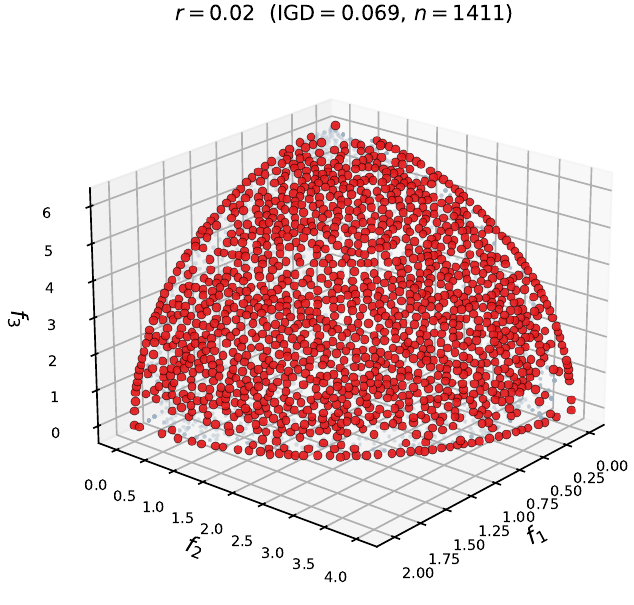}
    \caption{$r{=0.02}$\\IGD~$0.069$}
    \label{fig:r-wfg7-front-020}
  \end{subfigure}\hfill
  \begin{subfigure}[t]{0.19\linewidth}\centering
    \includegraphics[width=\linewidth]{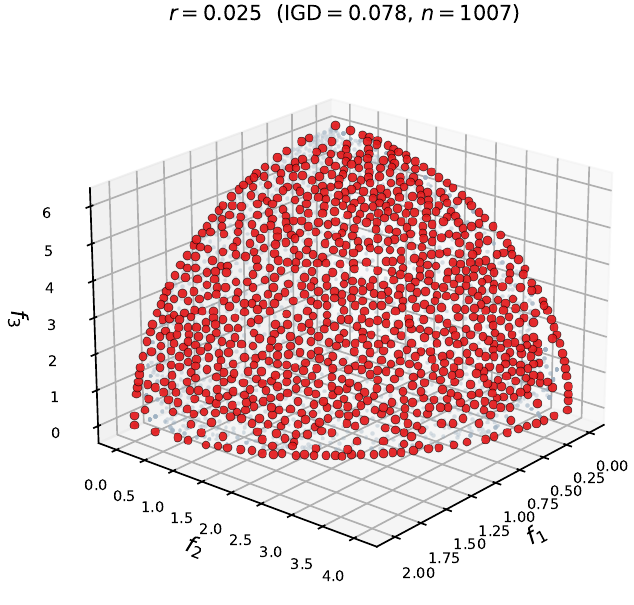}
    \caption{$r{=0.025}$\\IGD~$0.078$}
    \label{fig:r-wfg7-front-025}
  \end{subfigure}\hfill
  \begin{subfigure}[t]{0.19\linewidth}\centering
    \includegraphics[width=\linewidth]{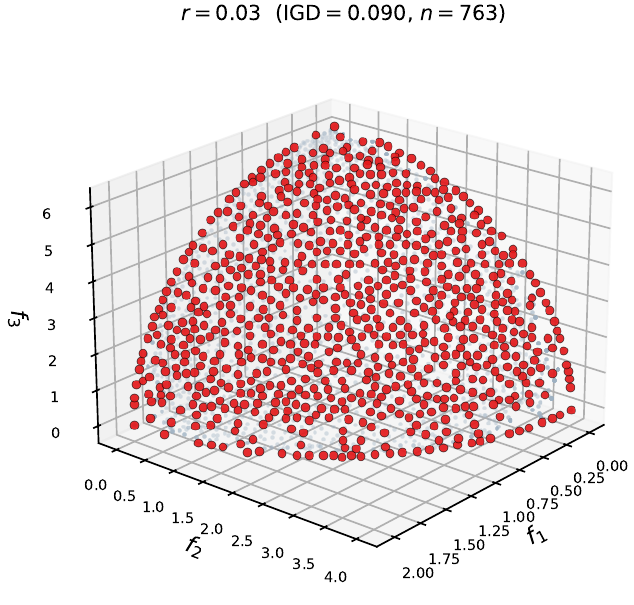}
    \caption{$r{=0.03}$\\IGD~$0.090$}
    \label{fig:r-wfg7-front-030}
  \end{subfigure}
  \caption{WFG7: attained front across the spacing-radius sweep.}
  \label{fig:r-front-wfg7}
\end{figure}

\begin{figure}[h!]
  \centering
  \begin{subfigure}[t]{0.19\linewidth}\centering
    \includegraphics[width=\linewidth]{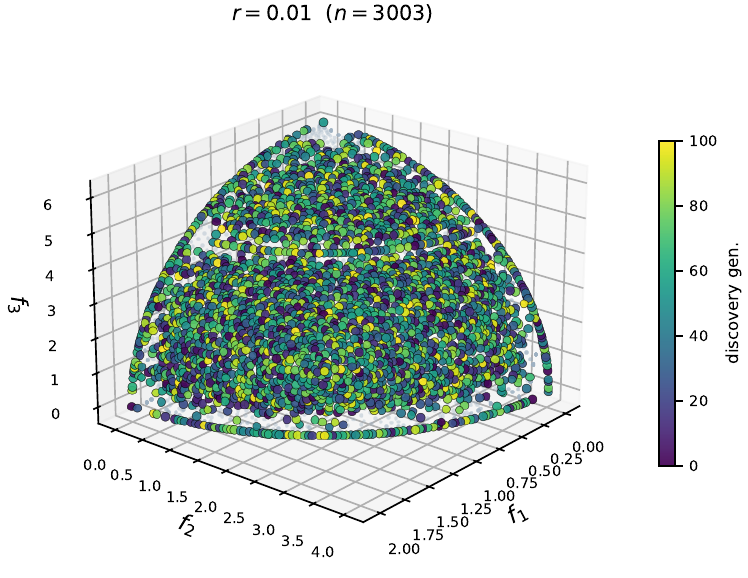}
    \caption{$r{=0.01}$\\$n{=3003}$}
    \label{fig:r-wfg7-archive-010}
  \end{subfigure}\hfill
  \begin{subfigure}[t]{0.19\linewidth}\centering
    \includegraphics[width=\linewidth]{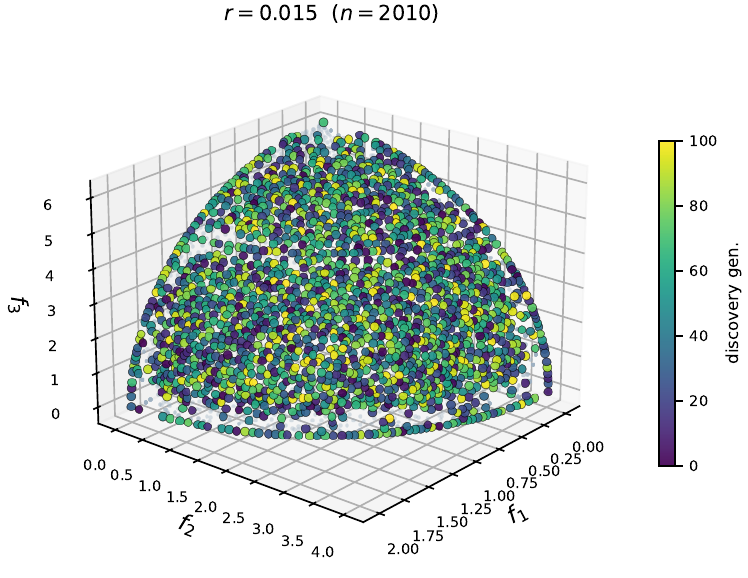}
    \caption{$r{=0.015}$\\$n{=2010}$}
    \label{fig:r-wfg7-archive-015}
  \end{subfigure}\hfill
  \begin{subfigure}[t]{0.19\linewidth}\centering
    \includegraphics[width=\linewidth]{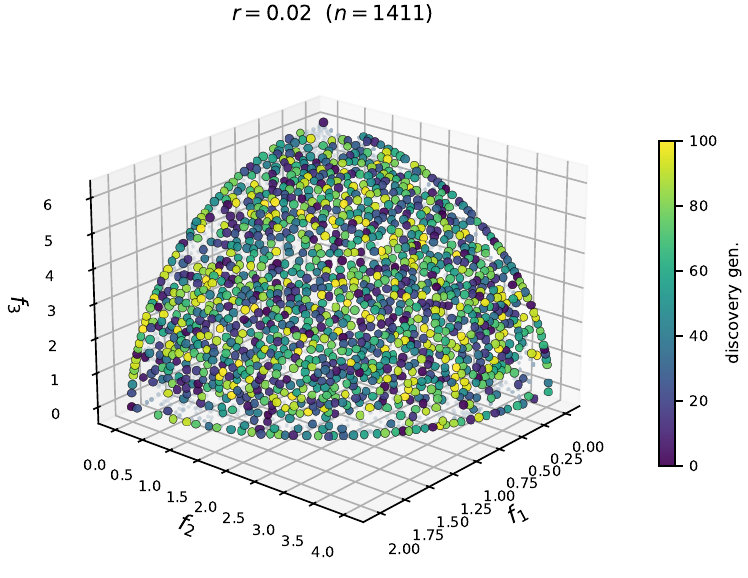}
    \caption{$r{=0.02}$\\$n{=1411}$}
    \label{fig:r-wfg7-archive-020}
  \end{subfigure}\hfill
  \begin{subfigure}[t]{0.19\linewidth}\centering
    \includegraphics[width=\linewidth]{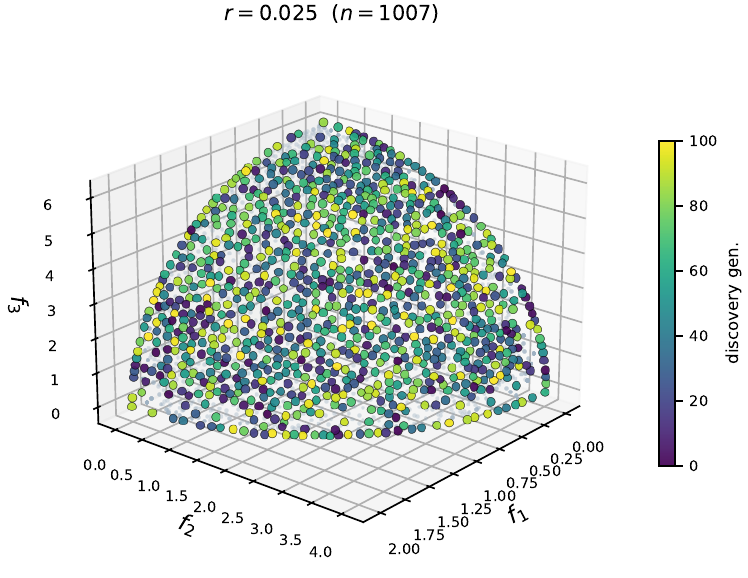}
    \caption{$r{=0.025}$\\$n{=1007}$}
    \label{fig:r-wfg7-archive-025}
  \end{subfigure}\hfill
  \begin{subfigure}[t]{0.19\linewidth}\centering
    \includegraphics[width=\linewidth]{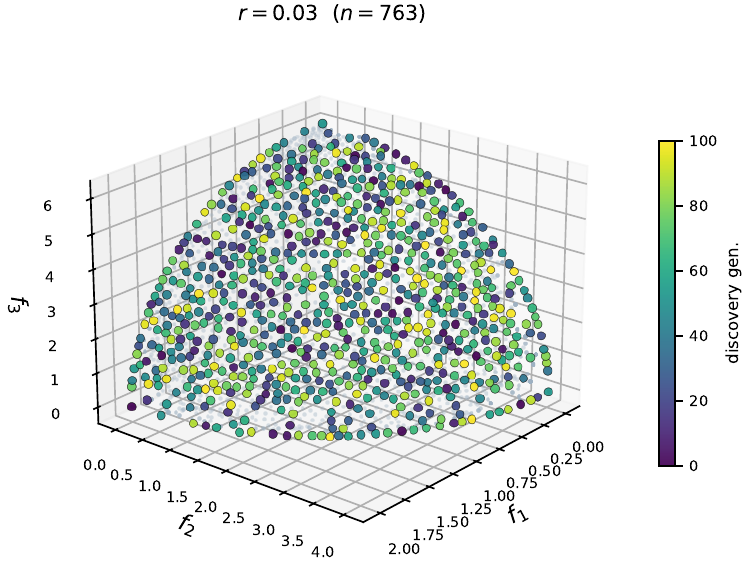}
    \caption{$r{=0.03}$\\$n{=763}$}
    \label{fig:r-wfg7-archive-030}
  \end{subfigure}
  \caption{WFG7: discovery by generation across the same radii (colour $=$ entry generation).}
  \label{fig:r-sweep-wfg7}
\end{figure}

\begin{figure}[h!]
  \centering
  \begin{subfigure}[t]{0.19\linewidth}\centering
    \includegraphics[width=\linewidth]{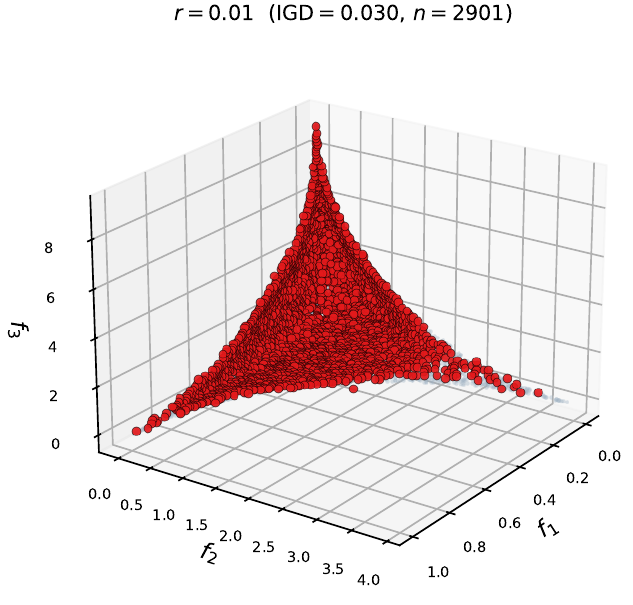}
    \caption{$r{=0.01}$\\IGD~$0.030$}
    \label{fig:r-zcat2-front-010}
  \end{subfigure}\hfill
  \begin{subfigure}[t]{0.19\linewidth}\centering
    \includegraphics[width=\linewidth]{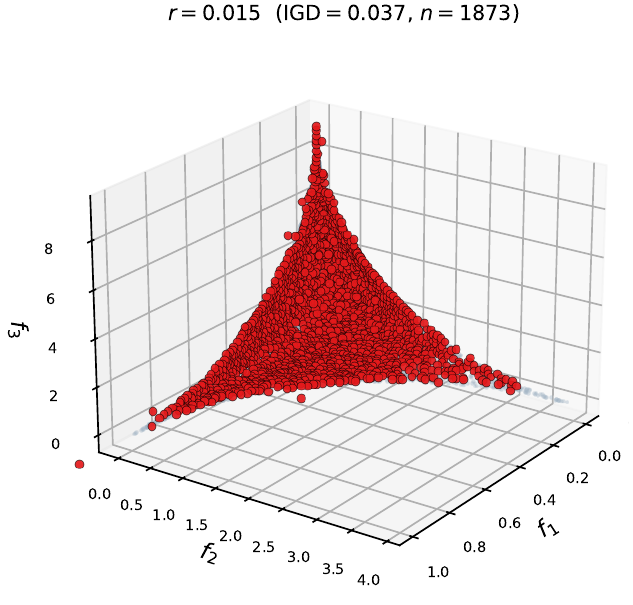}
    \caption{$r{=0.015}$\\IGD~$0.037$}
    \label{fig:r-zcat2-front-015}
  \end{subfigure}\hfill
  \begin{subfigure}[t]{0.19\linewidth}\centering
    \includegraphics[width=\linewidth]{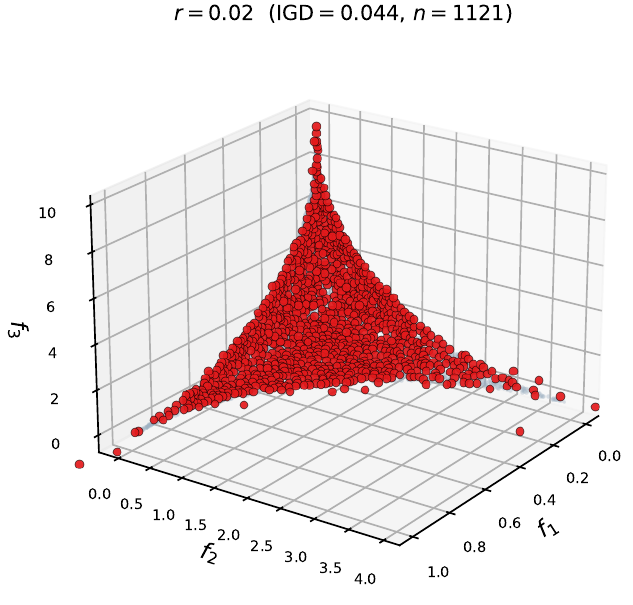}
    \caption{$r{=0.02}$\\IGD~$0.044$}
    \label{fig:r-zcat2-front-020}
  \end{subfigure}\hfill
  \begin{subfigure}[t]{0.19\linewidth}\centering
    \includegraphics[width=\linewidth]{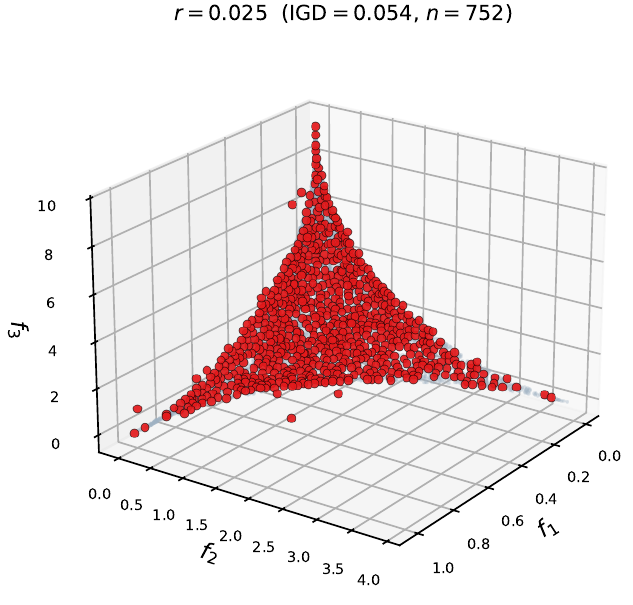}
    \caption{$r{=0.025}$\\IGD~$0.054$}
    \label{fig:r-zcat2-front-025}
  \end{subfigure}\hfill
  \begin{subfigure}[t]{0.19\linewidth}\centering
    \includegraphics[width=\linewidth]{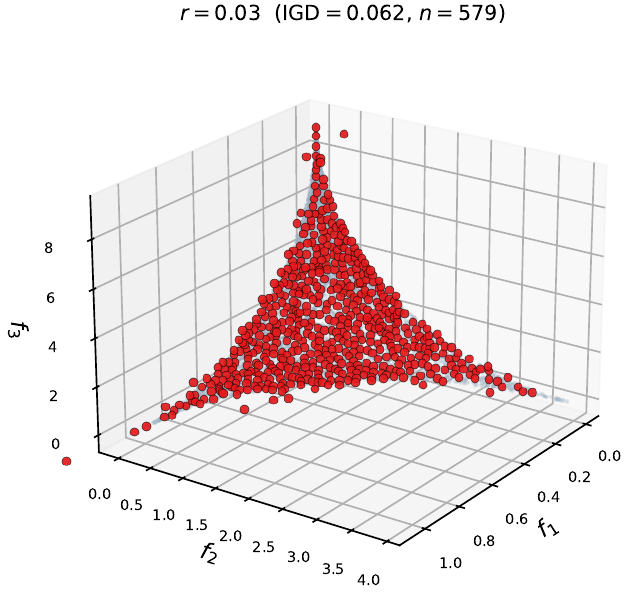}
    \caption{$r{=0.03}$\\IGD~$0.062$}
    \label{fig:r-zcat2-front-030}
  \end{subfigure}
  \caption{ZCAT2: attained front across the spacing-radius sweep.}
  \label{fig:r-front-zcat2}
\end{figure}

\begin{figure}[h!]
  \centering
  \begin{subfigure}[t]{0.19\linewidth}\centering
    \includegraphics[width=\linewidth]{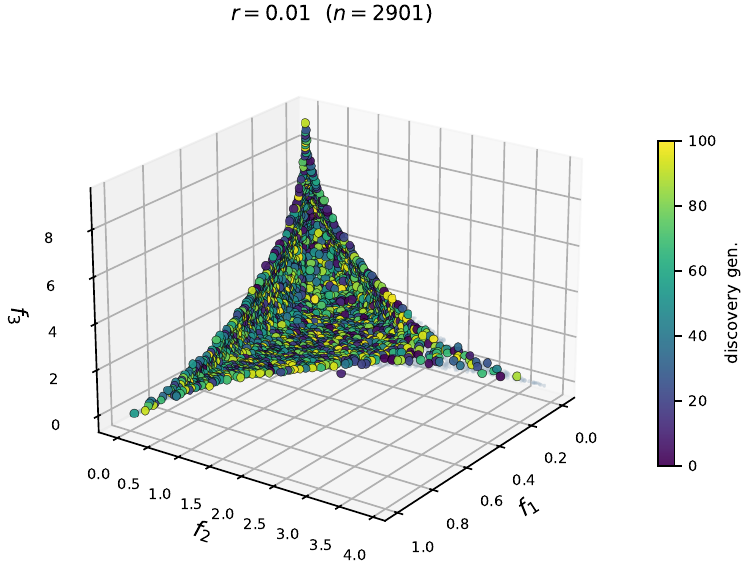}
    \caption{$r{=0.01}$\\$n{=2901}$}
    \label{fig:r-zcat2-archive-010}
  \end{subfigure}\hfill
  \begin{subfigure}[t]{0.19\linewidth}\centering
    \includegraphics[width=\linewidth]{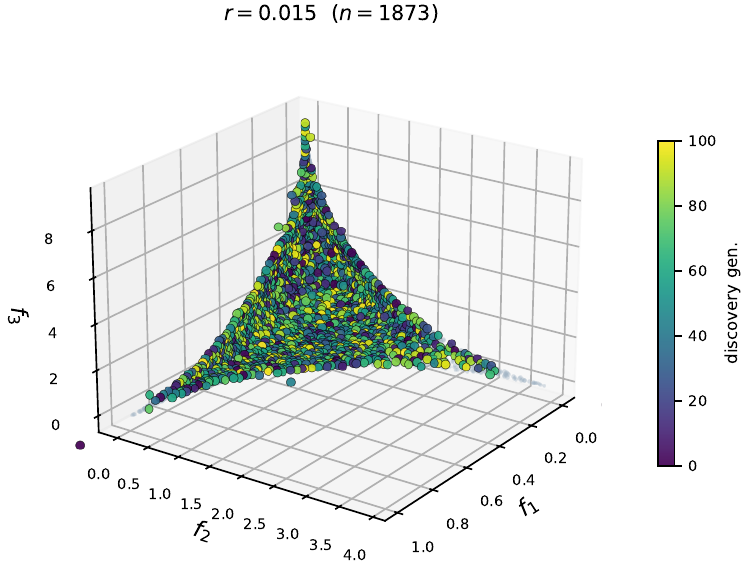}
    \caption{$r{=0.015}$\\$n{=1873}$}
    \label{fig:r-zcat2-archive-015}
  \end{subfigure}\hfill
  \begin{subfigure}[t]{0.19\linewidth}\centering
    \includegraphics[width=\linewidth]{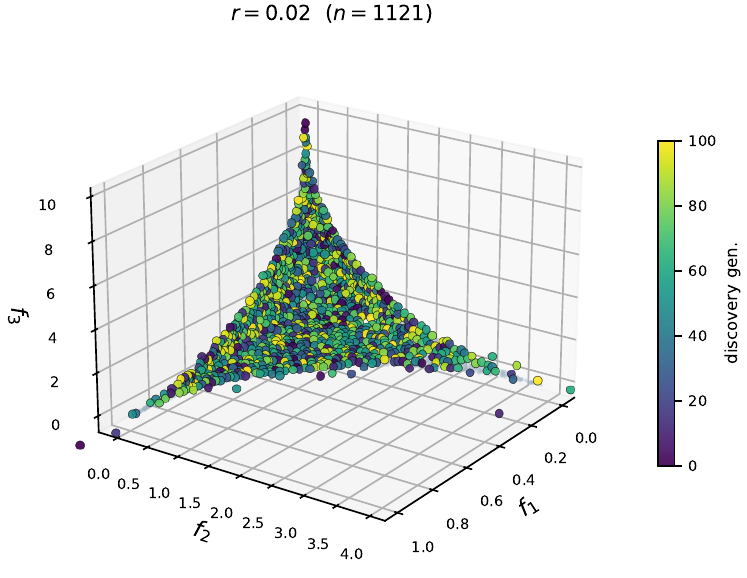}
    \caption{$r{=0.02}$\\$n{=1121}$}
    \label{fig:r-zcat2-archive-020}
  \end{subfigure}\hfill
  \begin{subfigure}[t]{0.19\linewidth}\centering
    \includegraphics[width=\linewidth]{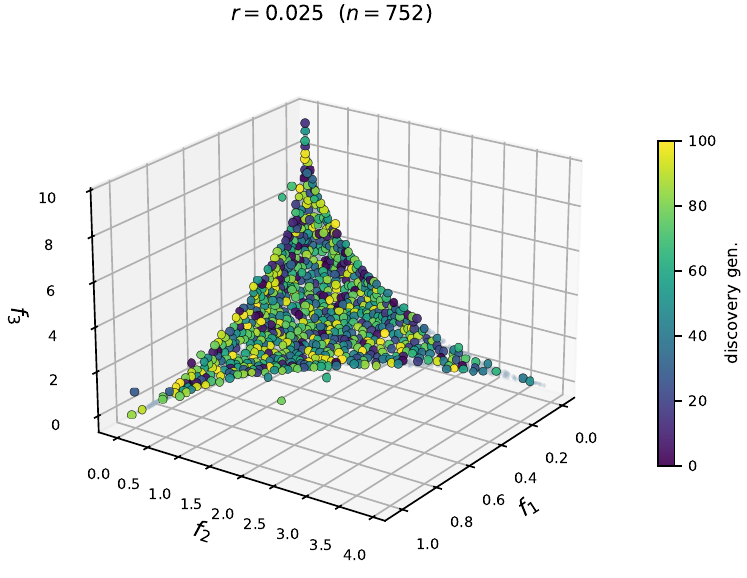}
    \caption{$r{=0.025}$\\$n{=752}$}
    \label{fig:r-zcat2-archive-025}
  \end{subfigure}\hfill
  \begin{subfigure}[t]{0.19\linewidth}\centering
    \includegraphics[width=\linewidth]{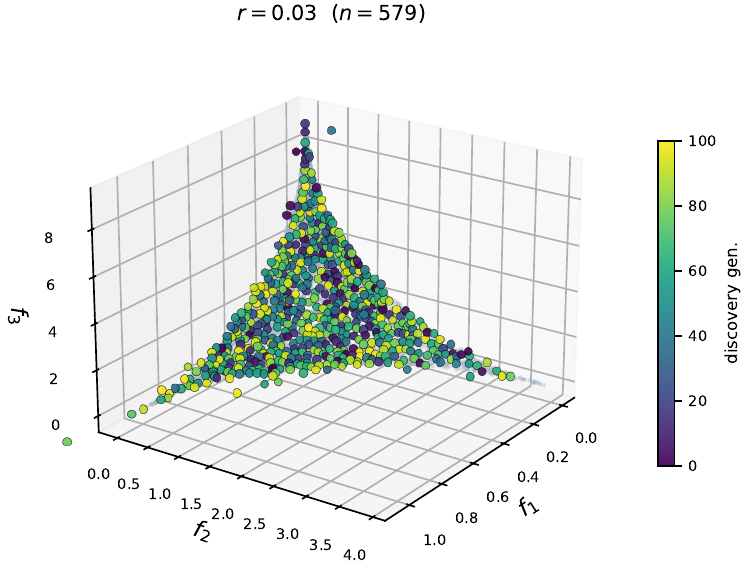}
    \caption{$r{=0.03}$\\$n{=579}$}
    \label{fig:r-zcat2-archive-030}
  \end{subfigure}
  \caption{ZCAT2: discovery by generation across the same radii (colour $=$ entry generation).}
  \label{fig:r-sweep-zcat2}
\end{figure}

\begin{figure}[h!]
  \centering
  \begin{subfigure}[t]{0.19\linewidth}\centering
    \includegraphics[width=\linewidth]{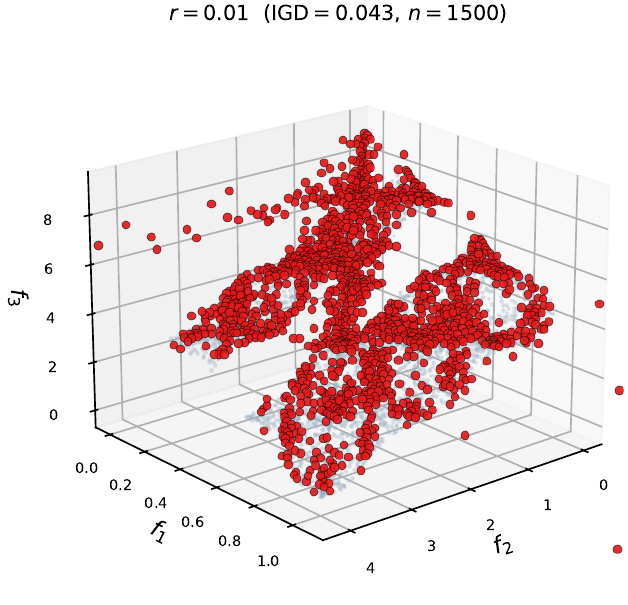}
    \caption{$r{=0.01}$\\IGD~$0.043$}
    \label{fig:r-zcat19-front-010}
  \end{subfigure}\hfill
  \begin{subfigure}[t]{0.19\linewidth}\centering
    \includegraphics[width=\linewidth]{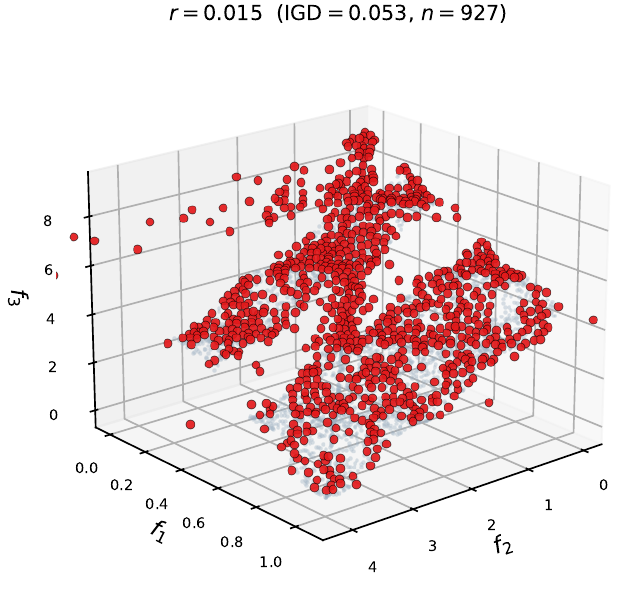}
    \caption{$r{=0.015}$\\IGD~$0.053$}
    \label{fig:r-zcat19-front-015}
  \end{subfigure}\hfill
  \begin{subfigure}[t]{0.19\linewidth}\centering
    \includegraphics[width=\linewidth]{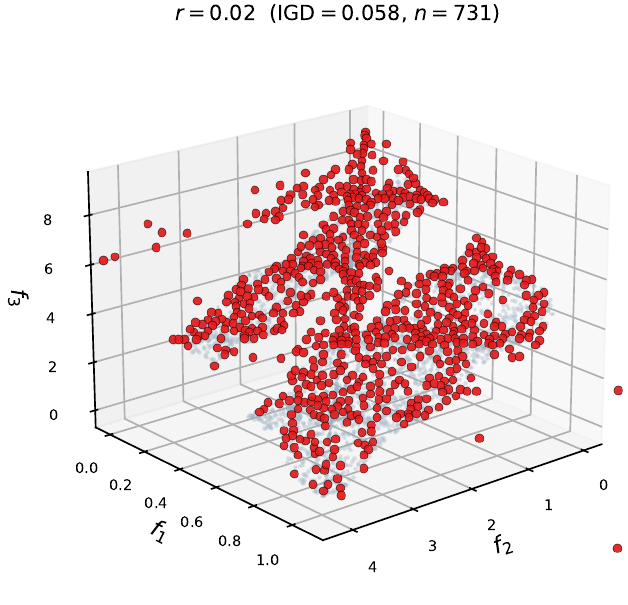}
    \caption{$r{=0.02}$\\IGD~$0.058$}
    \label{fig:r-zcat19-front-020}
  \end{subfigure}\hfill
  \begin{subfigure}[t]{0.19\linewidth}\centering
    \includegraphics[width=\linewidth]{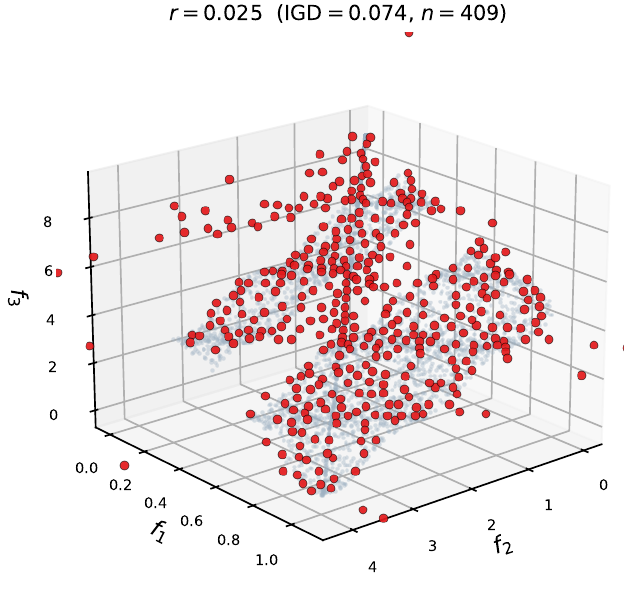}
    \caption{$r{=0.025}$\\IGD~$0.074$}
    \label{fig:r-zcat19-front-025}
  \end{subfigure}\hfill
  \begin{subfigure}[t]{0.19\linewidth}\centering
    \includegraphics[width=\linewidth]{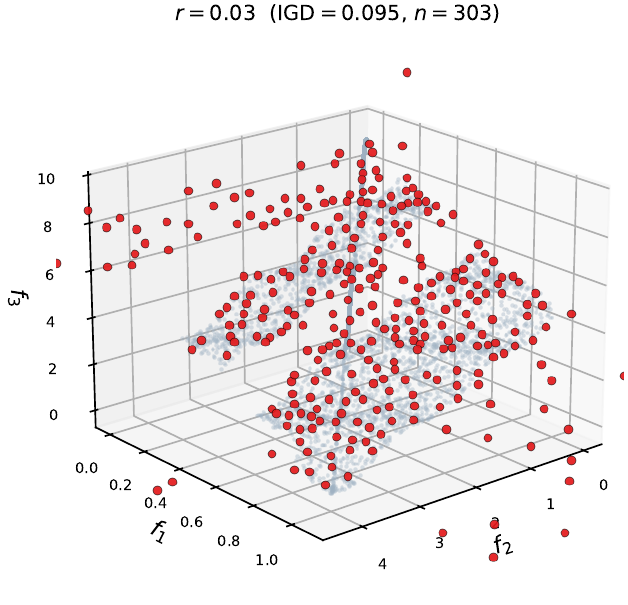}
    \caption{$r{=0.03}$\\IGD~$0.095$}
    \label{fig:r-zcat19-front-030}
  \end{subfigure}
  \caption{ZCAT19: attained front across the spacing-radius sweep.}
  \label{fig:r-front-zcat19}
\end{figure}

\begin{figure}[h!]
  \centering
  \begin{subfigure}[t]{0.19\linewidth}\centering
    \includegraphics[width=\linewidth]{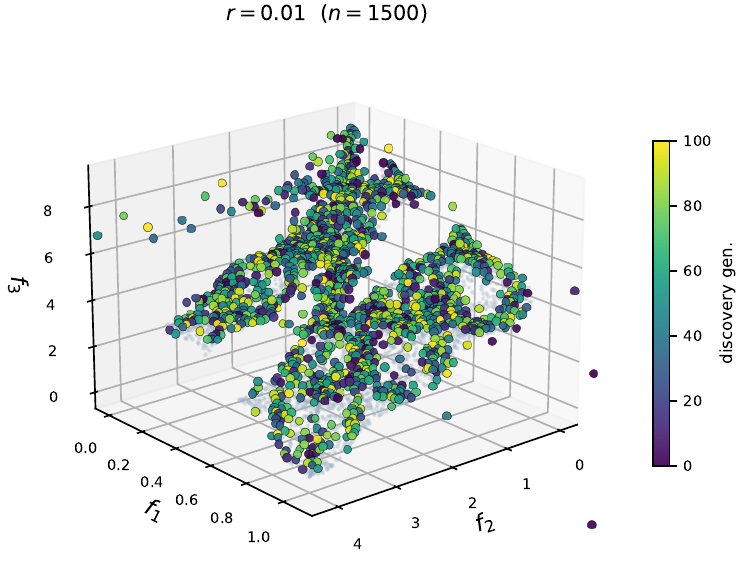}
    \caption{$r{=0.01}$\\$n{=1500}$}
    \label{fig:r-zcat19-archive-010}
  \end{subfigure}\hfill
  \begin{subfigure}[t]{0.19\linewidth}\centering
    \includegraphics[width=\linewidth]{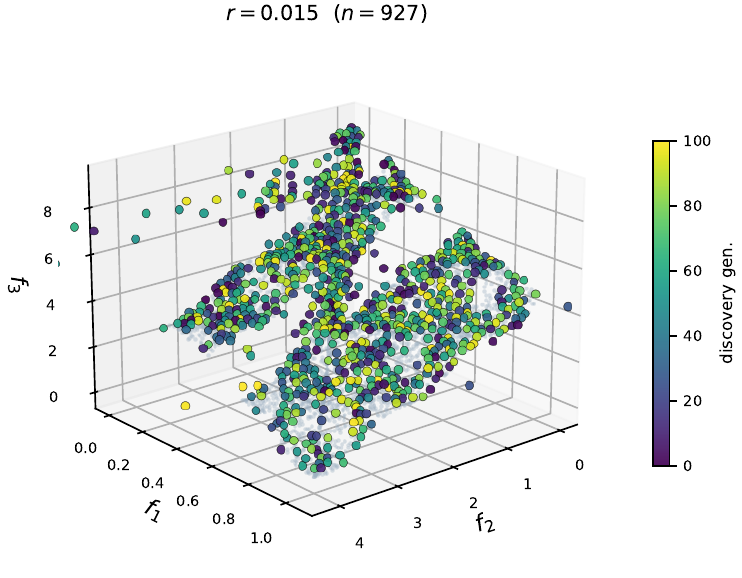}
    \caption{$r{=0.015}$\\$n{=927}$}
    \label{fig:r-zcat19-archive-015}
  \end{subfigure}\hfill
  \begin{subfigure}[t]{0.19\linewidth}\centering
    \includegraphics[width=\linewidth]{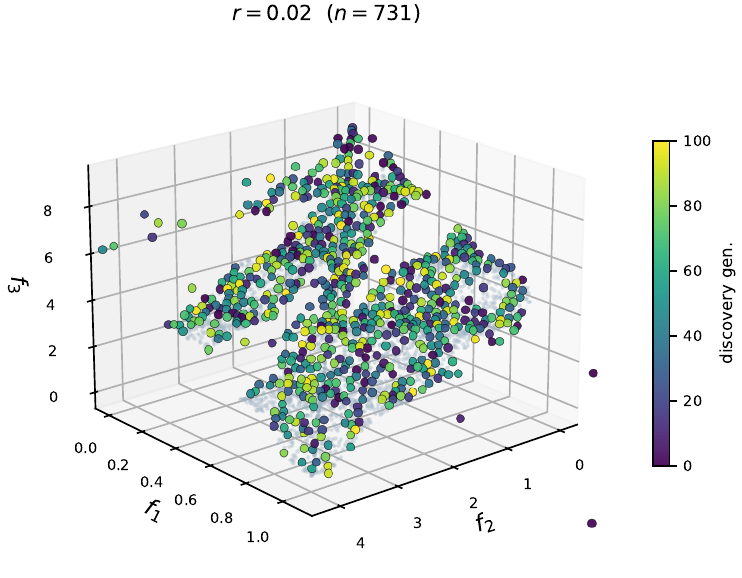}
    \caption{$r{=0.02}$\\$n{=731}$}
    \label{fig:r-zcat19-archive-020}
  \end{subfigure}\hfill
  \begin{subfigure}[t]{0.19\linewidth}\centering
    \includegraphics[width=\linewidth]{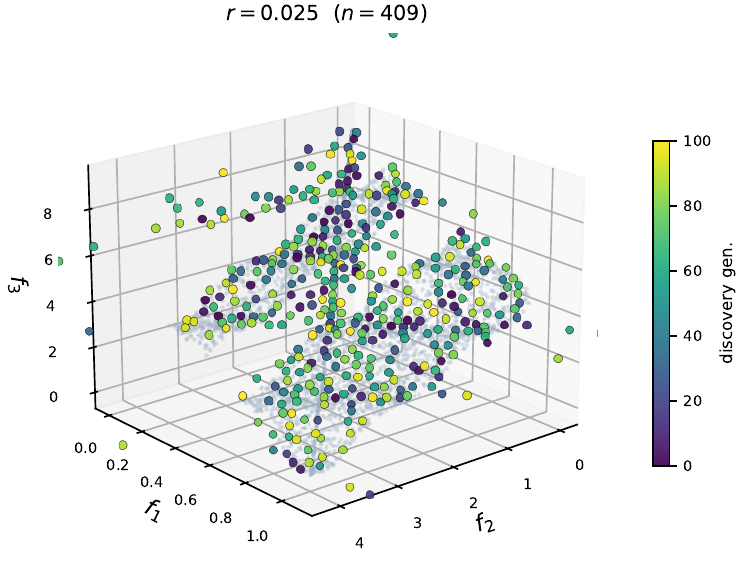}
    \caption{$r{=0.025}$\\$n{=409}$}
    \label{fig:r-zcat19-archive-025}
  \end{subfigure}\hfill
  \begin{subfigure}[t]{0.19\linewidth}\centering
    \includegraphics[width=\linewidth]{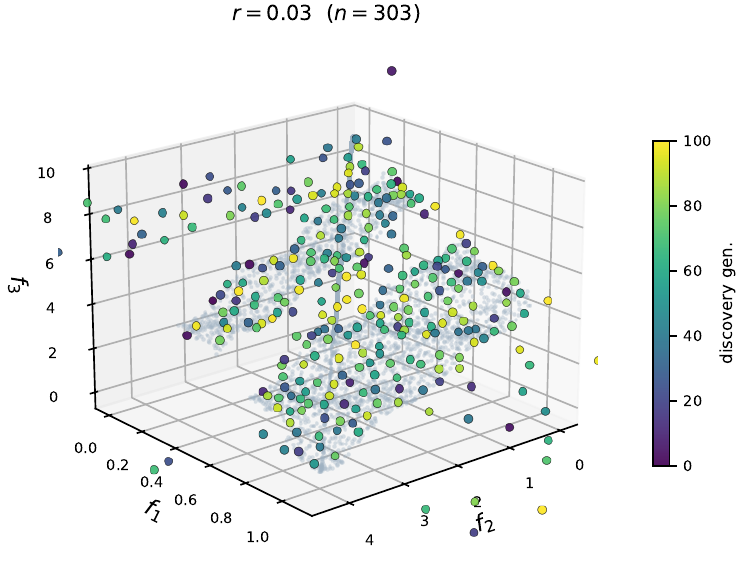}
    \caption{$r{=0.03}$\\$n{=303}$}
    \label{fig:r-zcat19-archive-030}
  \end{subfigure}
  \caption{ZCAT19: discovery by generation across the same radii (colour $=$ entry generation).}
  \label{fig:r-sweep-zcat19}
\end{figure}

\begin{figure}[h!]
  \centering
  \begin{subfigure}[t]{0.48\linewidth}\centering
    \includegraphics[width=\linewidth]{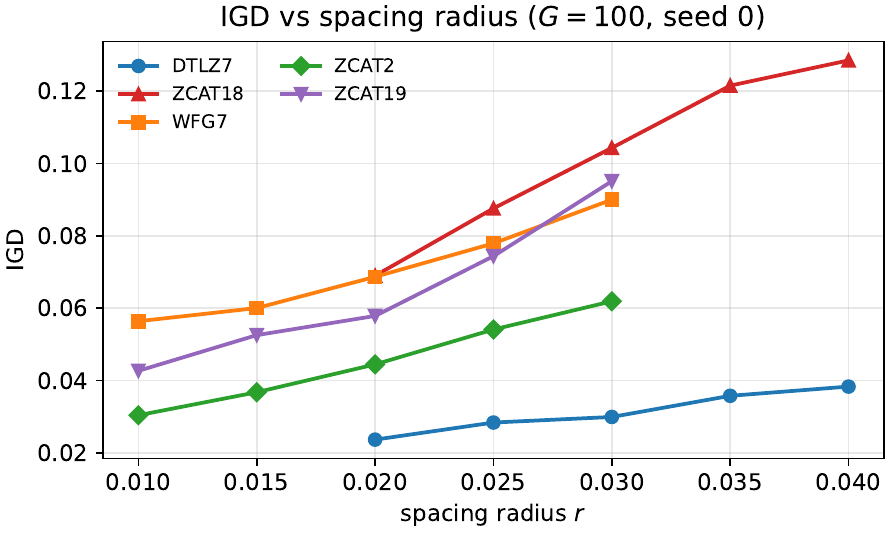}
    \caption{IGD vs $r$}\label{fig:igd-vs-r-igd}
  \end{subfigure}\hfill
  \begin{subfigure}[t]{0.48\linewidth}\centering
    \includegraphics[width=\linewidth]{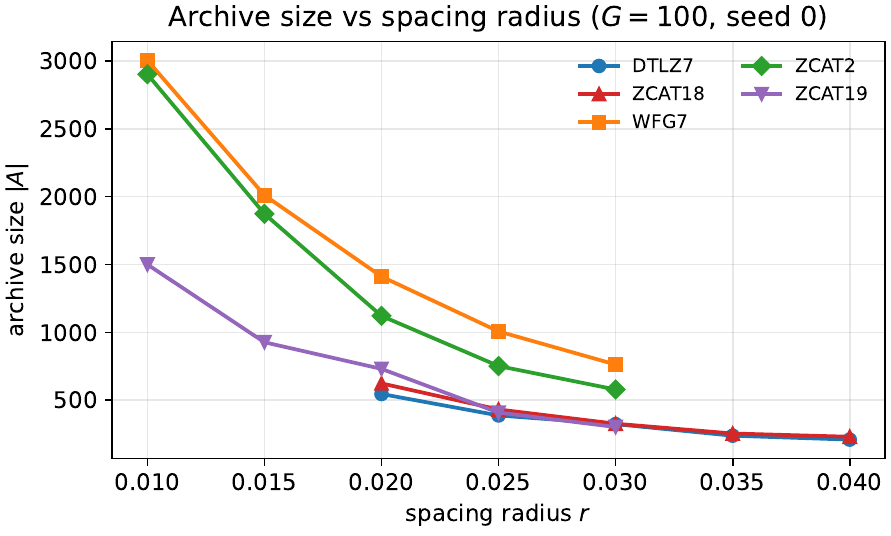}
    \caption{Archive size vs $r$}\label{fig:igd-vs-r-n}
  \end{subfigure}
  \caption{Spacing-test summary at $G{=}100$, seed~$0$ (TWARD with $\kappa=\rho=0$).}
  \label{fig:igd-vs-r}
\end{figure}

\paragraph{Spacing test sensitivity.}
\label{app:spacing-gate}
The archive is $r$-separated by the spacing test of Def.~\ref{def:spacing}: a
candidate whose objective vector falls within radius $r$ of an existing elite is
rejected (or contests the slot). That packing bound makes $r$ a density parameter, with the  outcome being sensitive to small changes. Around each problem's tuned default we
therefore sweep five nearby values in steps of $0.005$
(defaults $r{=}0.01$ on WFG7/ZCAT2/ZCAT19 and $r{=}0.02$ on DTLZ7/ZCAT18), all at
$G{=}100$ with the TWARD winners and seed~$0$.
For each problem, Figures~\ref{fig:r-front-dtlz7}--\ref{fig:r-sweep-zcat19}
show the attained front and the discovery-coloured archive across the five
radii; Figure~\ref{fig:igd-vs-r} then summarizes IGD and archive size against
$r$. Larger $r$ thins the archive and can raise IGD once the front is
under-sampled; too small an $r$ packs redundant stacked points without improving
coverage.

\newpage
\paragraph{The two scales are visibly separated.}
On ZDT3 the decision variables of TWARD-S settle within a few hundred inner steps
while the weights are still drifting thousands of steps later, which is the condition
under which the fast-scale analysis of Section~\ref{sec:method-fast} applies at
frozen $\lambda$. When the two move on the same timescale, $\eta_\lambda$ is too
large for the $\eta_x$ in use. The traces are in Appendix~\ref{app:paths}.

\subsection{Tuning: train seed versus held-out seeds}
\label{app:tuning}
Hyper-parameters for both TWARD-S and TWARD are selected on a single \emph{train}
seed ($0$). The main-text tables then re-evaluate the frozen winners on held-out
seeds $1$--$5$ (mean$\pm$std). Table~\ref{tab:train_vs_test} reports IGD for both
splits.

\paragraph{Training seeds.}
On seed~$0$, TWARD (evo) already beats TWARD-S on $28/31$ problems. The solver
wins only on ZDT3, DTLZ6 and WFG3. So the train seed does \emph{not} favour the
solver alone. What it \emph{does} show is that a single-seed ranking can overstate
gaps: on DTLZ7, evo looks far ahead on seed~$0$ ($0.060$ vs.\ $0.090$) but the two
are nearly tied on seeds $1$--$5$ ($0.090$ vs.\ $0.092$).

\paragraph{Robustness on the test seeds.}
The train-seed winner matches the multiseed winner on $30/31$ problems (only
DTLZ5 flips, within noise). Median relative IGD degradation from seed~$0$ to the
$1$--$5$ mean is about $13\%$ for TWARD-S and $18\%$ for TWARD, so both transfer,
and the outer loop's advantage is not an artefact of the tuning seed.
\begin{table}[H]
  \centering
  \scriptsize
  \setlength{\tabcolsep}{3.5pt}
  \resizebox{\textwidth}{!}{%
  \begin{tabular}{lcccccc}
    \toprule
    Problem & TWARD-S$_0$ & TWARD$_0$ & TWARD-S$_{1:5}$ & TWARD$_{1:5}$ & win$_0$ & win$_{1:5}$ \\
    \midrule
    ZDT3 & $\mathbf{0.008}$ & $0.008$ & $\mathbf{0.010}{\scriptstyle\,\pm0.000}$ & $0.010{\scriptstyle\,\pm0.001}$ & S & S \\
    DTLZ2 & $0.052$ & $\mathbf{0.027}$ & $0.055{\scriptstyle\,\pm0.001}$ & $\mathbf{0.029}{\scriptstyle\,\pm0.001}$ & E & E \\
    DTLZ5 & $0.006$ & $\mathbf{0.005}$ & $\mathbf{0.007}{\scriptstyle\,\pm0.000}$ & $0.007{\scriptstyle\,\pm0.001}$ & E & S \\
    DTLZ6 & $\mathbf{0.007}$ & $0.008$ & $\mathbf{0.008}{\scriptstyle\,\pm0.001}$ & $0.022{\scriptstyle\,\pm0.011}$ & S & S \\
    DTLZ7 & $0.090$ & $\mathbf{0.060}$ & $0.092{\scriptstyle\,\pm0.004}$ & $\mathbf{0.090}{\scriptstyle\,\pm0.014}$ & E & E \\
    WFG2 & $0.387$ & $\mathbf{0.254}$ & $0.467{\scriptstyle\,\pm0.082}$ & $\mathbf{0.287}{\scriptstyle\,\pm0.034}$ & E & E \\
    WFG3 & $\mathbf{0.019}$ & $0.022$ & $\mathbf{0.022}{\scriptstyle\,\pm0.001}$ & $0.035{\scriptstyle\,\pm0.006}$ & S & S \\
    WFG4 & $0.492$ & $\mathbf{0.407}$ & $0.640{\scriptstyle\,\pm0.092}$ & $\mathbf{0.482}{\scriptstyle\,\pm0.026}$ & E & E \\
    WFG5 & $0.217$ & $\mathbf{0.182}$ & $0.236{\scriptstyle\,\pm0.012}$ & $\mathbf{0.215}{\scriptstyle\,\pm0.012}$ & E & E \\
    WFG6 & $0.220$ & $\mathbf{0.155}$ & $0.220{\scriptstyle\,\pm0.004}$ & $\mathbf{0.168}{\scriptstyle\,\pm0.001}$ & E & E \\
    WFG7 & $0.225$ & $\mathbf{0.134}$ & $0.232{\scriptstyle\,\pm0.003}$ & $\mathbf{0.160}{\scriptstyle\,\pm0.006}$ & E & E \\
    ZCAT1 & $0.209$ & $\mathbf{0.133}$ & $0.243{\scriptstyle\,\pm0.013}$ & $\mathbf{0.178}{\scriptstyle\,\pm0.010}$ & E & E \\
    ZCAT2 & $0.142$ & $\mathbf{0.077}$ & $0.180{\scriptstyle\,\pm0.006}$ & $\mathbf{0.086}{\scriptstyle\,\pm0.003}$ & E & E \\
    ZCAT3 & $0.205$ & $\mathbf{0.119}$ & $0.204{\scriptstyle\,\pm0.004}$ & $\mathbf{0.130}{\scriptstyle\,\pm0.002}$ & E & E \\
    ZCAT4 & $0.239$ & $\mathbf{0.140}$ & $0.252{\scriptstyle\,\pm0.008}$ & $\mathbf{0.149}{\scriptstyle\,\pm0.004}$ & E & E \\
    ZCAT5 & $0.162$ & $\mathbf{0.103}$ & $0.169{\scriptstyle\,\pm0.003}$ & $\mathbf{0.110}{\scriptstyle\,\pm0.005}$ & E & E \\
    ZCAT6 & $0.204$ & $\mathbf{0.137}$ & $0.235{\scriptstyle\,\pm0.014}$ & $\mathbf{0.160}{\scriptstyle\,\pm0.011}$ & E & E \\
    ZCAT7 & $0.205$ & $\mathbf{0.133}$ & $0.231{\scriptstyle\,\pm0.008}$ & $\mathbf{0.148}{\scriptstyle\,\pm0.005}$ & E & E \\
    ZCAT8 & $0.186$ & $\mathbf{0.115}$ & $0.235{\scriptstyle\,\pm0.017}$ & $\mathbf{0.143}{\scriptstyle\,\pm0.013}$ & E & E \\
    ZCAT9 & $0.263$ & $\mathbf{0.178}$ & $0.284{\scriptstyle\,\pm0.015}$ & $\mathbf{0.209}{\scriptstyle\,\pm0.008}$ & E & E \\
    ZCAT10 & $0.118$ & $\mathbf{0.081}$ & $0.119{\scriptstyle\,\pm0.003}$ & $\mathbf{0.093}{\scriptstyle\,\pm0.002}$ & E & E \\
    ZCAT11 & $0.245$ & $\mathbf{0.158}$ & $0.264{\scriptstyle\,\pm0.014}$ & $\mathbf{0.186}{\scriptstyle\,\pm0.006}$ & E & E \\
    ZCAT12 & $0.224$ & $\mathbf{0.137}$ & $0.236{\scriptstyle\,\pm0.005}$ & $\mathbf{0.140}{\scriptstyle\,\pm0.006}$ & E & E \\
    ZCAT13 & $0.240$ & $\mathbf{0.142}$ & $0.353{\scriptstyle\,\pm0.053}$ & $\mathbf{0.157}{\scriptstyle\,\pm0.005}$ & E & E \\
    ZCAT14 & $0.101$ & $\mathbf{0.078}$ & $0.162{\scriptstyle\,\pm0.021}$ & $\mathbf{0.103}{\scriptstyle\,\pm0.004}$ & E & E \\
    ZCAT15 & $0.057$ & $\mathbf{0.049}$ & $0.066{\scriptstyle\,\pm0.007}$ & $\mathbf{0.062}{\scriptstyle\,\pm0.006}$ & E & E \\
    ZCAT16 & $0.158$ & $\mathbf{0.090}$ & $0.201{\scriptstyle\,\pm0.032}$ & $\mathbf{0.130}{\scriptstyle\,\pm0.015}$ & E & E \\
    ZCAT17 & $0.206$ & $\mathbf{0.109}$ & $0.242{\scriptstyle\,\pm0.023}$ & $\mathbf{0.229}{\scriptstyle\,\pm0.142}$ & E & E \\
    ZCAT18 & $0.209$ & $\mathbf{0.116}$ & $0.268{\scriptstyle\,\pm0.032}$ & $\mathbf{0.126}{\scriptstyle\,\pm0.005}$ & E & E \\
    ZCAT19 & $0.182$ & $\mathbf{0.113}$ & $0.197{\scriptstyle\,\pm0.015}$ & $\mathbf{0.127}{\scriptstyle\,\pm0.006}$ & E & E \\
    ZCAT20 & $0.227$ & $\mathbf{0.143}$ & $0.326{\scriptstyle\,\pm0.132}$ & $\mathbf{0.161}{\scriptstyle\,\pm0.008}$ & E & E \\
    \bottomrule
  \end{tabular}}
  \caption{IGD$\downarrow$ on the tuning seed ($0$) versus held-out seeds $1$--$5$ (mean$\pm$std). Bold marks the better of TWARD-S vs.\ TWARD in each block. The train-seed winner matches the multiseed winner on $29/31$ problems.}
  \label{tab:train_vs_test}
\end{table}

\paragraph{Where the method leads and where it does not.}
On ZDT/DTLZ geometries (disconnected patches, degenerate curves, concave
surfaces), TWARD and TWARD-S are at or near the best IGD, with a large margin on
DTLZ6. On WFG and ZCAT the same pattern holds in Tables~\ref{tab:res_wfg} and
\ref{tab:res_zcat}, with HVGrad or MOO-SVGD occasionally second. Multimodal
distance problems (DTLZ1/3) remain hard for every gradient method tested
(Appendix~\ref{app:multimodal}).

\subsection{Hyper-parameter sensitivity}
The spacing radius $r$ is swept in Appendix~\ref{app:spacing-gate}
(fronts and discovery rows, then Figure~\ref{fig:igd-vs-r}): near the tuned
default, steps of $0.005$ already move IGD and archive size. The
repulsion strength $\gamma$ is contrasted at off versus tuned in
Figure~\ref{fig:ablation} and Appendix~\ref{app:ablation-all}. The bandwidth $h$
and the test tolerance $\varepsilon$ are fixed per problem by the tuning grid of
Appendix~\ref{app:details}.

\subsection{Repulsion ablation, all problems}
\label{app:ablation-all}
Figure~\ref{fig:ablation} isolates $\gamma$ on WFG7 and ZDT3 in the main text.
Below, every tabulated problem gets the same TWARD-S comparison at
matched cost ($N{=}100$, $T{=}1600$): repulsion off ($\gamma{=}0$) versus the
tuned $\gamma^\star$.

\begin{figure}[h!]
  \centering
  \begin{subfigure}[t]{0.40\linewidth}\centering
    \includegraphics[width=\linewidth,height=0.18\textheight,keepaspectratio]{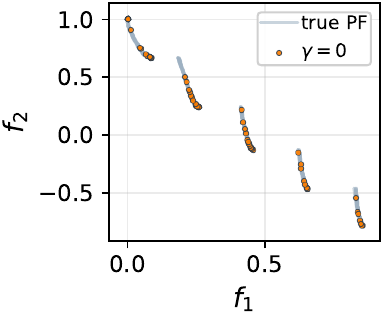}
    \caption{$\gamma{=}0$ ($0.020$)}\label{fig:ablation-all-zdt3-g0}
  \end{subfigure}\hspace{0.6em}
  \begin{subfigure}[t]{0.40\linewidth}\centering
    \includegraphics[width=\linewidth,height=0.18\textheight,keepaspectratio]{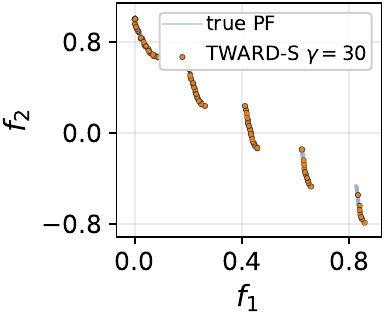}
    \caption{$\gamma^\star$ ($0.008$)}\label{fig:ablation-all-zdt3-tuned}
  \end{subfigure}

  \caption{ZDT3: repulsion off vs on (TWARD-S, $N{=}100$, $T{=}1600$). }
  \label{fig:ablation-all-zdt3}
\end{figure}

\begin{figure}[h!]
  \centering
  \begin{subfigure}[t]{0.40\linewidth}\centering
    \includegraphics[width=\linewidth,height=0.18\textheight,keepaspectratio]{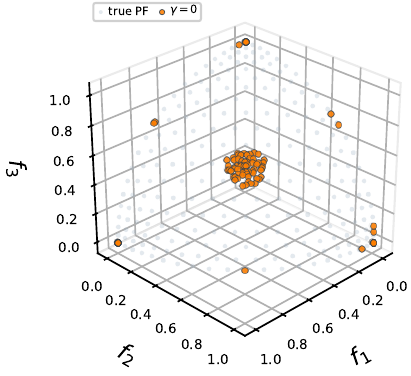}
    \caption{$\gamma{=}0$ ($0.214$)}\label{fig:ablation-all-dtlz2-g0}
  \end{subfigure}\hspace{0.6em}
  \begin{subfigure}[t]{0.40\linewidth}\centering
    \includegraphics[width=\linewidth,height=0.18\textheight,keepaspectratio]{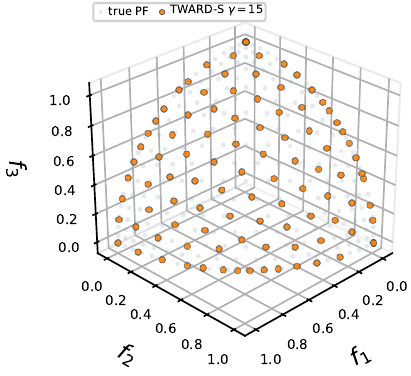}
    \caption{$\gamma^\star$ ($0.053$)}\label{fig:ablation-all-dtlz2-tuned}
  \end{subfigure}

  \caption{DTLZ2: repulsion off vs on (TWARD-S, $N{=}100$, $T{=}1600$). }
  \label{fig:ablation-all-dtlz2}
\end{figure}

\begin{figure}[h!]
  \centering
  \begin{subfigure}[t]{0.40\linewidth}\centering
    \includegraphics[width=\linewidth,height=0.18\textheight,keepaspectratio]{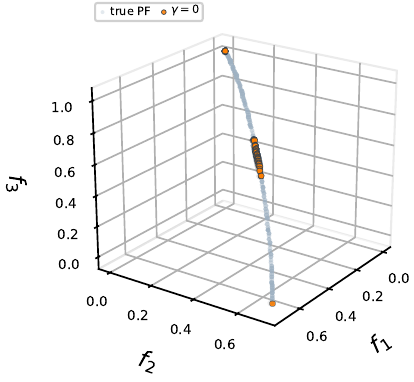}
    \caption{$\gamma{=}0$ ($0.149$)}\label{fig:ablation-all-dtlz5-g0}
  \end{subfigure}\hspace{0.6em}
  \begin{subfigure}[t]{0.40\linewidth}\centering
    \includegraphics[width=\linewidth,height=0.18\textheight,keepaspectratio]{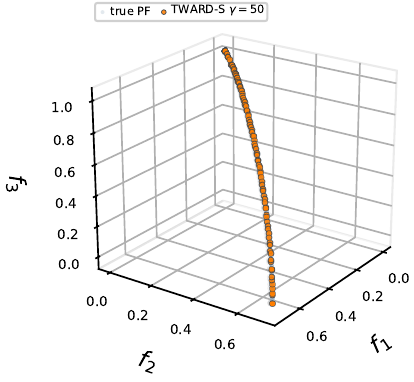}
    \caption{$\gamma^\star$ ($0.005$)}\label{fig:ablation-all-dtlz5-tuned}
  \end{subfigure}

  \caption{DTLZ5: repulsion off vs on (TWARD-S, $N{=}100$, $T{=}1600$). }
  \label{fig:ablation-all-dtlz5}
\end{figure}

\begin{figure}[h!]
  \centering
  \begin{subfigure}[t]{0.40\linewidth}\centering
    \includegraphics[width=\linewidth,height=0.18\textheight,keepaspectratio]{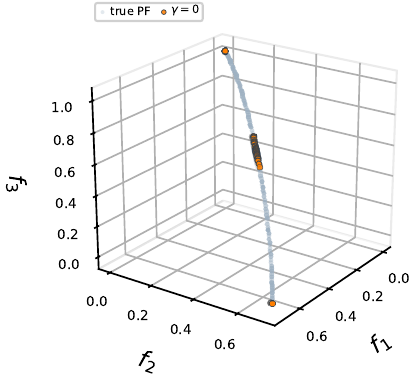}
    \caption{$\gamma{=}0$ ($0.154$)}\label{fig:ablation-all-dtlz6-g0}
  \end{subfigure}\hspace{0.6em}
  \begin{subfigure}[t]{0.40\linewidth}\centering
    \includegraphics[width=\linewidth,height=0.18\textheight,keepaspectratio]{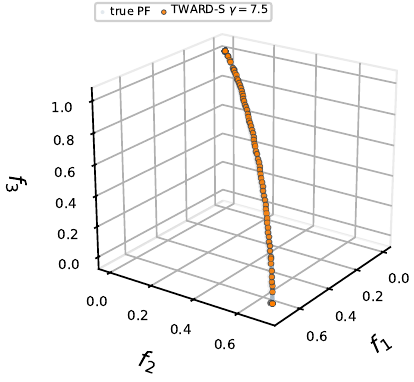}
    \caption{$\gamma^\star$ ($0.007$)}\label{fig:ablation-all-dtlz6-tuned}
  \end{subfigure}

  \caption{DTLZ6: repulsion off vs on (TWARD-S, $N{=}100$, $T{=}1600$). }
  \label{fig:ablation-all-dtlz6}
\end{figure}

\begin{figure}[h!]
  \centering
  \begin{subfigure}[t]{0.40\linewidth}\centering
    \includegraphics[width=\linewidth,height=0.18\textheight,keepaspectratio]{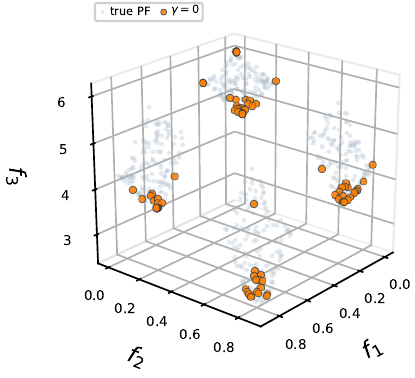}
    \caption{$\gamma{=}0$ ($0.206$)}\label{fig:ablation-all-dtlz7-g0}
  \end{subfigure}\hspace{0.6em}
  \begin{subfigure}[t]{0.40\linewidth}\centering
    \includegraphics[width=\linewidth,height=0.18\textheight,keepaspectratio]{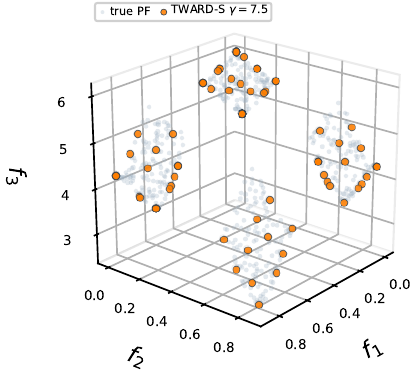}
    \caption{$\gamma^\star$ ($0.091$)}\label{fig:ablation-all-dtlz7-tuned}
  \end{subfigure}

  \caption{DTLZ7: repulsion off vs on (TWARD-S, $N{=}100$, $T{=}1600$). }
  \label{fig:ablation-all-dtlz7}
\end{figure}

\begin{figure}[h!]
  \centering
  \begin{subfigure}[t]{0.40\linewidth}\centering
    \includegraphics[width=\linewidth,height=0.18\textheight,keepaspectratio]{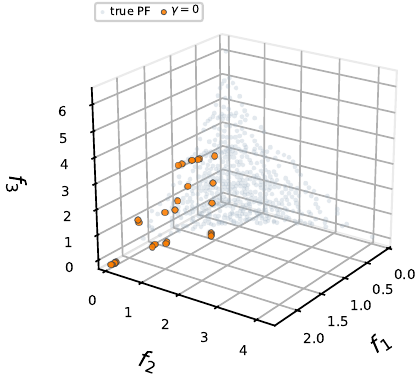}
    \caption{$\gamma{=}0$ ($1.370$)}\label{fig:ablation-all-wfg1-g0}
  \end{subfigure}\hspace{0.6em}
  \begin{subfigure}[t]{0.40\linewidth}\centering
    \includegraphics[width=\linewidth,height=0.18\textheight,keepaspectratio]{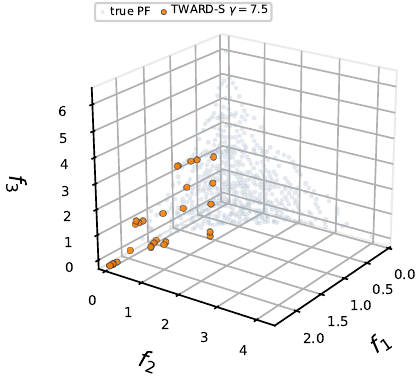}
    \caption{$\gamma^\star$ ($1.360$)}\label{fig:ablation-all-wfg1-tuned}
  \end{subfigure}

  \caption{WFG1: repulsion off vs on (TWARD-S, $N{=}100$, $T{=}1600$). }
  \label{fig:ablation-all-wfg1}
\end{figure}

\begin{figure}[h!]
  \centering
  \begin{subfigure}[t]{0.40\linewidth}\centering
    \includegraphics[width=\linewidth,height=0.18\textheight,keepaspectratio]{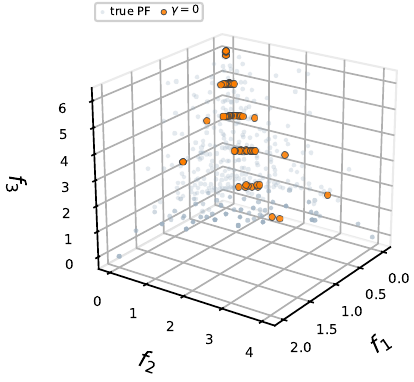}
    \caption{$\gamma{=}0$ ($0.604$)}\label{fig:ablation-all-wfg2-g0}
  \end{subfigure}\hspace{0.6em}
  \begin{subfigure}[t]{0.40\linewidth}\centering
    \includegraphics[width=\linewidth,height=0.18\textheight,keepaspectratio]{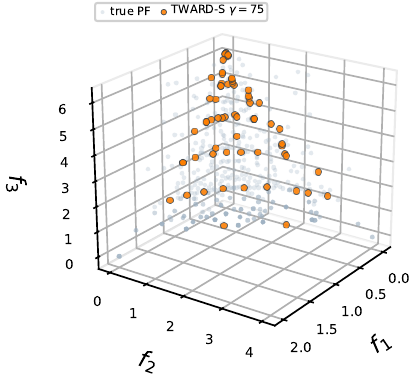}
    \caption{$\gamma^\star$ ($0.403$)}\label{fig:ablation-all-wfg2-tuned}
  \end{subfigure}

  \caption{WFG2: repulsion off vs on (TWARD-S, $N{=}100$, $T{=}1600$). }
  \label{fig:ablation-all-wfg2}
\end{figure}

\begin{figure}[h!]
  \centering
  \begin{subfigure}[t]{0.40\linewidth}\centering
    \includegraphics[width=\linewidth,height=0.18\textheight,keepaspectratio]{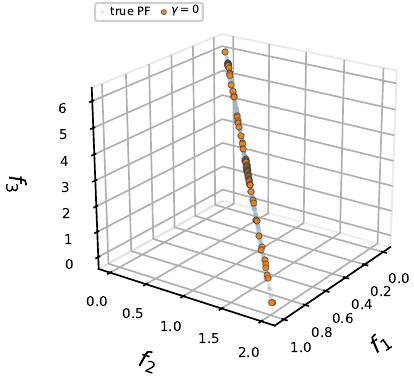}
    \caption{$\gamma{=}0$ ($0.052$)}\label{fig:ablation-all-wfg3-g0}
  \end{subfigure}\hspace{0.6em}
  \begin{subfigure}[t]{0.40\linewidth}\centering
    \includegraphics[width=\linewidth,height=0.18\textheight,keepaspectratio]{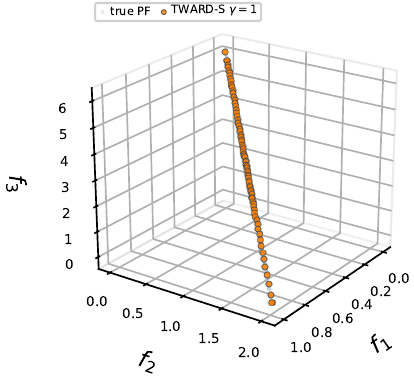}
    \caption{$\gamma^\star$ ($0.021$)}\label{fig:ablation-all-wfg3-tuned}
  \end{subfigure}

  \caption{WFG3: repulsion off vs on (TWARD-S, $N{=}100$, $T{=}1600$). }
  \label{fig:ablation-all-wfg3}
\end{figure}

\begin{figure}[h!]
  \centering
  \begin{subfigure}[t]{0.40\linewidth}\centering
    \includegraphics[width=\linewidth,height=0.18\textheight,keepaspectratio]{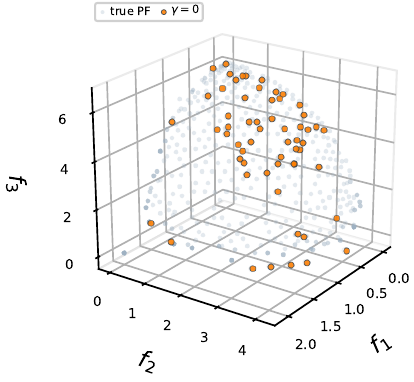}
    \caption{$\gamma{=}0$ ($0.660$)}\label{fig:ablation-all-wfg4-g0}
  \end{subfigure}\hspace{0.6em}
  \begin{subfigure}[t]{0.40\linewidth}\centering
    \includegraphics[width=\linewidth,height=0.18\textheight,keepaspectratio]{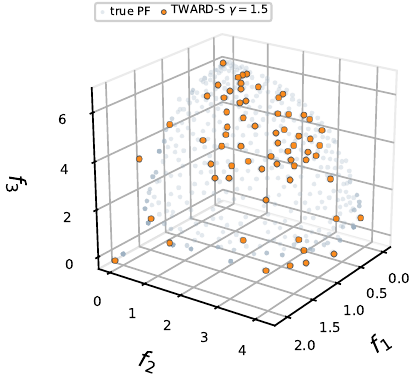}
    \caption{$\gamma^\star$ ($0.519$)}\label{fig:ablation-all-wfg4-tuned}
  \end{subfigure}

  \caption{WFG4: repulsion off vs on (TWARD-S, $N{=}100$, $T{=}1600$). }
  \label{fig:ablation-all-wfg4}
\end{figure}

\begin{figure}[h!]
  \centering
  \begin{subfigure}[t]{0.40\linewidth}\centering
    \includegraphics[width=\linewidth,height=0.18\textheight,keepaspectratio]{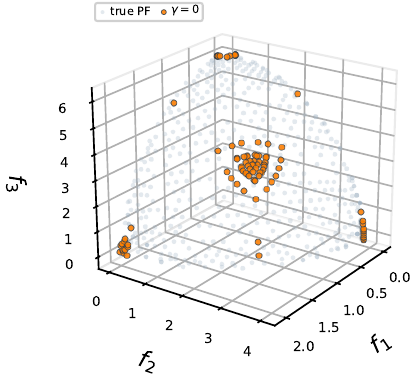}
    \caption{$\gamma{=}0$ ($0.598$)}\label{fig:ablation-all-wfg5-g0}
  \end{subfigure}\hspace{0.6em}
  \begin{subfigure}[t]{0.40\linewidth}\centering
    \includegraphics[width=\linewidth,height=0.18\textheight,keepaspectratio]{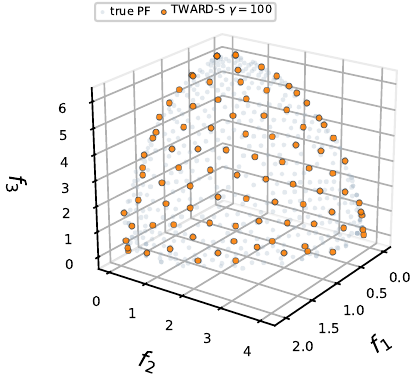}
    \caption{$\gamma^\star$ ($0.219$)}\label{fig:ablation-all-wfg5-tuned}
  \end{subfigure}

  \caption{WFG5: repulsion off vs on (TWARD-S, $N{=}100$, $T{=}1600$). }
  \label{fig:ablation-all-wfg5}
\end{figure}

\begin{figure}[h!]
  \centering
  \begin{subfigure}[t]{0.40\linewidth}\centering
    \includegraphics[width=\linewidth,height=0.18\textheight,keepaspectratio]{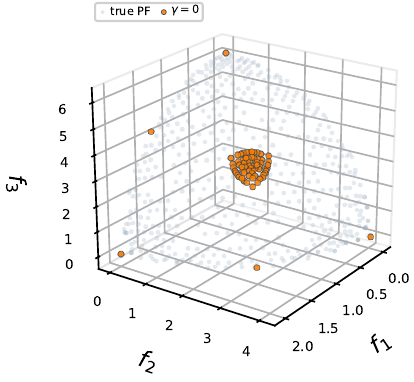}
    \caption{$\gamma{=}0$ ($0.981$)}\label{fig:ablation-all-wfg6-g0}
  \end{subfigure}\hspace{0.6em}
  \begin{subfigure}[t]{0.40\linewidth}\centering
    \includegraphics[width=\linewidth,height=0.18\textheight,keepaspectratio]{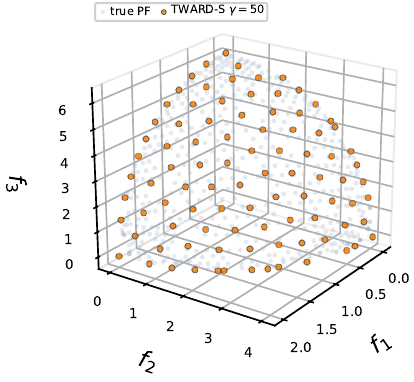}
    \caption{$\gamma^\star$ ($0.220$)}\label{fig:ablation-all-wfg6-tuned}
  \end{subfigure}

  \caption{WFG6: repulsion off vs on (TWARD-S, $N{=}100$, $T{=}1600$). }
  \label{fig:ablation-all-wfg6}
\end{figure}

\begin{figure}[h!]
  \centering
  \begin{subfigure}[t]{0.40\linewidth}\centering
    \includegraphics[width=\linewidth,height=0.18\textheight,keepaspectratio]{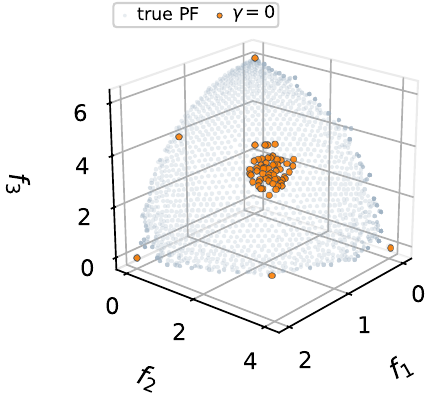}
    \caption{$\gamma{=}0$ ($0.924$)}\label{fig:ablation-all-wfg7-g0}
  \end{subfigure}\hspace{0.6em}
  \begin{subfigure}[t]{0.40\linewidth}\centering
    \includegraphics[width=\linewidth,height=0.18\textheight,keepaspectratio]{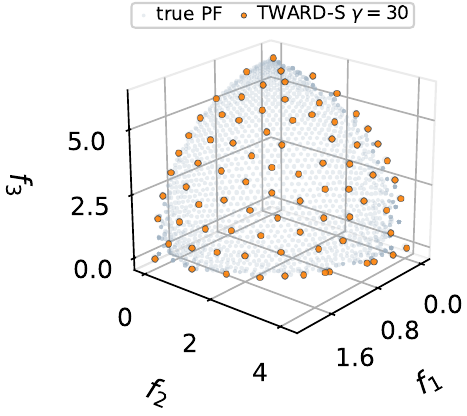}
    \caption{$\gamma^\star$ ($0.236$)}\label{fig:ablation-all-wfg7-tuned}
  \end{subfigure}

  \caption{WFG7: repulsion off vs on (TWARD-S, $N{=}100$, $T{=}1600$). }
  \label{fig:ablation-all-wfg7}
\end{figure}

\begin{figure}[h!]
  \centering
  \begin{subfigure}[t]{0.40\linewidth}\centering
    \includegraphics[width=\linewidth,height=0.18\textheight,keepaspectratio]{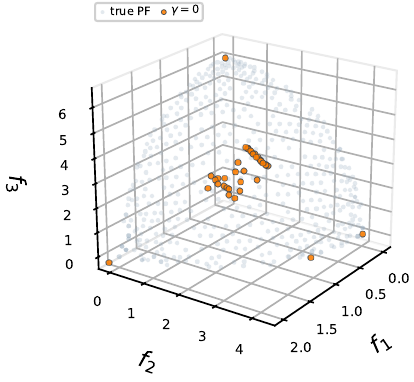}
    \caption{$\gamma{=}0$ ($1.017$)}\label{fig:ablation-all-wfg8-g0}
  \end{subfigure}\hspace{0.6em}
  \begin{subfigure}[t]{0.40\linewidth}\centering
    \includegraphics[width=\linewidth,height=0.18\textheight,keepaspectratio]{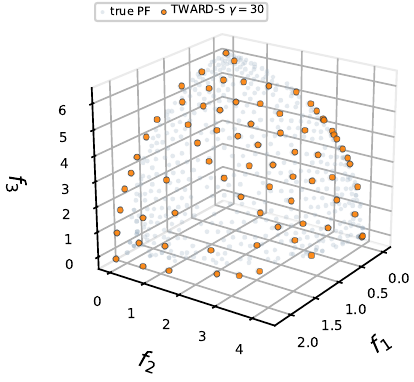}
    \caption{$\gamma^\star$ ($0.385$)}\label{fig:ablation-all-wfg8-tuned}
  \end{subfigure}

  \caption{WFG8: repulsion off vs on (TWARD-S, $N{=}100$, $T{=}1600$). }
  \label{fig:ablation-all-wfg8}
\end{figure}

\begin{figure}[h!]
  \centering
  \begin{subfigure}[t]{0.40\linewidth}\centering
    \includegraphics[width=\linewidth,height=0.18\textheight,keepaspectratio]{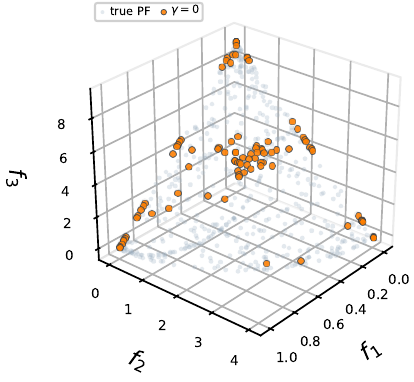}
    \caption{$\gamma{=}0$ ($0.592$)}\label{fig:ablation-all-zcat1-g0}
  \end{subfigure}\hspace{0.6em}
  \begin{subfigure}[t]{0.40\linewidth}\centering
    \includegraphics[width=\linewidth,height=0.18\textheight,keepaspectratio]{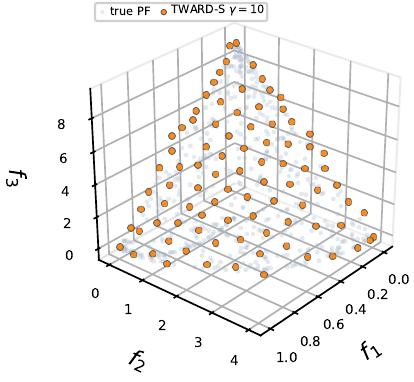}
    \caption{$\gamma^\star$ ($0.210$)}\label{fig:ablation-all-zcat1-tuned}
  \end{subfigure}

  \caption{ZCAT1: repulsion off vs on (TWARD-S, $N{=}100$, $T{=}1600$). }
  \label{fig:ablation-all-zcat1}
\end{figure}

\begin{figure}[h!]
  \centering
  \begin{subfigure}[t]{0.40\linewidth}\centering
    \includegraphics[width=\linewidth,height=0.18\textheight,keepaspectratio]{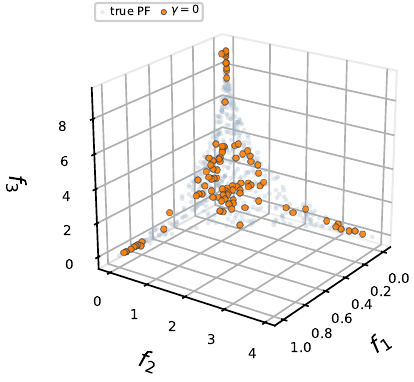}
    \caption{$\gamma{=}0$ ($0.265$)}\label{fig:ablation-all-zcat2-g0}
  \end{subfigure}\hspace{0.6em}
  \begin{subfigure}[t]{0.40\linewidth}\centering
    \includegraphics[width=\linewidth,height=0.18\textheight,keepaspectratio]{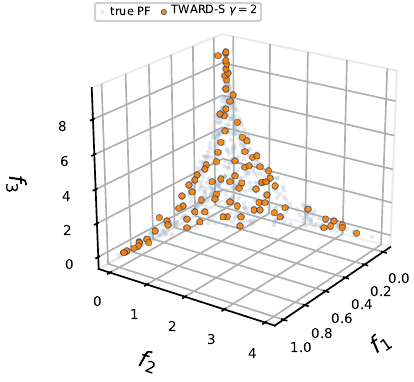}
    \caption{$\gamma^\star$ ($0.144$)}\label{fig:ablation-all-zcat2-tuned}
  \end{subfigure}

  \caption{ZCAT2: repulsion off vs on (TWARD-S, $N{=}100$, $T{=}1600$). }
  \label{fig:ablation-all-zcat2}
\end{figure}

\begin{figure}[h!]
  \centering
  \begin{subfigure}[t]{0.40\linewidth}\centering
    \includegraphics[width=\linewidth,height=0.18\textheight,keepaspectratio]{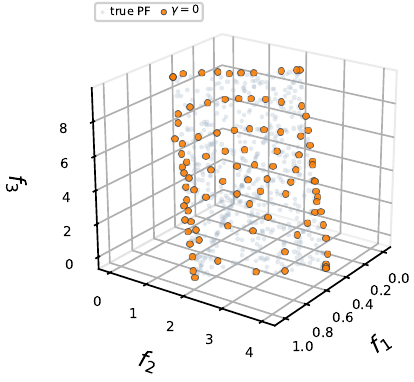}
    \caption{$\gamma{=}0$ ($0.261$)}\label{fig:ablation-all-zcat3-g0}
  \end{subfigure}\hspace{0.6em}
  \begin{subfigure}[t]{0.40\linewidth}\centering
    \includegraphics[width=\linewidth,height=0.18\textheight,keepaspectratio]{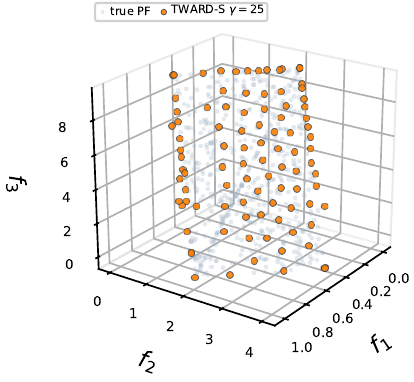}
    \caption{$\gamma^\star$ ($0.236$)}\label{fig:ablation-all-zcat3-tuned}
  \end{subfigure}

  \caption{ZCAT3: repulsion off vs on (TWARD-S, $N{=}100$, $T{=}1600$). }
  \label{fig:ablation-all-zcat3}
\end{figure}

\begin{figure}[h!]
  \centering
  \begin{subfigure}[t]{0.40\linewidth}\centering
    \includegraphics[width=\linewidth,height=0.18\textheight,keepaspectratio]{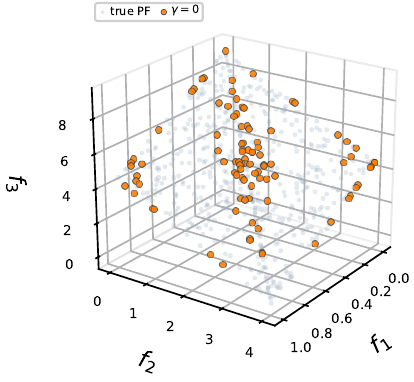}
    \caption{$\gamma{=}0$ ($0.341$)}\label{fig:ablation-all-zcat4-g0}
  \end{subfigure}\hspace{0.6em}
  \begin{subfigure}[t]{0.40\linewidth}\centering
    \includegraphics[width=\linewidth,height=0.18\textheight,keepaspectratio]{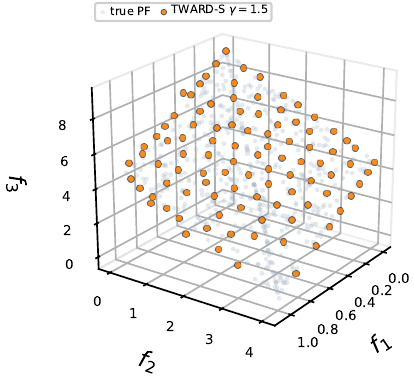}
    \caption{$\gamma^\star$ ($0.209$)}\label{fig:ablation-all-zcat4-tuned}
  \end{subfigure}

  \caption{ZCAT4: repulsion off vs on (TWARD-S, $N{=}100$, $T{=}1600$). }
  \label{fig:ablation-all-zcat4}
\end{figure}

\begin{figure}[h!]
  \centering
  \begin{subfigure}[t]{0.40\linewidth}\centering
    \includegraphics[width=\linewidth,height=0.18\textheight,keepaspectratio]{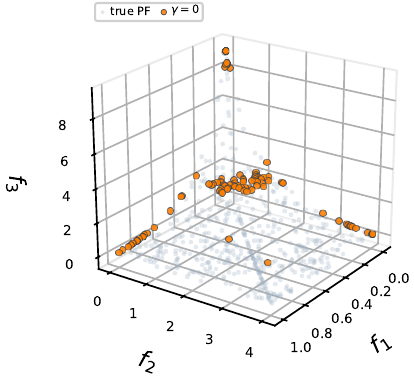}
    \caption{$\gamma{=}0$ ($0.470$)}\label{fig:ablation-all-zcat5-g0}
  \end{subfigure}\hspace{0.6em}
  \begin{subfigure}[t]{0.40\linewidth}\centering
    \includegraphics[width=\linewidth,height=0.18\textheight,keepaspectratio]{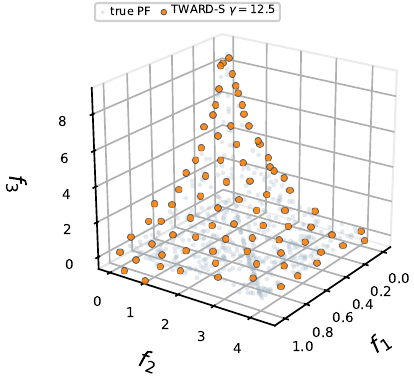}
    \caption{$\gamma^\star$ ($0.166$)}\label{fig:ablation-all-zcat5-tuned}
  \end{subfigure}

  \caption{ZCAT5: repulsion off vs on (TWARD-S, $N{=}100$, $T{=}1600$). }
  \label{fig:ablation-all-zcat5}
\end{figure}

\begin{figure}[h!]
  \centering
  \begin{subfigure}[t]{0.40\linewidth}\centering
    \includegraphics[width=\linewidth,height=0.18\textheight,keepaspectratio]{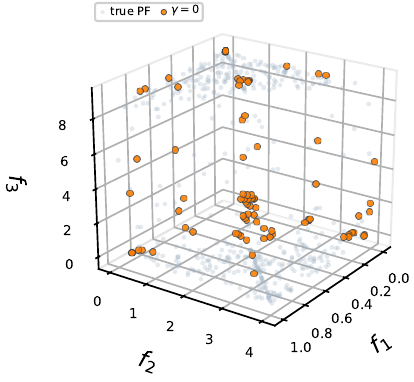}
    \caption{$\gamma{=}0$ ($0.363$)}\label{fig:ablation-all-zcat6-g0}
  \end{subfigure}\hspace{0.6em}
  \begin{subfigure}[t]{0.40\linewidth}\centering
    \includegraphics[width=\linewidth,height=0.18\textheight,keepaspectratio]{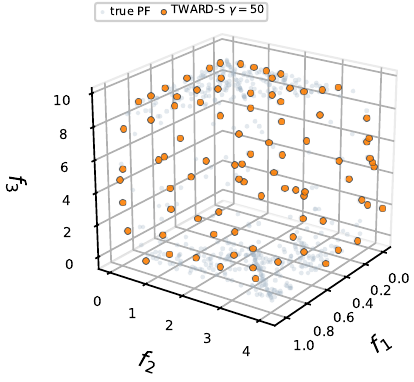}
    \caption{$\gamma^\star$ ($0.210$)}\label{fig:ablation-all-zcat6-tuned}
  \end{subfigure}

  \caption{ZCAT6: repulsion off vs on (TWARD-S, $N{=}100$, $T{=}1600$). }
  \label{fig:ablation-all-zcat6}
\end{figure}

\begin{figure}[h!]
  \centering
  \begin{subfigure}[t]{0.40\linewidth}\centering
    \includegraphics[width=\linewidth,height=0.18\textheight,keepaspectratio]{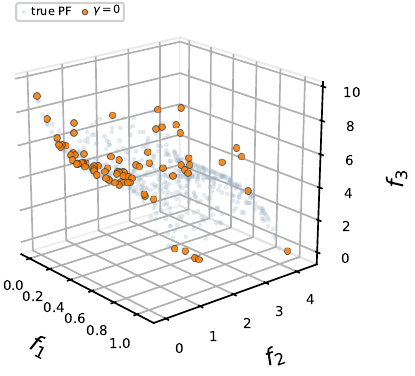}
    \caption{$\gamma{=}0$ ($0.445$)}\label{fig:ablation-all-zcat7-g0}
  \end{subfigure}\hspace{0.6em}
  \begin{subfigure}[t]{0.40\linewidth}\centering
    \includegraphics[width=\linewidth,height=0.18\textheight,keepaspectratio]{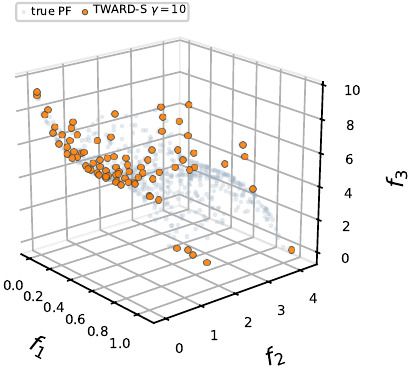}
    \caption{$\gamma^\star$ ($0.386$)}\label{fig:ablation-all-zcat7-tuned}
  \end{subfigure}

  \caption{ZCAT7: repulsion off vs on (TWARD-S, $N{=}100$, $T{=}1600$). }
  \label{fig:ablation-all-zcat7}
\end{figure}

\begin{figure}[h!]
  \centering
  \begin{subfigure}[t]{0.40\linewidth}\centering
    \includegraphics[width=\linewidth,height=0.18\textheight,keepaspectratio]{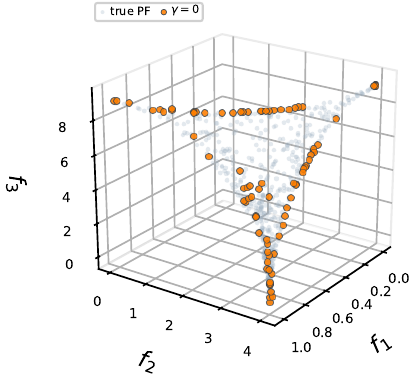}
    \caption{$\gamma{=}0$ ($0.225$)}\label{fig:ablation-all-zcat8-g0}
  \end{subfigure}\hspace{0.6em}
  \begin{subfigure}[t]{0.40\linewidth}\centering
    \includegraphics[width=\linewidth,height=0.18\textheight,keepaspectratio]{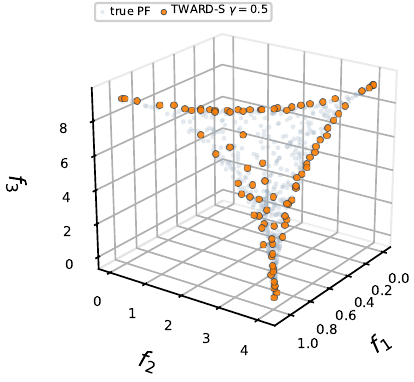}
    \caption{$\gamma^\star$ ($0.182$)}\label{fig:ablation-all-zcat8-tuned}
  \end{subfigure}

  \caption{ZCAT8: repulsion off vs on (TWARD-S, $N{=}100$, $T{=}1600$). }
  \label{fig:ablation-all-zcat8}
\end{figure}

\begin{figure}[h!]
  \centering
  \begin{subfigure}[t]{0.40\linewidth}\centering
    \includegraphics[width=\linewidth,height=0.18\textheight,keepaspectratio]{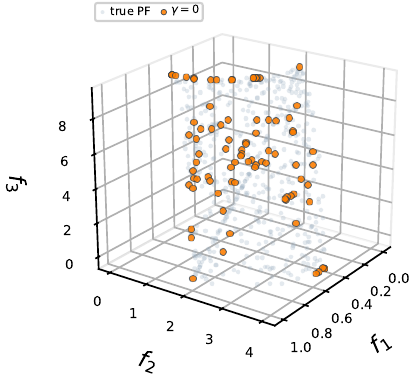}
    \caption{$\gamma{=}0$ ($0.347$)}\label{fig:ablation-all-zcat9-g0}
  \end{subfigure}\hspace{0.6em}
  \begin{subfigure}[t]{0.40\linewidth}\centering
    \includegraphics[width=\linewidth,height=0.18\textheight,keepaspectratio]{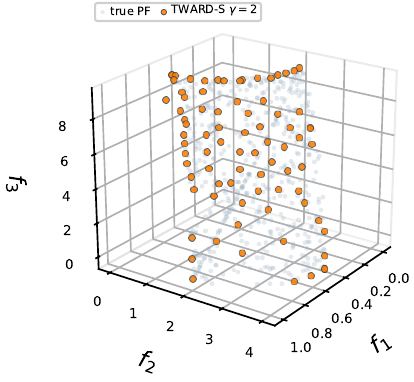}
    \caption{$\gamma^\star$ ($0.268$)}\label{fig:ablation-all-zcat9-tuned}
  \end{subfigure}

  \caption{ZCAT9: repulsion off vs on (TWARD-S, $N{=}100$, $T{=}1600$). }
  \label{fig:ablation-all-zcat9}
\end{figure}

\begin{figure}[h!]
  \centering
  \begin{subfigure}[t]{0.40\linewidth}\centering
    \includegraphics[width=\linewidth,height=0.18\textheight,keepaspectratio]{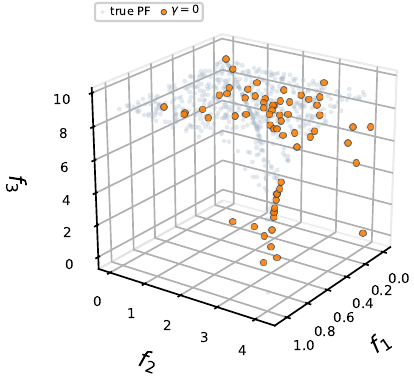}
    \caption{$\gamma{=}0$ ($0.230$)}\label{fig:ablation-all-zcat10-g0}
  \end{subfigure}\hspace{0.6em}
  \begin{subfigure}[t]{0.40\linewidth}\centering
    \includegraphics[width=\linewidth,height=0.18\textheight,keepaspectratio]{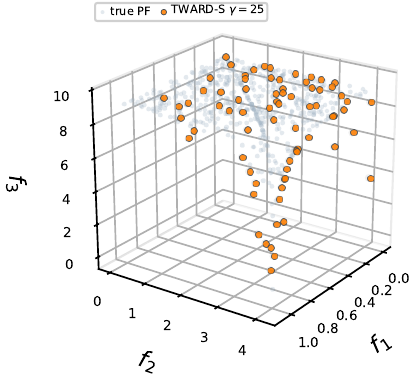}
    \caption{$\gamma^\star$ ($0.184$)}\label{fig:ablation-all-zcat10-tuned}
  \end{subfigure}

  \caption{ZCAT10: repulsion off vs on (TWARD-S, $N{=}100$, $T{=}1600$). }
  \label{fig:ablation-all-zcat10}
\end{figure}

\begin{figure}[h!]
  \centering
  \begin{subfigure}[t]{0.40\linewidth}\centering
    \includegraphics[width=\linewidth,height=0.18\textheight,keepaspectratio]{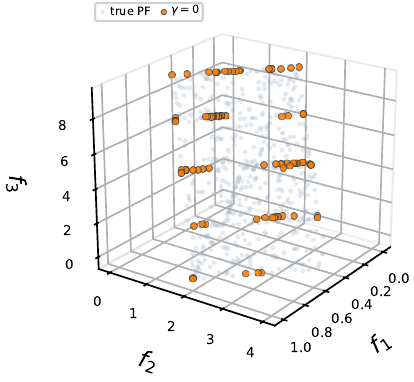}
    \caption{$\gamma{=}0$ ($0.496$)}\label{fig:ablation-all-zcat11-g0}
  \end{subfigure}\hspace{0.6em}
  \begin{subfigure}[t]{0.40\linewidth}\centering
    \includegraphics[width=\linewidth,height=0.18\textheight,keepaspectratio]{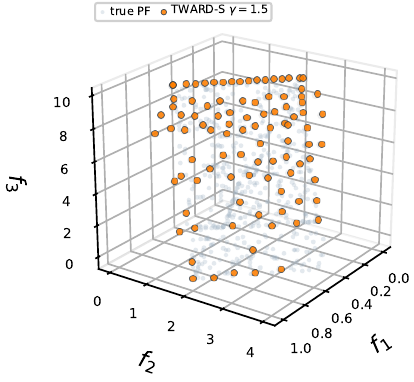}
    \caption{$\gamma^\star$ ($0.249$)}\label{fig:ablation-all-zcat11-tuned}
  \end{subfigure}

  \caption{ZCAT11: repulsion off vs on (TWARD-S, $N{=}100$, $T{=}1600$). }
  \label{fig:ablation-all-zcat11}
\end{figure}

\begin{figure}[h!]
  \centering
  \begin{subfigure}[t]{0.40\linewidth}\centering
    \includegraphics[width=\linewidth,height=0.18\textheight,keepaspectratio]{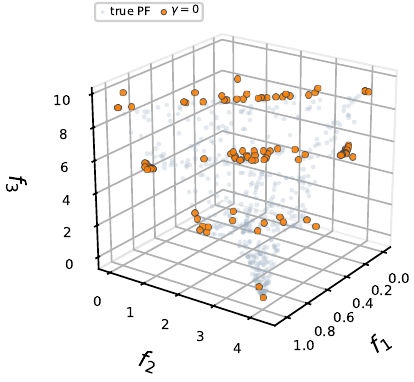}
    \caption{$\gamma{=}0$ ($0.486$)}\label{fig:ablation-all-zcat12-g0}
  \end{subfigure}\hspace{0.6em}
  \begin{subfigure}[t]{0.40\linewidth}\centering
    \includegraphics[width=\linewidth,height=0.18\textheight,keepaspectratio]{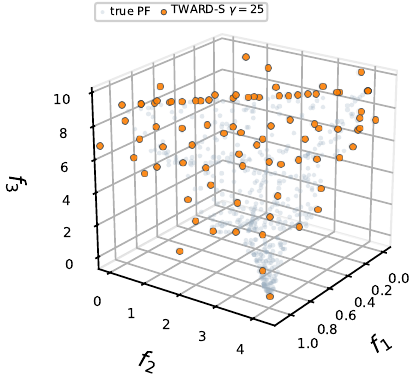}
    \caption{$\gamma^\star$ ($0.309$)}\label{fig:ablation-all-zcat12-tuned}
  \end{subfigure}

  \caption{ZCAT12: repulsion off vs on (TWARD-S, $N{=}100$, $T{=}1600$). }
  \label{fig:ablation-all-zcat12}
\end{figure}

\begin{figure}[h!]
  \centering
  \begin{subfigure}[t]{0.40\linewidth}\centering
    \includegraphics[width=\linewidth,height=0.18\textheight,keepaspectratio]{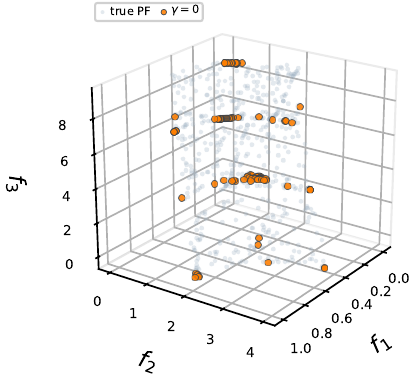}
    \caption{$\gamma{=}0$ ($0.549$)}\label{fig:ablation-all-zcat13-g0}
  \end{subfigure}\hspace{0.6em}
  \begin{subfigure}[t]{0.40\linewidth}\centering
    \includegraphics[width=\linewidth,height=0.18\textheight,keepaspectratio]{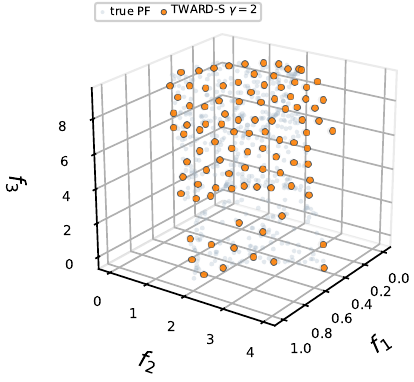}
    \caption{$\gamma^\star$ ($0.215$)}\label{fig:ablation-all-zcat13-tuned}
  \end{subfigure}

  \caption{ZCAT13: repulsion off vs on (TWARD-S, $N{=}100$, $T{=}1600$). }
  \label{fig:ablation-all-zcat13}
\end{figure}

\begin{figure}[h!]
  \centering
  \begin{subfigure}[t]{0.40\linewidth}\centering
    \includegraphics[width=\linewidth,height=0.18\textheight,keepaspectratio]{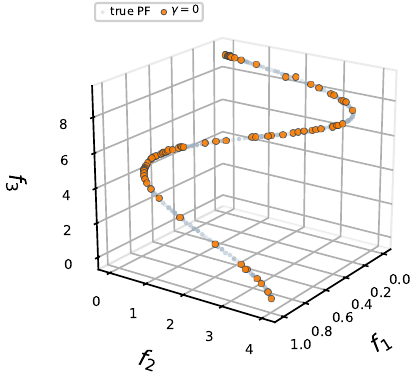}
    \caption{$\gamma{=}0$ ($0.108$)}\label{fig:ablation-all-zcat14-g0}
  \end{subfigure}\hspace{0.6em}
  \begin{subfigure}[t]{0.40\linewidth}\centering
    \includegraphics[width=\linewidth,height=0.18\textheight,keepaspectratio]{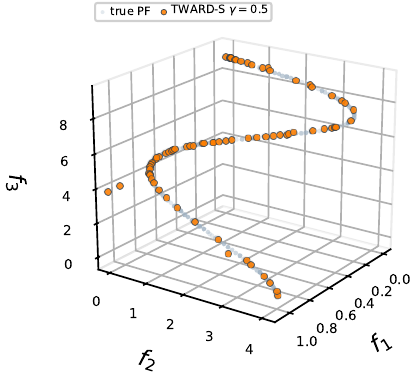}
    \caption{$\gamma^\star$ ($0.088$)}\label{fig:ablation-all-zcat14-tuned}
  \end{subfigure}

  \caption{ZCAT14: repulsion off vs on (TWARD-S, $N{=}100$, $T{=}1600$). }
  \label{fig:ablation-all-zcat14}
\end{figure}

\begin{figure}[h!]
  \centering
  \begin{subfigure}[t]{0.40\linewidth}\centering
    \includegraphics[width=\linewidth,height=0.18\textheight,keepaspectratio]{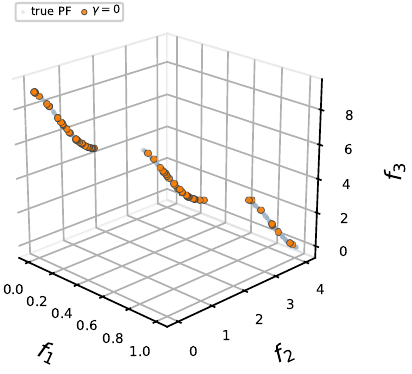}
    \caption{$\gamma{=}0$ ($0.082$)}\label{fig:ablation-all-zcat15-g0}
  \end{subfigure}\hspace{0.6em}
  \begin{subfigure}[t]{0.40\linewidth}\centering
    \includegraphics[width=\linewidth,height=0.18\textheight,keepaspectratio]{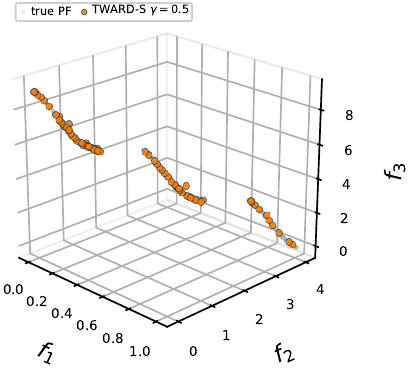}
    \caption{$\gamma^\star$ ($0.057$)}\label{fig:ablation-all-zcat15-tuned}
  \end{subfigure}

  \caption{ZCAT15: repulsion off vs on (TWARD-S, $N{=}100$, $T{=}1600$). }
  \label{fig:ablation-all-zcat15}
\end{figure}

\begin{figure}[h!]
  \centering
  \begin{subfigure}[t]{0.40\linewidth}\centering
    \includegraphics[width=\linewidth,height=0.18\textheight,keepaspectratio]{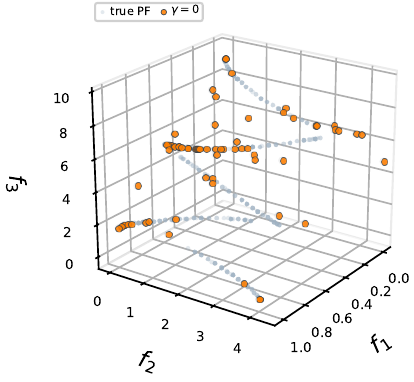}
    \caption{$\gamma{=}0$}\label{fig:ablation-all-zcat16-g0}
  \end{subfigure}\hspace{0.6em}
  \begin{subfigure}[t]{0.40\linewidth}\centering
    \includegraphics[width=\linewidth,height=0.18\textheight,keepaspectratio]{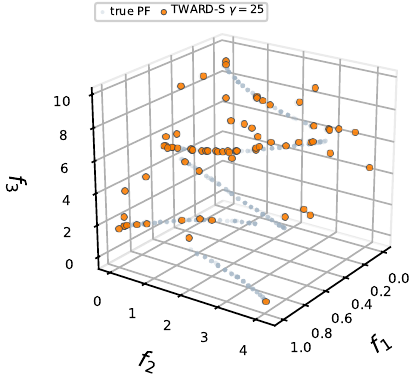}
    \caption{$\gamma^\star$}\label{fig:ablation-all-zcat16-tuned}
  \end{subfigure}

  \caption{ZCAT16: repulsion off vs on (TWARD-S, $N{=}100$, $T{=}1600$). }
  \label{fig:ablation-all-zcat16}
\end{figure}

\begin{figure}[h!]
  \centering
  \begin{subfigure}[t]{0.40\linewidth}\centering
    \includegraphics[width=\linewidth,height=0.18\textheight,keepaspectratio]{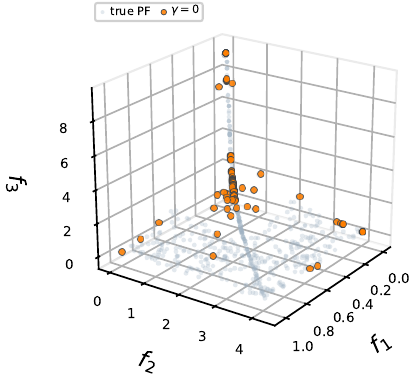}
    \caption{$\gamma{=}0$ ($0.453$)}\label{fig:ablation-all-zcat17-g0}
  \end{subfigure}\hspace{0.6em}
  \begin{subfigure}[t]{0.40\linewidth}\centering
    \includegraphics[width=\linewidth,height=0.18\textheight,keepaspectratio]{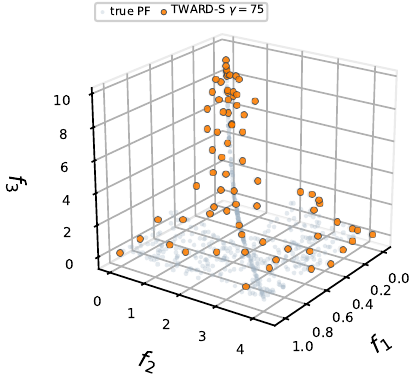}
    \caption{$\gamma^\star$ ($0.206$)}\label{fig:ablation-all-zcat17-tuned}
  \end{subfigure}

  \caption{ZCAT17: repulsion off vs on (TWARD-S, $N{=}100$, $T{=}1600$). }
  \label{fig:ablation-all-zcat17}
\end{figure}

\begin{figure}[h!]
  \centering
  \begin{subfigure}[t]{0.40\linewidth}\centering
    \includegraphics[width=\linewidth,height=0.18\textheight,keepaspectratio]{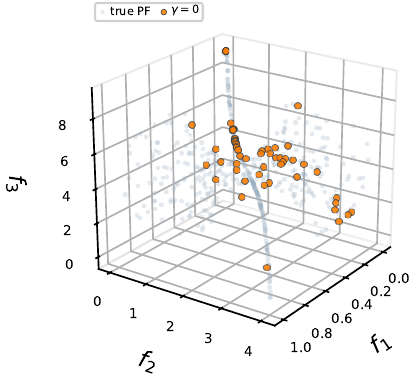}
    \caption{$\gamma{=}0$ ($0.373$)}\label{fig:ablation-all-zcat18-g0}
  \end{subfigure}\hspace{0.6em}
  \begin{subfigure}[t]{0.40\linewidth}\centering
    \includegraphics[width=\linewidth,height=0.18\textheight,keepaspectratio]{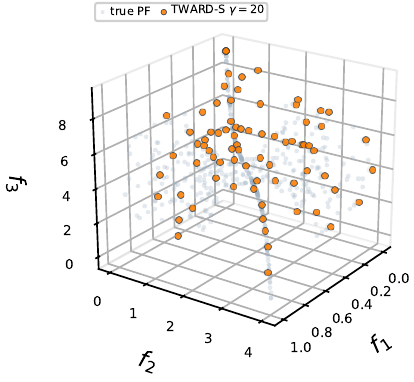}
    \caption{$\gamma^\star$ ($0.208$)}\label{fig:ablation-all-zcat18-tuned}
  \end{subfigure}

  \caption{ZCAT18: repulsion off vs on (TWARD-S, $N{=}100$, $T{=}1600$). }
  \label{fig:ablation-all-zcat18}
\end{figure}

\begin{figure}[h!]
  \centering
  \begin{subfigure}[t]{0.40\linewidth}\centering
    \includegraphics[width=\linewidth,height=0.18\textheight,keepaspectratio]{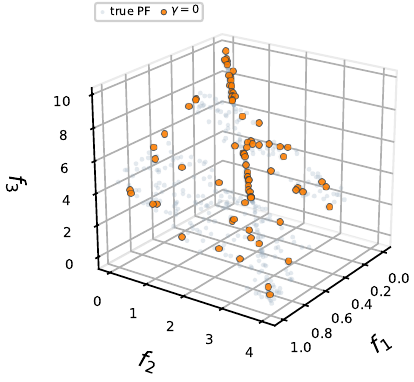}
    \caption{$\gamma{=}0$ ($0.196$)}\label{fig:ablation-all-zcat19-g0}
  \end{subfigure}\hspace{0.6em}
  \begin{subfigure}[t]{0.40\linewidth}\centering
    \includegraphics[width=\linewidth,height=0.18\textheight,keepaspectratio]{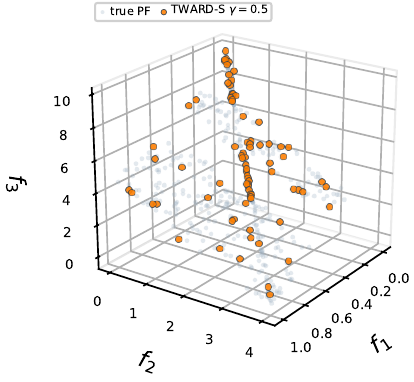}
    \caption{$\gamma^\star$ ($0.185$)}\label{fig:ablation-all-zcat19-tuned}
  \end{subfigure}

  \caption{ZCAT19: repulsion off vs on (TWARD-S, $N{=}100$, $T{=}1600$). }
  \label{fig:ablation-all-zcat19}
\end{figure}

\begin{figure}[h!]
  \centering
  \begin{subfigure}[t]{0.40\linewidth}\centering
    \includegraphics[width=\linewidth,height=0.18\textheight,keepaspectratio]{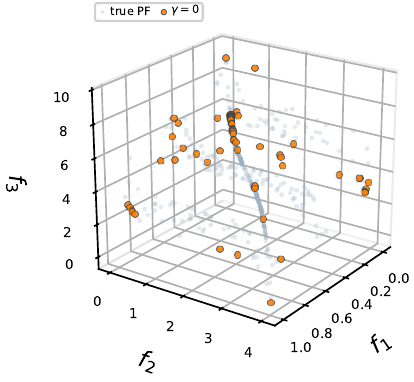}
    \caption{$\gamma{=}0$ ($0.322$)}\label{fig:ablation-all-zcat20-g0}
  \end{subfigure}\hspace{0.6em}
  \begin{subfigure}[t]{0.40\linewidth}\centering
    \includegraphics[width=\linewidth,height=0.18\textheight,keepaspectratio]{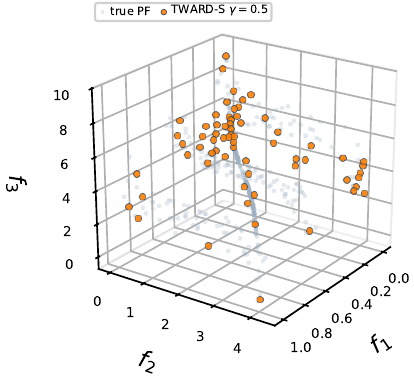}
    \caption{$\gamma^\star$ ($0.230$)}\label{fig:ablation-all-zcat20-tuned}
  \end{subfigure}

  \caption{ZCAT20: repulsion off vs on (TWARD-S, $N{=}100$, $T{=}1600$). }
  \label{fig:ablation-all-zcat20}
\end{figure}

\subsection{Details of the Outer Evolutionary  Search}
\label{app:evo-defs}
\begin{definition}[Genome space and random inner map]
\label{def:genome}
The genome space is $\mathcal G=\simplex\times\mathcal T$ with
$\mathcal T=\{\tau_1<\cdots<\tau_K\}$. The random inner map
$\Phi:\mathcal G\times\Omega\to\R^d\times\simplex\times\R^m$ runs
Algorithm~\ref{alg:tts} for $T_{\mathrm{in}}$ steps from a fresh restart
$x_0(\omega)\sim\mathrm{Unif}([x_{\min},x_{\max}]^d)$ with weight initialized at
$\lambda$ and temperature fixed at $\tau$, returning $(x^*,\lambda^*,F^*)$ and the
residual $\stat(x^*)$ below.
\end{definition}

\begin{definition}[Convergence Test]
\label{def:stat}
With $\nabla_x S_{\lambda,\tau}$ from \eqref{eq:stch-grad}, the box-projected
(approximate-KKT) residual is
\begin{equation}
  \label{eq:stat}
  \stat(x)=\big\lVert x-\cl_{[x_{\min},x_{\max}]}\!\big(x-\nabla_x
  S_{\lambda,\tau}(x)\big)\big\rVert,
\end{equation}
and the trial passes iff $\stat(x^*)\le\varepsilon$. On the interior this
reduces to $\norm{\nabla_x S_{\lambda,\tau}(x^*)}\le\varepsilon$
(Theorem~\ref{thm:iter}). The projection makes it a correct KKT test at active
box bounds.
\end{definition}

\begin{definition}[Spacing Test]
\label{def:spacing}
In objective space normalized by the population range $s$, two images are
$r$-close iff $d_s(F_a,F_b)=\norm{(F_a-F_b)/s}<r$. The radius $r$ sets the minimum
archive spacing.
\end{definition}
\clearpage

\subsection{Per-problem Pareto fronts, all methods}
\label{app:fronts-all}
Same attained fronts as the main comparison (seed~$0$, matched budget), not a
re-run. Every tabulated problem (33 problems: ZDT3, DTLZ2/5/6/7,
WFG1--8, ZCAT1--20) gets one figure with all twelve methods, sorted by IGD,
four panels per row over the true PF. The main text shows only the DTLZ7 top
four; this section is the full gallery. Marker shape identifies the method;
colour is shared.

\begin{figure}[h]
  \centering
  \begin{subfigure}[t]{0.235\linewidth}\centering
    \includegraphics[width=\linewidth,height=0.115\textheight,keepaspectratio]{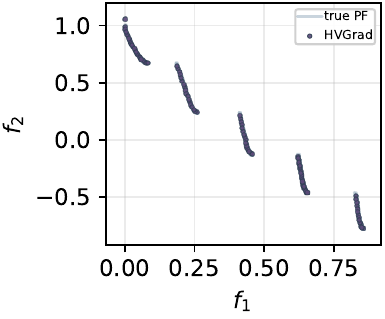}
    \caption{HVGrad ($0.005$)}\label{fig:panel-zdt3-HVGrad}
  \end{subfigure}\hfill
  \begin{subfigure}[t]{0.235\linewidth}\centering
    \includegraphics[width=\linewidth,height=0.115\textheight,keepaspectratio]{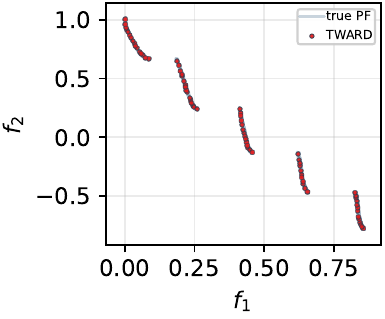}
    \caption{TWARD ($0.006$)}\label{fig:panel-zdt3-ours-evo}
  \end{subfigure}\hfill
  \begin{subfigure}[t]{0.235\linewidth}\centering
    \includegraphics[width=\linewidth,height=0.115\textheight,keepaspectratio]{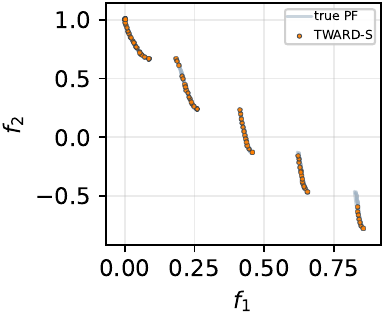}
    \caption{TWARD-S ($0.011$)}\label{fig:panel-zdt3-ours-solver}
  \end{subfigure}\hfill
  \begin{subfigure}[t]{0.235\linewidth}\centering
    \includegraphics[width=\linewidth,height=0.115\textheight,keepaspectratio]{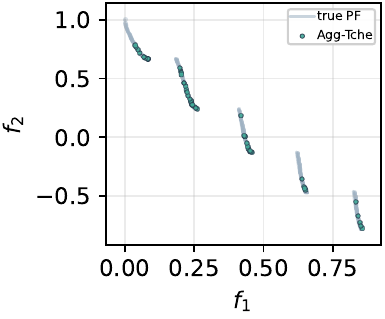}
    \caption{Agg-Tche ($0.030$)}\label{fig:panel-zdt3-Agg-Tche}
  \end{subfigure}

  \vspace{0.05em}
  \begin{subfigure}[t]{0.235\linewidth}\centering
    \includegraphics[width=\linewidth,height=0.115\textheight,keepaspectratio]{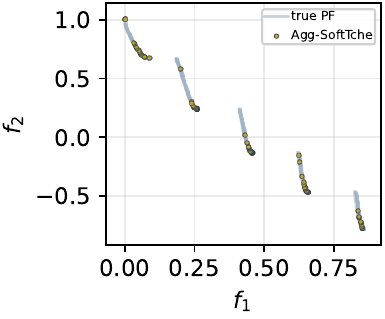}
    \caption{Agg-SoftTche ($0.030$)}\label{fig:panel-zdt3-Agg-SoftTche}
  \end{subfigure}\hfill
  \begin{subfigure}[t]{0.235\linewidth}\centering
    \includegraphics[width=\linewidth,height=0.115\textheight,keepaspectratio]{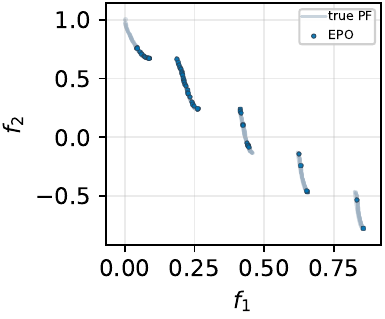}
    \caption{EPO ($0.033$)}\label{fig:panel-zdt3-EPO}
  \end{subfigure}\hfill
  \begin{subfigure}[t]{0.235\linewidth}\centering
    \includegraphics[width=\linewidth,height=0.115\textheight,keepaspectratio]{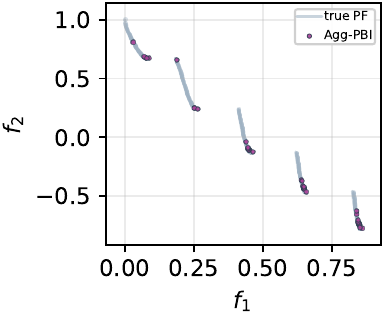}
    \caption{Agg-PBI ($0.054$)}\label{fig:panel-zdt3-Agg-PBI}
  \end{subfigure}\hfill
  \begin{subfigure}[t]{0.235\linewidth}\centering
    \includegraphics[width=\linewidth,height=0.115\textheight,keepaspectratio]{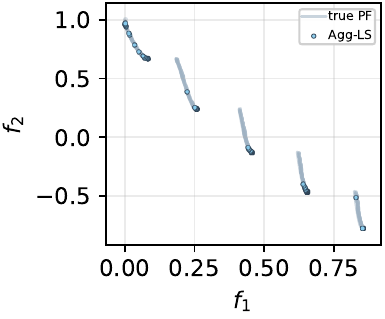}
    \caption{Agg-LS ($0.054$)}\label{fig:panel-zdt3-Agg-LS}
  \end{subfigure}

  \vspace{0.05em}
  \begin{subfigure}[t]{0.235\linewidth}\centering
    \includegraphics[width=\linewidth,height=0.115\textheight,keepaspectratio]{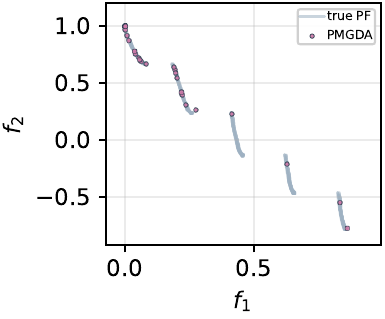}
    \caption{PMGDA ($0.077$)}\label{fig:panel-zdt3-PMGDA}
  \end{subfigure}\hfill
  \begin{subfigure}[t]{0.235\linewidth}\centering
    \includegraphics[width=\linewidth,height=0.115\textheight,keepaspectratio]{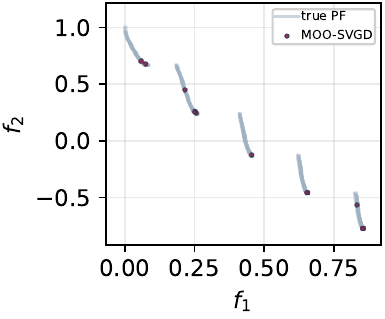}
    \caption{MOO-SVGD ($0.078$)}\label{fig:panel-zdt3-MOO-SVGD}
  \end{subfigure}\hfill
  \begin{subfigure}[t]{0.235\linewidth}\centering
    \includegraphics[width=\linewidth,height=0.115\textheight,keepaspectratio]{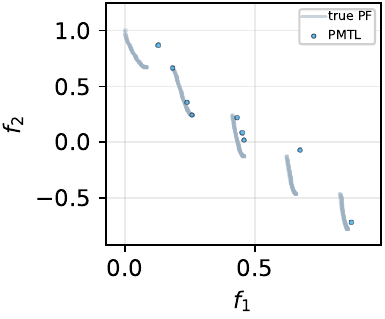}
    \caption{PMTL ($0.121$)}\label{fig:panel-zdt3-PMTL}
  \end{subfigure}\hfill
  \begin{subfigure}[t]{0.235\linewidth}\centering
    \includegraphics[width=\linewidth,height=0.115\textheight,keepaspectratio]{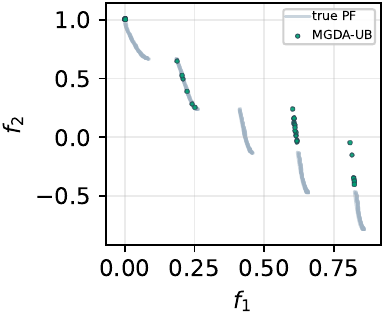}
    \caption{MGDA-UB ($0.155$)}\label{fig:panel-zdt3-MGDA-UB}
  \end{subfigure}

  \caption{ZDT3: every method (sorted by IGD). }
  \label{fig:fronts_zdt3}
\end{figure}

\begin{figure}[p]
  \centering
  \begin{subfigure}[t]{0.235\linewidth}\centering
    \includegraphics[width=\linewidth,height=0.115\textheight,keepaspectratio]{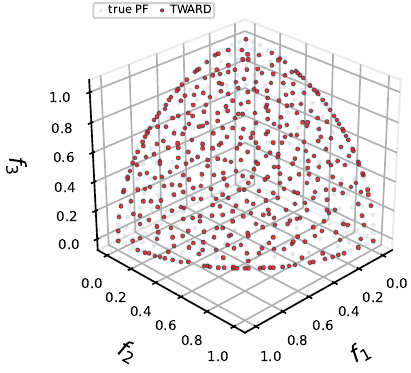}
    \caption{TWARD ($0.028$)}\label{fig:panel-dtlz2-ours-evo}
  \end{subfigure}\hfill
  \begin{subfigure}[t]{0.235\linewidth}\centering
    \includegraphics[width=\linewidth,height=0.115\textheight,keepaspectratio]{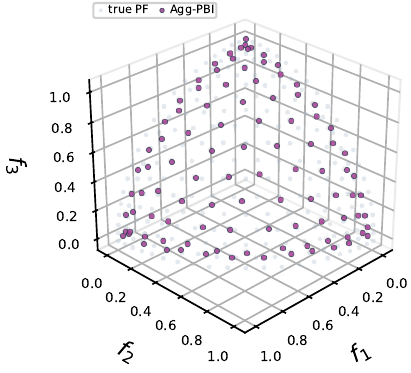}
    \caption{Agg-PBI ($0.054$)}\label{fig:panel-dtlz2-Agg-PBI}
  \end{subfigure}\hfill
  \begin{subfigure}[t]{0.235\linewidth}\centering
    \includegraphics[width=\linewidth,height=0.115\textheight,keepaspectratio]{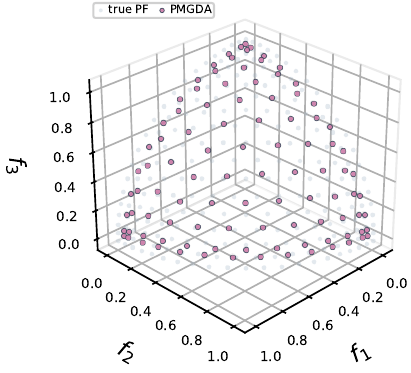}
    \caption{PMGDA ($0.054$)}\label{fig:panel-dtlz2-PMGDA}
  \end{subfigure}\hfill
  \begin{subfigure}[t]{0.235\linewidth}\centering
    \includegraphics[width=\linewidth,height=0.115\textheight,keepaspectratio]{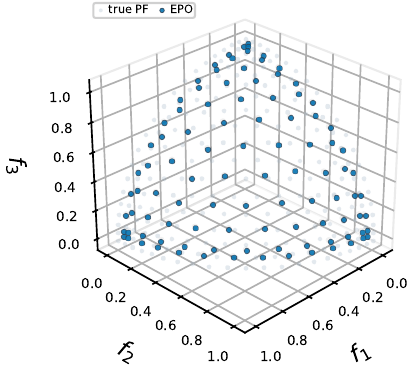}
    \caption{EPO ($0.054$)}\label{fig:panel-dtlz2-EPO}
  \end{subfigure}

  \vspace{0.05em}
  \begin{subfigure}[t]{0.235\linewidth}\centering
    \includegraphics[width=\linewidth,height=0.115\textheight,keepaspectratio]{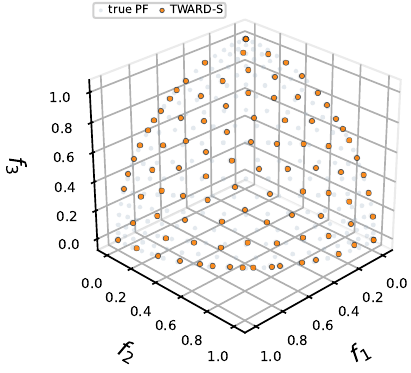}
    \caption{TWARD-S ($0.054$)}\label{fig:panel-dtlz2-ours-solver}
  \end{subfigure}\hfill
  \begin{subfigure}[t]{0.235\linewidth}\centering
    \includegraphics[width=\linewidth,height=0.115\textheight,keepaspectratio]{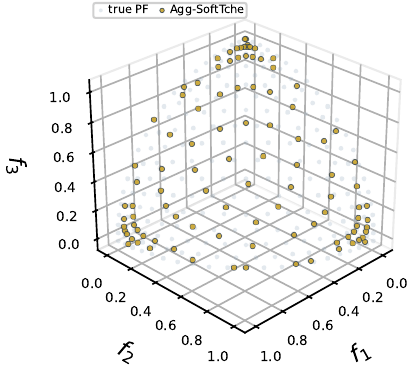}
    \caption{Agg-SoftTche ($0.060$)}\label{fig:panel-dtlz2-Agg-SoftTche}
  \end{subfigure}\hfill
  \begin{subfigure}[t]{0.235\linewidth}\centering
    \includegraphics[width=\linewidth,height=0.115\textheight,keepaspectratio]{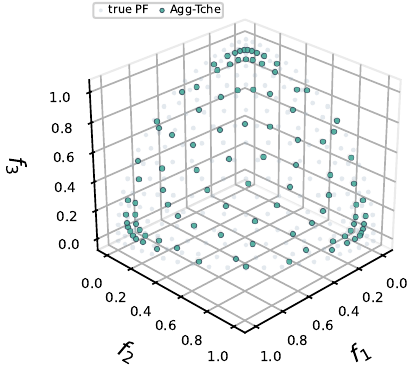}
    \caption{Agg-Tche ($0.062$)}\label{fig:panel-dtlz2-Agg-Tche}
  \end{subfigure}\hfill
  \begin{subfigure}[t]{0.235\linewidth}\centering
    \includegraphics[width=\linewidth,height=0.115\textheight,keepaspectratio]{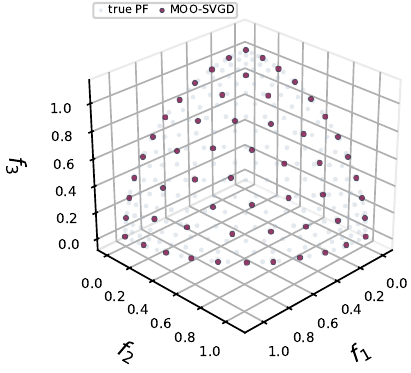}
    \caption{MOO-SVGD ($0.068$)}\label{fig:panel-dtlz2-MOO-SVGD}
  \end{subfigure}

  \vspace{0.05em}
  \begin{subfigure}[t]{0.235\linewidth}\centering
    \includegraphics[width=\linewidth,height=0.115\textheight,keepaspectratio]{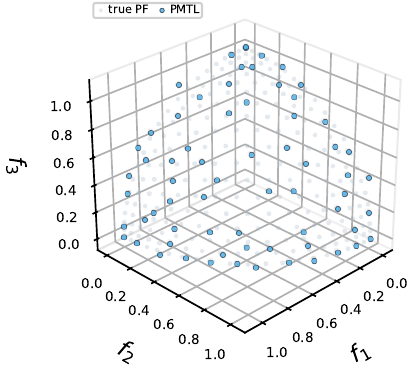}
    \caption{PMTL ($0.076$)}\label{fig:panel-dtlz2-PMTL}
  \end{subfigure}\hfill
  \begin{subfigure}[t]{0.235\linewidth}\centering
    \includegraphics[width=\linewidth,height=0.115\textheight,keepaspectratio]{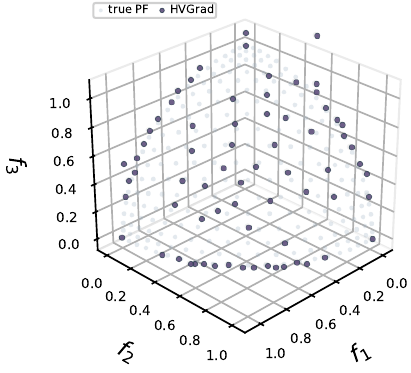}
    \caption{HVGrad ($0.090$)}\label{fig:panel-dtlz2-HVGrad}
  \end{subfigure}\hfill
  \begin{subfigure}[t]{0.235\linewidth}\centering
    \includegraphics[width=\linewidth,height=0.115\textheight,keepaspectratio]{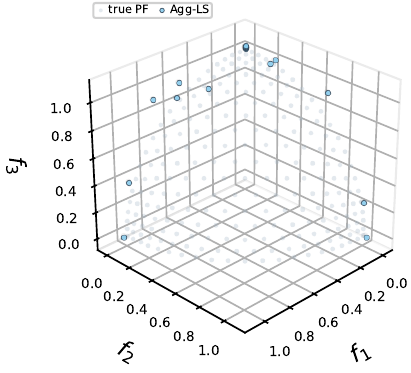}
    \caption{Agg-LS ($0.292$)}\label{fig:panel-dtlz2-Agg-LS}
  \end{subfigure}\hfill
  \begin{subfigure}[t]{0.235\linewidth}\centering
    \includegraphics[width=\linewidth,height=0.115\textheight,keepaspectratio]{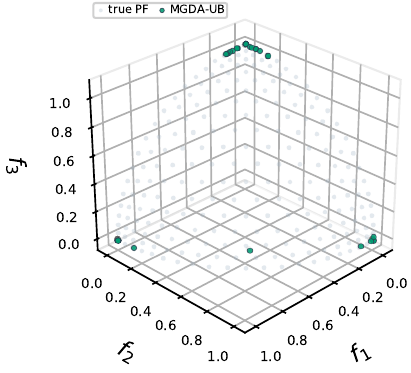}
    \caption{MGDA-UB ($0.316$)}\label{fig:panel-dtlz2-MGDA-UB}
  \end{subfigure}

  \caption{DTLZ2: every method (sorted by IGD). }
  \label{fig:fronts_dtlz2}
\end{figure}

\begin{figure}[p]
  \centering
  \begin{subfigure}[t]{0.235\linewidth}\centering
    \includegraphics[width=\linewidth,height=0.115\textheight,keepaspectratio]{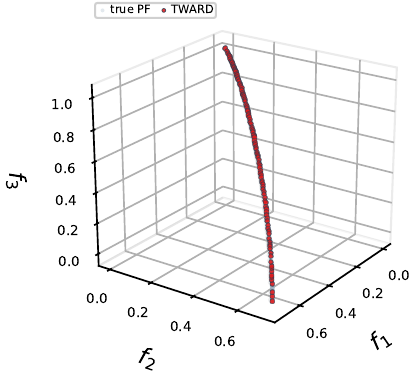}
    \caption{TWARD ($0.004$)}\label{fig:panel-dtlz5-ours-evo}
  \end{subfigure}\hfill
  \begin{subfigure}[t]{0.235\linewidth}\centering
    \includegraphics[width=\linewidth,height=0.115\textheight,keepaspectratio]{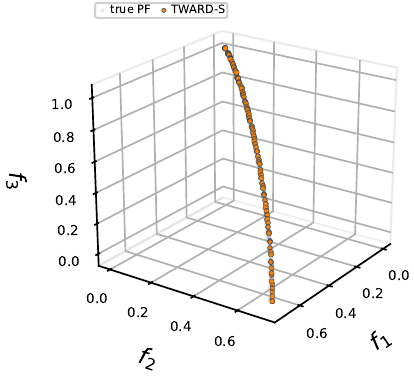}
    \caption{TWARD-S ($0.006$)}\label{fig:panel-dtlz5-ours-solver}
  \end{subfigure}\hfill
  \begin{subfigure}[t]{0.235\linewidth}\centering
    \includegraphics[width=\linewidth,height=0.115\textheight,keepaspectratio]{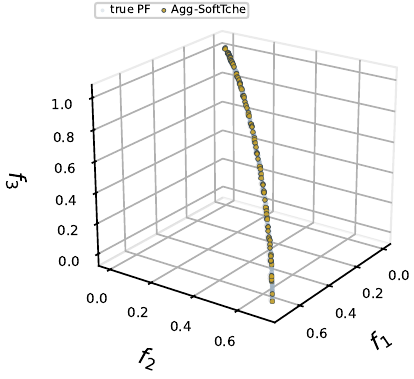}
    \caption{Agg-SoftTche ($0.008$)}\label{fig:panel-dtlz5-Agg-SoftTche}
  \end{subfigure}\hfill
  \begin{subfigure}[t]{0.235\linewidth}\centering
    \includegraphics[width=\linewidth,height=0.115\textheight,keepaspectratio]{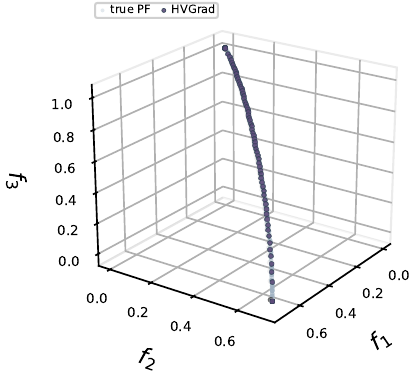}
    \caption{HVGrad ($0.008$)}\label{fig:panel-dtlz5-HVGrad}
  \end{subfigure}

  \vspace{0.05em}
  \begin{subfigure}[t]{0.235\linewidth}\centering
    \includegraphics[width=\linewidth,height=0.115\textheight,keepaspectratio]{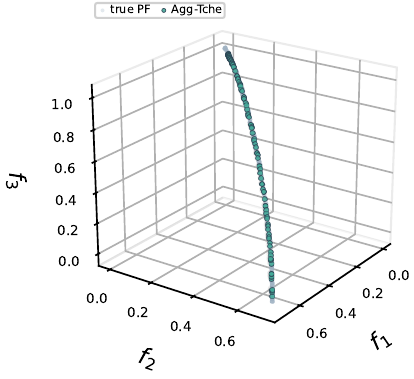}
    \caption{Agg-Tche ($0.008$)}\label{fig:panel-dtlz5-Agg-Tche}
  \end{subfigure}\hfill
  \begin{subfigure}[t]{0.235\linewidth}\centering
    \includegraphics[width=\linewidth,height=0.115\textheight,keepaspectratio]{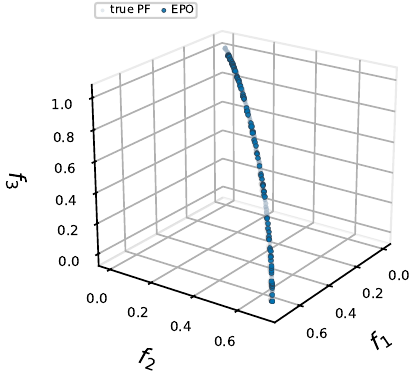}
    \caption{EPO ($0.010$)}\label{fig:panel-dtlz5-EPO}
  \end{subfigure}\hfill
  \begin{subfigure}[t]{0.235\linewidth}\centering
    \includegraphics[width=\linewidth,height=0.115\textheight,keepaspectratio]{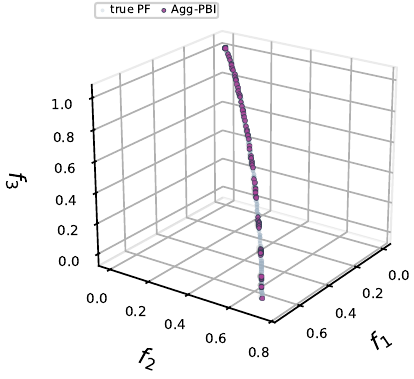}
    \caption{Agg-PBI ($0.012$)}\label{fig:panel-dtlz5-Agg-PBI}
  \end{subfigure}\hfill
  \begin{subfigure}[t]{0.235\linewidth}\centering
    \includegraphics[width=\linewidth,height=0.115\textheight,keepaspectratio]{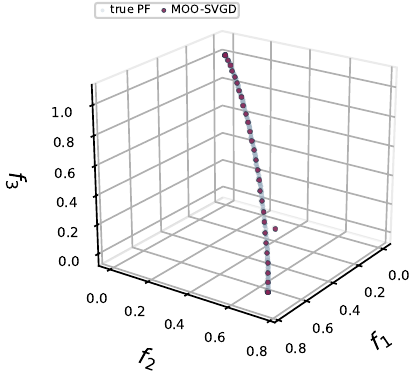}
    \caption{MOO-SVGD ($0.014$)}\label{fig:panel-dtlz5-MOO-SVGD}
  \end{subfigure}

  \vspace{0.05em}
  \begin{subfigure}[t]{0.235\linewidth}\centering
    \includegraphics[width=\linewidth,height=0.115\textheight,keepaspectratio]{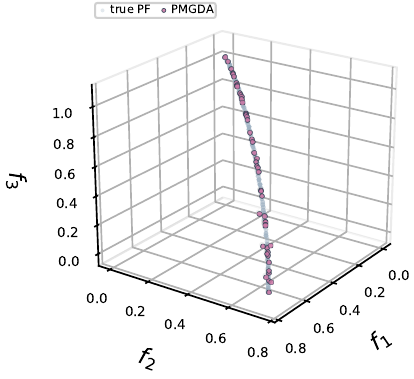}
    \caption{PMGDA ($0.015$)}\label{fig:panel-dtlz5-PMGDA}
  \end{subfigure}\hfill
  \begin{subfigure}[t]{0.235\linewidth}\centering
    \includegraphics[width=\linewidth,height=0.115\textheight,keepaspectratio]{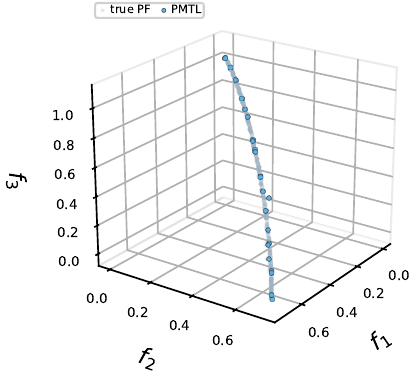}
    \caption{PMTL ($0.027$)}\label{fig:panel-dtlz5-PMTL}
  \end{subfigure}\hfill
  \begin{subfigure}[t]{0.235\linewidth}\centering
    \includegraphics[width=\linewidth,height=0.115\textheight,keepaspectratio]{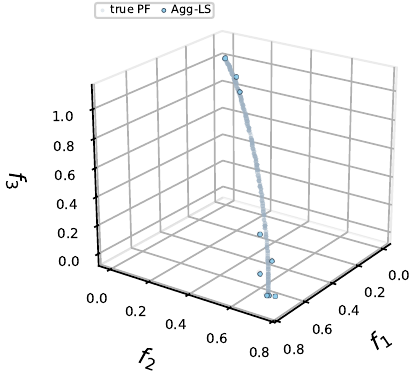}
    \caption{Agg-LS ($0.144$)}\label{fig:panel-dtlz5-Agg-LS}
  \end{subfigure}\hfill
  \begin{subfigure}[t]{0.235\linewidth}\centering
    \includegraphics[width=\linewidth,height=0.115\textheight,keepaspectratio]{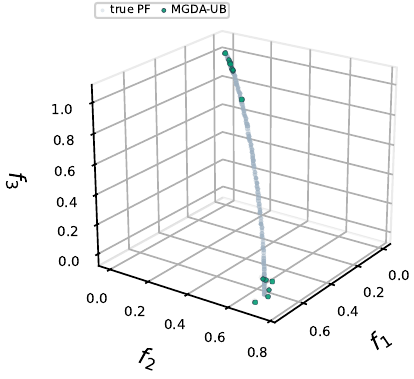}
    \caption{MGDA-UB ($0.176$)}\label{fig:panel-dtlz5-MGDA-UB}
  \end{subfigure}

  \caption{DTLZ5: every method (sorted by IGD). }
  \label{fig:fronts_dtlz5}
\end{figure}

\begin{figure}[p]
  \centering
  \begin{subfigure}[t]{0.235\linewidth}\centering
    \includegraphics[width=\linewidth,height=0.115\textheight,keepaspectratio]{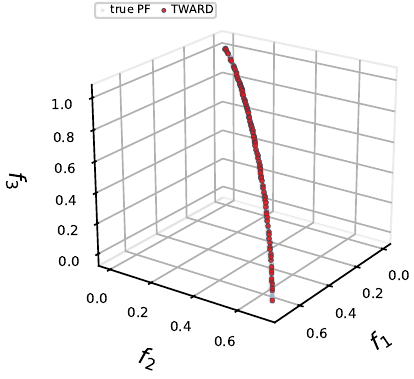}
    \caption{TWARD ($0.005$)}\label{fig:panel-dtlz6-ours-evo}
  \end{subfigure}\hfill
  \begin{subfigure}[t]{0.235\linewidth}\centering
    \includegraphics[width=\linewidth,height=0.115\textheight,keepaspectratio]{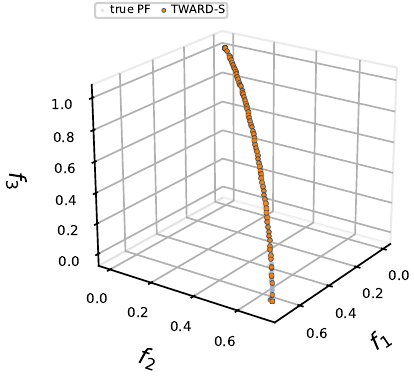}
    \caption{TWARD-S ($0.007$)}\label{fig:panel-dtlz6-ours-solver}
  \end{subfigure}\hfill
  \begin{subfigure}[t]{0.235\linewidth}\centering
    \includegraphics[width=\linewidth,height=0.115\textheight,keepaspectratio]{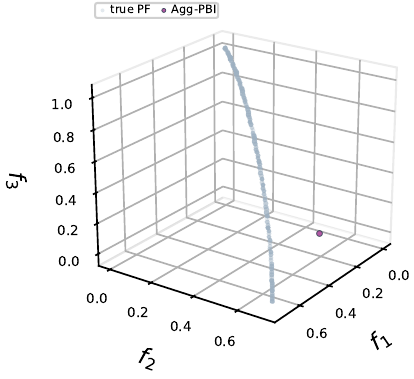}
    \caption{Agg-PBI ($3.165$)}\label{fig:panel-dtlz6-Agg-PBI}
  \end{subfigure}\hfill
  \begin{subfigure}[t]{0.235\linewidth}\centering
    \includegraphics[width=\linewidth,height=0.115\textheight,keepaspectratio]{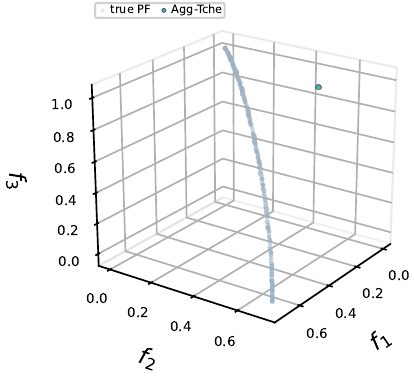}
    \caption{Agg-Tche ($3.165$)}\label{fig:panel-dtlz6-Agg-Tche}
  \end{subfigure}

  \vspace{0.05em}
  \begin{subfigure}[t]{0.235\linewidth}\centering
    \includegraphics[width=\linewidth,height=0.115\textheight,keepaspectratio]{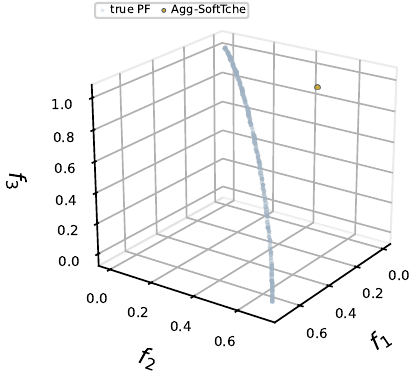}
    \caption{Agg-SoftTche ($3.165$)}\label{fig:panel-dtlz6-Agg-SoftTche}
  \end{subfigure}\hfill
  \begin{subfigure}[t]{0.235\linewidth}\centering
    \includegraphics[width=\linewidth,height=0.115\textheight,keepaspectratio]{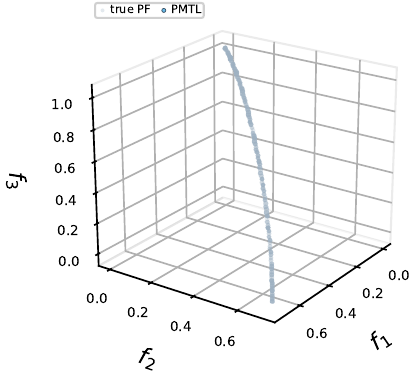}
    \caption{PMTL ($3.172$)}\label{fig:panel-dtlz6-PMTL}
  \end{subfigure}\hfill
  \begin{subfigure}[t]{0.235\linewidth}\centering
    \includegraphics[width=\linewidth,height=0.115\textheight,keepaspectratio]{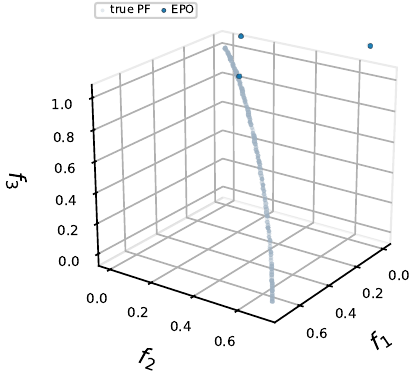}
    \caption{EPO ($3.178$)}\label{fig:panel-dtlz6-EPO}
  \end{subfigure}\hfill
  \begin{subfigure}[t]{0.235\linewidth}\centering
    \includegraphics[width=\linewidth,height=0.115\textheight,keepaspectratio]{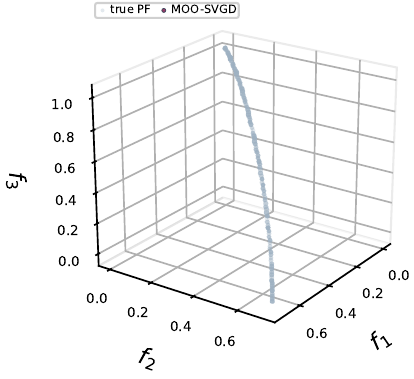}
    \caption{MOO-SVGD ($3.227$)}\label{fig:panel-dtlz6-MOO-SVGD}
  \end{subfigure}

  \vspace{0.05em}
  \begin{subfigure}[t]{0.235\linewidth}\centering
    \includegraphics[width=\linewidth,height=0.115\textheight,keepaspectratio]{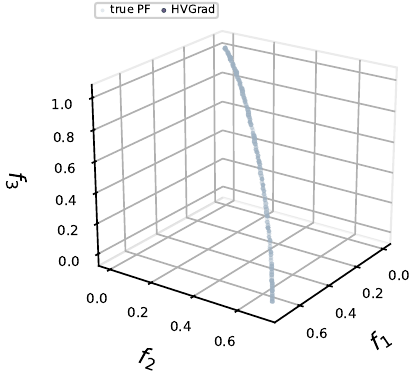}
    \caption{HVGrad ($3.230$)}\label{fig:panel-dtlz6-HVGrad}
  \end{subfigure}\hfill
  \begin{subfigure}[t]{0.235\linewidth}\centering
    \includegraphics[width=\linewidth,height=0.115\textheight,keepaspectratio]{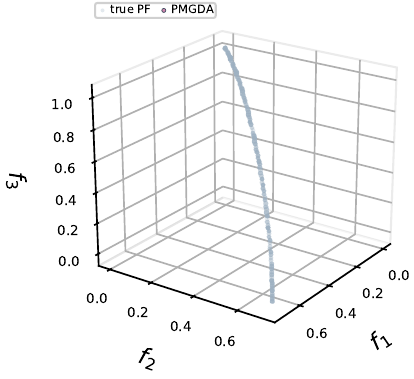}
    \caption{PMGDA ($3.288$)}\label{fig:panel-dtlz6-PMGDA}
  \end{subfigure}\hfill
  \begin{subfigure}[t]{0.235\linewidth}\centering
    \includegraphics[width=\linewidth,height=0.115\textheight,keepaspectratio]{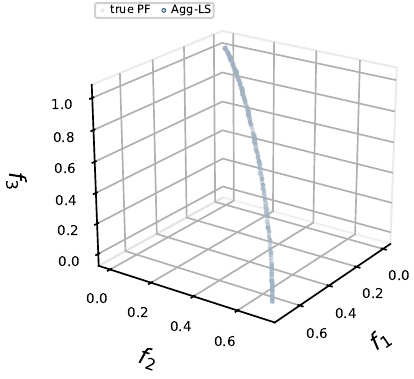}
    \caption{Agg-LS ($3.380$)}\label{fig:panel-dtlz6-Agg-LS}
  \end{subfigure}\hfill
  \begin{subfigure}[t]{0.235\linewidth}\centering
    \includegraphics[width=\linewidth,height=0.115\textheight,keepaspectratio]{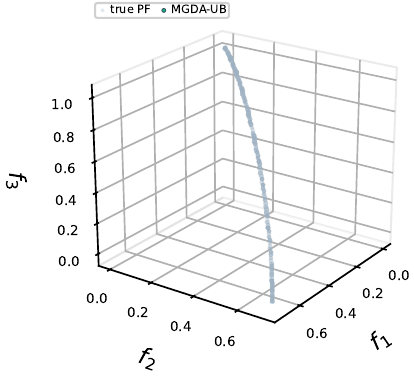}
    \caption{MGDA-UB ($3.380$)}\label{fig:panel-dtlz6-MGDA-UB}
  \end{subfigure}

  \caption{DTLZ6: every method (sorted by IGD). }
  \label{fig:fronts_dtlz6}
\end{figure}

\begin{figure}[p]
  \centering
  \begin{subfigure}[t]{0.235\linewidth}\centering
    \includegraphics[width=\linewidth,height=0.115\textheight,keepaspectratio]{paper_results/figures/fronts/dtlz7__ours-evo.pdf}
    \caption{TWARD ($0.062$)}\label{fig:panel-dtlz7-ours-evo}
  \end{subfigure}\hfill
  \begin{subfigure}[t]{0.235\linewidth}\centering
    \includegraphics[width=\linewidth,height=0.115\textheight,keepaspectratio]{paper_results/figures/fronts/dtlz7__ours-solver.pdf}
    \caption{TWARD-S ($0.088$)}\label{fig:panel-dtlz7-ours-solver}
  \end{subfigure}\hfill
  \begin{subfigure}[t]{0.235\linewidth}\centering
    \includegraphics[width=\linewidth,height=0.115\textheight,keepaspectratio]{paper_results/figures/fronts/dtlz7__Agg-PBI.pdf}
    \caption{Agg-PBI ($0.192$)}\label{fig:panel-dtlz7-Agg-PBI}
  \end{subfigure}\hfill
  \begin{subfigure}[t]{0.235\linewidth}\centering
    \includegraphics[width=\linewidth,height=0.115\textheight,keepaspectratio]{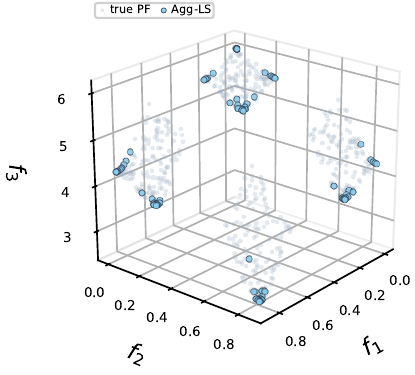}
    \caption{Agg-LS ($0.199$)}\label{fig:panel-dtlz7-Agg-LS}
  \end{subfigure}

  \vspace{0.05em}
  \begin{subfigure}[t]{0.235\linewidth}\centering
    \includegraphics[width=\linewidth,height=0.115\textheight,keepaspectratio]{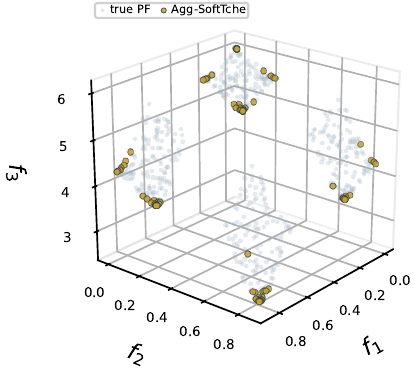}
    \caption{Agg-SoftTche ($0.201$)}\label{fig:panel-dtlz7-Agg-SoftTche}
  \end{subfigure}\hfill
  \begin{subfigure}[t]{0.235\linewidth}\centering
    \includegraphics[width=\linewidth,height=0.115\textheight,keepaspectratio]{paper_results/figures/fronts/dtlz7__PMGDA.pdf}
    \caption{PMGDA ($0.228$)}\label{fig:panel-dtlz7-PMGDA}
  \end{subfigure}\hfill
  \begin{subfigure}[t]{0.235\linewidth}\centering
    \includegraphics[width=\linewidth,height=0.115\textheight,keepaspectratio]{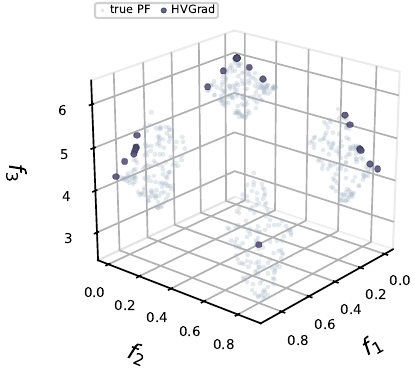}
    \caption{HVGrad ($0.247$)}\label{fig:panel-dtlz7-HVGrad}
  \end{subfigure}\hfill
  \begin{subfigure}[t]{0.235\linewidth}\centering
    \includegraphics[width=\linewidth,height=0.115\textheight,keepaspectratio]{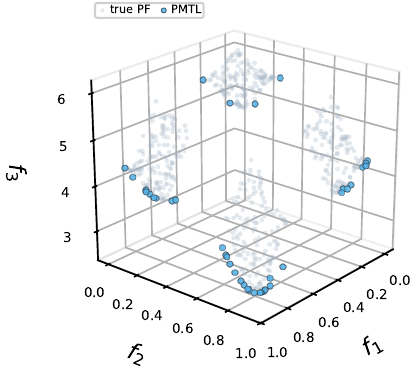}
    \caption{PMTL ($0.253$)}\label{fig:panel-dtlz7-PMTL}
  \end{subfigure}

  \vspace{0.05em}
  \begin{subfigure}[t]{0.235\linewidth}\centering
    \includegraphics[width=\linewidth,height=0.115\textheight,keepaspectratio]{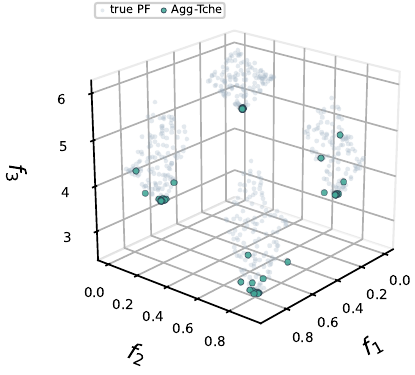}
    \caption{Agg-Tche ($0.302$)}\label{fig:panel-dtlz7-Agg-Tche}
  \end{subfigure}\hfill
  \begin{subfigure}[t]{0.235\linewidth}\centering
    \includegraphics[width=\linewidth,height=0.115\textheight,keepaspectratio]{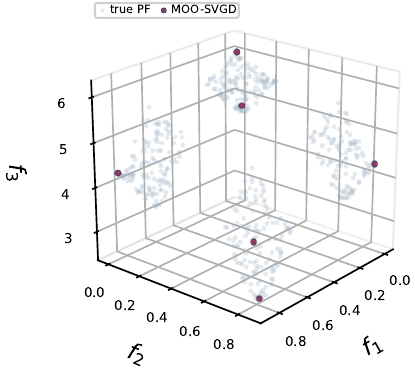}
    \caption{MOO-SVGD ($0.321$)}\label{fig:panel-dtlz7-MOO-SVGD}
  \end{subfigure}\hfill
  \begin{subfigure}[t]{0.235\linewidth}\centering
    \includegraphics[width=\linewidth,height=0.115\textheight,keepaspectratio]{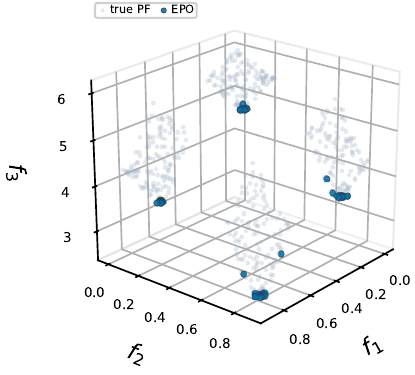}
    \caption{EPO ($0.365$)}\label{fig:panel-dtlz7-EPO}
  \end{subfigure}\hfill
  \begin{subfigure}[t]{0.235\linewidth}\centering
    \includegraphics[width=\linewidth,height=0.115\textheight,keepaspectratio]{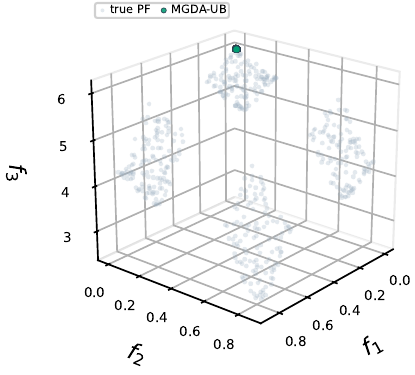}
    \caption{MGDA-UB ($1.539$)}\label{fig:panel-dtlz7-MGDA-UB}
  \end{subfigure}

  \caption{DTLZ7: every method (sorted by IGD). }
  \label{fig:fronts_dtlz7}
\end{figure}

\begin{figure}[p]
  \centering
  \begin{subfigure}[t]{0.235\linewidth}\centering
    \includegraphics[width=\linewidth,height=0.115\textheight,keepaspectratio]{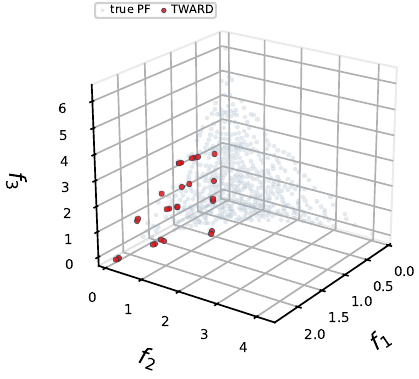}
    \caption{TWARD ($1.374$)}\label{fig:panel-wfg1-ours-evo}
  \end{subfigure}\hfill
  \begin{subfigure}[t]{0.235\linewidth}\centering
    \includegraphics[width=\linewidth,height=0.115\textheight,keepaspectratio]{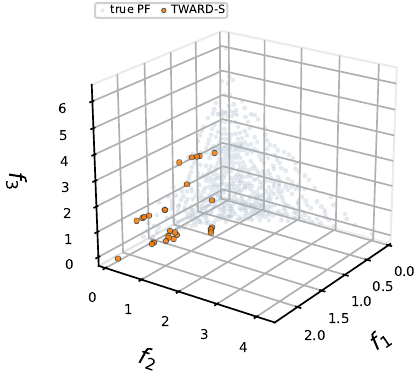}
    \caption{TWARD-S ($1.379$)}\label{fig:panel-wfg1-ours-solver}
  \end{subfigure}\hfill
  \begin{subfigure}[t]{0.235\linewidth}\centering
    \includegraphics[width=\linewidth,height=0.115\textheight,keepaspectratio]{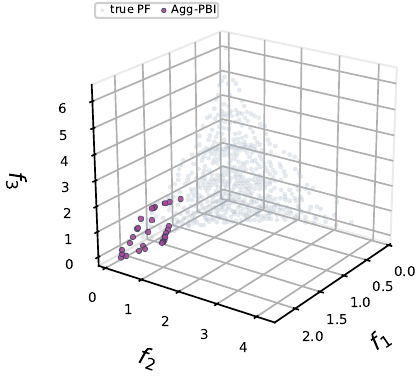}
    \caption{Agg-PBI ($1.683$)}\label{fig:panel-wfg1-Agg-PBI}
  \end{subfigure}\hfill
  \begin{subfigure}[t]{0.235\linewidth}\centering
    \includegraphics[width=\linewidth,height=0.115\textheight,keepaspectratio]{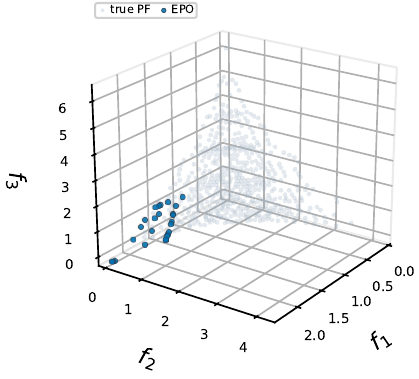}
    \caption{EPO ($1.691$)}\label{fig:panel-wfg1-EPO}
  \end{subfigure}

  \vspace{0.05em}
  \begin{subfigure}[t]{0.235\linewidth}\centering
    \includegraphics[width=\linewidth,height=0.115\textheight,keepaspectratio]{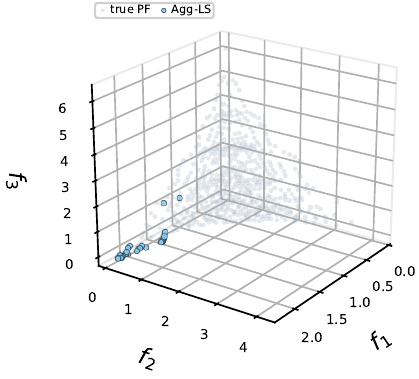}
    \caption{Agg-LS ($1.701$)}\label{fig:panel-wfg1-Agg-LS}
  \end{subfigure}\hfill
  \begin{subfigure}[t]{0.235\linewidth}\centering
    \includegraphics[width=\linewidth,height=0.115\textheight,keepaspectratio]{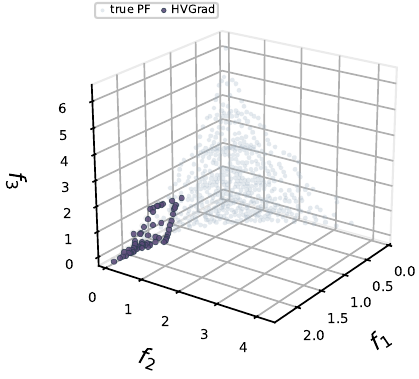}
    \caption{HVGrad ($1.702$)}\label{fig:panel-wfg1-HVGrad}
  \end{subfigure}\hfill
  \begin{subfigure}[t]{0.235\linewidth}\centering
    \includegraphics[width=\linewidth,height=0.115\textheight,keepaspectratio]{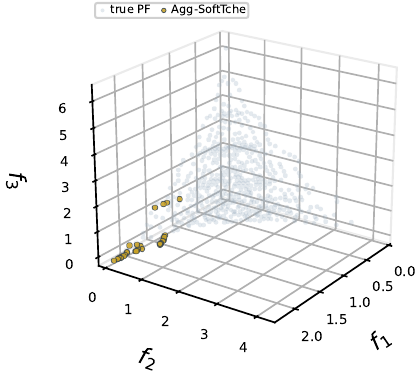}
    \caption{Agg-SoftTche ($1.703$)}\label{fig:panel-wfg1-Agg-SoftTche}
  \end{subfigure}\hfill
  \begin{subfigure}[t]{0.235\linewidth}\centering
    \includegraphics[width=\linewidth,height=0.115\textheight,keepaspectratio]{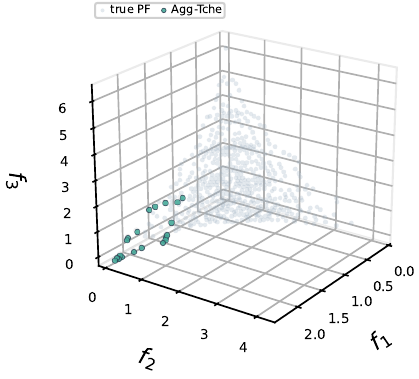}
    \caption{Agg-Tche ($1.721$)}\label{fig:panel-wfg1-Agg-Tche}
  \end{subfigure}

  \vspace{0.05em}
  \begin{subfigure}[t]{0.235\linewidth}\centering
    \includegraphics[width=\linewidth,height=0.115\textheight,keepaspectratio]{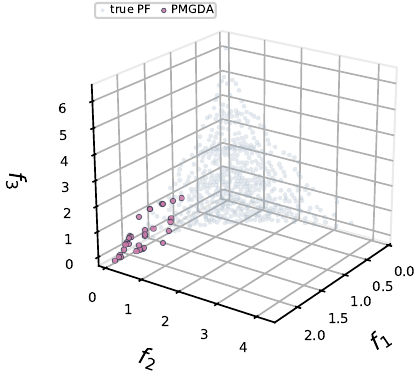}
    \caption{PMGDA ($1.725$)}\label{fig:panel-wfg1-PMGDA}
  \end{subfigure}\hfill
  \begin{subfigure}[t]{0.235\linewidth}\centering
    \includegraphics[width=\linewidth,height=0.115\textheight,keepaspectratio]{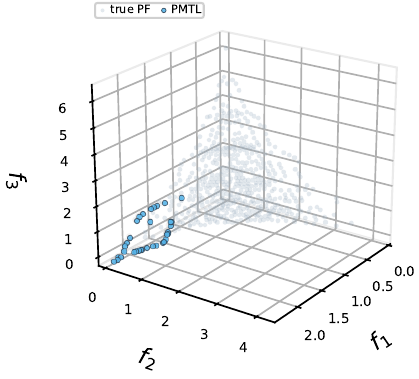}
    \caption{PMTL ($1.739$)}\label{fig:panel-wfg1-PMTL}
  \end{subfigure}\hfill
  \begin{subfigure}[t]{0.235\linewidth}\centering
    \includegraphics[width=\linewidth,height=0.115\textheight,keepaspectratio]{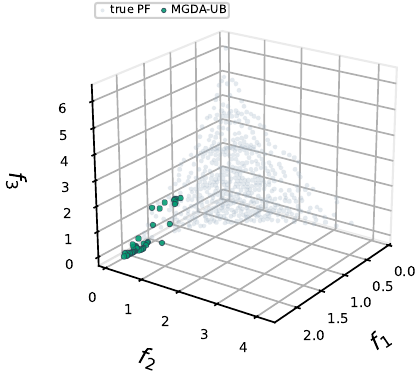}
    \caption{MGDA-UB ($1.747$)}\label{fig:panel-wfg1-MGDA-UB}
  \end{subfigure}\hfill
  \begin{subfigure}[t]{0.235\linewidth}\centering
    \includegraphics[width=\linewidth,height=0.115\textheight,keepaspectratio]{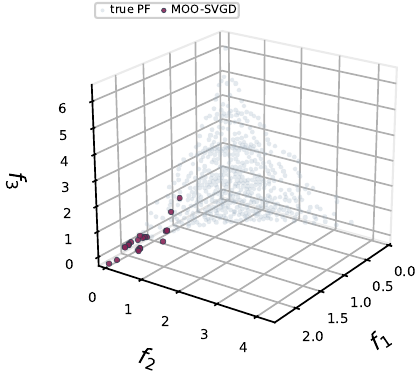}
    \caption{MOO-SVGD ($1.748$)}\label{fig:panel-wfg1-MOO-SVGD}
  \end{subfigure}

  \caption{WFG1: every method (sorted by IGD). }
  \label{fig:fronts_wfg1}
\end{figure}

\begin{figure}[p]
  \centering
  \begin{subfigure}[t]{0.235\linewidth}\centering
    \includegraphics[width=\linewidth,height=0.115\textheight,keepaspectratio]{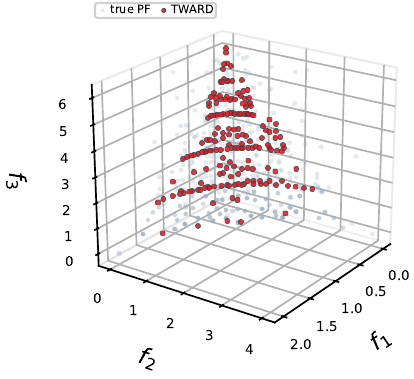}
    \caption{TWARD ($0.264$)}\label{fig:panel-wfg2-ours-evo}
  \end{subfigure}\hfill
  \begin{subfigure}[t]{0.235\linewidth}\centering
    \includegraphics[width=\linewidth,height=0.115\textheight,keepaspectratio]{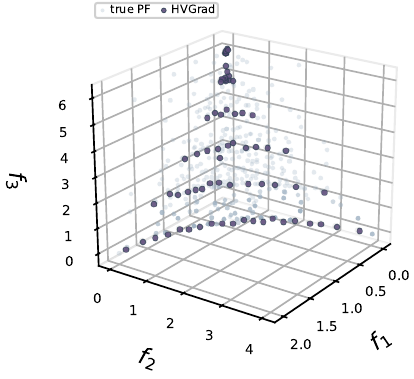}
    \caption{HVGrad ($0.268$)}\label{fig:panel-wfg2-HVGrad}
  \end{subfigure}\hfill
  \begin{subfigure}[t]{0.235\linewidth}\centering
    \includegraphics[width=\linewidth,height=0.115\textheight,keepaspectratio]{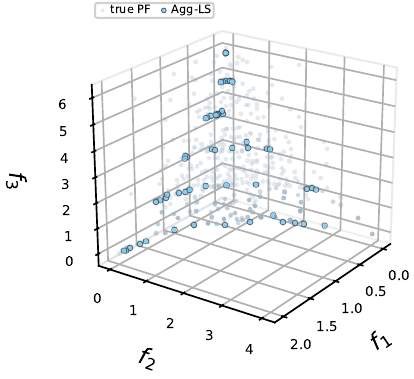}
    \caption{Agg-LS ($0.306$)}\label{fig:panel-wfg2-Agg-LS}
  \end{subfigure}\hfill
  \begin{subfigure}[t]{0.235\linewidth}\centering
    \includegraphics[width=\linewidth,height=0.115\textheight,keepaspectratio]{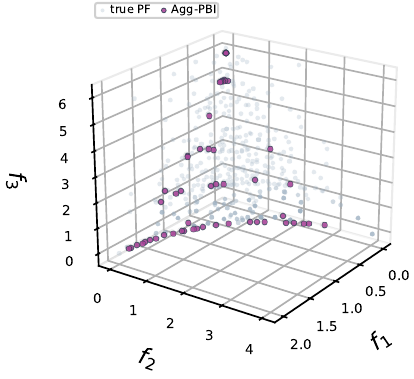}
    \caption{Agg-PBI ($0.324$)}\label{fig:panel-wfg2-Agg-PBI}
  \end{subfigure}

  \vspace{0.05em}
  \begin{subfigure}[t]{0.235\linewidth}\centering
    \includegraphics[width=\linewidth,height=0.115\textheight,keepaspectratio]{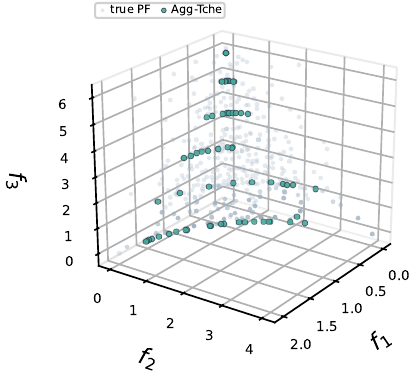}
    \caption{Agg-Tche ($0.331$)}\label{fig:panel-wfg2-Agg-Tche}
  \end{subfigure}\hfill
  \begin{subfigure}[t]{0.235\linewidth}\centering
    \includegraphics[width=\linewidth,height=0.115\textheight,keepaspectratio]{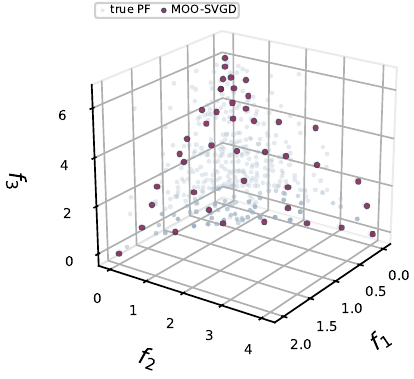}
    \caption{MOO-SVGD ($0.332$)}\label{fig:panel-wfg2-MOO-SVGD}
  \end{subfigure}\hfill
  \begin{subfigure}[t]{0.235\linewidth}\centering
    \includegraphics[width=\linewidth,height=0.115\textheight,keepaspectratio]{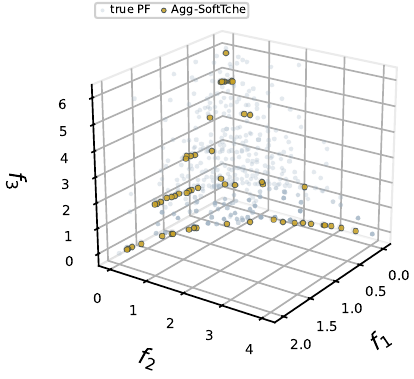}
    \caption{Agg-SoftTche ($0.337$)}\label{fig:panel-wfg2-Agg-SoftTche}
  \end{subfigure}\hfill
  \begin{subfigure}[t]{0.235\linewidth}\centering
    \includegraphics[width=\linewidth,height=0.115\textheight,keepaspectratio]{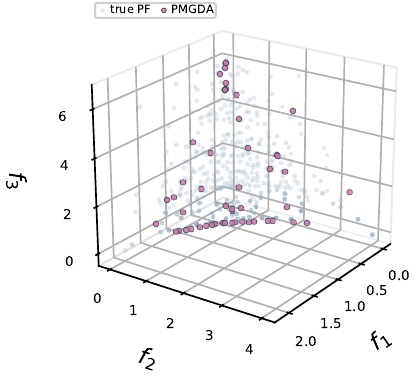}
    \caption{PMGDA ($0.342$)}\label{fig:panel-wfg2-PMGDA}
  \end{subfigure}

  \vspace{0.05em}
  \begin{subfigure}[t]{0.235\linewidth}\centering
    \includegraphics[width=\linewidth,height=0.115\textheight,keepaspectratio]{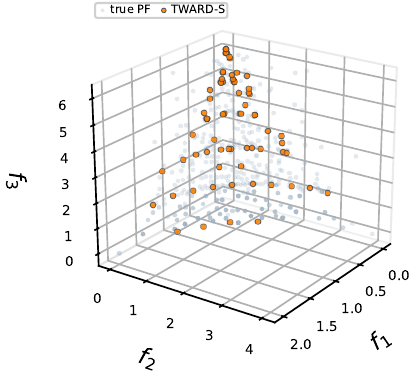}
    \caption{TWARD-S ($0.356$)}\label{fig:panel-wfg2-ours-solver}
  \end{subfigure}\hfill
  \begin{subfigure}[t]{0.235\linewidth}\centering
    \includegraphics[width=\linewidth,height=0.115\textheight,keepaspectratio]{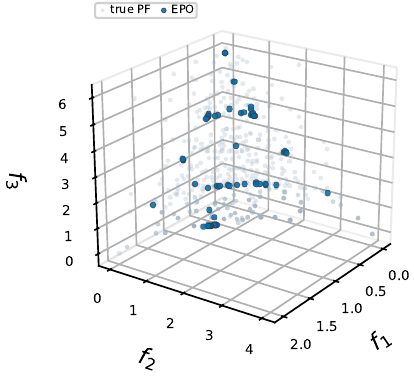}
    \caption{EPO ($0.448$)}\label{fig:panel-wfg2-EPO}
  \end{subfigure}\hfill
  \begin{subfigure}[t]{0.235\linewidth}\centering
    \includegraphics[width=\linewidth,height=0.115\textheight,keepaspectratio]{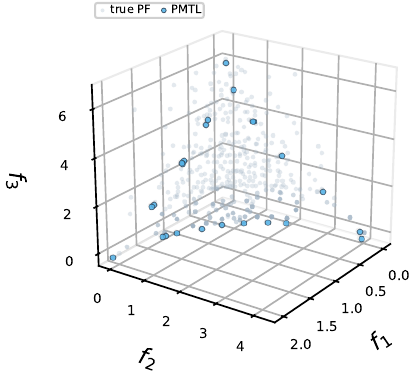}
    \caption{PMTL ($0.547$)}\label{fig:panel-wfg2-PMTL}
  \end{subfigure}\hfill
  \begin{subfigure}[t]{0.235\linewidth}\centering
    \includegraphics[width=\linewidth,height=0.115\textheight,keepaspectratio]{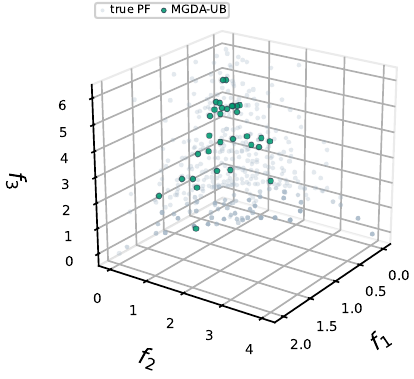}
    \caption{MGDA-UB ($0.656$)}\label{fig:panel-wfg2-MGDA-UB}
  \end{subfigure}

  \caption{WFG2: every method (sorted by IGD). }
  \label{fig:fronts_wfg2}
\end{figure}

\begin{figure}[p]
  \centering
  \begin{subfigure}[t]{0.235\linewidth}\centering
    \includegraphics[width=\linewidth,height=0.115\textheight,keepaspectratio]{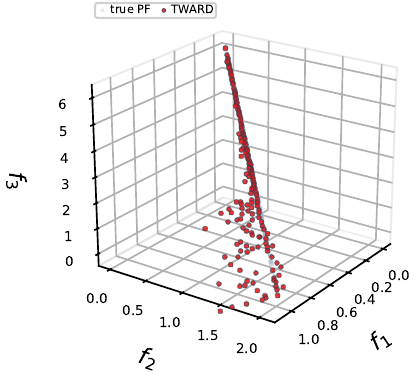}
    \caption{TWARD ($0.020$)}\label{fig:panel-wfg3-ours-evo}
  \end{subfigure}\hfill
  \begin{subfigure}[t]{0.235\linewidth}\centering
    \includegraphics[width=\linewidth,height=0.115\textheight,keepaspectratio]{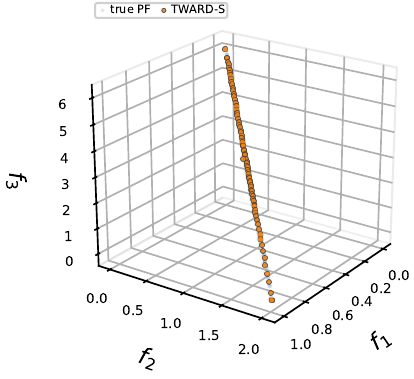}
    \caption{TWARD-S ($0.020$)}\label{fig:panel-wfg3-ours-solver}
  \end{subfigure}\hfill
  \begin{subfigure}[t]{0.235\linewidth}\centering
    \includegraphics[width=\linewidth,height=0.115\textheight,keepaspectratio]{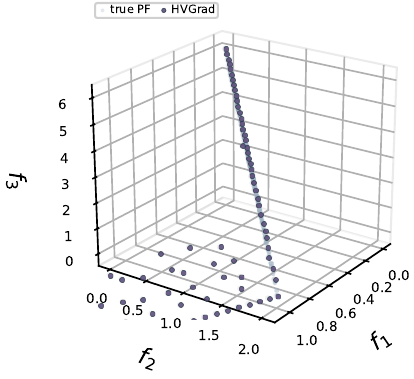}
    \caption{HVGrad ($0.044$)}\label{fig:panel-wfg3-HVGrad}
  \end{subfigure}\hfill
  \begin{subfigure}[t]{0.235\linewidth}\centering
    \includegraphics[width=\linewidth,height=0.115\textheight,keepaspectratio]{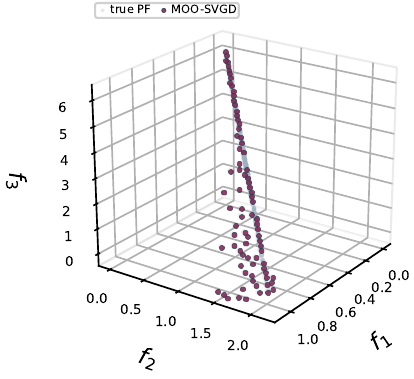}
    \caption{MOO-SVGD ($0.047$)}\label{fig:panel-wfg3-MOO-SVGD}
  \end{subfigure}

  \vspace{0.05em}
  \begin{subfigure}[t]{0.235\linewidth}\centering
    \includegraphics[width=\linewidth,height=0.115\textheight,keepaspectratio]{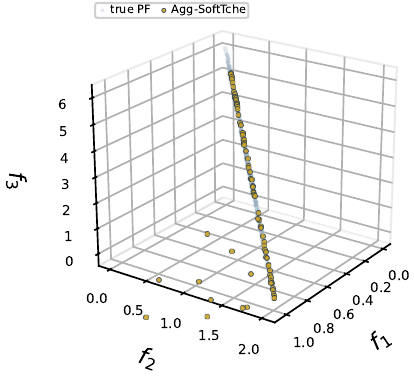}
    \caption{Agg-SoftTche ($0.053$)}\label{fig:panel-wfg3-Agg-SoftTche}
  \end{subfigure}\hfill
  \begin{subfigure}[t]{0.235\linewidth}\centering
    \includegraphics[width=\linewidth,height=0.115\textheight,keepaspectratio]{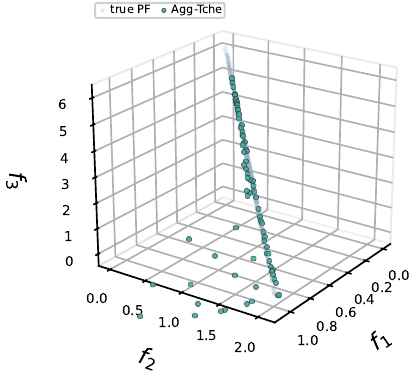}
    \caption{Agg-Tche ($0.064$)}\label{fig:panel-wfg3-Agg-Tche}
  \end{subfigure}\hfill
  \begin{subfigure}[t]{0.235\linewidth}\centering
    \includegraphics[width=\linewidth,height=0.115\textheight,keepaspectratio]{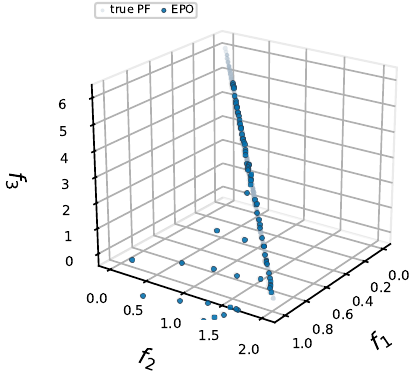}
    \caption{EPO ($0.067$)}\label{fig:panel-wfg3-EPO}
  \end{subfigure}\hfill
  \begin{subfigure}[t]{0.235\linewidth}\centering
    \includegraphics[width=\linewidth,height=0.115\textheight,keepaspectratio]{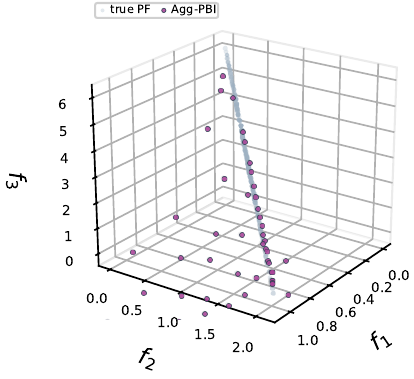}
    \caption{Agg-PBI ($0.140$)}\label{fig:panel-wfg3-Agg-PBI}
  \end{subfigure}

  \vspace{0.05em}
  \begin{subfigure}[t]{0.235\linewidth}\centering
    \includegraphics[width=\linewidth,height=0.115\textheight,keepaspectratio]{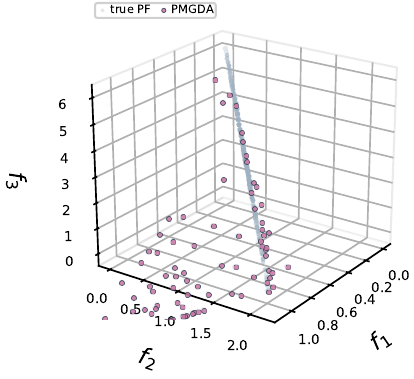}
    \caption{PMGDA ($0.154$)}\label{fig:panel-wfg3-PMGDA}
  \end{subfigure}\hfill
  \begin{subfigure}[t]{0.235\linewidth}\centering
    \includegraphics[width=\linewidth,height=0.115\textheight,keepaspectratio]{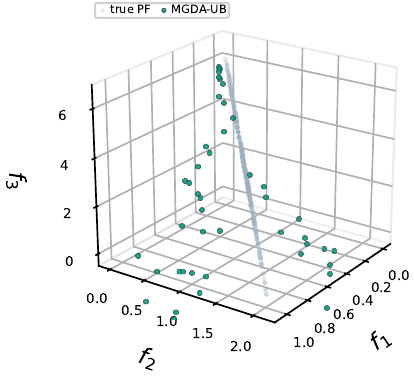}
    \caption{MGDA-UB ($0.499$)}\label{fig:panel-wfg3-MGDA-UB}
  \end{subfigure}\hfill
  \begin{subfigure}[t]{0.235\linewidth}\centering
    \includegraphics[width=\linewidth,height=0.115\textheight,keepaspectratio]{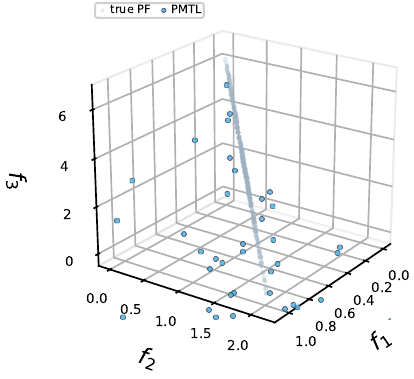}
    \caption{PMTL ($0.529$)}\label{fig:panel-wfg3-PMTL}
  \end{subfigure}\hfill
  \begin{subfigure}[t]{0.235\linewidth}\centering
    \includegraphics[width=\linewidth,height=0.115\textheight,keepaspectratio]{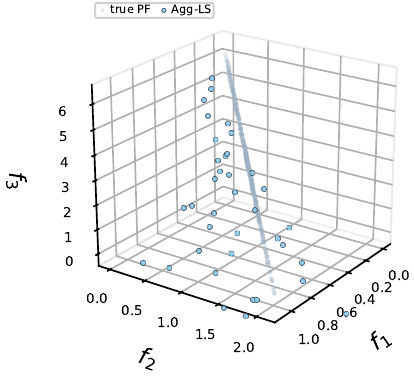}
    \caption{Agg-LS ($0.544$)}\label{fig:panel-wfg3-Agg-LS}
  \end{subfigure}

  \caption{WFG3: every method (sorted by IGD). }
  \label{fig:fronts_wfg3}
\end{figure}

\begin{figure}[p]
  \centering
  \begin{subfigure}[t]{0.235\linewidth}\centering
    \includegraphics[width=\linewidth,height=0.115\textheight,keepaspectratio]{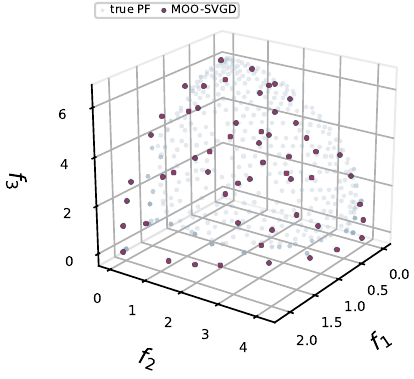}
    \caption{MOO-SVGD ($0.421$)}\label{fig:panel-wfg4-MOO-SVGD}
  \end{subfigure}\hfill
  \begin{subfigure}[t]{0.235\linewidth}\centering
    \includegraphics[width=\linewidth,height=0.115\textheight,keepaspectratio]{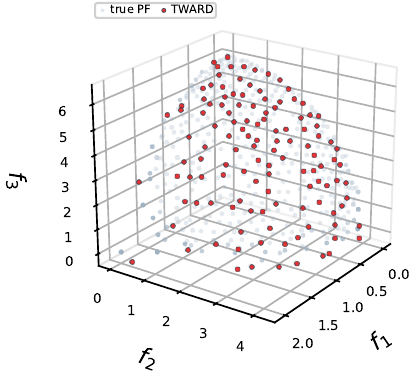}
    \caption{TWARD ($0.449$)}\label{fig:panel-wfg4-ours-evo}
  \end{subfigure}\hfill
  \begin{subfigure}[t]{0.235\linewidth}\centering
    \includegraphics[width=\linewidth,height=0.115\textheight,keepaspectratio]{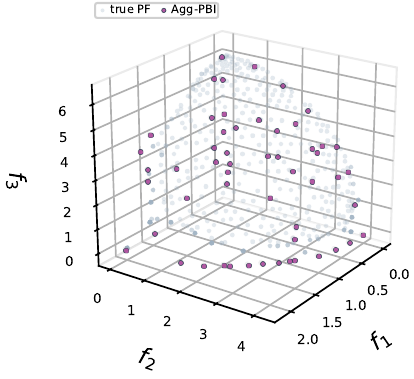}
    \caption{Agg-PBI ($0.495$)}\label{fig:panel-wfg4-Agg-PBI}
  \end{subfigure}\hfill
  \begin{subfigure}[t]{0.235\linewidth}\centering
    \includegraphics[width=\linewidth,height=0.115\textheight,keepaspectratio]{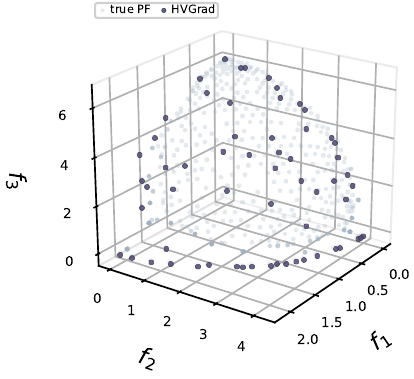}
    \caption{HVGrad ($0.506$)}\label{fig:panel-wfg4-HVGrad}
  \end{subfigure}

  \vspace{0.05em}
  \begin{subfigure}[t]{0.235\linewidth}\centering
    \includegraphics[width=\linewidth,height=0.115\textheight,keepaspectratio]{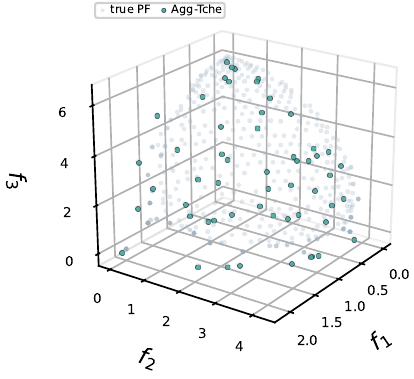}
    \caption{Agg-Tche ($0.515$)}\label{fig:panel-wfg4-Agg-Tche}
  \end{subfigure}\hfill
  \begin{subfigure}[t]{0.235\linewidth}\centering
    \includegraphics[width=\linewidth,height=0.115\textheight,keepaspectratio]{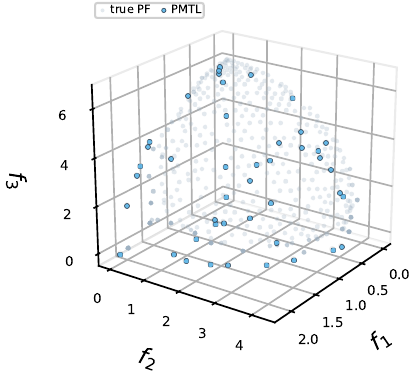}
    \caption{PMTL ($0.532$)}\label{fig:panel-wfg4-PMTL}
  \end{subfigure}\hfill
  \begin{subfigure}[t]{0.235\linewidth}\centering
    \includegraphics[width=\linewidth,height=0.115\textheight,keepaspectratio]{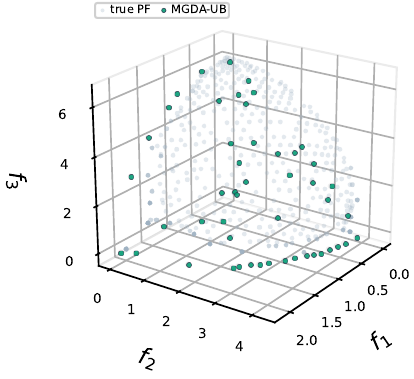}
    \caption{MGDA-UB ($0.534$)}\label{fig:panel-wfg4-MGDA-UB}
  \end{subfigure}\hfill
  \begin{subfigure}[t]{0.235\linewidth}\centering
    \includegraphics[width=\linewidth,height=0.115\textheight,keepaspectratio]{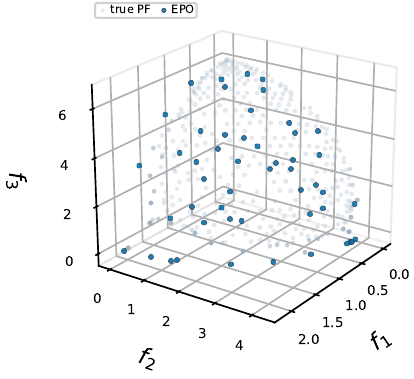}
    \caption{EPO ($0.538$)}\label{fig:panel-wfg4-EPO}
  \end{subfigure}

  \vspace{0.05em}
  \begin{subfigure}[t]{0.235\linewidth}\centering
    \includegraphics[width=\linewidth,height=0.115\textheight,keepaspectratio]{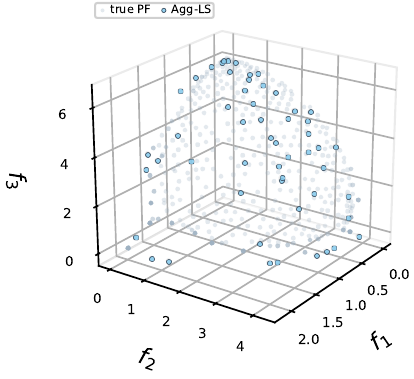}
    \caption{Agg-LS ($0.551$)}\label{fig:panel-wfg4-Agg-LS}
  \end{subfigure}\hfill
  \begin{subfigure}[t]{0.235\linewidth}\centering
    \includegraphics[width=\linewidth,height=0.115\textheight,keepaspectratio]{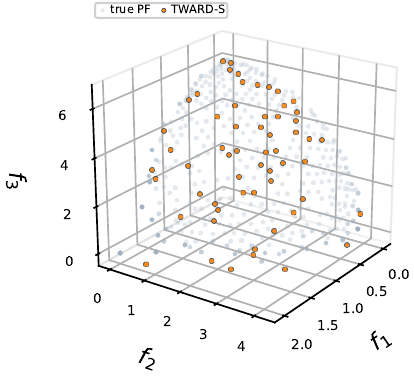}
    \caption{TWARD-S ($0.563$)}\label{fig:panel-wfg4-ours-solver}
  \end{subfigure}\hfill
  \begin{subfigure}[t]{0.235\linewidth}\centering
    \includegraphics[width=\linewidth,height=0.115\textheight,keepaspectratio]{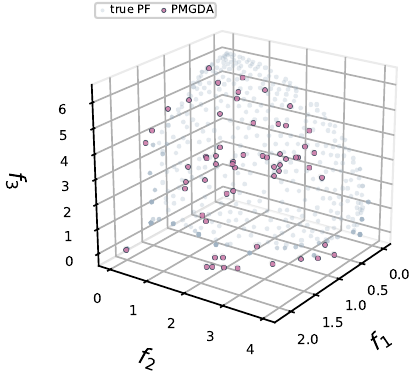}
    \caption{PMGDA ($0.578$)}\label{fig:panel-wfg4-PMGDA}
  \end{subfigure}\hfill
  \begin{subfigure}[t]{0.235\linewidth}\centering
    \includegraphics[width=\linewidth,height=0.115\textheight,keepaspectratio]{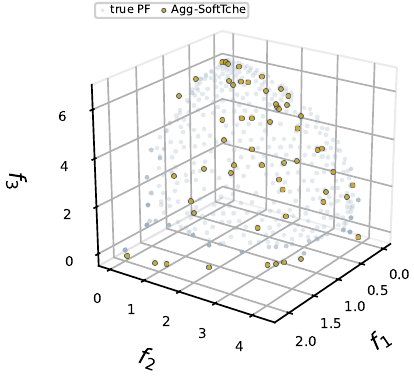}
    \caption{Agg-SoftTche ($0.581$)}\label{fig:panel-wfg4-Agg-SoftTche}
  \end{subfigure}

  \caption{WFG4: every method (sorted by IGD). }
  \label{fig:fronts_wfg4}
\end{figure}

\begin{figure}[p]
  \centering
  \begin{subfigure}[t]{0.235\linewidth}\centering
    \includegraphics[width=\linewidth,height=0.115\textheight,keepaspectratio]{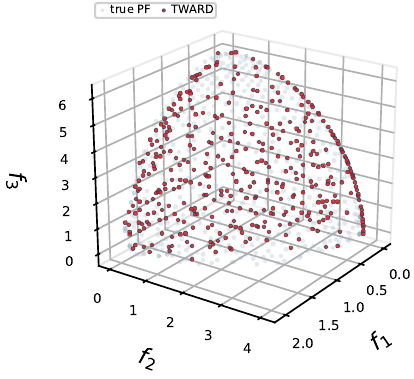}
    \caption{TWARD ($0.160$)}\label{fig:panel-wfg5-ours-evo}
  \end{subfigure}\hfill
  \begin{subfigure}[t]{0.235\linewidth}\centering
    \includegraphics[width=\linewidth,height=0.115\textheight,keepaspectratio]{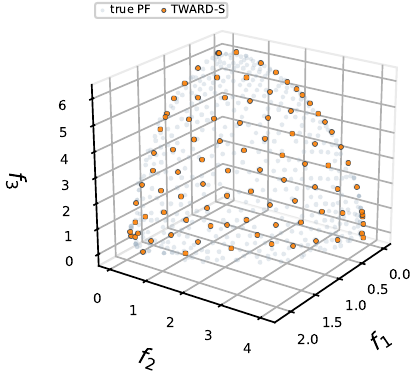}
    \caption{TWARD-S ($0.226$)}\label{fig:panel-wfg5-ours-solver}
  \end{subfigure}\hfill
  \begin{subfigure}[t]{0.235\linewidth}\centering
    \includegraphics[width=\linewidth,height=0.115\textheight,keepaspectratio]{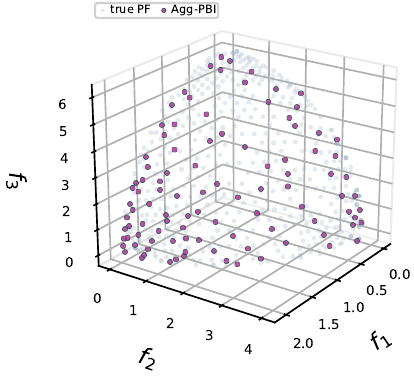}
    \caption{Agg-PBI ($0.233$)}\label{fig:panel-wfg5-Agg-PBI}
  \end{subfigure}\hfill
  \begin{subfigure}[t]{0.235\linewidth}\centering
    \includegraphics[width=\linewidth,height=0.115\textheight,keepaspectratio]{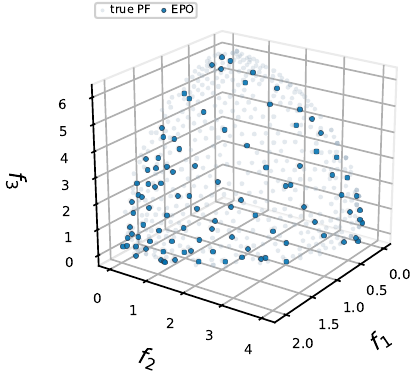}
    \caption{EPO ($0.236$)}\label{fig:panel-wfg5-EPO}
  \end{subfigure}

  \vspace{0.05em}
  \begin{subfigure}[t]{0.235\linewidth}\centering
    \includegraphics[width=\linewidth,height=0.115\textheight,keepaspectratio]{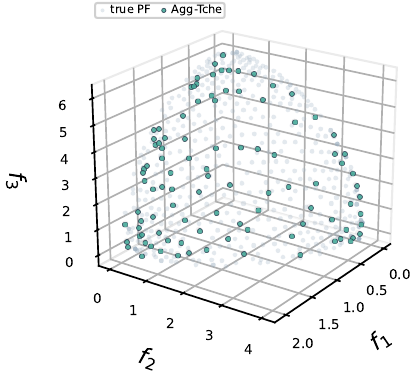}
    \caption{Agg-Tche ($0.244$)}\label{fig:panel-wfg5-Agg-Tche}
  \end{subfigure}\hfill
  \begin{subfigure}[t]{0.235\linewidth}\centering
    \includegraphics[width=\linewidth,height=0.115\textheight,keepaspectratio]{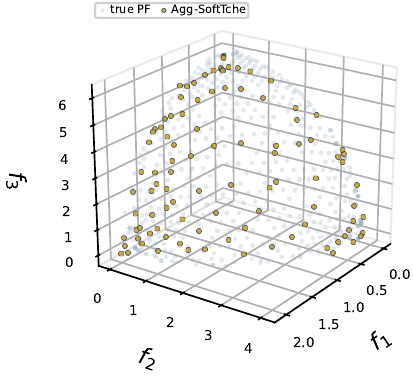}
    \caption{Agg-SoftTche ($0.249$)}\label{fig:panel-wfg5-Agg-SoftTche}
  \end{subfigure}\hfill
  \begin{subfigure}[t]{0.235\linewidth}\centering
    \includegraphics[width=\linewidth,height=0.115\textheight,keepaspectratio]{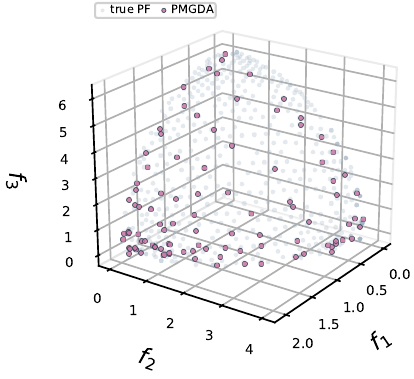}
    \caption{PMGDA ($0.253$)}\label{fig:panel-wfg5-PMGDA}
  \end{subfigure}\hfill
  \begin{subfigure}[t]{0.235\linewidth}\centering
    \includegraphics[width=\linewidth,height=0.115\textheight,keepaspectratio]{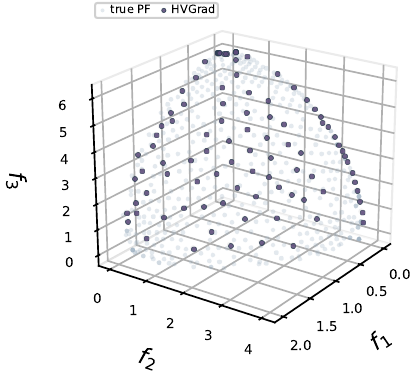}
    \caption{HVGrad ($0.295$)}\label{fig:panel-wfg5-HVGrad}
  \end{subfigure}

  \vspace{0.05em}
  \begin{subfigure}[t]{0.235\linewidth}\centering
    \includegraphics[width=\linewidth,height=0.115\textheight,keepaspectratio]{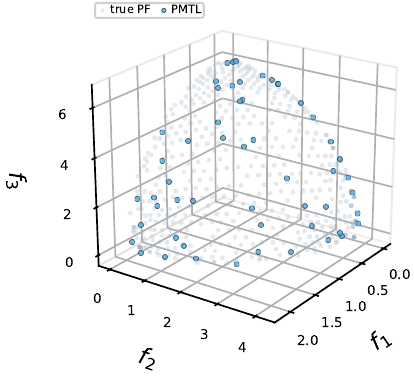}
    \caption{PMTL ($0.339$)}\label{fig:panel-wfg5-PMTL}
  \end{subfigure}\hfill
  \begin{subfigure}[t]{0.235\linewidth}\centering
    \includegraphics[width=\linewidth,height=0.115\textheight,keepaspectratio]{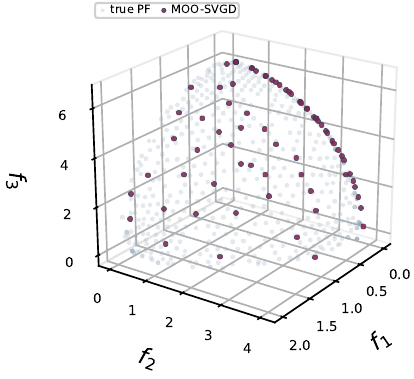}
    \caption{MOO-SVGD ($0.350$)}\label{fig:panel-wfg5-MOO-SVGD}
  \end{subfigure}\hfill
  \begin{subfigure}[t]{0.235\linewidth}\centering
    \includegraphics[width=\linewidth,height=0.115\textheight,keepaspectratio]{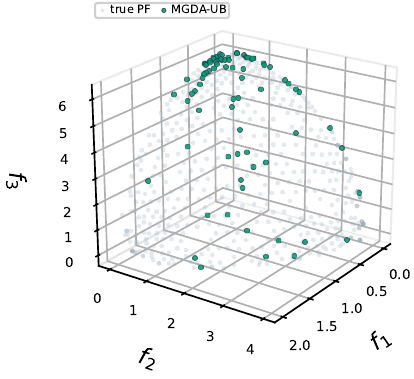}
    \caption{MGDA-UB ($0.488$)}\label{fig:panel-wfg5-MGDA-UB}
  \end{subfigure}\hfill
  \begin{subfigure}[t]{0.235\linewidth}\centering
    \includegraphics[width=\linewidth,height=0.115\textheight,keepaspectratio]{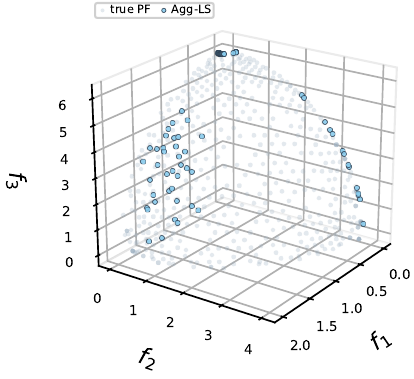}
    \caption{Agg-LS ($0.573$)}\label{fig:panel-wfg5-Agg-LS}
  \end{subfigure}

  \caption{WFG5: every method (sorted by IGD). }
  \label{fig:fronts_wfg5}
\end{figure}

\begin{figure}[p]
  \centering
  \begin{subfigure}[t]{0.235\linewidth}\centering
    \includegraphics[width=\linewidth,height=0.115\textheight,keepaspectratio]{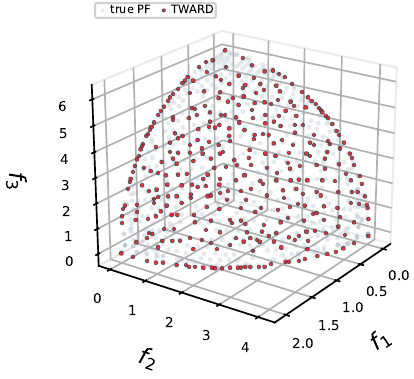}
    \caption{TWARD ($0.158$)}\label{fig:panel-wfg6-ours-evo}
  \end{subfigure}\hfill
  \begin{subfigure}[t]{0.235\linewidth}\centering
    \includegraphics[width=\linewidth,height=0.115\textheight,keepaspectratio]{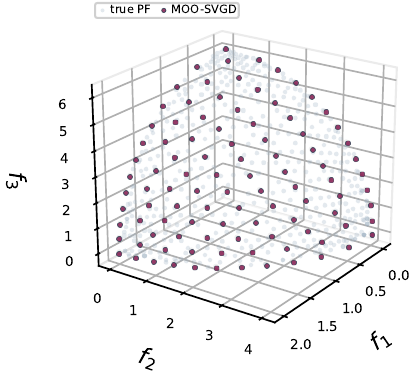}
    \caption{MOO-SVGD ($0.207$)}\label{fig:panel-wfg6-MOO-SVGD}
  \end{subfigure}\hfill
  \begin{subfigure}[t]{0.235\linewidth}\centering
    \includegraphics[width=\linewidth,height=0.115\textheight,keepaspectratio]{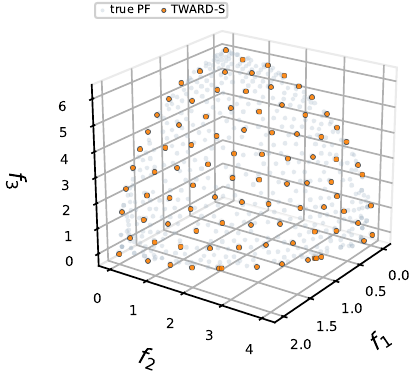}
    \caption{TWARD-S ($0.215$)}\label{fig:panel-wfg6-ours-solver}
  \end{subfigure}\hfill
  \begin{subfigure}[t]{0.235\linewidth}\centering
    \includegraphics[width=\linewidth,height=0.115\textheight,keepaspectratio]{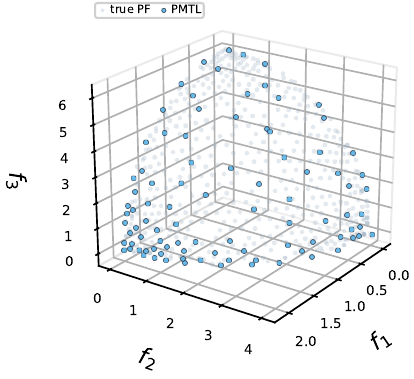}
    \caption{PMTL ($0.235$)}\label{fig:panel-wfg6-PMTL}
  \end{subfigure}

  \vspace{0.05em}
  \begin{subfigure}[t]{0.235\linewidth}\centering
    \includegraphics[width=\linewidth,height=0.115\textheight,keepaspectratio]{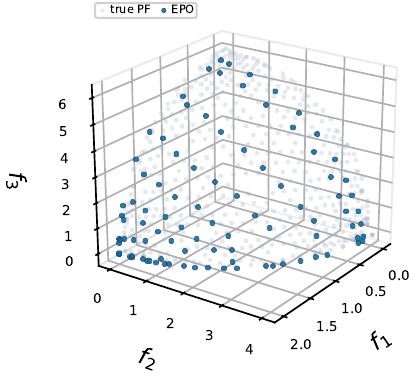}
    \caption{EPO ($0.245$)}\label{fig:panel-wfg6-EPO}
  \end{subfigure}\hfill
  \begin{subfigure}[t]{0.235\linewidth}\centering
    \includegraphics[width=\linewidth,height=0.115\textheight,keepaspectratio]{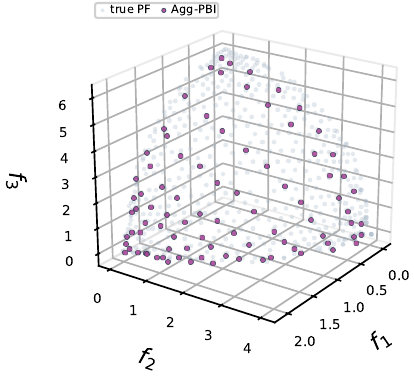}
    \caption{Agg-PBI ($0.246$)}\label{fig:panel-wfg6-Agg-PBI}
  \end{subfigure}\hfill
  \begin{subfigure}[t]{0.235\linewidth}\centering
    \includegraphics[width=\linewidth,height=0.115\textheight,keepaspectratio]{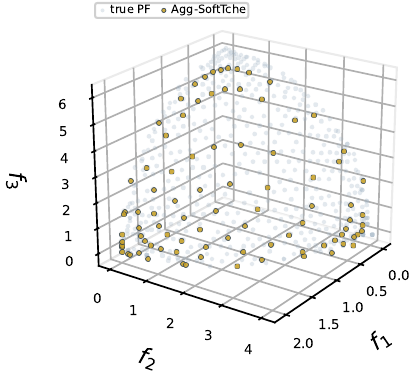}
    \caption{Agg-SoftTche ($0.263$)}\label{fig:panel-wfg6-Agg-SoftTche}
  \end{subfigure}\hfill
  \begin{subfigure}[t]{0.235\linewidth}\centering
    \includegraphics[width=\linewidth,height=0.115\textheight,keepaspectratio]{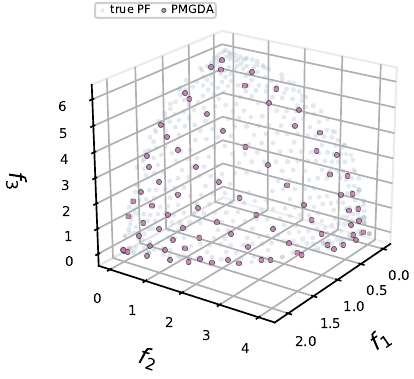}
    \caption{PMGDA ($0.271$)}\label{fig:panel-wfg6-PMGDA}
  \end{subfigure}

  \vspace{0.05em}
  \begin{subfigure}[t]{0.235\linewidth}\centering
    \includegraphics[width=\linewidth,height=0.115\textheight,keepaspectratio]{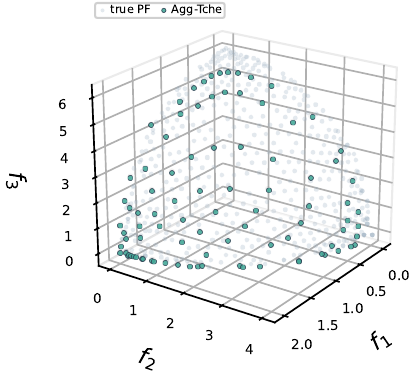}
    \caption{Agg-Tche ($0.275$)}\label{fig:panel-wfg6-Agg-Tche}
  \end{subfigure}\hfill
  \begin{subfigure}[t]{0.235\linewidth}\centering
    \includegraphics[width=\linewidth,height=0.115\textheight,keepaspectratio]{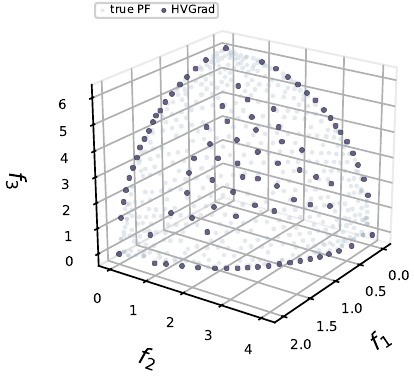}
    \caption{HVGrad ($0.299$)}\label{fig:panel-wfg6-HVGrad}
  \end{subfigure}\hfill
  \begin{subfigure}[t]{0.235\linewidth}\centering
    \includegraphics[width=\linewidth,height=0.115\textheight,keepaspectratio]{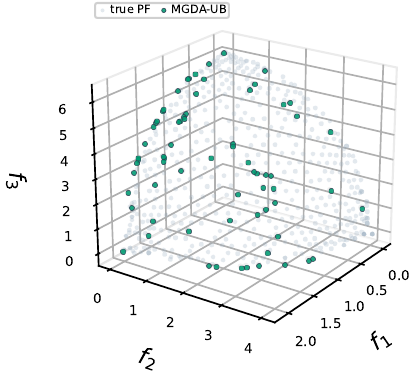}
    \caption{MGDA-UB ($0.422$)}\label{fig:panel-wfg6-MGDA-UB}
  \end{subfigure}\hfill
  \begin{subfigure}[t]{0.235\linewidth}\centering
    \includegraphics[width=\linewidth,height=0.115\textheight,keepaspectratio]{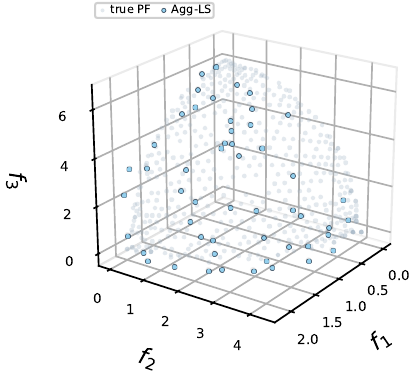}
    \caption{Agg-LS ($0.754$)}\label{fig:panel-wfg6-Agg-LS}
  \end{subfigure}

  \caption{WFG6: every method (sorted by IGD). }
  \label{fig:fronts_wfg6}
\end{figure}

\begin{figure}[p]
  \centering
  \begin{subfigure}[t]{0.235\linewidth}\centering
    \includegraphics[width=\linewidth,height=0.115\textheight,keepaspectratio]{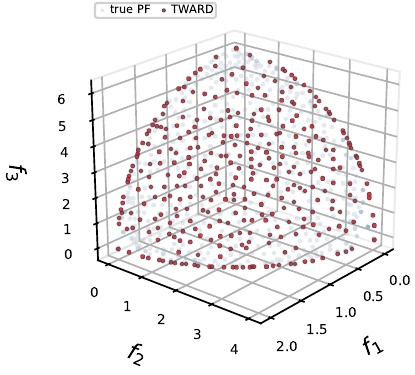}
    \caption{TWARD ($0.143$)}\label{fig:panel-wfg7-ours-evo}
  \end{subfigure}\hfill
  \begin{subfigure}[t]{0.235\linewidth}\centering
    \includegraphics[width=\linewidth,height=0.115\textheight,keepaspectratio]{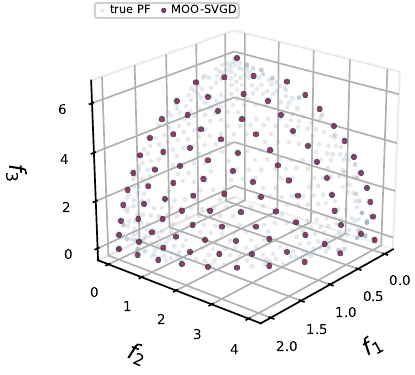}
    \caption{MOO-SVGD ($0.210$)}\label{fig:panel-wfg7-MOO-SVGD}
  \end{subfigure}\hfill
  \begin{subfigure}[t]{0.235\linewidth}\centering
    \includegraphics[width=\linewidth,height=0.115\textheight,keepaspectratio]{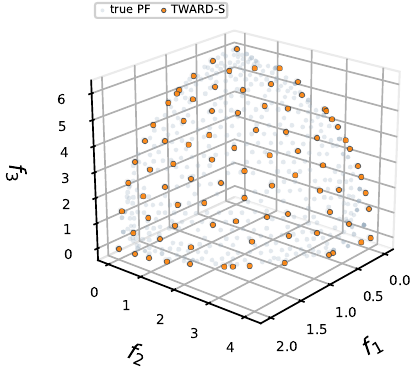}
    \caption{TWARD-S ($0.227$)}\label{fig:panel-wfg7-ours-solver}
  \end{subfigure}\hfill
  \begin{subfigure}[t]{0.235\linewidth}\centering
    \includegraphics[width=\linewidth,height=0.115\textheight,keepaspectratio]{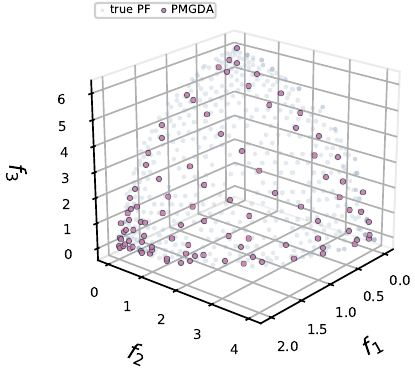}
    \caption{PMGDA ($0.229$)}\label{fig:panel-wfg7-PMGDA}
  \end{subfigure}

  \vspace{0.05em}
  \begin{subfigure}[t]{0.235\linewidth}\centering
    \includegraphics[width=\linewidth,height=0.115\textheight,keepaspectratio]{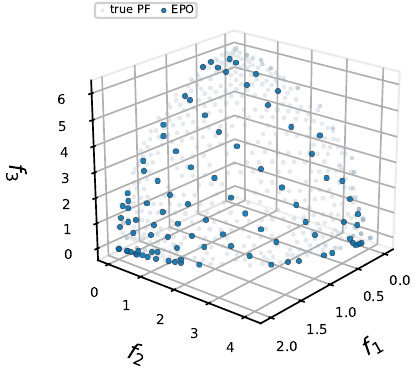}
    \caption{EPO ($0.245$)}\label{fig:panel-wfg7-EPO}
  \end{subfigure}\hfill
  \begin{subfigure}[t]{0.235\linewidth}\centering
    \includegraphics[width=\linewidth,height=0.115\textheight,keepaspectratio]{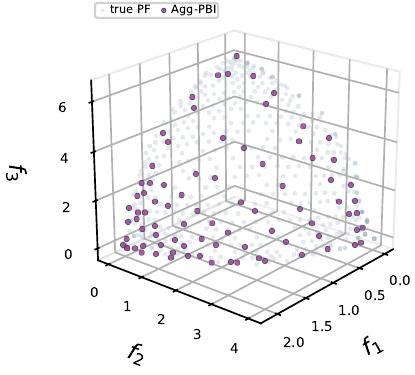}
    \caption{Agg-PBI ($0.257$)}\label{fig:panel-wfg7-Agg-PBI}
  \end{subfigure}\hfill
  \begin{subfigure}[t]{0.235\linewidth}\centering
    \includegraphics[width=\linewidth,height=0.115\textheight,keepaspectratio]{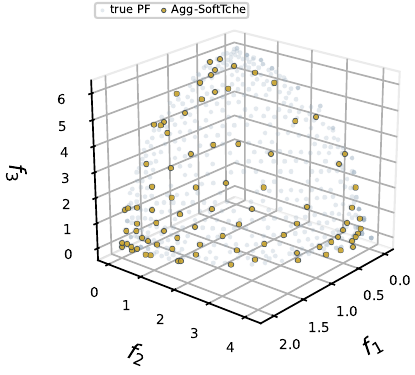}
    \caption{Agg-SoftTche ($0.268$)}\label{fig:panel-wfg7-Agg-SoftTche}
  \end{subfigure}\hfill
  \begin{subfigure}[t]{0.235\linewidth}\centering
    \includegraphics[width=\linewidth,height=0.115\textheight,keepaspectratio]{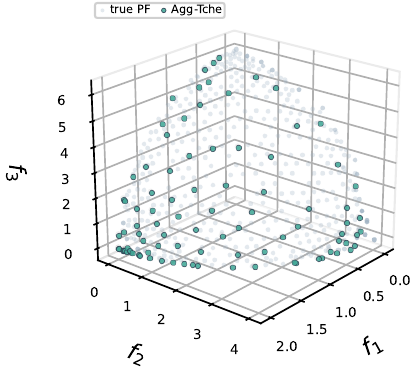}
    \caption{Agg-Tche ($0.273$)}\label{fig:panel-wfg7-Agg-Tche}
  \end{subfigure}

  \vspace{0.05em}
  \begin{subfigure}[t]{0.235\linewidth}\centering
    \includegraphics[width=\linewidth,height=0.115\textheight,keepaspectratio]{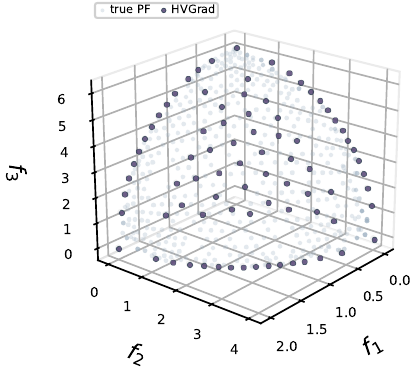}
    \caption{HVGrad ($0.298$)}\label{fig:panel-wfg7-HVGrad}
  \end{subfigure}\hfill
  \begin{subfigure}[t]{0.235\linewidth}\centering
    \includegraphics[width=\linewidth,height=0.115\textheight,keepaspectratio]{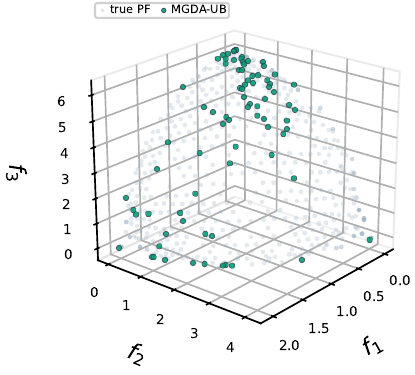}
    \caption{MGDA-UB ($0.441$)}\label{fig:panel-wfg7-MGDA-UB}
  \end{subfigure}\hfill
  \begin{subfigure}[t]{0.235\linewidth}\centering
    \includegraphics[width=\linewidth,height=0.115\textheight,keepaspectratio]{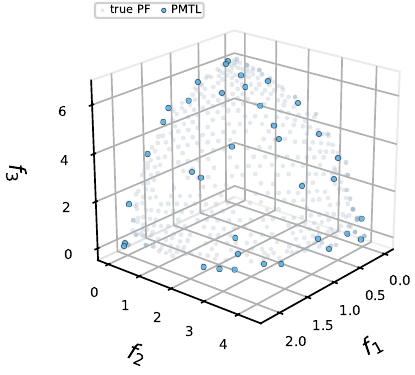}
    \caption{PMTL ($0.689$)}\label{fig:panel-wfg7-PMTL}
  \end{subfigure}\hfill
  \begin{subfigure}[t]{0.235\linewidth}\centering
    \includegraphics[width=\linewidth,height=0.115\textheight,keepaspectratio]{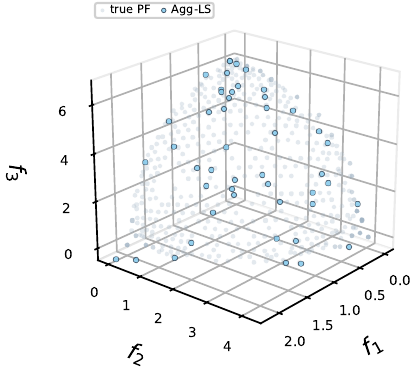}
    \caption{Agg-LS ($0.788$)}\label{fig:panel-wfg7-Agg-LS}
  \end{subfigure}

  \caption{WFG7: every method (sorted by IGD). }
  \label{fig:fronts_wfg7}
\end{figure}

\begin{figure}[p]
  \centering
  \begin{subfigure}[t]{0.235\linewidth}\centering
    \includegraphics[width=\linewidth,height=0.115\textheight,keepaspectratio]{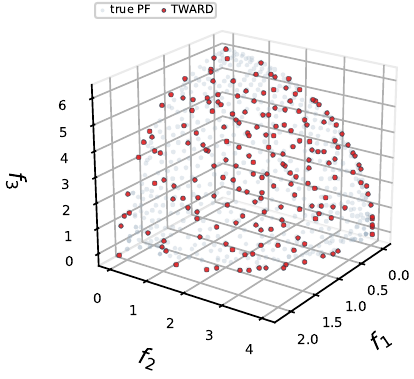}
    \caption{TWARD ($0.300$)}\label{fig:panel-wfg8-ours-evo}
  \end{subfigure}\hfill
  \begin{subfigure}[t]{0.235\linewidth}\centering
    \includegraphics[width=\linewidth,height=0.115\textheight,keepaspectratio]{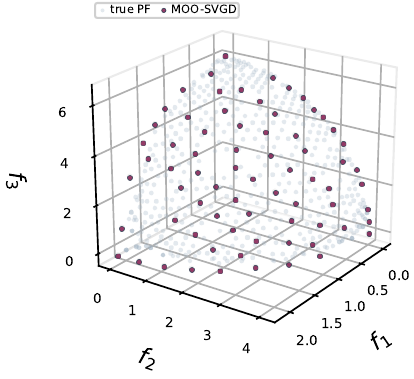}
    \caption{MOO-SVGD ($0.375$)}\label{fig:panel-wfg8-MOO-SVGD}
  \end{subfigure}\hfill
  \begin{subfigure}[t]{0.235\linewidth}\centering
    \includegraphics[width=\linewidth,height=0.115\textheight,keepaspectratio]{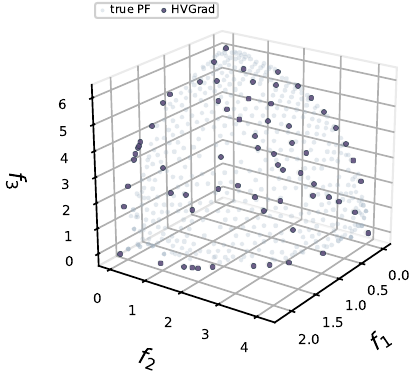}
    \caption{HVGrad ($0.394$)}\label{fig:panel-wfg8-HVGrad}
  \end{subfigure}\hfill
  \begin{subfigure}[t]{0.235\linewidth}\centering
    \includegraphics[width=\linewidth,height=0.115\textheight,keepaspectratio]{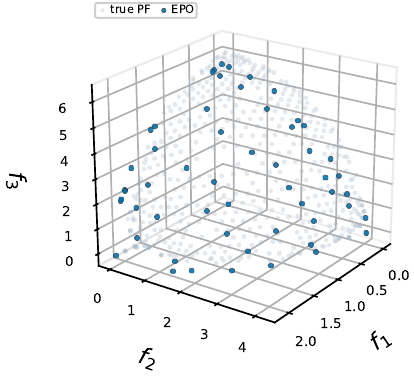}
    \caption{EPO ($0.418$)}\label{fig:panel-wfg8-EPO}
  \end{subfigure}

  \vspace{0.05em}
  \begin{subfigure}[t]{0.235\linewidth}\centering
    \includegraphics[width=\linewidth,height=0.115\textheight,keepaspectratio]{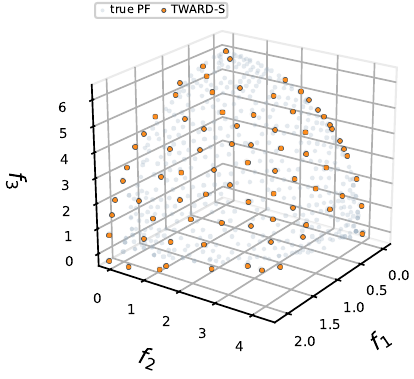}
    \caption{TWARD-S ($0.427$)}\label{fig:panel-wfg8-ours-solver}
  \end{subfigure}\hfill
  \begin{subfigure}[t]{0.235\linewidth}\centering
    \includegraphics[width=\linewidth,height=0.115\textheight,keepaspectratio]{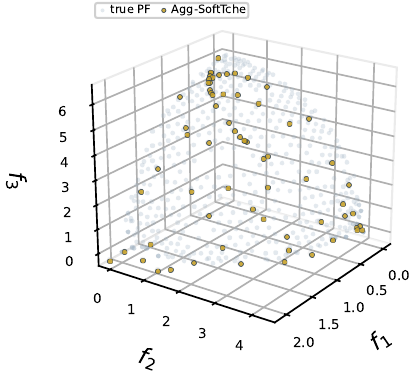}
    \caption{Agg-SoftTche ($0.428$)}\label{fig:panel-wfg8-Agg-SoftTche}
  \end{subfigure}\hfill
  \begin{subfigure}[t]{0.235\linewidth}\centering
    \includegraphics[width=\linewidth,height=0.115\textheight,keepaspectratio]{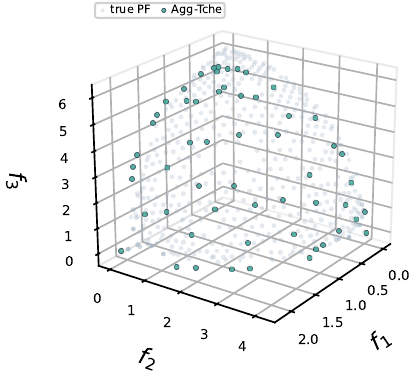}
    \caption{Agg-Tche ($0.431$)}\label{fig:panel-wfg8-Agg-Tche}
  \end{subfigure}\hfill
  \begin{subfigure}[t]{0.235\linewidth}\centering
    \includegraphics[width=\linewidth,height=0.115\textheight,keepaspectratio]{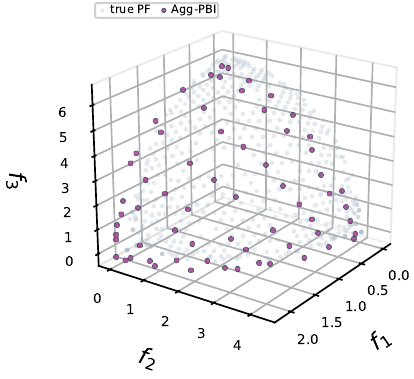}
    \caption{Agg-PBI ($0.435$)}\label{fig:panel-wfg8-Agg-PBI}
  \end{subfigure}

  \vspace{0.05em}
  \begin{subfigure}[t]{0.235\linewidth}\centering
    \includegraphics[width=\linewidth,height=0.115\textheight,keepaspectratio]{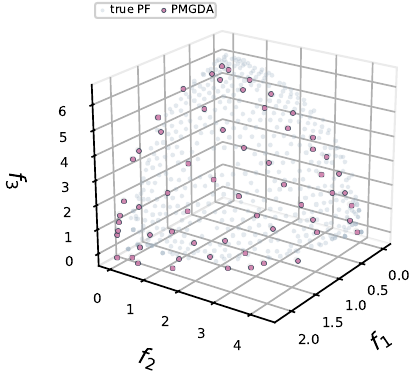}
    \caption{PMGDA ($0.437$)}\label{fig:panel-wfg8-PMGDA}
  \end{subfigure}\hfill
  \begin{subfigure}[t]{0.235\linewidth}\centering
    \includegraphics[width=\linewidth,height=0.115\textheight,keepaspectratio]{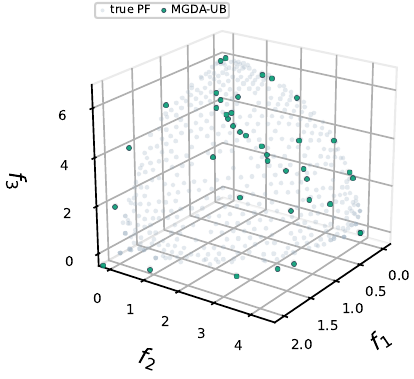}
    \caption{MGDA-UB ($0.587$)}\label{fig:panel-wfg8-MGDA-UB}
  \end{subfigure}\hfill
  \begin{subfigure}[t]{0.235\linewidth}\centering
    \includegraphics[width=\linewidth,height=0.115\textheight,keepaspectratio]{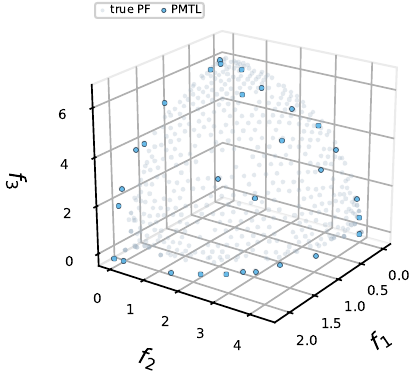}
    \caption{PMTL ($0.781$)}\label{fig:panel-wfg8-PMTL}
  \end{subfigure}\hfill
  \begin{subfigure}[t]{0.235\linewidth}\centering
    \includegraphics[width=\linewidth,height=0.115\textheight,keepaspectratio]{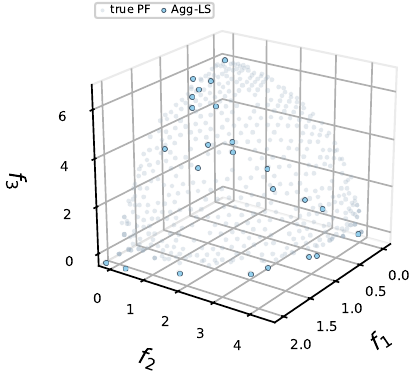}
    \caption{Agg-LS ($0.806$)}\label{fig:panel-wfg8-Agg-LS}
  \end{subfigure}

  \caption{WFG8: every method (sorted by IGD). }
  \label{fig:fronts_wfg8}
\end{figure}

\begin{figure}[p]
  \centering
  \begin{subfigure}[t]{0.235\linewidth}\centering
    \includegraphics[width=\linewidth,height=0.115\textheight,keepaspectratio]{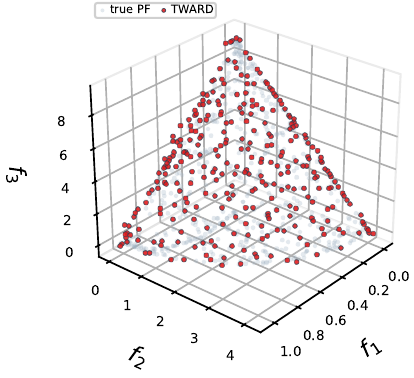}
    \caption{TWARD ($0.137$)}\label{fig:panel-zcat1-ours-evo}
  \end{subfigure}\hfill
  \begin{subfigure}[t]{0.235\linewidth}\centering
    \includegraphics[width=\linewidth,height=0.115\textheight,keepaspectratio]{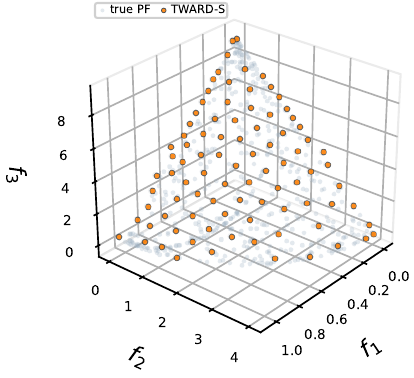}
    \caption{TWARD-S ($0.218$)}\label{fig:panel-zcat1-ours-solver}
  \end{subfigure}\hfill
  \begin{subfigure}[t]{0.235\linewidth}\centering
    \includegraphics[width=\linewidth,height=0.115\textheight,keepaspectratio]{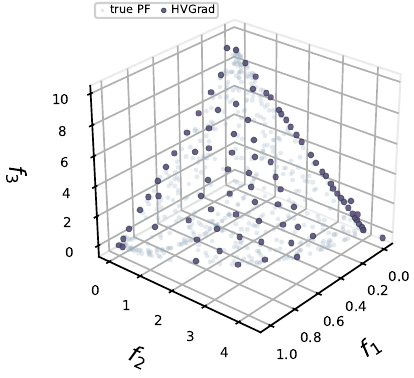}
    \caption{HVGrad ($0.243$)}\label{fig:panel-zcat1-HVGrad}
  \end{subfigure}\hfill
  \begin{subfigure}[t]{0.235\linewidth}\centering
    \includegraphics[width=\linewidth,height=0.115\textheight,keepaspectratio]{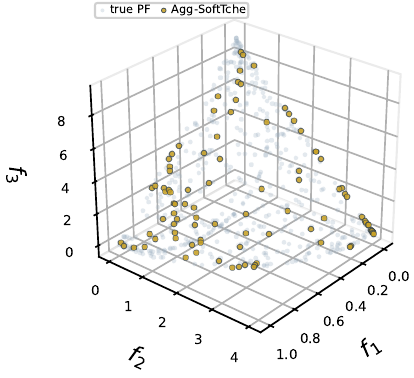}
    \caption{Agg-SoftTche ($0.258$)}\label{fig:panel-zcat1-Agg-SoftTche}
  \end{subfigure}

  \vspace{0.05em}
  \begin{subfigure}[t]{0.235\linewidth}\centering
    \includegraphics[width=\linewidth,height=0.115\textheight,keepaspectratio]{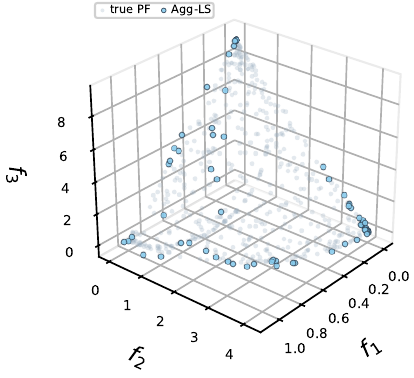}
    \caption{Agg-LS ($0.441$)}\label{fig:panel-zcat1-Agg-LS}
  \end{subfigure}\hfill
  \begin{subfigure}[t]{0.235\linewidth}\centering
    \includegraphics[width=\linewidth,height=0.115\textheight,keepaspectratio]{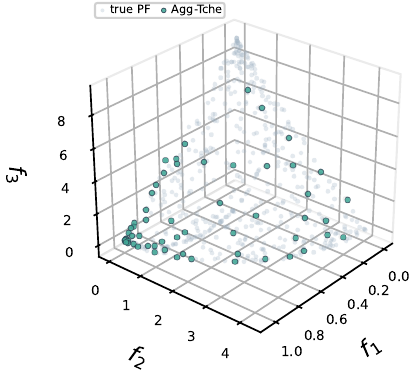}
    \caption{Agg-Tche ($0.477$)}\label{fig:panel-zcat1-Agg-Tche}
  \end{subfigure}\hfill
  \begin{subfigure}[t]{0.235\linewidth}\centering
    \includegraphics[width=\linewidth,height=0.115\textheight,keepaspectratio]{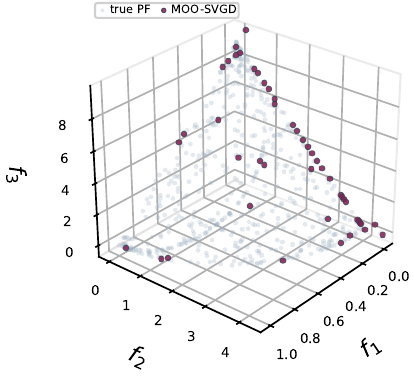}
    \caption{MOO-SVGD ($0.494$)}\label{fig:panel-zcat1-MOO-SVGD}
  \end{subfigure}\hfill
  \begin{subfigure}[t]{0.235\linewidth}\centering
    \includegraphics[width=\linewidth,height=0.115\textheight,keepaspectratio]{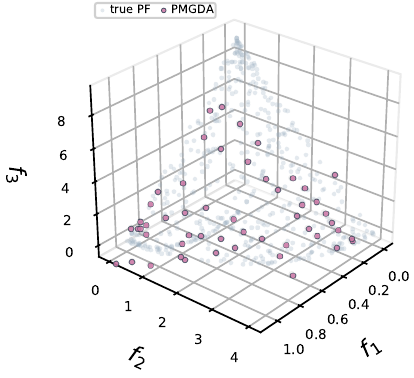}
    \caption{PMGDA ($0.526$)}\label{fig:panel-zcat1-PMGDA}
  \end{subfigure}

  \vspace{0.05em}
  \begin{subfigure}[t]{0.235\linewidth}\centering
    \includegraphics[width=\linewidth,height=0.115\textheight,keepaspectratio]{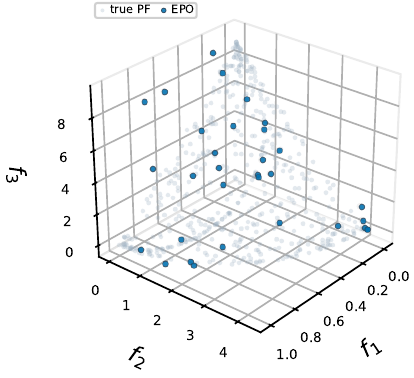}
    \caption{EPO ($0.598$)}\label{fig:panel-zcat1-EPO}
  \end{subfigure}\hfill
  \begin{subfigure}[t]{0.235\linewidth}\centering
    \includegraphics[width=\linewidth,height=0.115\textheight,keepaspectratio]{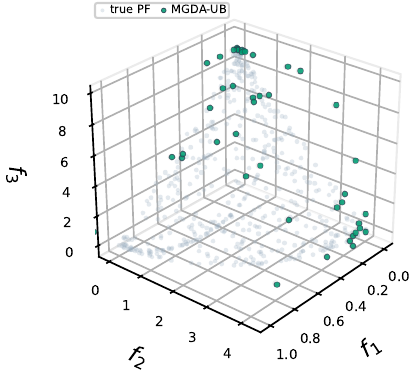}
    \caption{MGDA-UB ($0.780$)}\label{fig:panel-zcat1-MGDA-UB}
  \end{subfigure}\hfill
  \begin{subfigure}[t]{0.235\linewidth}\centering
    \includegraphics[width=\linewidth,height=0.115\textheight,keepaspectratio]{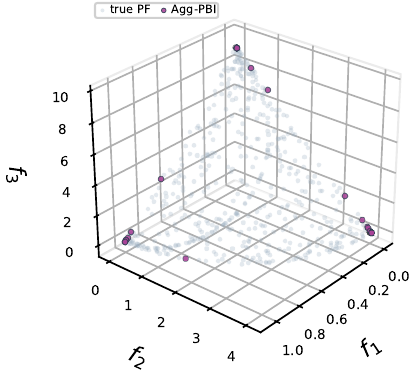}
    \caption{Agg-PBI ($0.895$)}\label{fig:panel-zcat1-Agg-PBI}
  \end{subfigure}\hfill
  \begin{subfigure}[t]{0.235\linewidth}\centering
    \includegraphics[width=\linewidth,height=0.115\textheight,keepaspectratio]{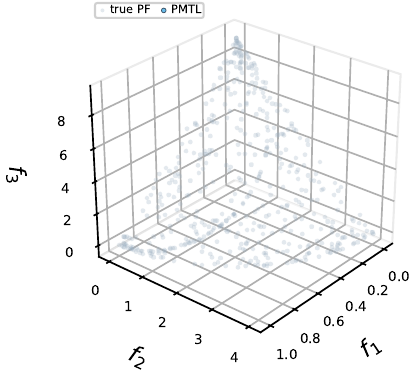}
    \caption{PMTL ($2.231$)}\label{fig:panel-zcat1-PMTL}
  \end{subfigure}

  \caption{ZCAT1: every method (sorted by IGD). }
  \label{fig:fronts_zcat1}
\end{figure}

\begin{figure}[p]
  \centering
  \begin{subfigure}[t]{0.235\linewidth}\centering
    \includegraphics[width=\linewidth,height=0.115\textheight,keepaspectratio]{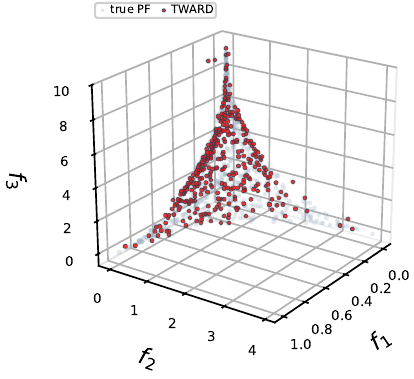}
    \caption{TWARD ($0.099$)}\label{fig:panel-zcat2-ours-evo}
  \end{subfigure}\hfill
  \begin{subfigure}[t]{0.235\linewidth}\centering
    \includegraphics[width=\linewidth,height=0.115\textheight,keepaspectratio]{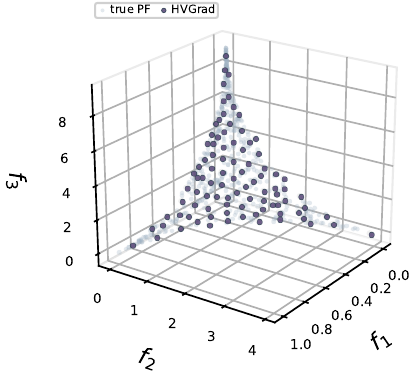}
    \caption{HVGrad ($0.144$)}\label{fig:panel-zcat2-HVGrad}
  \end{subfigure}\hfill
  \begin{subfigure}[t]{0.235\linewidth}\centering
    \includegraphics[width=\linewidth,height=0.115\textheight,keepaspectratio]{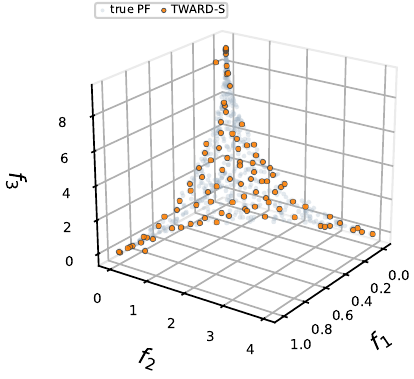}
    \caption{TWARD-S ($0.155$)}\label{fig:panel-zcat2-ours-solver}
  \end{subfigure}\hfill
  \begin{subfigure}[t]{0.235\linewidth}\centering
    \includegraphics[width=\linewidth,height=0.115\textheight,keepaspectratio]{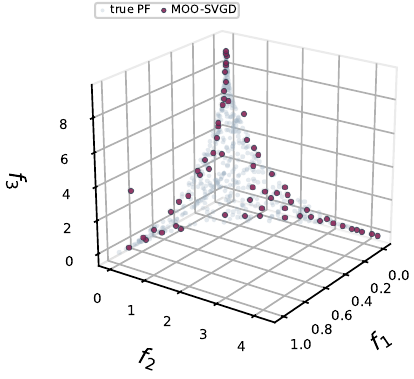}
    \caption{MOO-SVGD ($0.200$)}\label{fig:panel-zcat2-MOO-SVGD}
  \end{subfigure}

  \vspace{0.05em}
  \begin{subfigure}[t]{0.235\linewidth}\centering
    \includegraphics[width=\linewidth,height=0.115\textheight,keepaspectratio]{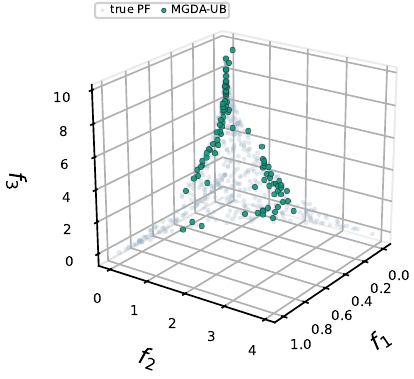}
    \caption{MGDA-UB ($0.262$)}\label{fig:panel-zcat2-MGDA-UB}
  \end{subfigure}\hfill
  \begin{subfigure}[t]{0.235\linewidth}\centering
    \includegraphics[width=\linewidth,height=0.115\textheight,keepaspectratio]{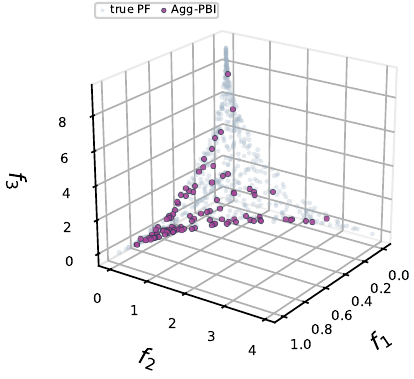}
    \caption{Agg-PBI ($0.357$)}\label{fig:panel-zcat2-Agg-PBI}
  \end{subfigure}\hfill
  \begin{subfigure}[t]{0.235\linewidth}\centering
    \includegraphics[width=\linewidth,height=0.115\textheight,keepaspectratio]{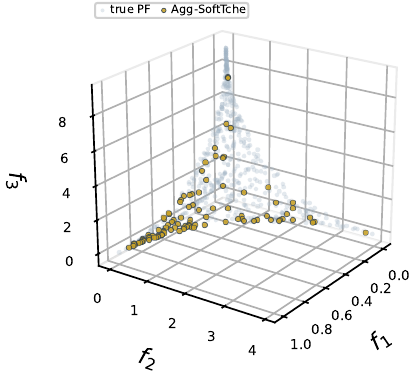}
    \caption{Agg-SoftTche ($0.389$)}\label{fig:panel-zcat2-Agg-SoftTche}
  \end{subfigure}\hfill
  \begin{subfigure}[t]{0.235\linewidth}\centering
    \includegraphics[width=\linewidth,height=0.115\textheight,keepaspectratio]{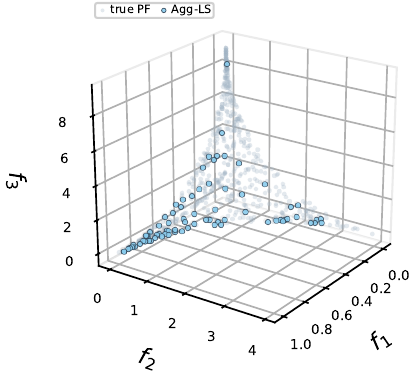}
    \caption{Agg-LS ($0.475$)}\label{fig:panel-zcat2-Agg-LS}
  \end{subfigure}

  \vspace{0.05em}
  \begin{subfigure}[t]{0.235\linewidth}\centering
    \includegraphics[width=\linewidth,height=0.115\textheight,keepaspectratio]{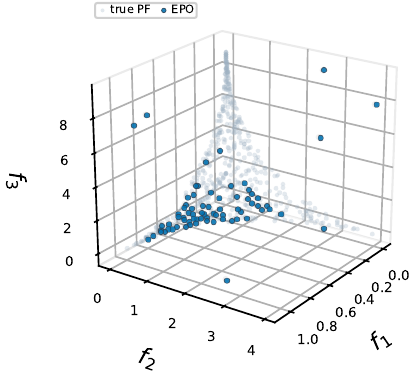}
    \caption{EPO ($0.603$)}\label{fig:panel-zcat2-EPO}
  \end{subfigure}\hfill
  \begin{subfigure}[t]{0.235\linewidth}\centering
    \includegraphics[width=\linewidth,height=0.115\textheight,keepaspectratio]{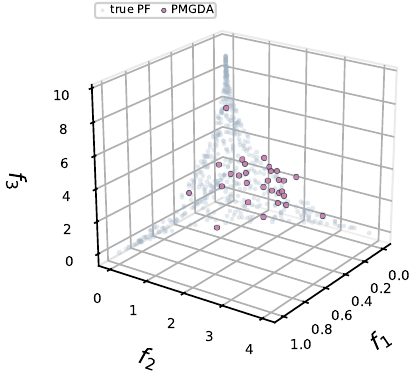}
    \caption{PMGDA ($0.782$)}\label{fig:panel-zcat2-PMGDA}
  \end{subfigure}\hfill
  \begin{subfigure}[t]{0.235\linewidth}\centering
    \includegraphics[width=\linewidth,height=0.115\textheight,keepaspectratio]{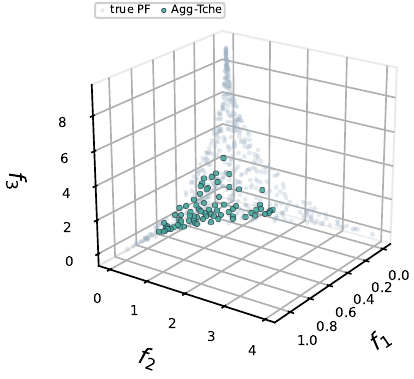}
    \caption{Agg-Tche ($1.398$)}\label{fig:panel-zcat2-Agg-Tche}
  \end{subfigure}\hfill
  \begin{subfigure}[t]{0.235\linewidth}\centering
    \includegraphics[width=\linewidth,height=0.115\textheight,keepaspectratio]{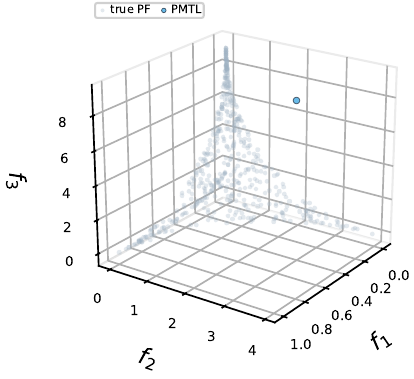}
    \caption{PMTL ($3.094$)}\label{fig:panel-zcat2-PMTL}
  \end{subfigure}

  \caption{ZCAT2: every method (sorted by IGD). }
  \label{fig:fronts_zcat2}
\end{figure}

\begin{figure}[p]
  \centering
  \begin{subfigure}[t]{0.235\linewidth}\centering
    \includegraphics[width=\linewidth,height=0.115\textheight,keepaspectratio]{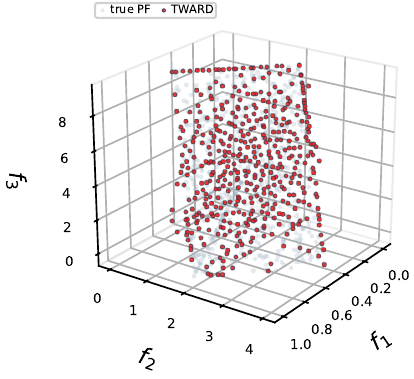}
    \caption{TWARD ($0.110$)}\label{fig:panel-zcat3-ours-evo}
  \end{subfigure}\hfill
  \begin{subfigure}[t]{0.235\linewidth}\centering
    \includegraphics[width=\linewidth,height=0.115\textheight,keepaspectratio]{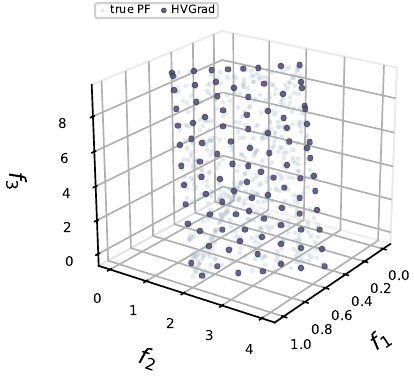}
    \caption{HVGrad ($0.199$)}\label{fig:panel-zcat3-HVGrad}
  \end{subfigure}\hfill
  \begin{subfigure}[t]{0.235\linewidth}\centering
    \includegraphics[width=\linewidth,height=0.115\textheight,keepaspectratio]{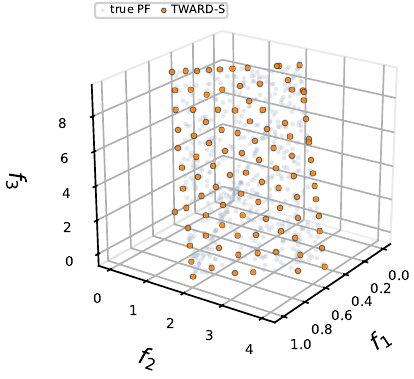}
    \caption{TWARD-S ($0.200$)}\label{fig:panel-zcat3-ours-solver}
  \end{subfigure}\hfill
  \begin{subfigure}[t]{0.235\linewidth}\centering
    \includegraphics[width=\linewidth,height=0.115\textheight,keepaspectratio]{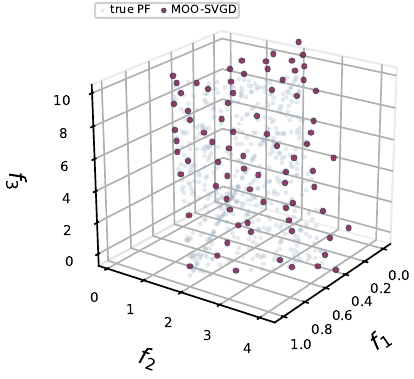}
    \caption{MOO-SVGD ($0.273$)}\label{fig:panel-zcat3-MOO-SVGD}
  \end{subfigure}

  \vspace{0.05em}
  \begin{subfigure}[t]{0.235\linewidth}\centering
    \includegraphics[width=\linewidth,height=0.115\textheight,keepaspectratio]{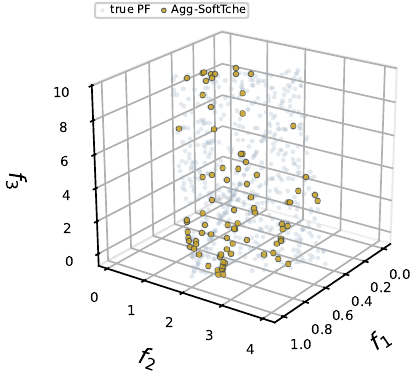}
    \caption{Agg-SoftTche ($0.331$)}\label{fig:panel-zcat3-Agg-SoftTche}
  \end{subfigure}\hfill
  \begin{subfigure}[t]{0.235\linewidth}\centering
    \includegraphics[width=\linewidth,height=0.115\textheight,keepaspectratio]{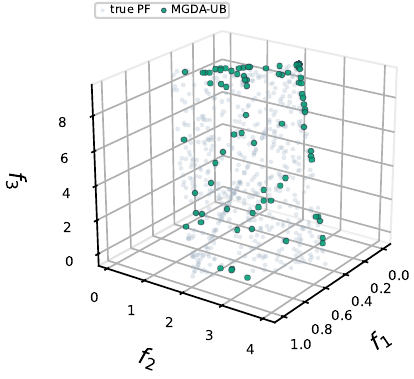}
    \caption{MGDA-UB ($0.354$)}\label{fig:panel-zcat3-MGDA-UB}
  \end{subfigure}\hfill
  \begin{subfigure}[t]{0.235\linewidth}\centering
    \includegraphics[width=\linewidth,height=0.115\textheight,keepaspectratio]{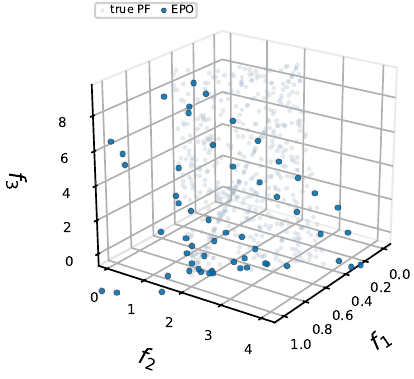}
    \caption{EPO ($0.431$)}\label{fig:panel-zcat3-EPO}
  \end{subfigure}\hfill
  \begin{subfigure}[t]{0.235\linewidth}\centering
    \includegraphics[width=\linewidth,height=0.115\textheight,keepaspectratio]{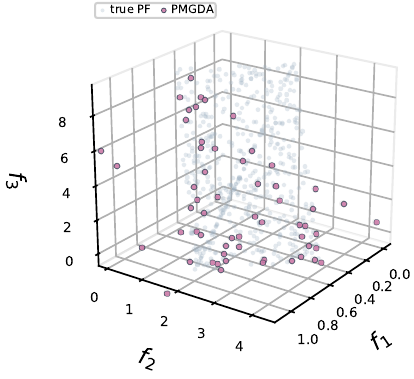}
    \caption{PMGDA ($0.432$)}\label{fig:panel-zcat3-PMGDA}
  \end{subfigure}

  \vspace{0.05em}
  \begin{subfigure}[t]{0.235\linewidth}\centering
    \includegraphics[width=\linewidth,height=0.115\textheight,keepaspectratio]{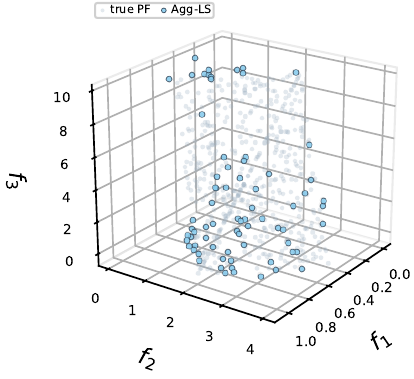}
    \caption{Agg-LS ($0.448$)}\label{fig:panel-zcat3-Agg-LS}
  \end{subfigure}\hfill
  \begin{subfigure}[t]{0.235\linewidth}\centering
    \includegraphics[width=\linewidth,height=0.115\textheight,keepaspectratio]{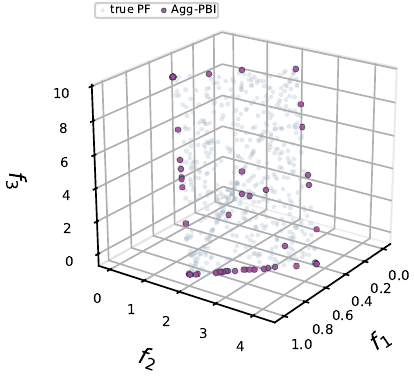}
    \caption{Agg-PBI ($0.569$)}\label{fig:panel-zcat3-Agg-PBI}
  \end{subfigure}\hfill
  \begin{subfigure}[t]{0.235\linewidth}\centering
    \includegraphics[width=\linewidth,height=0.115\textheight,keepaspectratio]{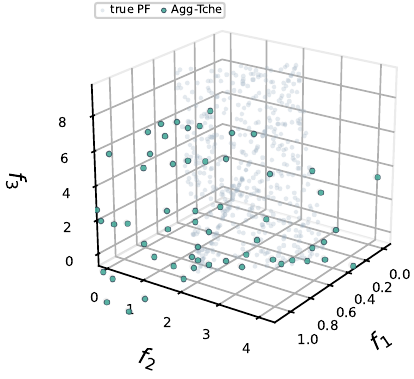}
    \caption{Agg-Tche ($0.584$)}\label{fig:panel-zcat3-Agg-Tche}
  \end{subfigure}\hfill
  \begin{subfigure}[t]{0.235\linewidth}\centering
    \includegraphics[width=\linewidth,height=0.115\textheight,keepaspectratio]{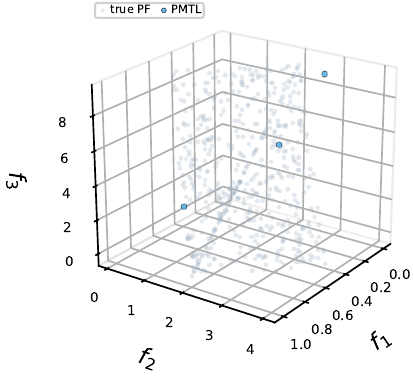}
    \caption{PMTL ($2.063$)}\label{fig:panel-zcat3-PMTL}
  \end{subfigure}

  \caption{ZCAT3: every method (sorted by IGD). }
  \label{fig:fronts_zcat3}
\end{figure}

\begin{figure}[p]
  \centering
  \begin{subfigure}[t]{0.235\linewidth}\centering
    \includegraphics[width=\linewidth,height=0.115\textheight,keepaspectratio]{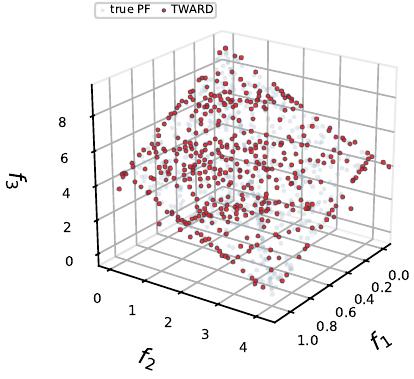}
    \caption{TWARD ($0.120$)}\label{fig:panel-zcat4-ours-evo}
  \end{subfigure}\hfill
  \begin{subfigure}[t]{0.235\linewidth}\centering
    \includegraphics[width=\linewidth,height=0.115\textheight,keepaspectratio]{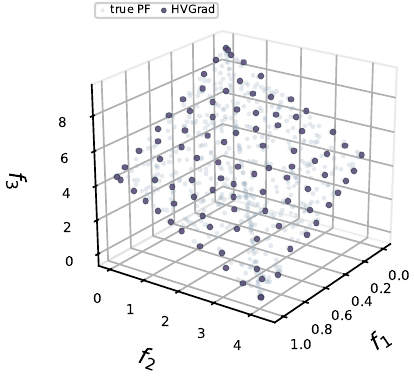}
    \caption{HVGrad ($0.207$)}\label{fig:panel-zcat4-HVGrad}
  \end{subfigure}\hfill
  \begin{subfigure}[t]{0.235\linewidth}\centering
    \includegraphics[width=\linewidth,height=0.115\textheight,keepaspectratio]{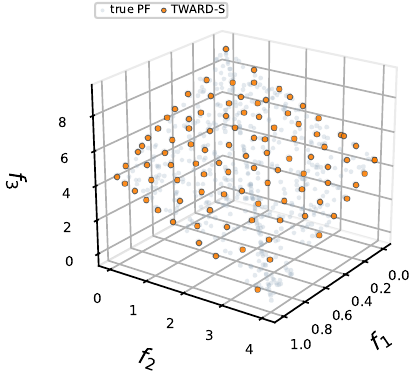}
    \caption{TWARD-S ($0.209$)}\label{fig:panel-zcat4-ours-solver}
  \end{subfigure}\hfill
  \begin{subfigure}[t]{0.235\linewidth}\centering
    \includegraphics[width=\linewidth,height=0.115\textheight,keepaspectratio]{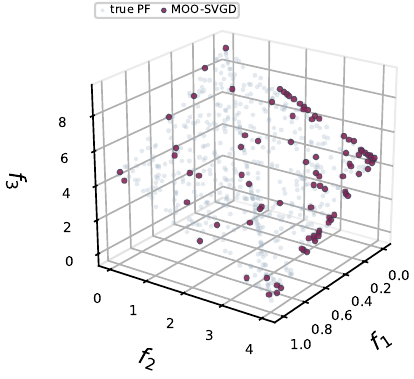}
    \caption{MOO-SVGD ($0.321$)}\label{fig:panel-zcat4-MOO-SVGD}
  \end{subfigure}

  \vspace{0.05em}
  \begin{subfigure}[t]{0.235\linewidth}\centering
    \includegraphics[width=\linewidth,height=0.115\textheight,keepaspectratio]{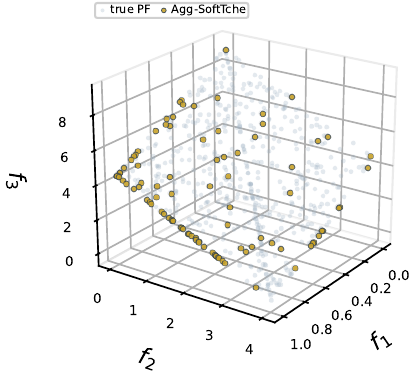}
    \caption{Agg-SoftTche ($0.338$)}\label{fig:panel-zcat4-Agg-SoftTche}
  \end{subfigure}\hfill
  \begin{subfigure}[t]{0.235\linewidth}\centering
    \includegraphics[width=\linewidth,height=0.115\textheight,keepaspectratio]{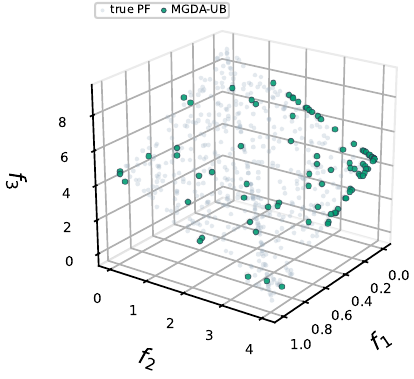}
    \caption{MGDA-UB ($0.360$)}\label{fig:panel-zcat4-MGDA-UB}
  \end{subfigure}\hfill
  \begin{subfigure}[t]{0.235\linewidth}\centering
    \includegraphics[width=\linewidth,height=0.115\textheight,keepaspectratio]{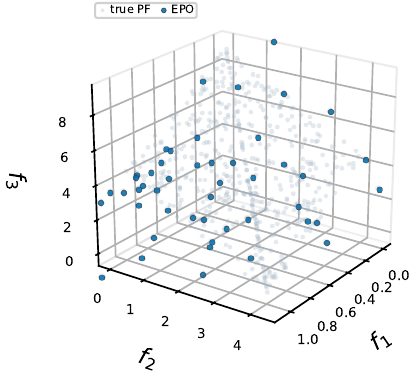}
    \caption{EPO ($0.443$)}\label{fig:panel-zcat4-EPO}
  \end{subfigure}\hfill
  \begin{subfigure}[t]{0.235\linewidth}\centering
    \includegraphics[width=\linewidth,height=0.115\textheight,keepaspectratio]{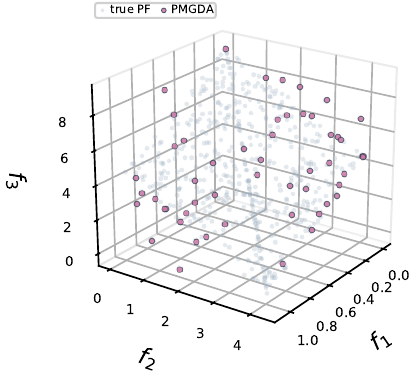}
    \caption{PMGDA ($0.462$)}\label{fig:panel-zcat4-PMGDA}
  \end{subfigure}

  \vspace{0.05em}
  \begin{subfigure}[t]{0.235\linewidth}\centering
    \includegraphics[width=\linewidth,height=0.115\textheight,keepaspectratio]{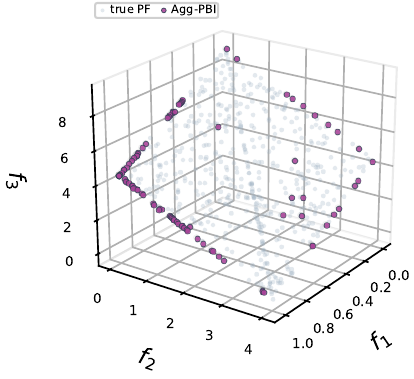}
    \caption{Agg-PBI ($0.496$)}\label{fig:panel-zcat4-Agg-PBI}
  \end{subfigure}\hfill
  \begin{subfigure}[t]{0.235\linewidth}\centering
    \includegraphics[width=\linewidth,height=0.115\textheight,keepaspectratio]{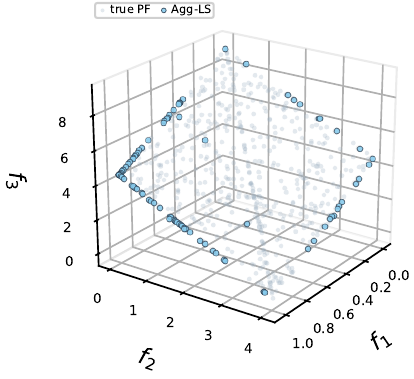}
    \caption{Agg-LS ($0.571$)}\label{fig:panel-zcat4-Agg-LS}
  \end{subfigure}\hfill
  \begin{subfigure}[t]{0.235\linewidth}\centering
    \includegraphics[width=\linewidth,height=0.115\textheight,keepaspectratio]{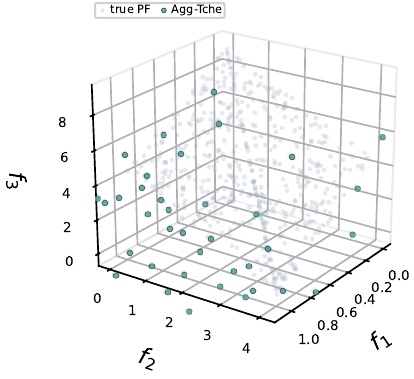}
    \caption{Agg-Tche ($0.676$)}\label{fig:panel-zcat4-Agg-Tche}
  \end{subfigure}\hfill
  \begin{subfigure}[t]{0.235\linewidth}\centering
    \includegraphics[width=\linewidth,height=0.115\textheight,keepaspectratio]{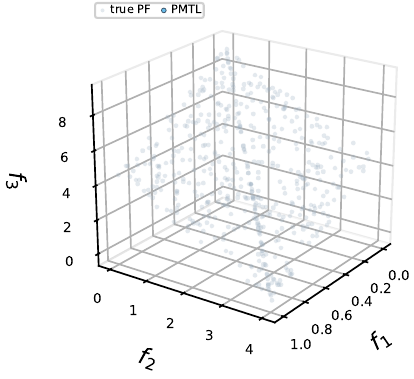}
    \caption{PMTL ($3.499$)}\label{fig:panel-zcat4-PMTL}
  \end{subfigure}

  \caption{ZCAT4: every method (sorted by IGD). }
  \label{fig:fronts_zcat4}
\end{figure}

\begin{figure}[p]
  \centering
  \begin{subfigure}[t]{0.235\linewidth}\centering
    \includegraphics[width=\linewidth,height=0.115\textheight,keepaspectratio]{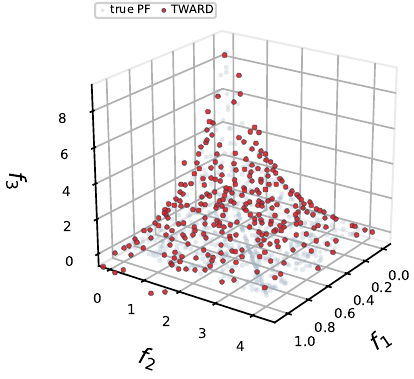}
    \caption{TWARD ($0.108$)}\label{fig:panel-zcat5-ours-evo}
  \end{subfigure}\hfill
  \begin{subfigure}[t]{0.235\linewidth}\centering
    \includegraphics[width=\linewidth,height=0.115\textheight,keepaspectratio]{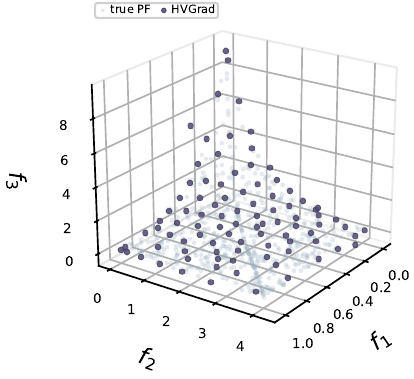}
    \caption{HVGrad ($0.149$)}\label{fig:panel-zcat5-HVGrad}
  \end{subfigure}\hfill
  \begin{subfigure}[t]{0.235\linewidth}\centering
    \includegraphics[width=\linewidth,height=0.115\textheight,keepaspectratio]{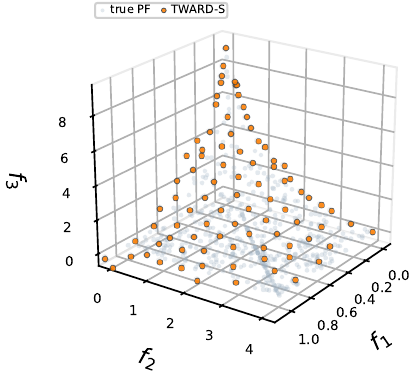}
    \caption{TWARD-S ($0.166$)}\label{fig:panel-zcat5-ours-solver}
  \end{subfigure}\hfill
  \begin{subfigure}[t]{0.235\linewidth}\centering
    \includegraphics[width=\linewidth,height=0.115\textheight,keepaspectratio]{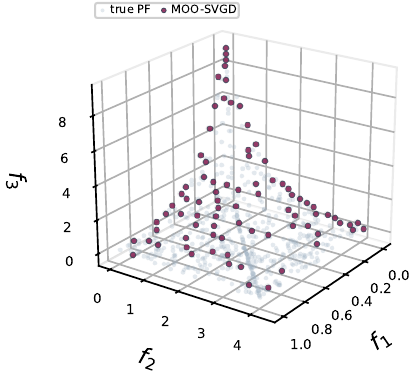}
    \caption{MOO-SVGD ($0.174$)}\label{fig:panel-zcat5-MOO-SVGD}
  \end{subfigure}

  \vspace{0.05em}
  \begin{subfigure}[t]{0.235\linewidth}\centering
    \includegraphics[width=\linewidth,height=0.115\textheight,keepaspectratio]{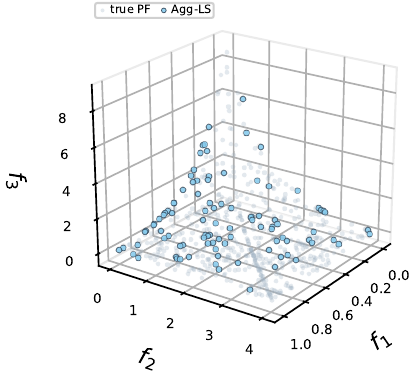}
    \caption{Agg-LS ($0.200$)}\label{fig:panel-zcat5-Agg-LS}
  \end{subfigure}\hfill
  \begin{subfigure}[t]{0.235\linewidth}\centering
    \includegraphics[width=\linewidth,height=0.115\textheight,keepaspectratio]{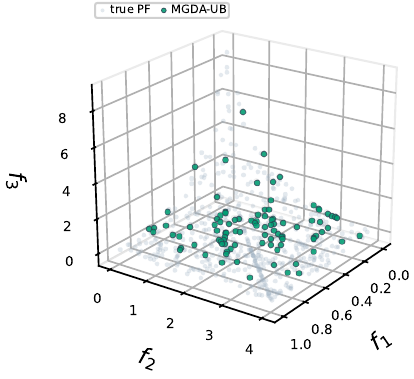}
    \caption{MGDA-UB ($0.211$)}\label{fig:panel-zcat5-MGDA-UB}
  \end{subfigure}\hfill
  \begin{subfigure}[t]{0.235\linewidth}\centering
    \includegraphics[width=\linewidth,height=0.115\textheight,keepaspectratio]{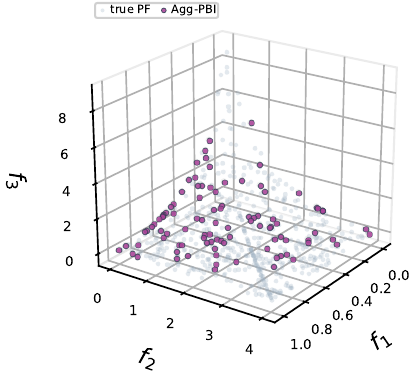}
    \caption{Agg-PBI ($0.231$)}\label{fig:panel-zcat5-Agg-PBI}
  \end{subfigure}\hfill
  \begin{subfigure}[t]{0.235\linewidth}\centering
    \includegraphics[width=\linewidth,height=0.115\textheight,keepaspectratio]{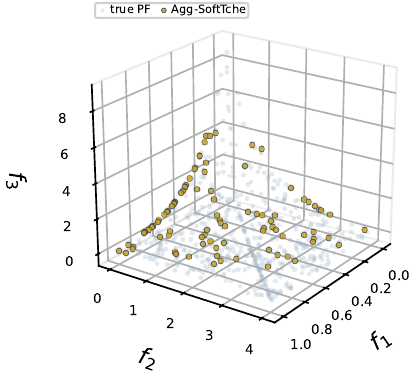}
    \caption{Agg-SoftTche ($0.250$)}\label{fig:panel-zcat5-Agg-SoftTche}
  \end{subfigure}

  \vspace{0.05em}
  \begin{subfigure}[t]{0.235\linewidth}\centering
    \includegraphics[width=\linewidth,height=0.115\textheight,keepaspectratio]{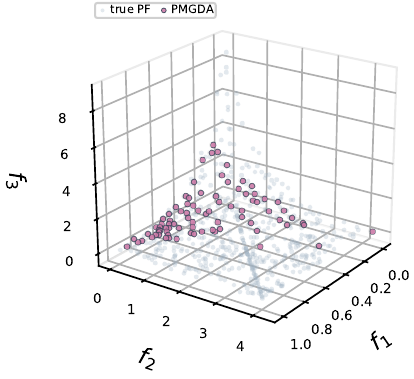}
    \caption{PMGDA ($0.354$)}\label{fig:panel-zcat5-PMGDA}
  \end{subfigure}\hfill
  \begin{subfigure}[t]{0.235\linewidth}\centering
    \includegraphics[width=\linewidth,height=0.115\textheight,keepaspectratio]{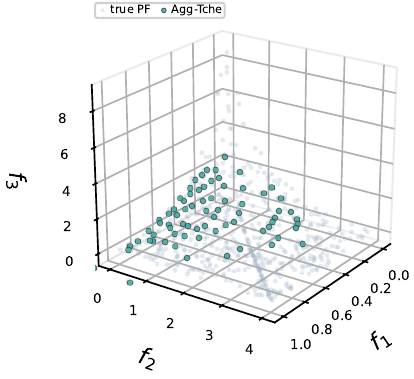}
    \caption{Agg-Tche ($0.380$)}\label{fig:panel-zcat5-Agg-Tche}
  \end{subfigure}\hfill
  \begin{subfigure}[t]{0.235\linewidth}\centering
    \includegraphics[width=\linewidth,height=0.115\textheight,keepaspectratio]{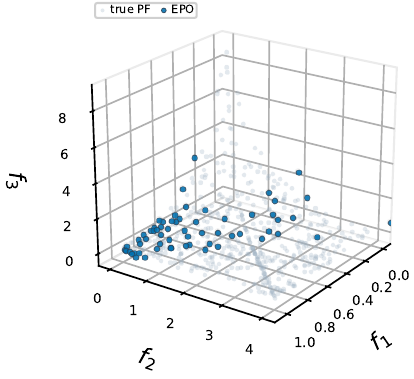}
    \caption{EPO ($0.421$)}\label{fig:panel-zcat5-EPO}
  \end{subfigure}\hfill
  \begin{subfigure}[t]{0.235\linewidth}\centering
    \includegraphics[width=\linewidth,height=0.115\textheight,keepaspectratio]{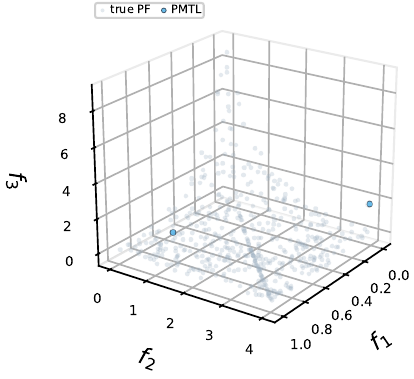}
    \caption{PMTL ($2.499$)}\label{fig:panel-zcat5-PMTL}
  \end{subfigure}

  \caption{ZCAT5: every method (sorted by IGD). }
  \label{fig:fronts_zcat5}
\end{figure}

\begin{figure}[p]
  \centering
  \begin{subfigure}[t]{0.235\linewidth}\centering
    \includegraphics[width=\linewidth,height=0.115\textheight,keepaspectratio]{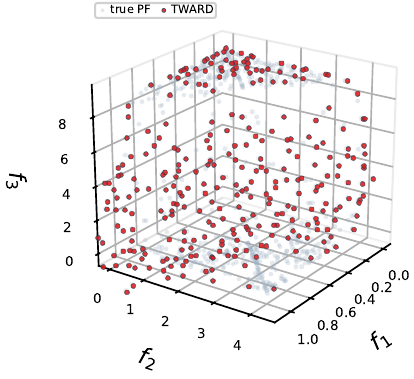}
    \caption{TWARD ($0.144$)}\label{fig:panel-zcat6-ours-evo}
  \end{subfigure}\hfill
  \begin{subfigure}[t]{0.235\linewidth}\centering
    \includegraphics[width=\linewidth,height=0.115\textheight,keepaspectratio]{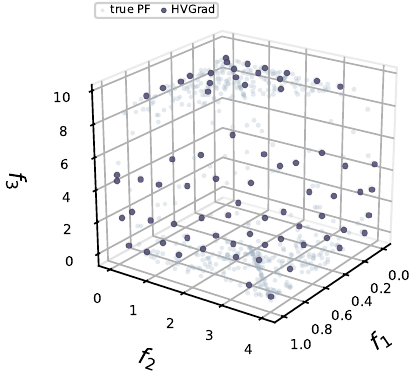}
    \caption{HVGrad ($0.222$)}\label{fig:panel-zcat6-HVGrad}
  \end{subfigure}\hfill
  \begin{subfigure}[t]{0.235\linewidth}\centering
    \includegraphics[width=\linewidth,height=0.115\textheight,keepaspectratio]{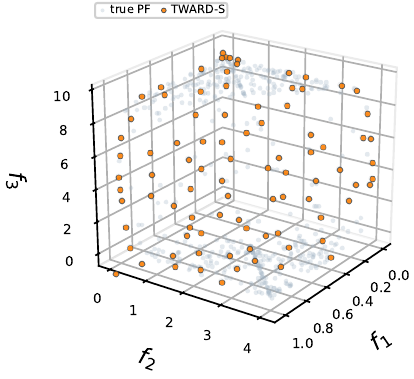}
    \caption{TWARD-S ($0.223$)}\label{fig:panel-zcat6-ours-solver}
  \end{subfigure}\hfill
  \begin{subfigure}[t]{0.235\linewidth}\centering
    \includegraphics[width=\linewidth,height=0.115\textheight,keepaspectratio]{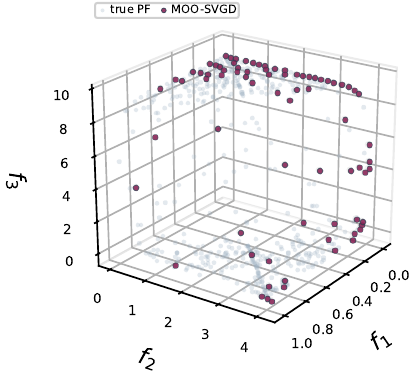}
    \caption{MOO-SVGD ($0.285$)}\label{fig:panel-zcat6-MOO-SVGD}
  \end{subfigure}

  \vspace{0.05em}
  \begin{subfigure}[t]{0.235\linewidth}\centering
    \includegraphics[width=\linewidth,height=0.115\textheight,keepaspectratio]{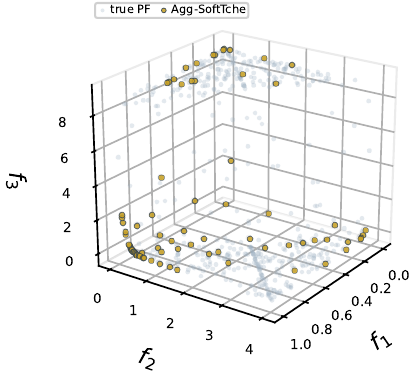}
    \caption{Agg-SoftTche ($0.328$)}\label{fig:panel-zcat6-Agg-SoftTche}
  \end{subfigure}\hfill
  \begin{subfigure}[t]{0.235\linewidth}\centering
    \includegraphics[width=\linewidth,height=0.115\textheight,keepaspectratio]{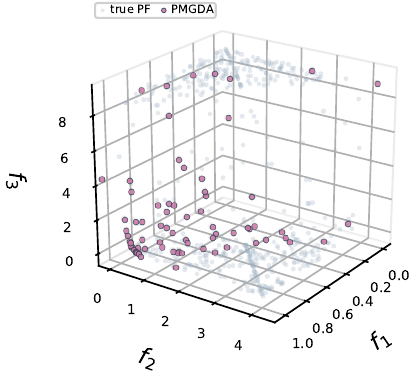}
    \caption{PMGDA ($0.366$)}\label{fig:panel-zcat6-PMGDA}
  \end{subfigure}\hfill
  \begin{subfigure}[t]{0.235\linewidth}\centering
    \includegraphics[width=\linewidth,height=0.115\textheight,keepaspectratio]{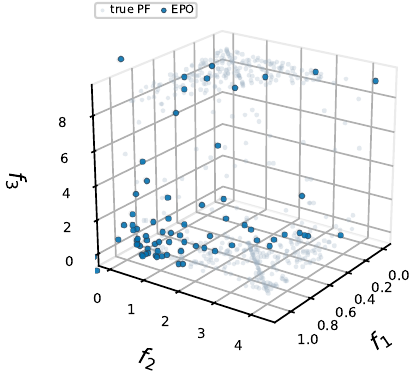}
    \caption{EPO ($0.382$)}\label{fig:panel-zcat6-EPO}
  \end{subfigure}\hfill
  \begin{subfigure}[t]{0.235\linewidth}\centering
    \includegraphics[width=\linewidth,height=0.115\textheight,keepaspectratio]{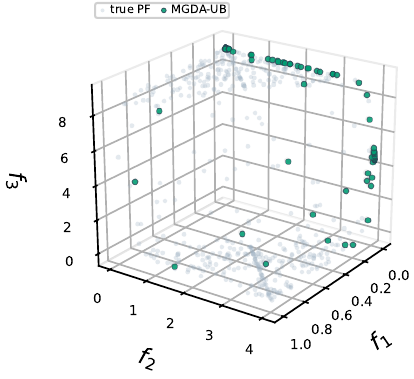}
    \caption{MGDA-UB ($0.422$)}\label{fig:panel-zcat6-MGDA-UB}
  \end{subfigure}

  \vspace{0.05em}
  \begin{subfigure}[t]{0.235\linewidth}\centering
    \includegraphics[width=\linewidth,height=0.115\textheight,keepaspectratio]{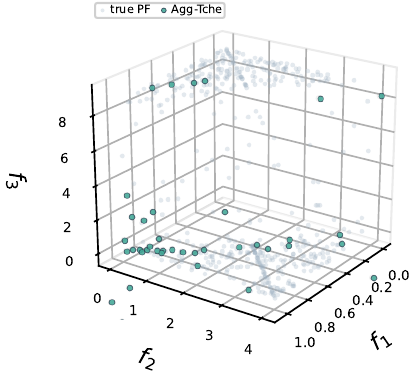}
    \caption{Agg-Tche ($0.537$)}\label{fig:panel-zcat6-Agg-Tche}
  \end{subfigure}\hfill
  \begin{subfigure}[t]{0.235\linewidth}\centering
    \includegraphics[width=\linewidth,height=0.115\textheight,keepaspectratio]{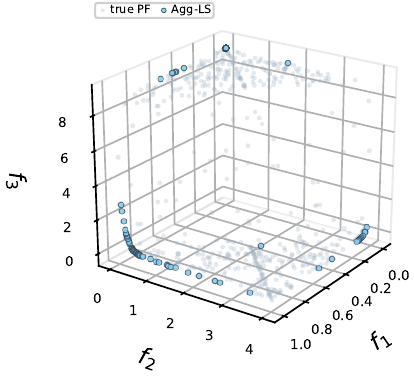}
    \caption{Agg-LS ($0.575$)}\label{fig:panel-zcat6-Agg-LS}
  \end{subfigure}\hfill
  \begin{subfigure}[t]{0.235\linewidth}\centering
    \includegraphics[width=\linewidth,height=0.115\textheight,keepaspectratio]{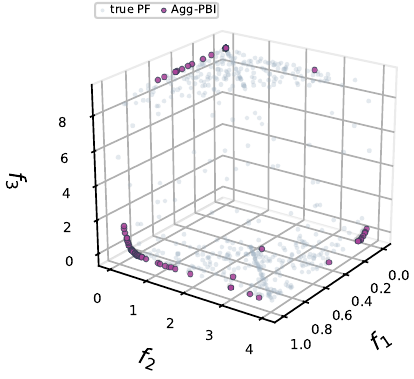}
    \caption{Agg-PBI ($0.611$)}\label{fig:panel-zcat6-Agg-PBI}
  \end{subfigure}\hfill
  \begin{subfigure}[t]{0.235\linewidth}\centering
    \includegraphics[width=\linewidth,height=0.115\textheight,keepaspectratio]{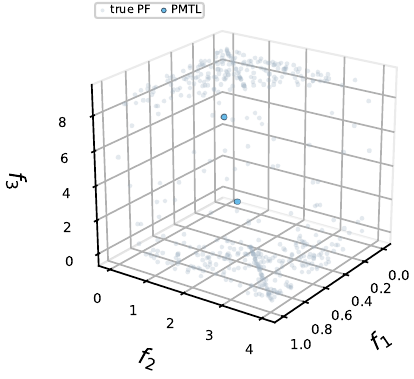}
    \caption{PMTL ($2.512$)}\label{fig:panel-zcat6-PMTL}
  \end{subfigure}

  \caption{ZCAT6: every method (sorted by IGD).}
  \label{fig:fronts_zcat6}
\end{figure}

\begin{figure}[p]
  \centering
  \begin{subfigure}[t]{0.235\linewidth}\centering
    \includegraphics[width=\linewidth,height=0.115\textheight,keepaspectratio]{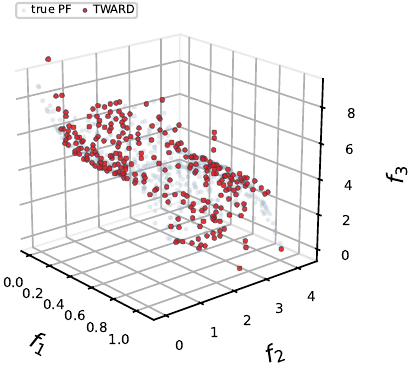}
    \caption{TWARD ($0.150$)}\label{fig:panel-zcat7-ours-evo}
  \end{subfigure}\hfill
  \begin{subfigure}[t]{0.235\linewidth}\centering
    \includegraphics[width=\linewidth,height=0.115\textheight,keepaspectratio]{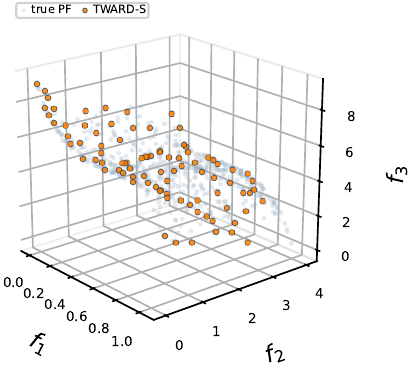}
    \caption{TWARD-S ($0.219$)}\label{fig:panel-zcat7-ours-solver}
  \end{subfigure}\hfill
  \begin{subfigure}[t]{0.235\linewidth}\centering
    \includegraphics[width=\linewidth,height=0.115\textheight,keepaspectratio]{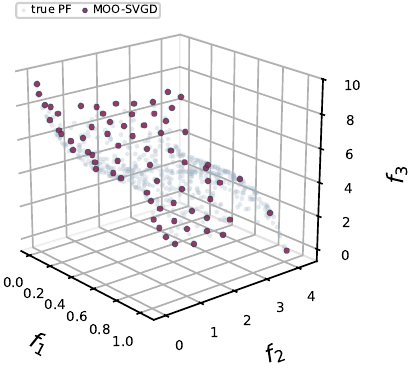}
    \caption{MOO-SVGD ($0.267$)}\label{fig:panel-zcat7-MOO-SVGD}
  \end{subfigure}\hfill
  \begin{subfigure}[t]{0.235\linewidth}\centering
    \includegraphics[width=\linewidth,height=0.115\textheight,keepaspectratio]{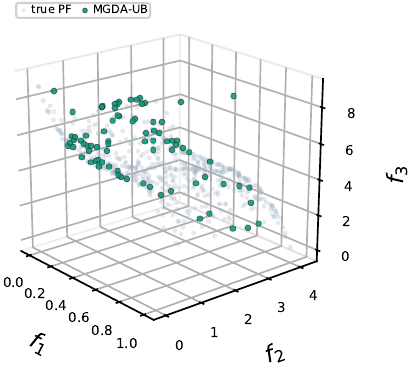}
    \caption{MGDA-UB ($0.316$)}\label{fig:panel-zcat7-MGDA-UB}
  \end{subfigure}

  \vspace{0.05em}
  \begin{subfigure}[t]{0.235\linewidth}\centering
    \includegraphics[width=\linewidth,height=0.115\textheight,keepaspectratio]{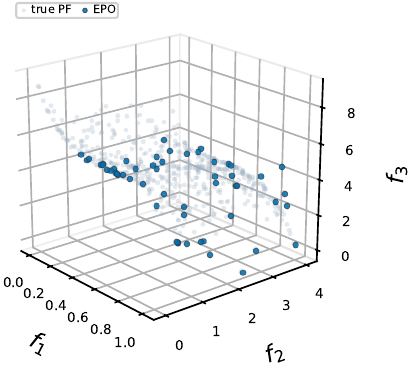}
    \caption{EPO ($0.363$)}\label{fig:panel-zcat7-EPO}
  \end{subfigure}\hfill
  \begin{subfigure}[t]{0.235\linewidth}\centering
    \includegraphics[width=\linewidth,height=0.115\textheight,keepaspectratio]{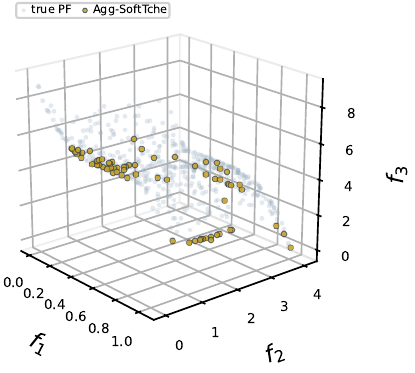}
    \caption{Agg-SoftTche ($0.382$)}\label{fig:panel-zcat7-Agg-SoftTche}
  \end{subfigure}\hfill
  \begin{subfigure}[t]{0.235\linewidth}\centering
    \includegraphics[width=\linewidth,height=0.115\textheight,keepaspectratio]{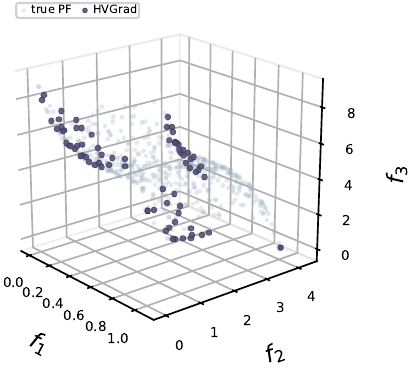}
    \caption{HVGrad ($0.400$)}\label{fig:panel-zcat7-HVGrad}
  \end{subfigure}\hfill
  \begin{subfigure}[t]{0.235\linewidth}\centering
    \includegraphics[width=\linewidth,height=0.115\textheight,keepaspectratio]{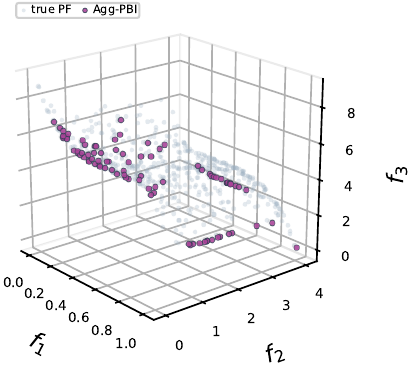}
    \caption{Agg-PBI ($0.433$)}\label{fig:panel-zcat7-Agg-PBI}
  \end{subfigure}

  \vspace{0.05em}
  \begin{subfigure}[t]{0.235\linewidth}\centering
    \includegraphics[width=\linewidth,height=0.115\textheight,keepaspectratio]{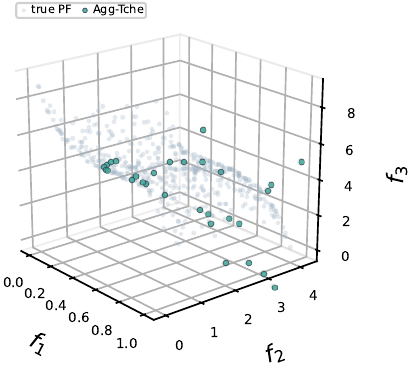}
    \caption{Agg-Tche ($0.464$)}\label{fig:panel-zcat7-Agg-Tche}
  \end{subfigure}\hfill
  \begin{subfigure}[t]{0.235\linewidth}\centering
    \includegraphics[width=\linewidth,height=0.115\textheight,keepaspectratio]{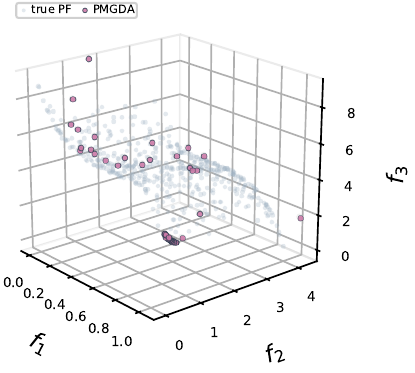}
    \caption{PMGDA ($0.476$)}\label{fig:panel-zcat7-PMGDA}
  \end{subfigure}\hfill
  \begin{subfigure}[t]{0.235\linewidth}\centering
    \includegraphics[width=\linewidth,height=0.115\textheight,keepaspectratio]{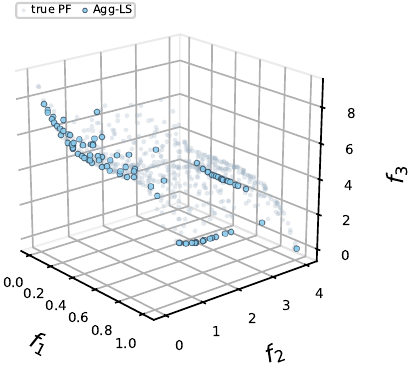}
    \caption{Agg-LS ($0.492$)}\label{fig:panel-zcat7-Agg-LS}
  \end{subfigure}\hfill
  \begin{subfigure}[t]{0.235\linewidth}\centering
    \includegraphics[width=\linewidth,height=0.115\textheight,keepaspectratio]{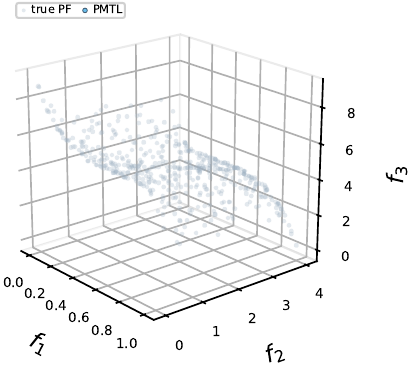}
    \caption{PMTL ($2.439$)}\label{fig:panel-zcat7-PMTL}
  \end{subfigure}

  \caption{ZCAT7: every method (sorted by IGD). }
  \label{fig:fronts_zcat7}
\end{figure}

\begin{figure}[p]
  \centering
  \begin{subfigure}[t]{0.235\linewidth}\centering
    \includegraphics[width=\linewidth,height=0.115\textheight,keepaspectratio]{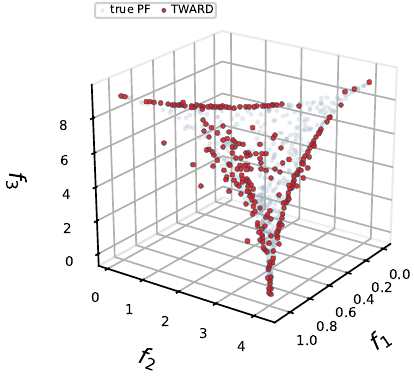}
    \caption{TWARD ($0.123$)}\label{fig:panel-zcat8-ours-evo}
  \end{subfigure}\hfill
  \begin{subfigure}[t]{0.235\linewidth}\centering
    \includegraphics[width=\linewidth,height=0.115\textheight,keepaspectratio]{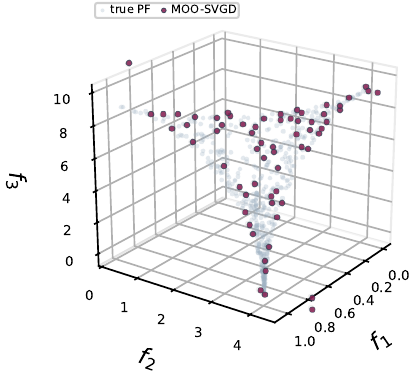}
    \caption{MOO-SVGD ($0.208$)}\label{fig:panel-zcat8-MOO-SVGD}
  \end{subfigure}\hfill
  \begin{subfigure}[t]{0.235\linewidth}\centering
    \includegraphics[width=\linewidth,height=0.115\textheight,keepaspectratio]{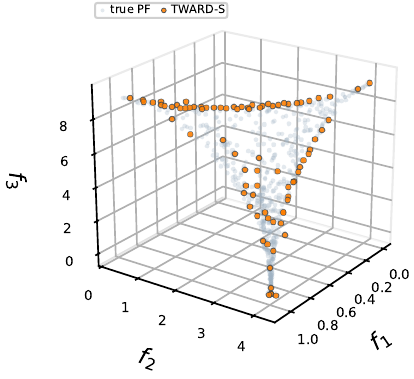}
    \caption{TWARD-S ($0.223$)}\label{fig:panel-zcat8-ours-solver}
  \end{subfigure}\hfill
  \begin{subfigure}[t]{0.235\linewidth}\centering
    \includegraphics[width=\linewidth,height=0.115\textheight,keepaspectratio]{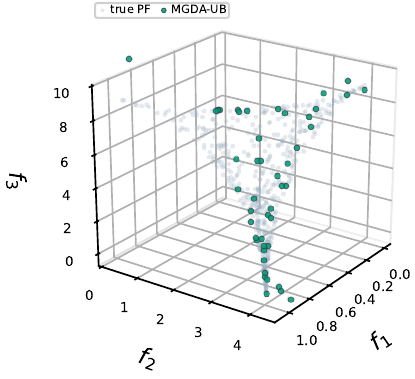}
    \caption{MGDA-UB ($0.287$)}\label{fig:panel-zcat8-MGDA-UB}
  \end{subfigure}

  \vspace{0.05em}
  \begin{subfigure}[t]{0.235\linewidth}\centering
    \includegraphics[width=\linewidth,height=0.115\textheight,keepaspectratio]{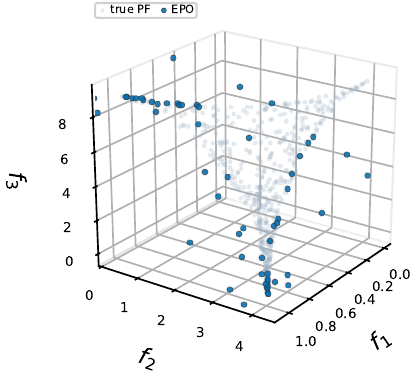}
    \caption{EPO ($0.356$)}\label{fig:panel-zcat8-EPO}
  \end{subfigure}\hfill
  \begin{subfigure}[t]{0.235\linewidth}\centering
    \includegraphics[width=\linewidth,height=0.115\textheight,keepaspectratio]{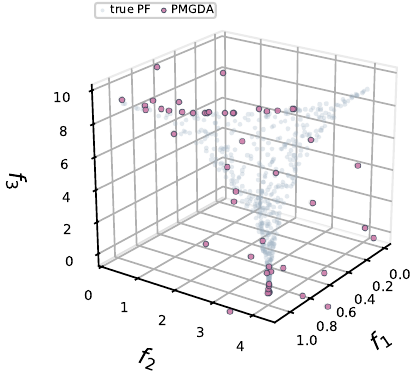}
    \caption{PMGDA ($0.384$)}\label{fig:panel-zcat8-PMGDA}
  \end{subfigure}\hfill
  \begin{subfigure}[t]{0.235\linewidth}\centering
    \includegraphics[width=\linewidth,height=0.115\textheight,keepaspectratio]{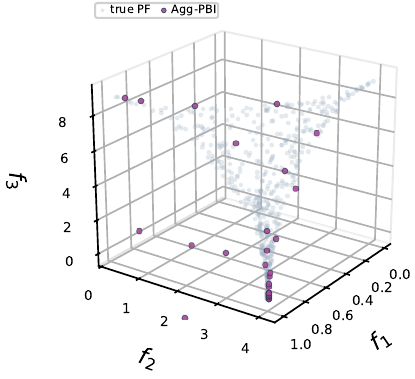}
    \caption{Agg-PBI ($0.415$)}\label{fig:panel-zcat8-Agg-PBI}
  \end{subfigure}\hfill
  \begin{subfigure}[t]{0.235\linewidth}\centering
    \includegraphics[width=\linewidth,height=0.115\textheight,keepaspectratio]{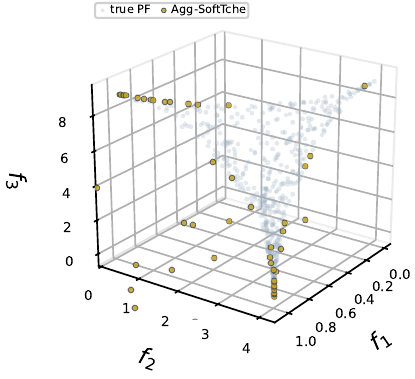}
    \caption{Agg-SoftTche ($0.425$)}\label{fig:panel-zcat8-Agg-SoftTche}
  \end{subfigure}

  \vspace{0.05em}
  \begin{subfigure}[t]{0.235\linewidth}\centering
    \includegraphics[width=\linewidth,height=0.115\textheight,keepaspectratio]{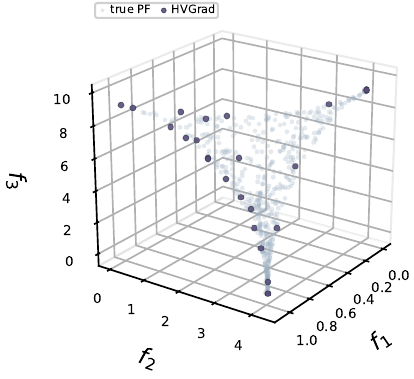}
    \caption{HVGrad ($0.431$)}\label{fig:panel-zcat8-HVGrad}
  \end{subfigure}\hfill
  \begin{subfigure}[t]{0.235\linewidth}\centering
    \includegraphics[width=\linewidth,height=0.115\textheight,keepaspectratio]{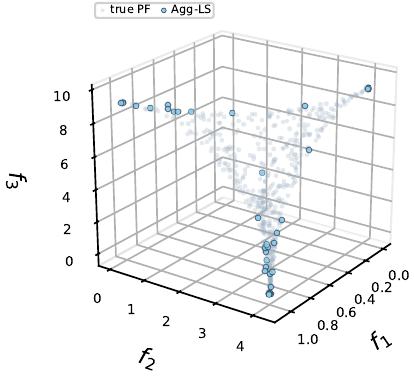}
    \caption{Agg-LS ($0.444$)}\label{fig:panel-zcat8-Agg-LS}
  \end{subfigure}\hfill
  \begin{subfigure}[t]{0.235\linewidth}\centering
    \includegraphics[width=\linewidth,height=0.115\textheight,keepaspectratio]{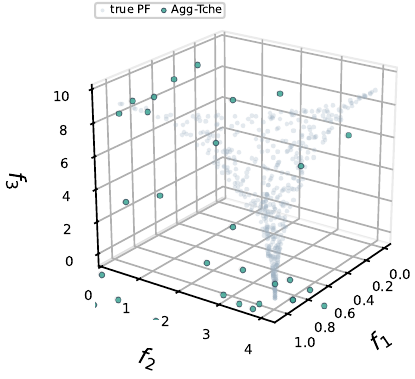}
    \caption{Agg-Tche ($0.586$)}\label{fig:panel-zcat8-Agg-Tche}
  \end{subfigure}\hfill
  \begin{subfigure}[t]{0.235\linewidth}\centering
    \includegraphics[width=\linewidth,height=0.115\textheight,keepaspectratio]{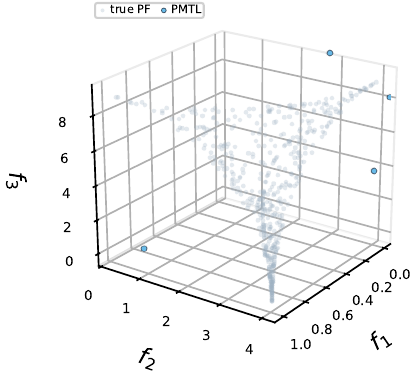}
    \caption{PMTL ($2.192$)}\label{fig:panel-zcat8-PMTL}
  \end{subfigure}

  \caption{ZCAT8: every method (sorted by IGD). }
  \label{fig:fronts_zcat8}
\end{figure}

\begin{figure}[p]
  \centering
  \begin{subfigure}[t]{0.235\linewidth}\centering
    \includegraphics[width=\linewidth,height=0.115\textheight,keepaspectratio]{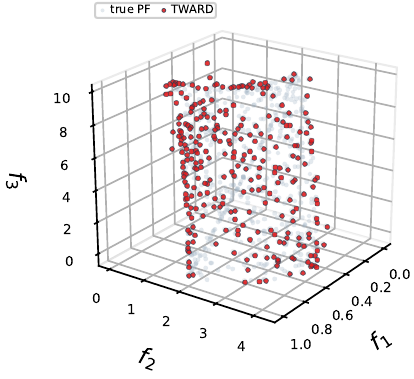}
    \caption{TWARD ($0.150$)}\label{fig:panel-zcat9-ours-evo}
  \end{subfigure}\hfill
  \begin{subfigure}[t]{0.235\linewidth}\centering
    \includegraphics[width=\linewidth,height=0.115\textheight,keepaspectratio]{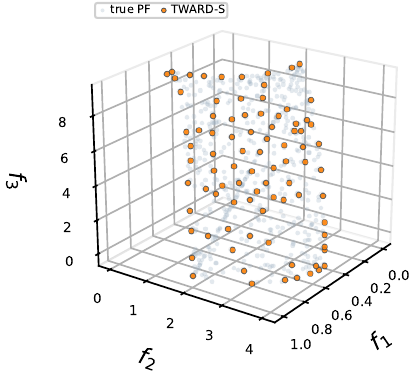}
    \caption{TWARD-S ($0.240$)}\label{fig:panel-zcat9-ours-solver}
  \end{subfigure}\hfill
  \begin{subfigure}[t]{0.235\linewidth}\centering
    \includegraphics[width=\linewidth,height=0.115\textheight,keepaspectratio]{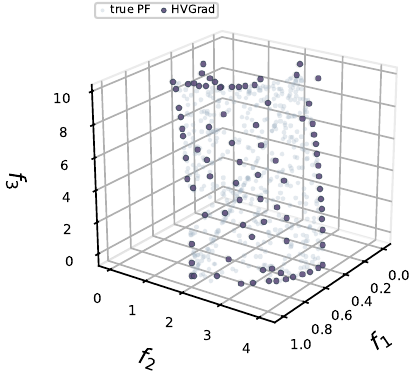}
    \caption{HVGrad ($0.259$)}\label{fig:panel-zcat9-HVGrad}
  \end{subfigure}\hfill
  \begin{subfigure}[t]{0.235\linewidth}\centering
    \includegraphics[width=\linewidth,height=0.115\textheight,keepaspectratio]{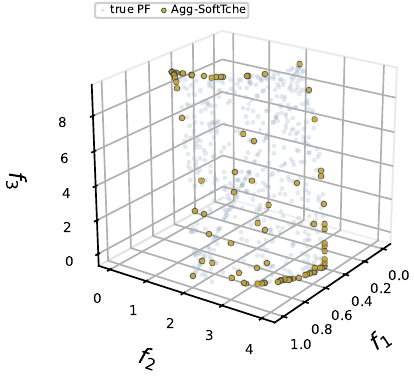}
    \caption{Agg-SoftTche ($0.374$)}\label{fig:panel-zcat9-Agg-SoftTche}
  \end{subfigure}

  \vspace{0.05em}
  \begin{subfigure}[t]{0.235\linewidth}\centering
    \includegraphics[width=\linewidth,height=0.115\textheight,keepaspectratio]{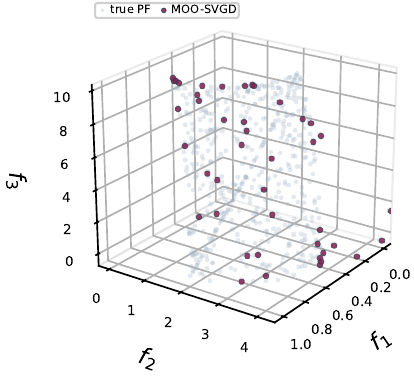}
    \caption{MOO-SVGD ($0.424$)}\label{fig:panel-zcat9-MOO-SVGD}
  \end{subfigure}\hfill
  \begin{subfigure}[t]{0.235\linewidth}\centering
    \includegraphics[width=\linewidth,height=0.115\textheight,keepaspectratio]{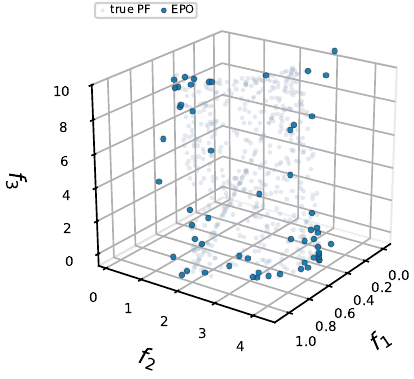}
    \caption{EPO ($0.469$)}\label{fig:panel-zcat9-EPO}
  \end{subfigure}\hfill
  \begin{subfigure}[t]{0.235\linewidth}\centering
    \includegraphics[width=\linewidth,height=0.115\textheight,keepaspectratio]{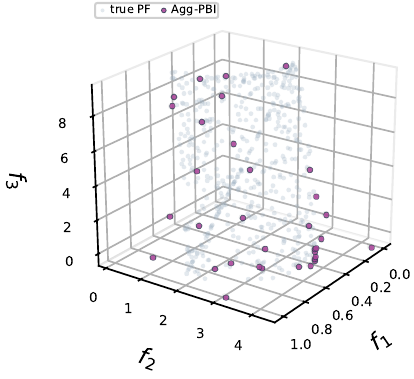}
    \caption{Agg-PBI ($0.487$)}\label{fig:panel-zcat9-Agg-PBI}
  \end{subfigure}\hfill
  \begin{subfigure}[t]{0.235\linewidth}\centering
    \includegraphics[width=\linewidth,height=0.115\textheight,keepaspectratio]{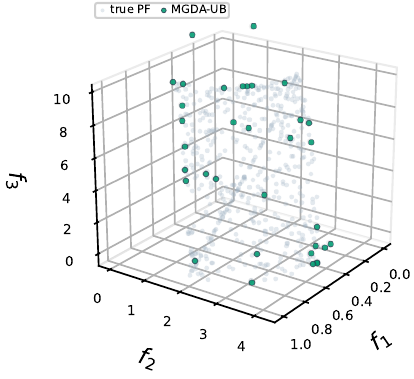}
    \caption{MGDA-UB ($0.508$)}\label{fig:panel-zcat9-MGDA-UB}
  \end{subfigure}

  \vspace{0.05em}
  \begin{subfigure}[t]{0.235\linewidth}\centering
    \includegraphics[width=\linewidth,height=0.115\textheight,keepaspectratio]{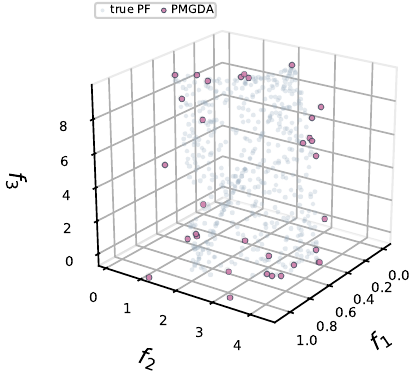}
    \caption{PMGDA ($0.610$)}\label{fig:panel-zcat9-PMGDA}
  \end{subfigure}\hfill
  \begin{subfigure}[t]{0.235\linewidth}\centering
    \includegraphics[width=\linewidth,height=0.115\textheight,keepaspectratio]{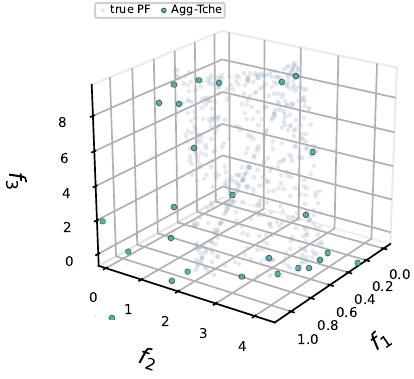}
    \caption{Agg-Tche ($0.630$)}\label{fig:panel-zcat9-Agg-Tche}
  \end{subfigure}\hfill
  \begin{subfigure}[t]{0.235\linewidth}\centering
    \includegraphics[width=\linewidth,height=0.115\textheight,keepaspectratio]{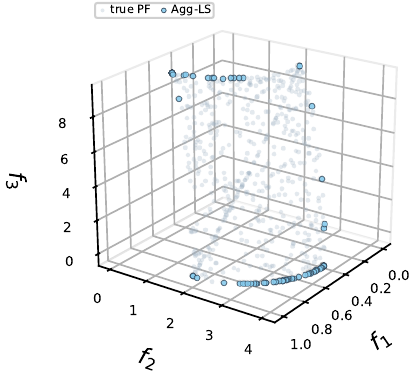}
    \caption{Agg-LS ($0.877$)}\label{fig:panel-zcat9-Agg-LS}
  \end{subfigure}\hfill
  \begin{subfigure}[t]{0.235\linewidth}\centering
    \includegraphics[width=\linewidth,height=0.115\textheight,keepaspectratio]{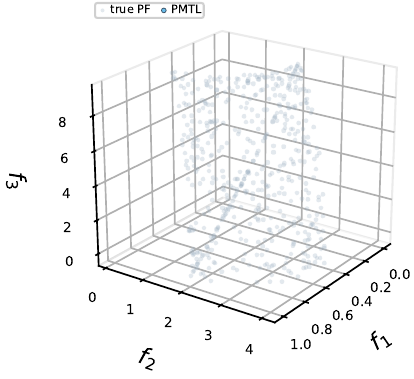}
    \caption{PMTL ($2.588$)}\label{fig:panel-zcat9-PMTL}
  \end{subfigure}

  \caption{ZCAT9: every method (sorted by IGD). }
  \label{fig:fronts_zcat9}
\end{figure}

\begin{figure}[p]
  \centering
  \begin{subfigure}[t]{0.235\linewidth}\centering
    \includegraphics[width=\linewidth,height=0.115\textheight,keepaspectratio]{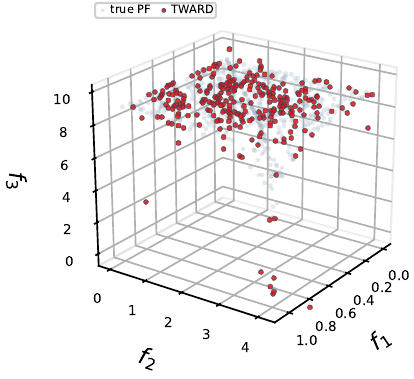}
    \caption{TWARD ($0.091$)}\label{fig:panel-zcat10-ours-evo}
  \end{subfigure}\hfill
  \begin{subfigure}[t]{0.235\linewidth}\centering
    \includegraphics[width=\linewidth,height=0.115\textheight,keepaspectratio]{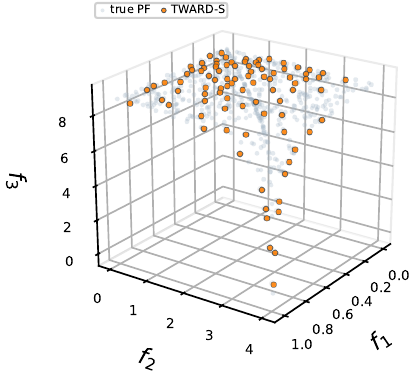}
    \caption{TWARD-S ($0.144$)}\label{fig:panel-zcat10-ours-solver}
  \end{subfigure}\hfill
  \begin{subfigure}[t]{0.235\linewidth}\centering
    \includegraphics[width=\linewidth,height=0.115\textheight,keepaspectratio]{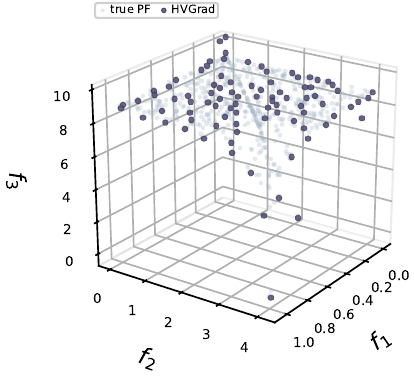}
    \caption{HVGrad ($0.147$)}\label{fig:panel-zcat10-HVGrad}
  \end{subfigure}\hfill
  \begin{subfigure}[t]{0.235\linewidth}\centering
    \includegraphics[width=\linewidth,height=0.115\textheight,keepaspectratio]{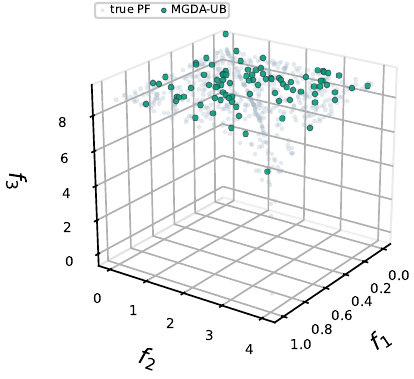}
    \caption{MGDA-UB ($0.170$)}\label{fig:panel-zcat10-MGDA-UB}
  \end{subfigure}

  \vspace{0.05em}
  \begin{subfigure}[t]{0.235\linewidth}\centering
    \includegraphics[width=\linewidth,height=0.115\textheight,keepaspectratio]{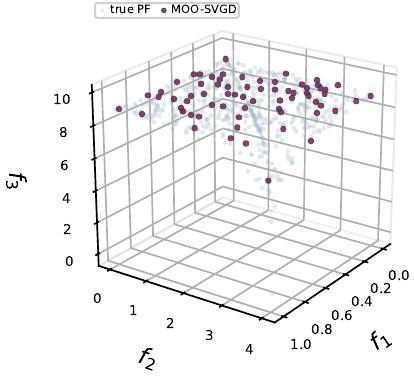}
    \caption{MOO-SVGD ($0.175$)}\label{fig:panel-zcat10-MOO-SVGD}
  \end{subfigure}\hfill
  \begin{subfigure}[t]{0.235\linewidth}\centering
    \includegraphics[width=\linewidth,height=0.115\textheight,keepaspectratio]{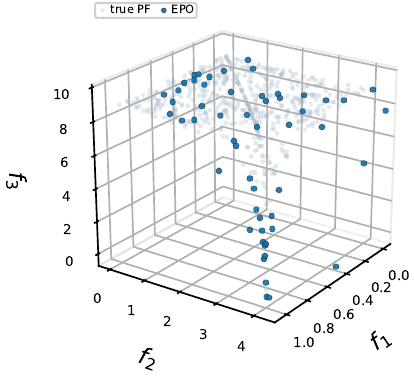}
    \caption{EPO ($0.224$)}\label{fig:panel-zcat10-EPO}
  \end{subfigure}\hfill
  \begin{subfigure}[t]{0.235\linewidth}\centering
    \includegraphics[width=\linewidth,height=0.115\textheight,keepaspectratio]{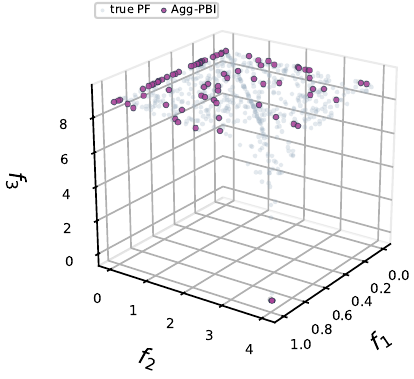}
    \caption{Agg-PBI ($0.230$)}\label{fig:panel-zcat10-Agg-PBI}
  \end{subfigure}\hfill
  \begin{subfigure}[t]{0.235\linewidth}\centering
    \includegraphics[width=\linewidth,height=0.115\textheight,keepaspectratio]{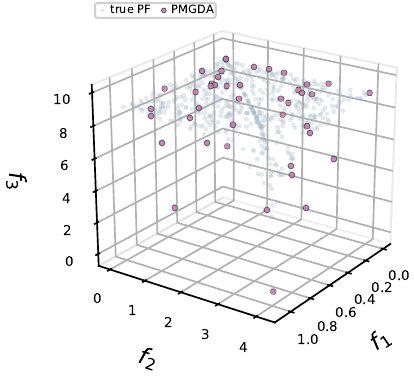}
    \caption{PMGDA ($0.243$)}\label{fig:panel-zcat10-PMGDA}
  \end{subfigure}

  \vspace{0.05em}
  \begin{subfigure}[t]{0.235\linewidth}\centering
    \includegraphics[width=\linewidth,height=0.115\textheight,keepaspectratio]{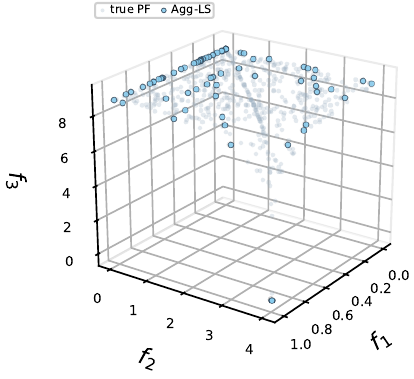}
    \caption{Agg-LS ($0.254$)}\label{fig:panel-zcat10-Agg-LS}
  \end{subfigure}\hfill
  \begin{subfigure}[t]{0.235\linewidth}\centering
    \includegraphics[width=\linewidth,height=0.115\textheight,keepaspectratio]{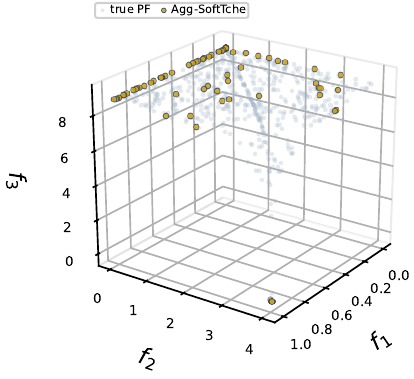}
    \caption{Agg-SoftTche ($0.318$)}\label{fig:panel-zcat10-Agg-SoftTche}
  \end{subfigure}\hfill
  \begin{subfigure}[t]{0.235\linewidth}\centering
    \includegraphics[width=\linewidth,height=0.115\textheight,keepaspectratio]{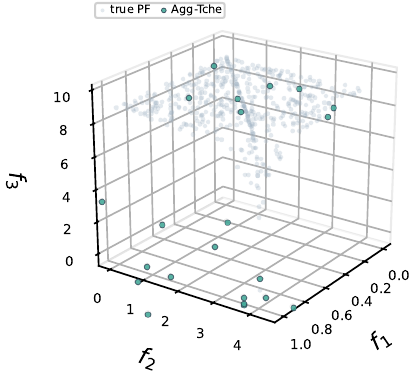}
    \caption{Agg-Tche ($0.492$)}\label{fig:panel-zcat10-Agg-Tche}
  \end{subfigure}\hfill
  \begin{subfigure}[t]{0.235\linewidth}\centering
    \includegraphics[width=\linewidth,height=0.115\textheight,keepaspectratio]{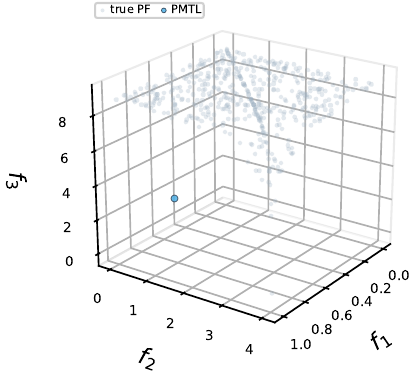}
    \caption{PMTL ($2.499$)}\label{fig:panel-zcat10-PMTL}
  \end{subfigure}

  \caption{ZCAT10: every method (sorted by IGD). }
  \label{fig:fronts_zcat10}
\end{figure}

\begin{figure}[p]
  \centering
  \begin{subfigure}[t]{0.235\linewidth}\centering
    \includegraphics[width=\linewidth,height=0.115\textheight,keepaspectratio]{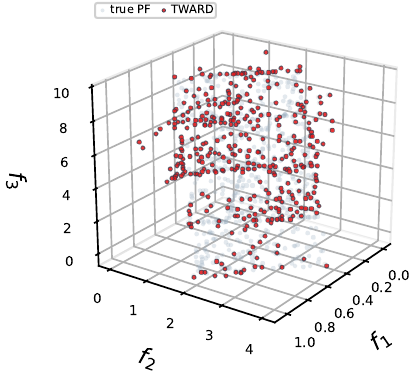}
    \caption{TWARD ($0.156$)}\label{fig:panel-zcat11-ours-evo}
  \end{subfigure}\hfill
  \begin{subfigure}[t]{0.235\linewidth}\centering
    \includegraphics[width=\linewidth,height=0.115\textheight,keepaspectratio]{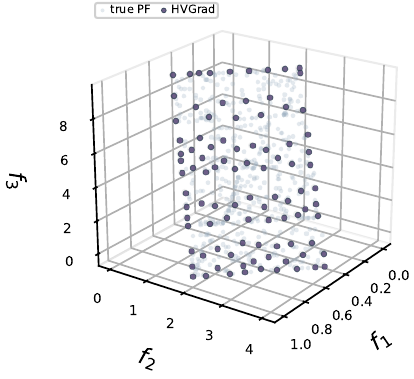}
    \caption{HVGrad ($0.227$)}\label{fig:panel-zcat11-HVGrad}
  \end{subfigure}\hfill
  \begin{subfigure}[t]{0.235\linewidth}\centering
    \includegraphics[width=\linewidth,height=0.115\textheight,keepaspectratio]{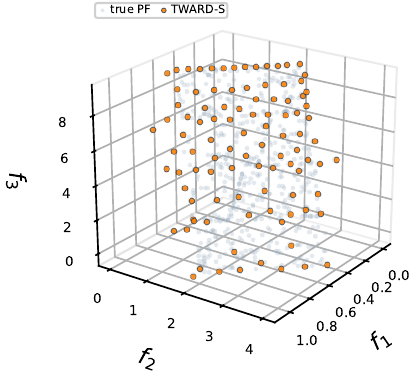}
    \caption{TWARD-S ($0.239$)}\label{fig:panel-zcat11-ours-solver}
  \end{subfigure}\hfill
  \begin{subfigure}[t]{0.235\linewidth}\centering
    \includegraphics[width=\linewidth,height=0.115\textheight,keepaspectratio]{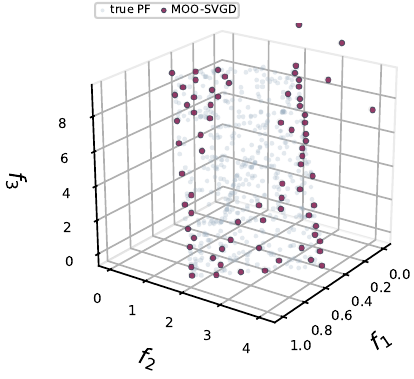}
    \caption{MOO-SVGD ($0.320$)}\label{fig:panel-zcat11-MOO-SVGD}
  \end{subfigure}

  \vspace{0.05em}
  \begin{subfigure}[t]{0.235\linewidth}\centering
    \includegraphics[width=\linewidth,height=0.115\textheight,keepaspectratio]{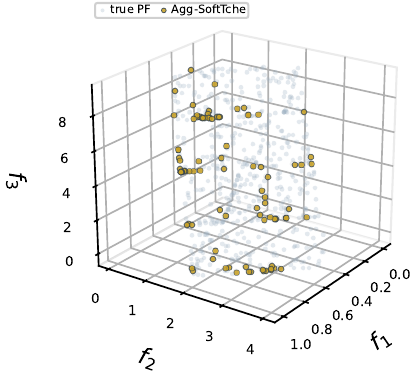}
    \caption{Agg-SoftTche ($0.373$)}\label{fig:panel-zcat11-Agg-SoftTche}
  \end{subfigure}\hfill
  \begin{subfigure}[t]{0.235\linewidth}\centering
    \includegraphics[width=\linewidth,height=0.115\textheight,keepaspectratio]{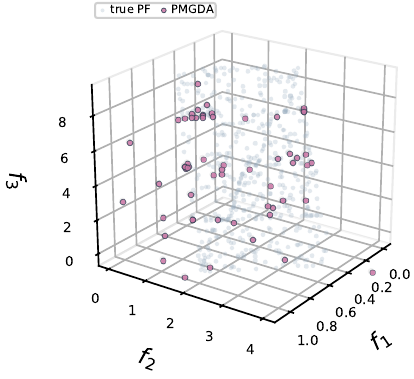}
    \caption{PMGDA ($0.436$)}\label{fig:panel-zcat11-PMGDA}
  \end{subfigure}\hfill
  \begin{subfigure}[t]{0.235\linewidth}\centering
    \includegraphics[width=\linewidth,height=0.115\textheight,keepaspectratio]{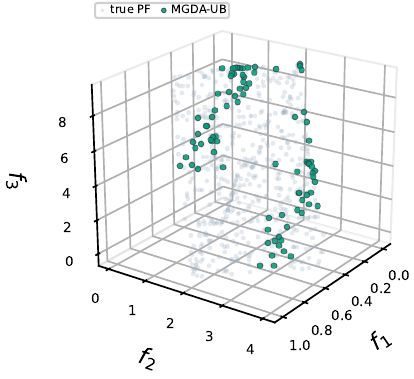}
    \caption{MGDA-UB ($0.440$)}\label{fig:panel-zcat11-MGDA-UB}
  \end{subfigure}\hfill
  \begin{subfigure}[t]{0.235\linewidth}\centering
    \includegraphics[width=\linewidth,height=0.115\textheight,keepaspectratio]{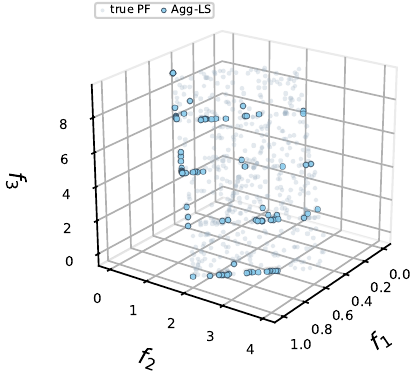}
    \caption{Agg-LS ($0.461$)}\label{fig:panel-zcat11-Agg-LS}
  \end{subfigure}

  \vspace{0.05em}
  \begin{subfigure}[t]{0.235\linewidth}\centering
    \includegraphics[width=\linewidth,height=0.115\textheight,keepaspectratio]{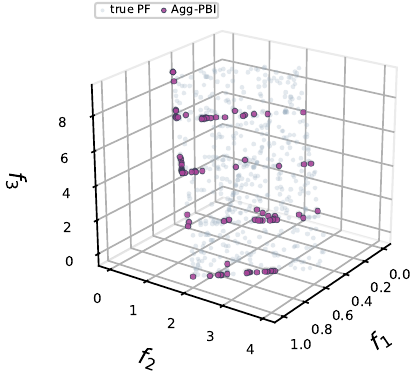}
    \caption{Agg-PBI ($0.488$)}\label{fig:panel-zcat11-Agg-PBI}
  \end{subfigure}\hfill
  \begin{subfigure}[t]{0.235\linewidth}\centering
    \includegraphics[width=\linewidth,height=0.115\textheight,keepaspectratio]{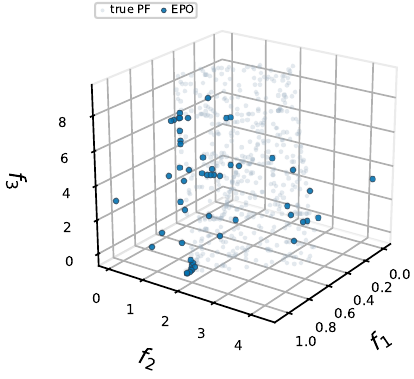}
    \caption{EPO ($0.539$)}\label{fig:panel-zcat11-EPO}
  \end{subfigure}\hfill
  \begin{subfigure}[t]{0.235\linewidth}\centering
    \includegraphics[width=\linewidth,height=0.115\textheight,keepaspectratio]{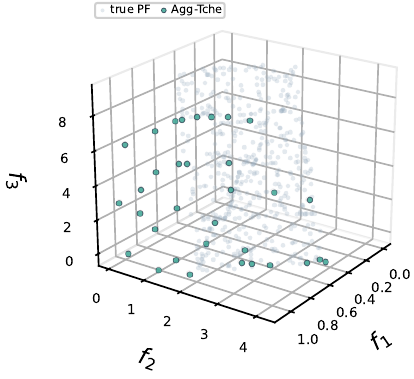}
    \caption{Agg-Tche ($0.671$)}\label{fig:panel-zcat11-Agg-Tche}
  \end{subfigure}\hfill
  \begin{subfigure}[t]{0.235\linewidth}\centering
    \includegraphics[width=\linewidth,height=0.115\textheight,keepaspectratio]{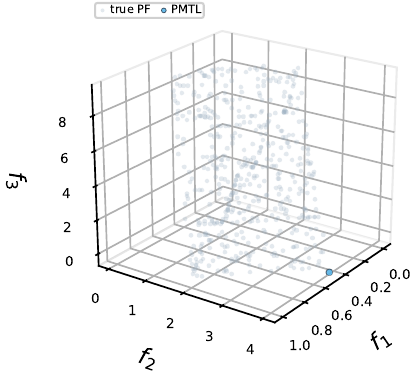}
    \caption{PMTL ($2.478$)}\label{fig:panel-zcat11-PMTL}
  \end{subfigure}

  \caption{ZCAT11: every method (sorted by IGD). }
  \label{fig:fronts_zcat11}
\end{figure}

\begin{figure}[p]
  \centering
  \begin{subfigure}[t]{0.235\linewidth}\centering
    \includegraphics[width=\linewidth,height=0.115\textheight,keepaspectratio]{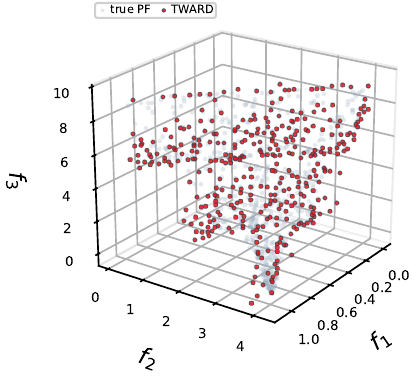}
    \caption{TWARD ($0.130$)}\label{fig:panel-zcat12-ours-evo}
  \end{subfigure}\hfill
  \begin{subfigure}[t]{0.235\linewidth}\centering
    \includegraphics[width=\linewidth,height=0.115\textheight,keepaspectratio]{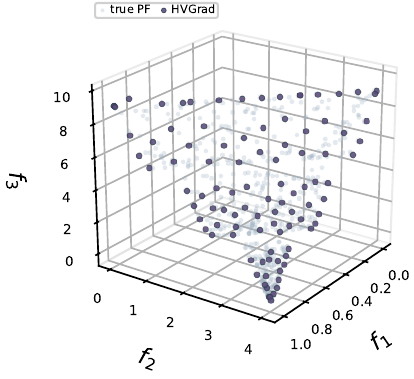}
    \caption{HVGrad ($0.198$)}\label{fig:panel-zcat12-HVGrad}
  \end{subfigure}\hfill
  \begin{subfigure}[t]{0.235\linewidth}\centering
    \includegraphics[width=\linewidth,height=0.115\textheight,keepaspectratio]{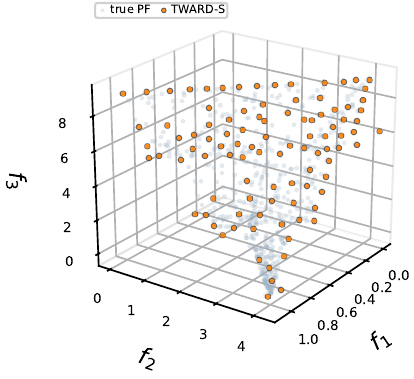}
    \caption{TWARD-S ($0.219$)}\label{fig:panel-zcat12-ours-solver}
  \end{subfigure}\hfill
  \begin{subfigure}[t]{0.235\linewidth}\centering
    \includegraphics[width=\linewidth,height=0.115\textheight,keepaspectratio]{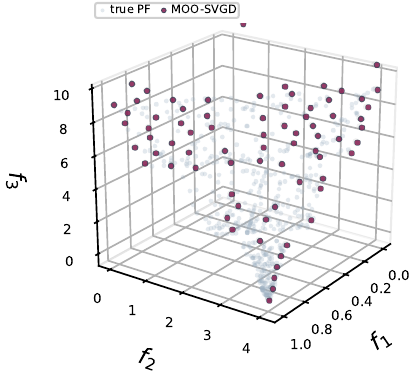}
    \caption{MOO-SVGD ($0.250$)}\label{fig:panel-zcat12-MOO-SVGD}
  \end{subfigure}

  \vspace{0.05em}
  \begin{subfigure}[t]{0.235\linewidth}\centering
    \includegraphics[width=\linewidth,height=0.115\textheight,keepaspectratio]{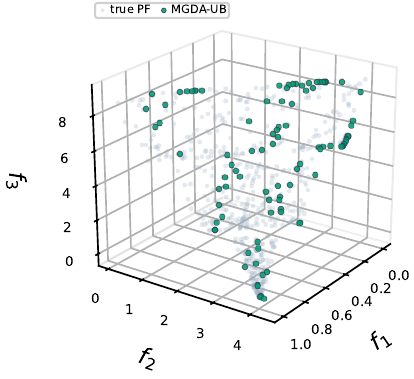}
    \caption{MGDA-UB ($0.266$)}\label{fig:panel-zcat12-MGDA-UB}
  \end{subfigure}\hfill
  \begin{subfigure}[t]{0.235\linewidth}\centering
    \includegraphics[width=\linewidth,height=0.115\textheight,keepaspectratio]{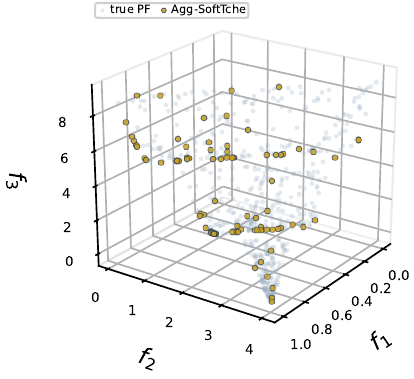}
    \caption{Agg-SoftTche ($0.324$)}\label{fig:panel-zcat12-Agg-SoftTche}
  \end{subfigure}\hfill
  \begin{subfigure}[t]{0.235\linewidth}\centering
    \includegraphics[width=\linewidth,height=0.115\textheight,keepaspectratio]{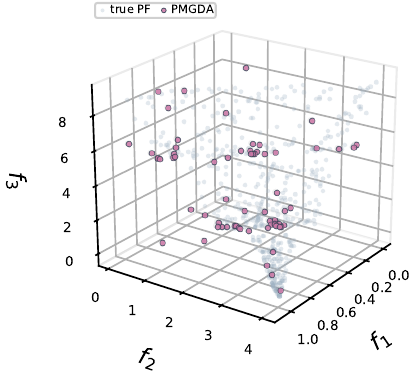}
    \caption{PMGDA ($0.350$)}\label{fig:panel-zcat12-PMGDA}
  \end{subfigure}\hfill
  \begin{subfigure}[t]{0.235\linewidth}\centering
    \includegraphics[width=\linewidth,height=0.115\textheight,keepaspectratio]{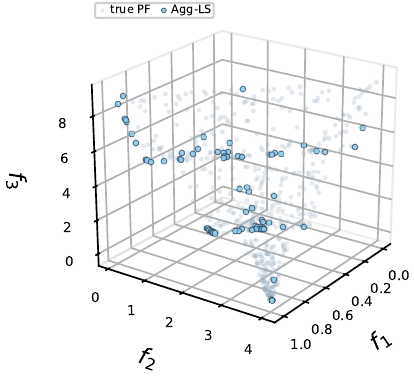}
    \caption{Agg-LS ($0.425$)}\label{fig:panel-zcat12-Agg-LS}
  \end{subfigure}

  \vspace{0.05em}
  \begin{subfigure}[t]{0.235\linewidth}\centering
    \includegraphics[width=\linewidth,height=0.115\textheight,keepaspectratio]{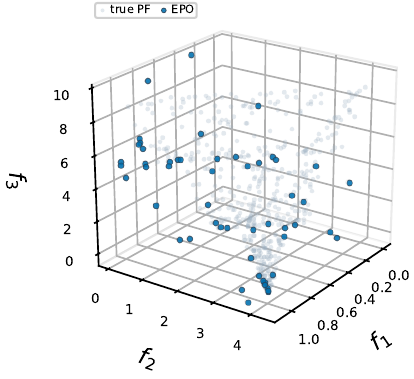}
    \caption{EPO ($0.446$)}\label{fig:panel-zcat12-EPO}
  \end{subfigure}\hfill
  \begin{subfigure}[t]{0.235\linewidth}\centering
    \includegraphics[width=\linewidth,height=0.115\textheight,keepaspectratio]{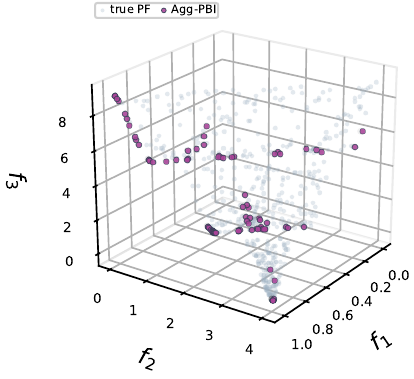}
    \caption{Agg-PBI ($0.456$)}\label{fig:panel-zcat12-Agg-PBI}
  \end{subfigure}\hfill
  \begin{subfigure}[t]{0.235\linewidth}\centering
    \includegraphics[width=\linewidth,height=0.115\textheight,keepaspectratio]{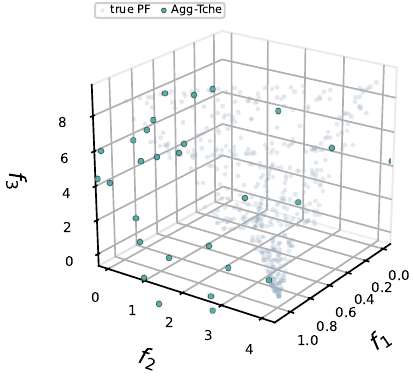}
    \caption{Agg-Tche ($0.612$)}\label{fig:panel-zcat12-Agg-Tche}
  \end{subfigure}\hfill
  \begin{subfigure}[t]{0.235\linewidth}\centering
    \includegraphics[width=\linewidth,height=0.115\textheight,keepaspectratio]{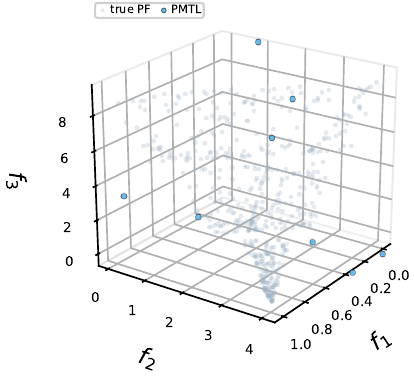}
    \caption{PMTL ($2.533$)}\label{fig:panel-zcat12-PMTL}
  \end{subfigure}

  \caption{ZCAT12: every method (sorted by IGD). }
  \label{fig:fronts_zcat12}
\end{figure}

\begin{figure}[p]
  \centering
  \begin{subfigure}[t]{0.235\linewidth}\centering
    \includegraphics[width=\linewidth,height=0.115\textheight,keepaspectratio]{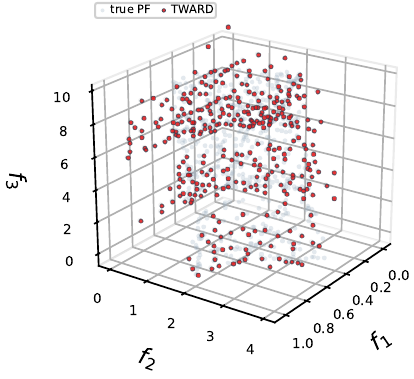}
    \caption{TWARD ($0.139$)}\label{fig:panel-zcat13-ours-evo}
  \end{subfigure}\hfill
  \begin{subfigure}[t]{0.235\linewidth}\centering
    \includegraphics[width=\linewidth,height=0.115\textheight,keepaspectratio]{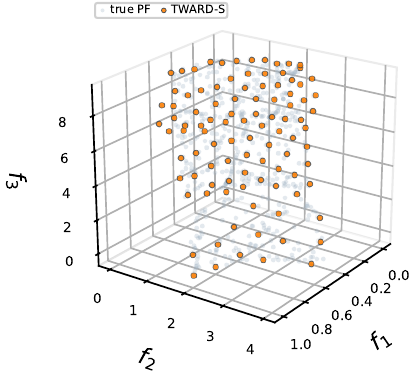}
    \caption{TWARD-S ($0.221$)}\label{fig:panel-zcat13-ours-solver}
  \end{subfigure}\hfill
  \begin{subfigure}[t]{0.235\linewidth}\centering
    \includegraphics[width=\linewidth,height=0.115\textheight,keepaspectratio]{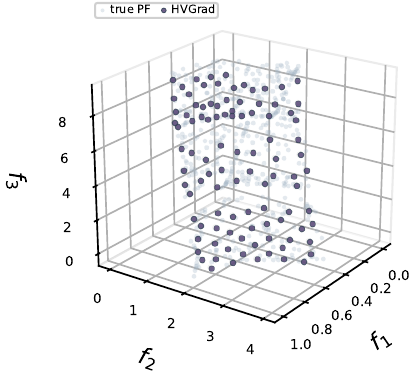}
    \caption{HVGrad ($0.227$)}\label{fig:panel-zcat13-HVGrad}
  \end{subfigure}\hfill
  \begin{subfigure}[t]{0.235\linewidth}\centering
    \includegraphics[width=\linewidth,height=0.115\textheight,keepaspectratio]{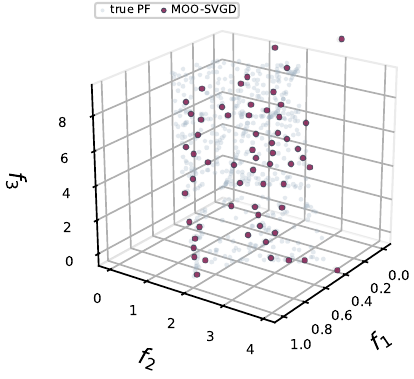}
    \caption{MOO-SVGD ($0.287$)}\label{fig:panel-zcat13-MOO-SVGD}
  \end{subfigure}

  \vspace{0.05em}
  \begin{subfigure}[t]{0.235\linewidth}\centering
    \includegraphics[width=\linewidth,height=0.115\textheight,keepaspectratio]{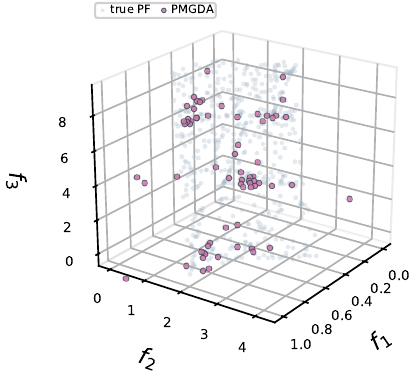}
    \caption{PMGDA ($0.367$)}\label{fig:panel-zcat13-PMGDA}
  \end{subfigure}\hfill
  \begin{subfigure}[t]{0.235\linewidth}\centering
    \includegraphics[width=\linewidth,height=0.115\textheight,keepaspectratio]{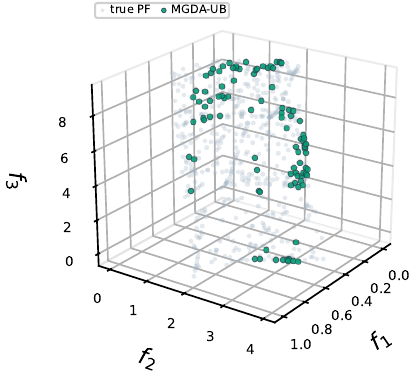}
    \caption{MGDA-UB ($0.405$)}\label{fig:panel-zcat13-MGDA-UB}
  \end{subfigure}\hfill
  \begin{subfigure}[t]{0.235\linewidth}\centering
    \includegraphics[width=\linewidth,height=0.115\textheight,keepaspectratio]{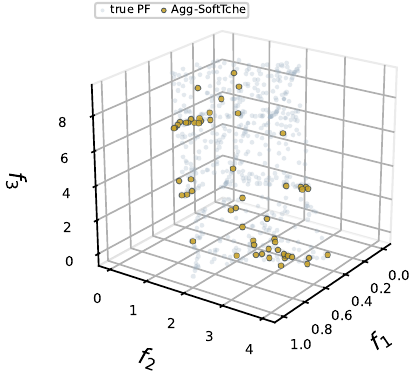}
    \caption{Agg-SoftTche ($0.478$)}\label{fig:panel-zcat13-Agg-SoftTche}
  \end{subfigure}\hfill
  \begin{subfigure}[t]{0.235\linewidth}\centering
    \includegraphics[width=\linewidth,height=0.115\textheight,keepaspectratio]{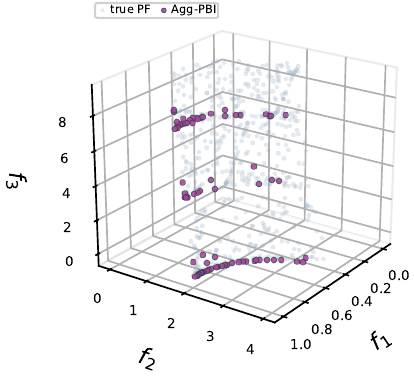}
    \caption{Agg-PBI ($0.698$)}\label{fig:panel-zcat13-Agg-PBI}
  \end{subfigure}

  \vspace{0.05em}
  \begin{subfigure}[t]{0.235\linewidth}\centering
    \includegraphics[width=\linewidth,height=0.115\textheight,keepaspectratio]{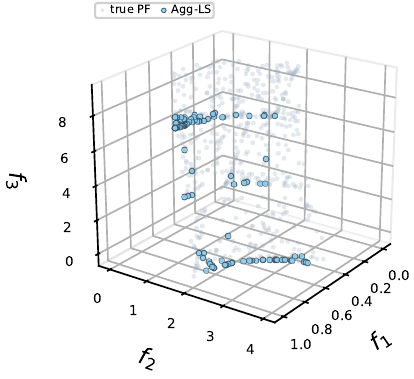}
    \caption{Agg-LS ($0.723$)}\label{fig:panel-zcat13-Agg-LS}
  \end{subfigure}\hfill
  \begin{subfigure}[t]{0.235\linewidth}\centering
    \includegraphics[width=\linewidth,height=0.115\textheight,keepaspectratio]{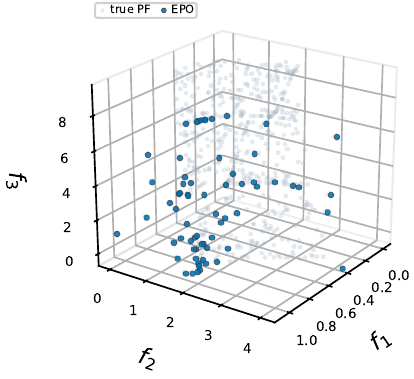}
    \caption{EPO ($0.758$)}\label{fig:panel-zcat13-EPO}
  \end{subfigure}\hfill
  \begin{subfigure}[t]{0.235\linewidth}\centering
    \includegraphics[width=\linewidth,height=0.115\textheight,keepaspectratio]{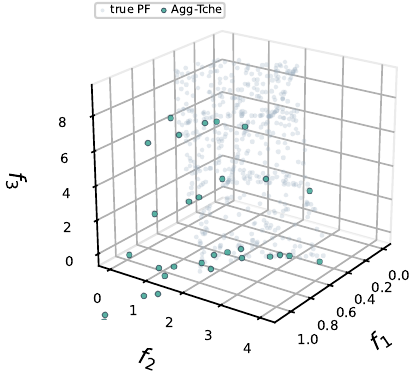}
    \caption{Agg-Tche ($0.766$)}\label{fig:panel-zcat13-Agg-Tche}
  \end{subfigure}\hfill
  \begin{subfigure}[t]{0.235\linewidth}\centering
    \includegraphics[width=\linewidth,height=0.115\textheight,keepaspectratio]{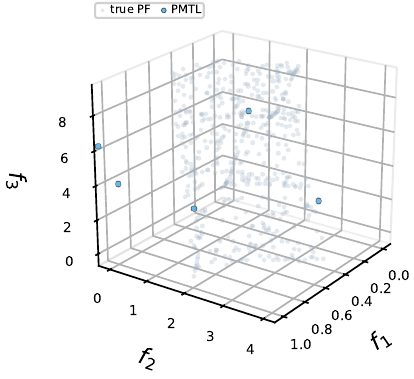}
    \caption{PMTL ($2.566$)}\label{fig:panel-zcat13-PMTL}
  \end{subfigure}

  \caption{ZCAT13: every method (sorted by IGD). }
  \label{fig:fronts_zcat13}
\end{figure}

\begin{figure}[p]
  \centering
  \begin{subfigure}[t]{0.235\linewidth}\centering
    \includegraphics[width=\linewidth,height=0.115\textheight,keepaspectratio]{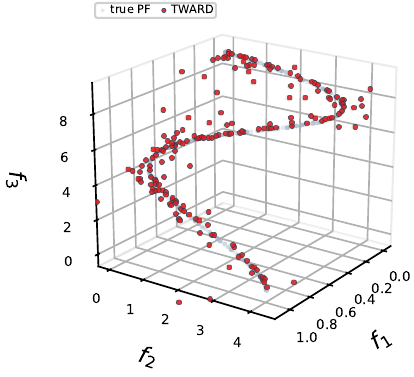}
    \caption{TWARD ($0.067$)}\label{fig:panel-zcat14-ours-evo}
  \end{subfigure}\hfill
  \begin{subfigure}[t]{0.235\linewidth}\centering
    \includegraphics[width=\linewidth,height=0.115\textheight,keepaspectratio]{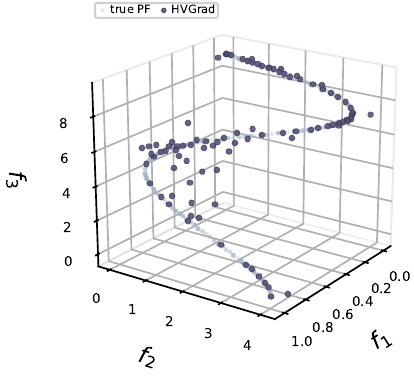}
    \caption{HVGrad ($0.102$)}\label{fig:panel-zcat14-HVGrad}
  \end{subfigure}\hfill
  \begin{subfigure}[t]{0.235\linewidth}\centering
    \includegraphics[width=\linewidth,height=0.115\textheight,keepaspectratio]{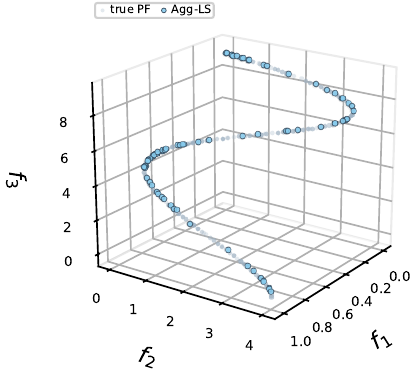}
    \caption{Agg-LS ($0.107$)}\label{fig:panel-zcat14-Agg-LS}
  \end{subfigure}\hfill
  \begin{subfigure}[t]{0.235\linewidth}\centering
    \includegraphics[width=\linewidth,height=0.115\textheight,keepaspectratio]{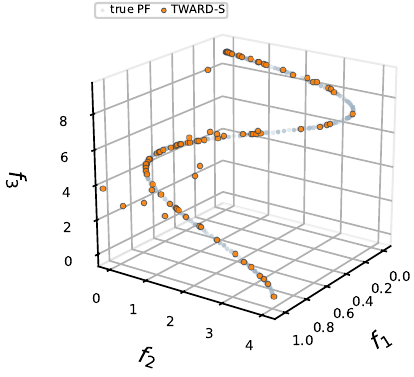}
    \caption{TWARD-S ($0.108$)}\label{fig:panel-zcat14-ours-solver}
  \end{subfigure}

  \vspace{0.05em}
  \begin{subfigure}[t]{0.235\linewidth}\centering
    \includegraphics[width=\linewidth,height=0.115\textheight,keepaspectratio]{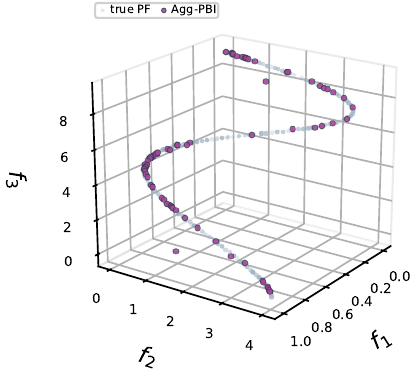}
    \caption{Agg-PBI ($0.130$)}\label{fig:panel-zcat14-Agg-PBI}
  \end{subfigure}\hfill
  \begin{subfigure}[t]{0.235\linewidth}\centering
    \includegraphics[width=\linewidth,height=0.115\textheight,keepaspectratio]{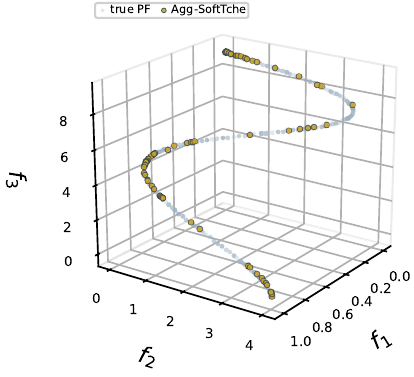}
    \caption{Agg-SoftTche ($0.172$)}\label{fig:panel-zcat14-Agg-SoftTche}
  \end{subfigure}\hfill
  \begin{subfigure}[t]{0.235\linewidth}\centering
    \includegraphics[width=\linewidth,height=0.115\textheight,keepaspectratio]{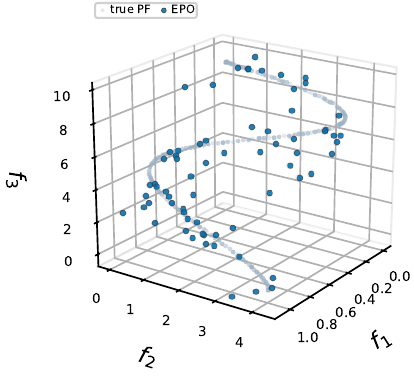}
    \caption{EPO ($0.253$)}\label{fig:panel-zcat14-EPO}
  \end{subfigure}\hfill
  \begin{subfigure}[t]{0.235\linewidth}\centering
    \includegraphics[width=\linewidth,height=0.115\textheight,keepaspectratio]{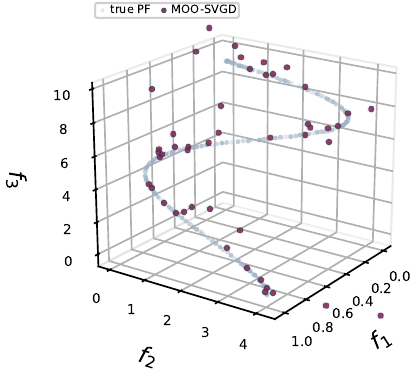}
    \caption{MOO-SVGD ($0.264$)}\label{fig:panel-zcat14-MOO-SVGD}
  \end{subfigure}

  \vspace{0.05em}
  \begin{subfigure}[t]{0.235\linewidth}\centering
    \includegraphics[width=\linewidth,height=0.115\textheight,keepaspectratio]{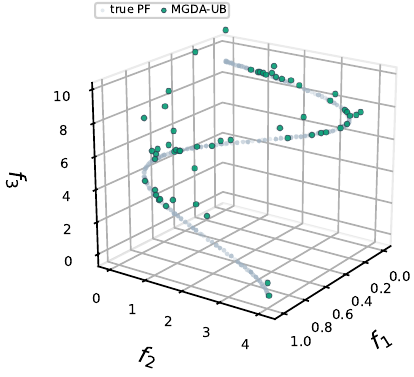}
    \caption{MGDA-UB ($0.300$)}\label{fig:panel-zcat14-MGDA-UB}
  \end{subfigure}\hfill
  \begin{subfigure}[t]{0.235\linewidth}\centering
    \includegraphics[width=\linewidth,height=0.115\textheight,keepaspectratio]{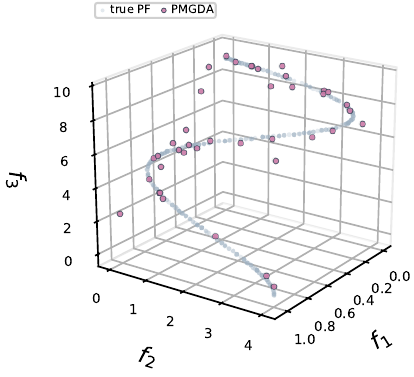}
    \caption{PMGDA ($0.305$)}\label{fig:panel-zcat14-PMGDA}
  \end{subfigure}\hfill
  \begin{subfigure}[t]{0.235\linewidth}\centering
    \includegraphics[width=\linewidth,height=0.115\textheight,keepaspectratio]{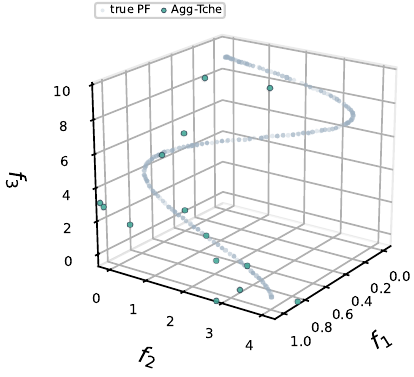}
    \caption{Agg-Tche ($0.901$)}\label{fig:panel-zcat14-Agg-Tche}
  \end{subfigure}\hfill
  \begin{subfigure}[t]{0.235\linewidth}\centering
    \includegraphics[width=\linewidth,height=0.115\textheight,keepaspectratio]{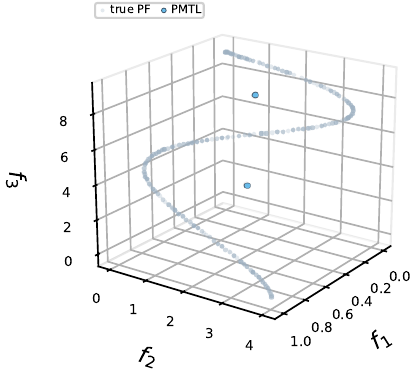}
    \caption{PMTL ($2.910$)}\label{fig:panel-zcat14-PMTL}
  \end{subfigure}

  \caption{ZCAT14: every method (sorted by IGD). }
  \label{fig:fronts_zcat14}
\end{figure}

\begin{figure}[p]
  \centering
  \begin{subfigure}[t]{0.235\linewidth}\centering
    \includegraphics[width=\linewidth,height=0.115\textheight,keepaspectratio]{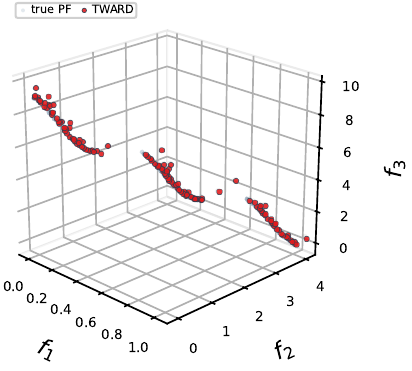}
    \caption{TWARD ($0.040$)}\label{fig:panel-zcat15-ours-evo}
  \end{subfigure}\hfill
  \begin{subfigure}[t]{0.235\linewidth}\centering
    \includegraphics[width=\linewidth,height=0.115\textheight,keepaspectratio]{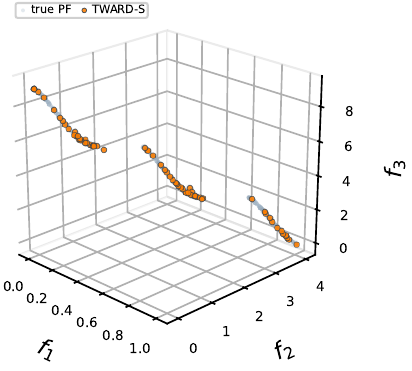}
    \caption{TWARD-S ($0.072$)}\label{fig:panel-zcat15-ours-solver}
  \end{subfigure}\hfill
  \begin{subfigure}[t]{0.235\linewidth}\centering
    \includegraphics[width=\linewidth,height=0.115\textheight,keepaspectratio]{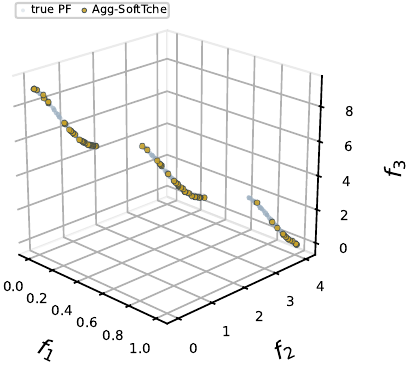}
    \caption{Agg-SoftTche ($0.103$)}\label{fig:panel-zcat15-Agg-SoftTche}
  \end{subfigure}\hfill
  \begin{subfigure}[t]{0.235\linewidth}\centering
    \includegraphics[width=\linewidth,height=0.115\textheight,keepaspectratio]{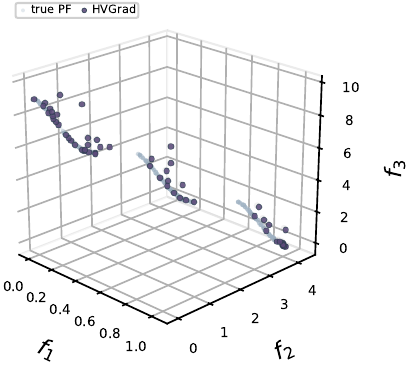}
    \caption{HVGrad ($0.133$)}\label{fig:panel-zcat15-HVGrad}
  \end{subfigure}

  \vspace{0.05em}
  \begin{subfigure}[t]{0.235\linewidth}\centering
    \includegraphics[width=\linewidth,height=0.115\textheight,keepaspectratio]{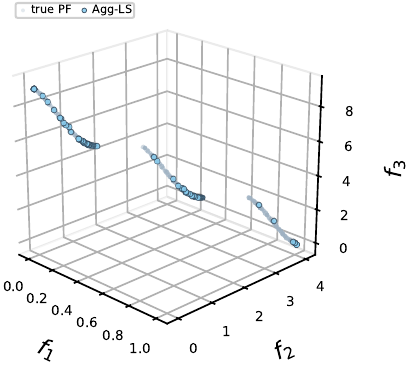}
    \caption{Agg-LS ($0.153$)}\label{fig:panel-zcat15-Agg-LS}
  \end{subfigure}\hfill
  \begin{subfigure}[t]{0.235\linewidth}\centering
    \includegraphics[width=\linewidth,height=0.115\textheight,keepaspectratio]{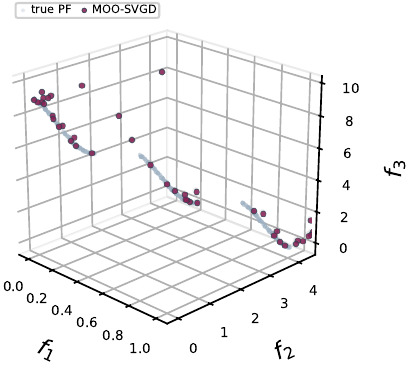}
    \caption{MOO-SVGD ($0.182$)}\label{fig:panel-zcat15-MOO-SVGD}
  \end{subfigure}\hfill
  \begin{subfigure}[t]{0.235\linewidth}\centering
    \includegraphics[width=\linewidth,height=0.115\textheight,keepaspectratio]{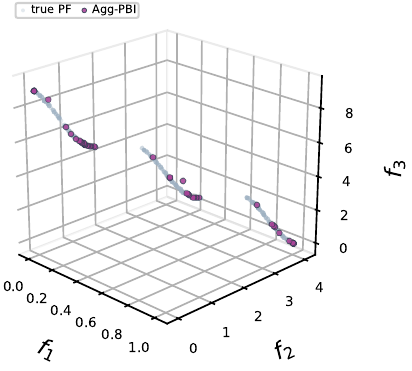}
    \caption{Agg-PBI ($0.185$)}\label{fig:panel-zcat15-Agg-PBI}
  \end{subfigure}\hfill
  \begin{subfigure}[t]{0.235\linewidth}\centering
    \includegraphics[width=\linewidth,height=0.115\textheight,keepaspectratio]{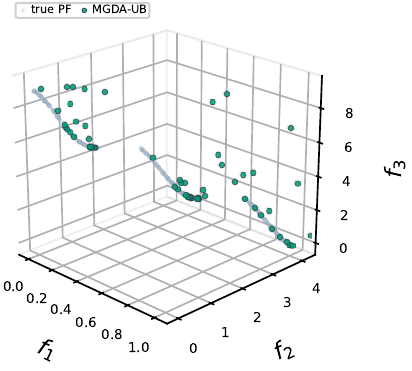}
    \caption{MGDA-UB ($0.185$)}\label{fig:panel-zcat15-MGDA-UB}
  \end{subfigure}

  \vspace{0.05em}
  \begin{subfigure}[t]{0.235\linewidth}\centering
    \includegraphics[width=\linewidth,height=0.115\textheight,keepaspectratio]{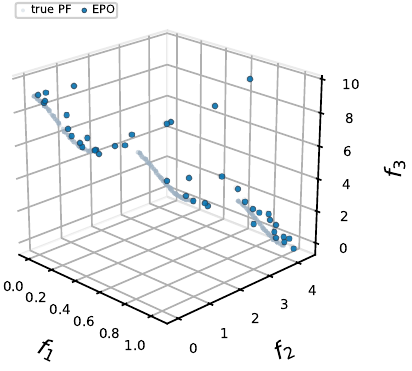}
    \caption{EPO ($0.226$)}\label{fig:panel-zcat15-EPO}
  \end{subfigure}\hfill
  \begin{subfigure}[t]{0.235\linewidth}\centering
    \includegraphics[width=\linewidth,height=0.115\textheight,keepaspectratio]{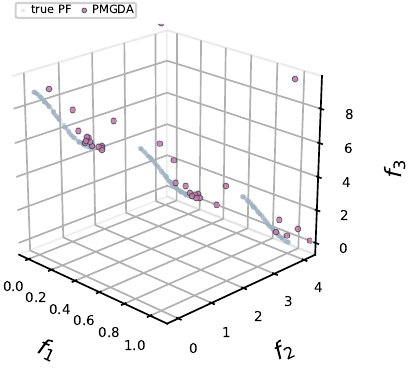}
    \caption{PMGDA ($0.299$)}\label{fig:panel-zcat15-PMGDA}
  \end{subfigure}\hfill
  \begin{subfigure}[t]{0.235\linewidth}\centering
    \includegraphics[width=\linewidth,height=0.115\textheight,keepaspectratio]{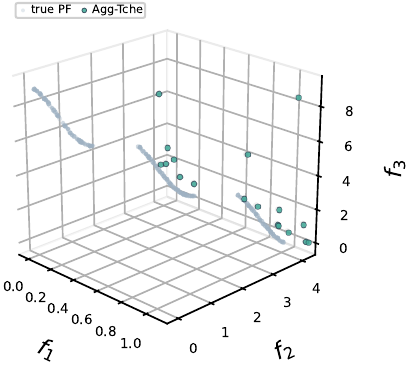}
    \caption{Agg-Tche ($0.759$)}\label{fig:panel-zcat15-Agg-Tche}
  \end{subfigure}\hfill
  \begin{subfigure}[t]{0.235\linewidth}\centering
    \includegraphics[width=\linewidth,height=0.115\textheight,keepaspectratio]{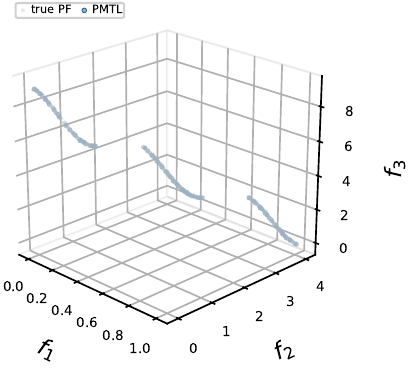}
    \caption{PMTL ($3.054$)}\label{fig:panel-zcat15-PMTL}
  \end{subfigure}

  \caption{ZCAT15: every method (sorted by IGD). }
  \label{fig:fronts_zcat15}
\end{figure}

\begin{figure}[p]
  \centering
  \begin{subfigure}[t]{0.235\linewidth}\centering
    \includegraphics[width=\linewidth,height=0.115\textheight,keepaspectratio]{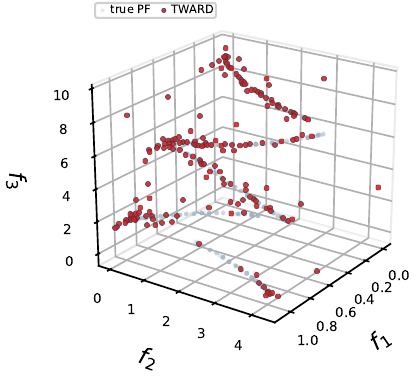}
    \caption{TWARD ($0.110$)}\label{fig:panel-zcat16-ours-evo}
  \end{subfigure}\hfill
  \begin{subfigure}[t]{0.235\linewidth}\centering
    \includegraphics[width=\linewidth,height=0.115\textheight,keepaspectratio]{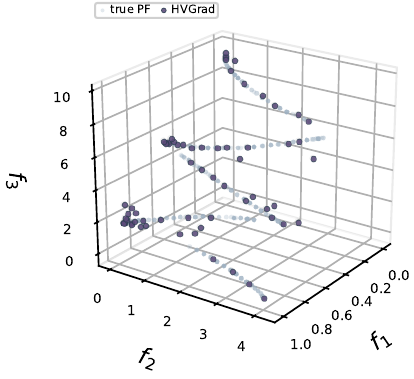}
    \caption{HVGrad ($0.168$)}\label{fig:panel-zcat16-HVGrad}
  \end{subfigure}\hfill
  \begin{subfigure}[t]{0.235\linewidth}\centering
    \includegraphics[width=\linewidth,height=0.115\textheight,keepaspectratio]{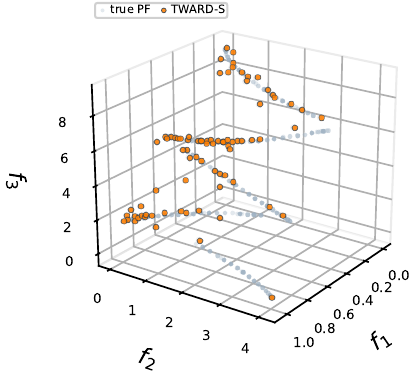}
    \caption{TWARD-S ($0.222$)}\label{fig:panel-zcat16-ours-solver}
  \end{subfigure}\hfill
  \begin{subfigure}[t]{0.235\linewidth}\centering
    \includegraphics[width=\linewidth,height=0.115\textheight,keepaspectratio]{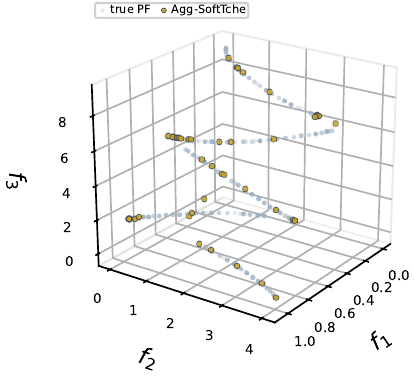}
    \caption{Agg-SoftTche ($0.232$)}\label{fig:panel-zcat16-Agg-SoftTche}
  \end{subfigure}

  \vspace{0.05em}
  \begin{subfigure}[t]{0.235\linewidth}\centering
    \includegraphics[width=\linewidth,height=0.115\textheight,keepaspectratio]{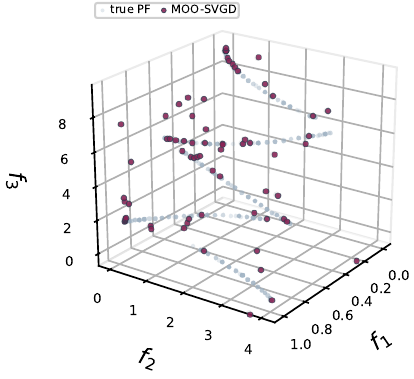}
    \caption{MOO-SVGD ($0.252$)}\label{fig:panel-zcat16-MOO-SVGD}
  \end{subfigure}\hfill
  \begin{subfigure}[t]{0.235\linewidth}\centering
    \includegraphics[width=\linewidth,height=0.115\textheight,keepaspectratio]{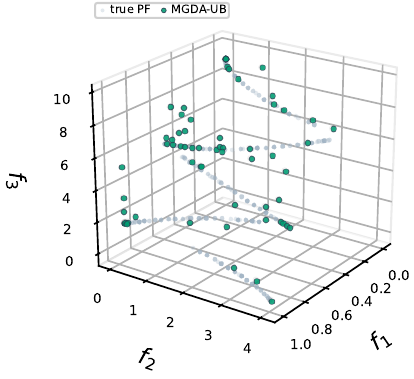}
    \caption{MGDA-UB ($0.253$)}\label{fig:panel-zcat16-MGDA-UB}
  \end{subfigure}\hfill
  \begin{subfigure}[t]{0.235\linewidth}\centering
    \includegraphics[width=\linewidth,height=0.115\textheight,keepaspectratio]{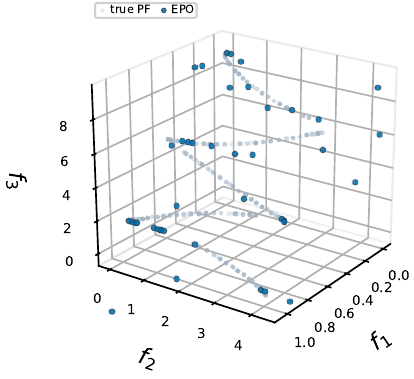}
    \caption{EPO ($0.362$)}\label{fig:panel-zcat16-EPO}
  \end{subfigure}\hfill
  \begin{subfigure}[t]{0.235\linewidth}\centering
    \includegraphics[width=\linewidth,height=0.115\textheight,keepaspectratio]{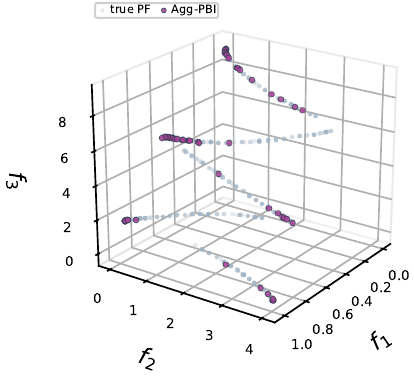}
    \caption{Agg-PBI ($0.363$)}\label{fig:panel-zcat16-Agg-PBI}
  \end{subfigure}

  \vspace{0.05em}
  \begin{subfigure}[t]{0.235\linewidth}\centering
    \includegraphics[width=\linewidth,height=0.115\textheight,keepaspectratio]{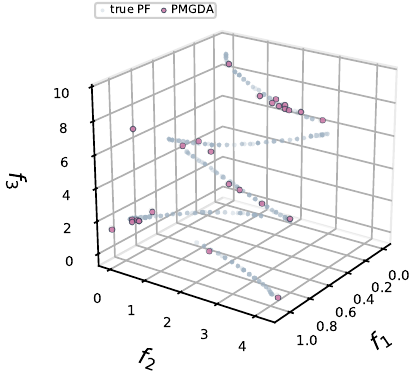}
    \caption{PMGDA ($0.416$)}\label{fig:panel-zcat16-PMGDA}
  \end{subfigure}\hfill
  \begin{subfigure}[t]{0.235\linewidth}\centering
    \includegraphics[width=\linewidth,height=0.115\textheight,keepaspectratio]{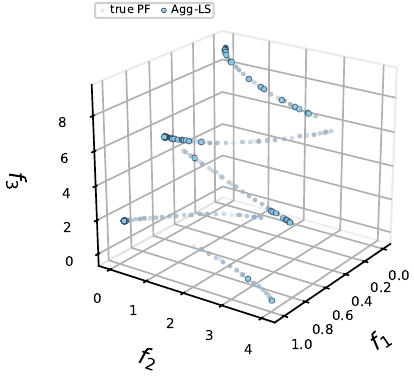}
    \caption{Agg-LS ($0.474$)}\label{fig:panel-zcat16-Agg-LS}
  \end{subfigure}\hfill
  \begin{subfigure}[t]{0.235\linewidth}\centering
    \includegraphics[width=\linewidth,height=0.115\textheight,keepaspectratio]{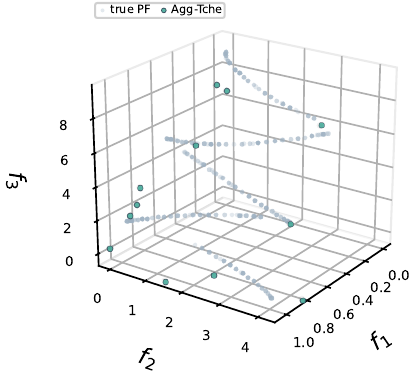}
    \caption{Agg-Tche ($0.788$)}\label{fig:panel-zcat16-Agg-Tche}
  \end{subfigure}\hfill
  \begin{subfigure}[t]{0.235\linewidth}\centering
    \includegraphics[width=\linewidth,height=0.115\textheight,keepaspectratio]{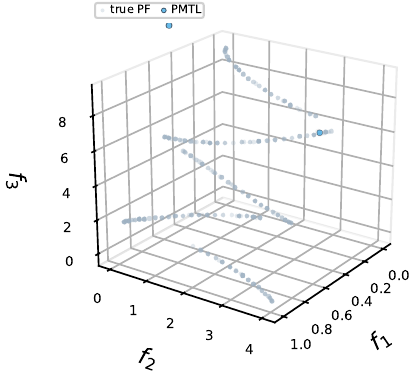}
    \caption{PMTL ($3.471$)}\label{fig:panel-zcat16-PMTL}
  \end{subfigure}

  \caption{ZCAT16: every method (sorted by IGD). }
  \label{fig:fronts_zcat16}
\end{figure}

\begin{figure}[p]
  \centering
  \begin{subfigure}[t]{0.235\linewidth}\centering
    \includegraphics[width=\linewidth,height=0.115\textheight,keepaspectratio]{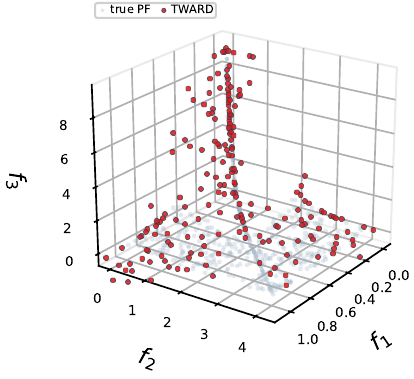}
    \caption{TWARD ($0.133$)}\label{fig:panel-zcat17-ours-evo}
  \end{subfigure}\hfill
  \begin{subfigure}[t]{0.235\linewidth}\centering
    \includegraphics[width=\linewidth,height=0.115\textheight,keepaspectratio]{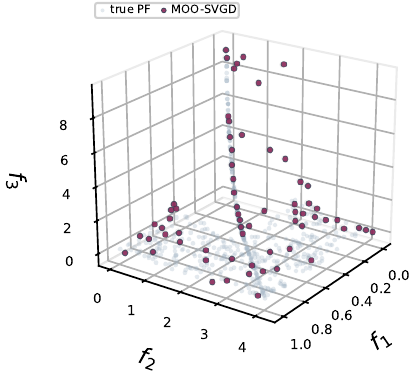}
    \caption{MOO-SVGD ($0.172$)}\label{fig:panel-zcat17-MOO-SVGD}
  \end{subfigure}\hfill
  \begin{subfigure}[t]{0.235\linewidth}\centering
    \includegraphics[width=\linewidth,height=0.115\textheight,keepaspectratio]{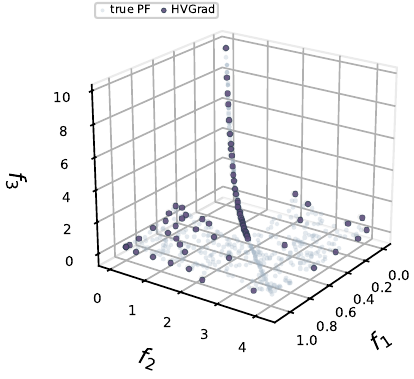}
    \caption{HVGrad ($0.194$)}\label{fig:panel-zcat17-HVGrad}
  \end{subfigure}\hfill
  \begin{subfigure}[t]{0.235\linewidth}\centering
    \includegraphics[width=\linewidth,height=0.115\textheight,keepaspectratio]{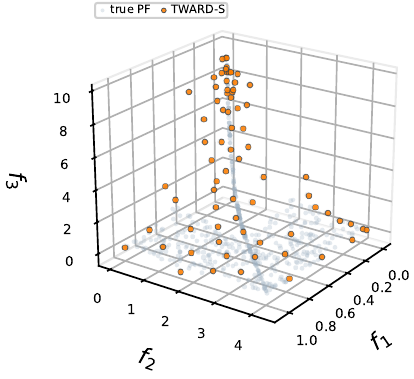}
    \caption{TWARD-S ($0.210$)}\label{fig:panel-zcat17-ours-solver}
  \end{subfigure}

  \vspace{0.05em}
  \begin{subfigure}[t]{0.235\linewidth}\centering
    \includegraphics[width=\linewidth,height=0.115\textheight,keepaspectratio]{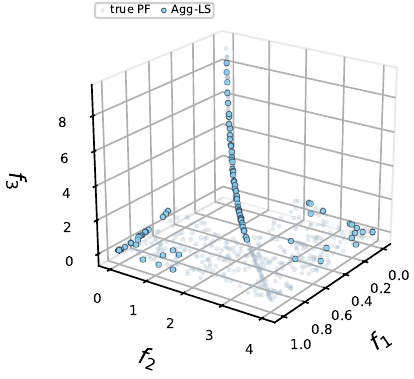}
    \caption{Agg-LS ($0.218$)}\label{fig:panel-zcat17-Agg-LS}
  \end{subfigure}\hfill
  \begin{subfigure}[t]{0.235\linewidth}\centering
    \includegraphics[width=\linewidth,height=0.115\textheight,keepaspectratio]{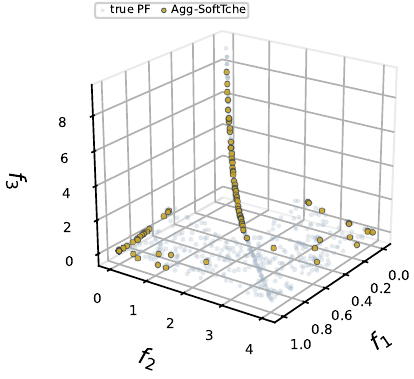}
    \caption{Agg-SoftTche ($0.223$)}\label{fig:panel-zcat17-Agg-SoftTche}
  \end{subfigure}\hfill
  \begin{subfigure}[t]{0.235\linewidth}\centering
    \includegraphics[width=\linewidth,height=0.115\textheight,keepaspectratio]{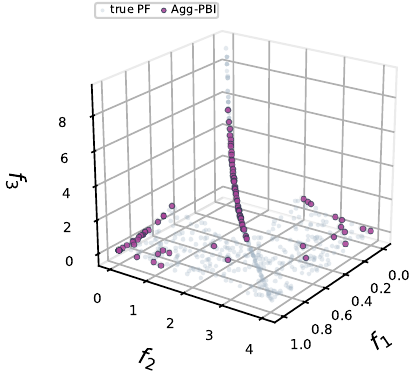}
    \caption{Agg-PBI ($0.275$)}\label{fig:panel-zcat17-Agg-PBI}
  \end{subfigure}\hfill
  \begin{subfigure}[t]{0.235\linewidth}\centering
    \includegraphics[width=\linewidth,height=0.115\textheight,keepaspectratio]{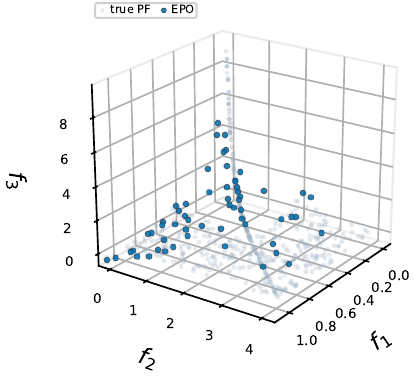}
    \caption{EPO ($0.329$)}\label{fig:panel-zcat17-EPO}
  \end{subfigure}

  \vspace{0.05em}
  \begin{subfigure}[t]{0.235\linewidth}\centering
    \includegraphics[width=\linewidth,height=0.115\textheight,keepaspectratio]{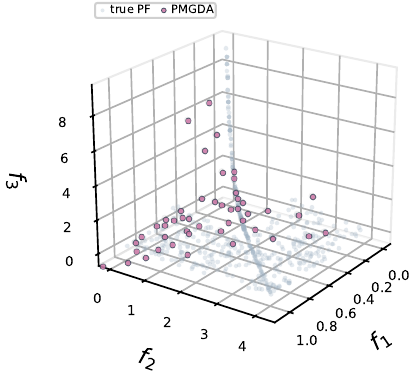}
    \caption{PMGDA ($0.351$)}\label{fig:panel-zcat17-PMGDA}
  \end{subfigure}\hfill
  \begin{subfigure}[t]{0.235\linewidth}\centering
    \includegraphics[width=\linewidth,height=0.115\textheight,keepaspectratio]{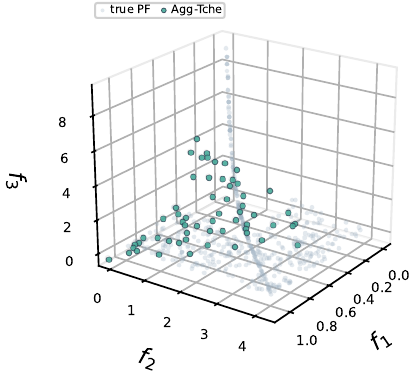}
    \caption{Agg-Tche ($0.368$)}\label{fig:panel-zcat17-Agg-Tche}
  \end{subfigure}\hfill
  \begin{subfigure}[t]{0.235\linewidth}\centering
    \includegraphics[width=\linewidth,height=0.115\textheight,keepaspectratio]{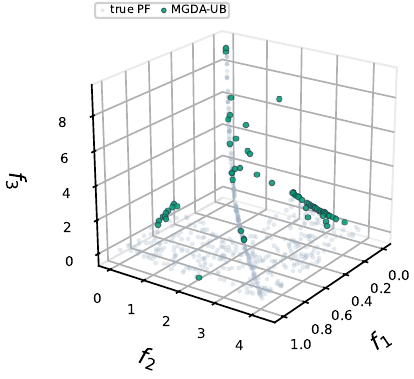}
    \caption{MGDA-UB ($0.455$)}\label{fig:panel-zcat17-MGDA-UB}
  \end{subfigure}\hfill
  \begin{subfigure}[t]{0.235\linewidth}\centering
    \includegraphics[width=\linewidth,height=0.115\textheight,keepaspectratio]{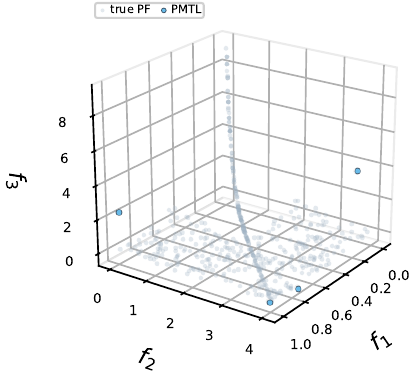}
    \caption{PMTL ($2.050$)}\label{fig:panel-zcat17-PMTL}
  \end{subfigure}

  \caption{ZCAT17: every method (sorted by IGD). }
  \label{fig:fronts_zcat17}
\end{figure}

\begin{figure}[p]
  \centering
  \begin{subfigure}[t]{0.235\linewidth}\centering
    \includegraphics[width=\linewidth,height=0.115\textheight,keepaspectratio]{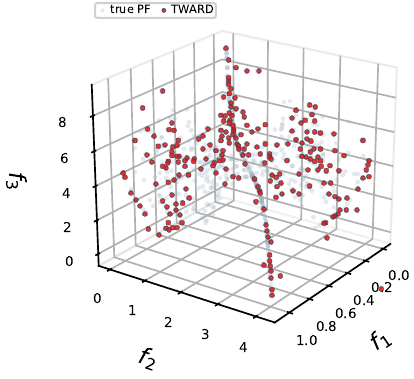}
    \caption{TWARD ($0.122$)}\label{fig:panel-zcat18-ours-evo}
  \end{subfigure}\hfill
  \begin{subfigure}[t]{0.235\linewidth}\centering
    \includegraphics[width=\linewidth,height=0.115\textheight,keepaspectratio]{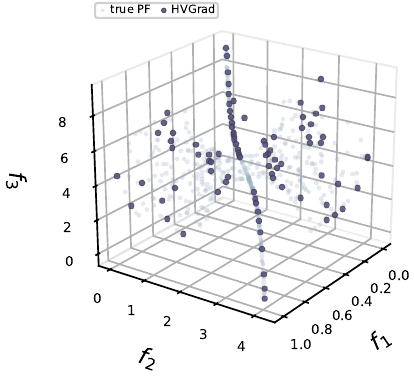}
    \caption{HVGrad ($0.177$)}\label{fig:panel-zcat18-HVGrad}
  \end{subfigure}\hfill
  \begin{subfigure}[t]{0.235\linewidth}\centering
    \includegraphics[width=\linewidth,height=0.115\textheight,keepaspectratio]{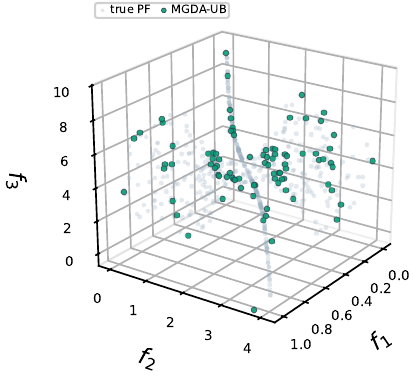}
    \caption{MGDA-UB ($0.215$)}\label{fig:panel-zcat18-MGDA-UB}
  \end{subfigure}\hfill
  \begin{subfigure}[t]{0.235\linewidth}\centering
    \includegraphics[width=\linewidth,height=0.115\textheight,keepaspectratio]{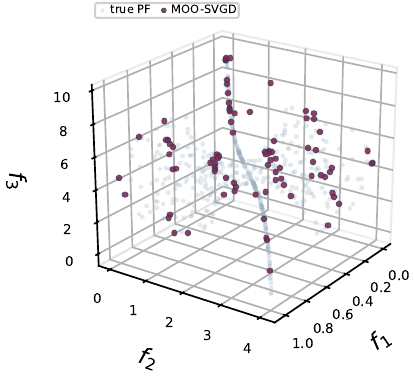}
    \caption{MOO-SVGD ($0.219$)}\label{fig:panel-zcat18-MOO-SVGD}
  \end{subfigure}

  \vspace{0.05em}
  \begin{subfigure}[t]{0.235\linewidth}\centering
    \includegraphics[width=\linewidth,height=0.115\textheight,keepaspectratio]{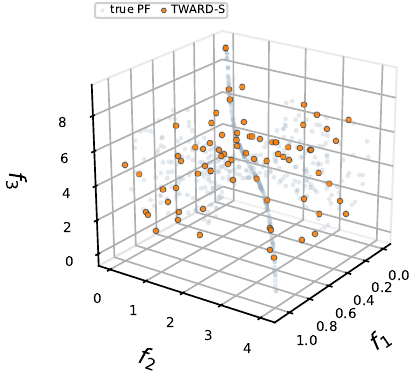}
    \caption{TWARD-S ($0.231$)}\label{fig:panel-zcat18-ours-solver}
  \end{subfigure}\hfill
  \begin{subfigure}[t]{0.235\linewidth}\centering
    \includegraphics[width=\linewidth,height=0.115\textheight,keepaspectratio]{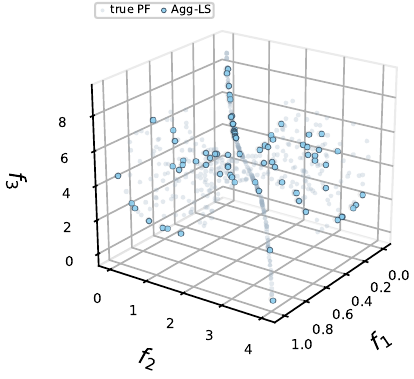}
    \caption{Agg-LS ($0.238$)}\label{fig:panel-zcat18-Agg-LS}
  \end{subfigure}\hfill
  \begin{subfigure}[t]{0.235\linewidth}\centering
    \includegraphics[width=\linewidth,height=0.115\textheight,keepaspectratio]{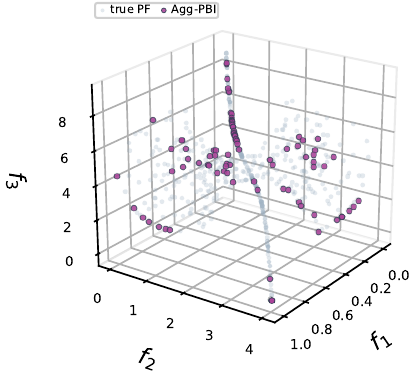}
    \caption{Agg-PBI ($0.244$)}\label{fig:panel-zcat18-Agg-PBI}
  \end{subfigure}\hfill
  \begin{subfigure}[t]{0.235\linewidth}\centering
    \includegraphics[width=\linewidth,height=0.115\textheight,keepaspectratio]{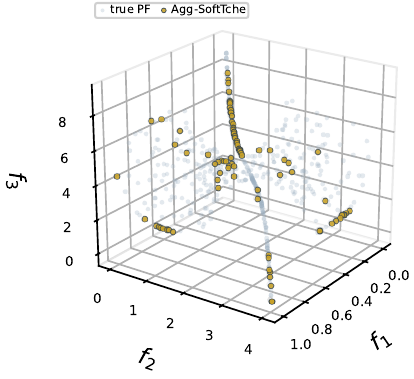}
    \caption{Agg-SoftTche ($0.286$)}\label{fig:panel-zcat18-Agg-SoftTche}
  \end{subfigure}

  \vspace{0.05em}
  \begin{subfigure}[t]{0.235\linewidth}\centering
    \includegraphics[width=\linewidth,height=0.115\textheight,keepaspectratio]{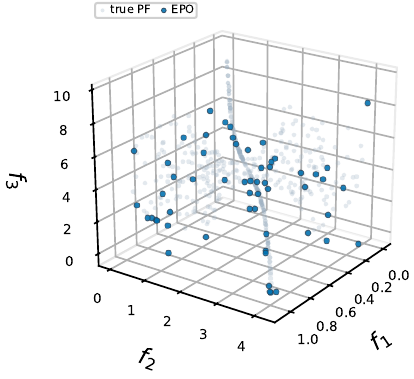}
    \caption{EPO ($0.316$)}\label{fig:panel-zcat18-EPO}
  \end{subfigure}\hfill
  \begin{subfigure}[t]{0.235\linewidth}\centering
    \includegraphics[width=\linewidth,height=0.115\textheight,keepaspectratio]{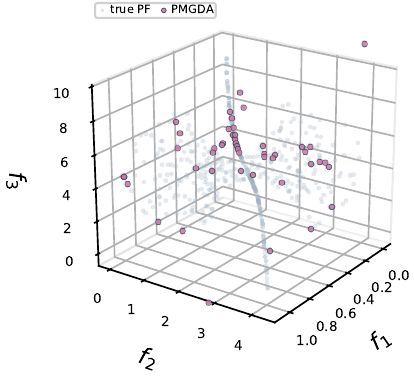}
    \caption{PMGDA ($0.356$)}\label{fig:panel-zcat18-PMGDA}
  \end{subfigure}\hfill
  \begin{subfigure}[t]{0.235\linewidth}\centering
    \includegraphics[width=\linewidth,height=0.115\textheight,keepaspectratio]{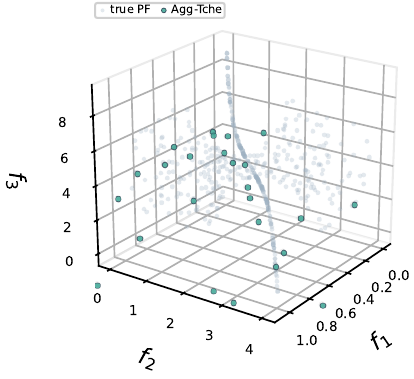}
    \caption{Agg-Tche ($0.484$)}\label{fig:panel-zcat18-Agg-Tche}
  \end{subfigure}\hfill
  \begin{subfigure}[t]{0.235\linewidth}\centering
    \includegraphics[width=\linewidth,height=0.115\textheight,keepaspectratio]{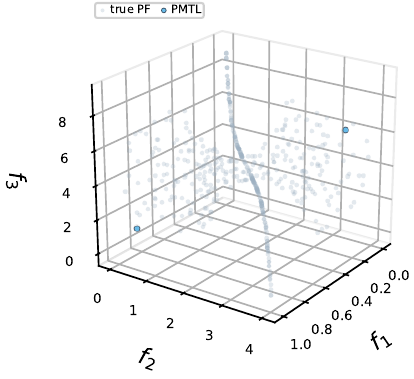}
    \caption{PMTL ($3.212$)}\label{fig:panel-zcat18-PMTL}
  \end{subfigure}

  \caption{ZCAT18: every method (sorted by IGD). }
  \label{fig:fronts_zcat18}
\end{figure}

\clearpage
\subsection{Rank-1 and rank-2 fronts}
\label{app:fronts-rank2}
\begin{figure}[H]
  \centering
  \begin{subfigure}[t]{0.24\linewidth}\centering
    \includegraphics[width=\linewidth,height=0.19\textheight,keepaspectratio]{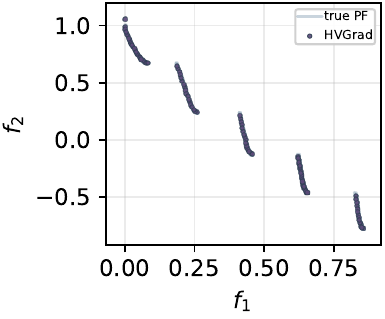}
    \caption{ZDT3: HVGrad ($0.005$)}\label{fig:front-zdt3-HVGrad}
  \end{subfigure}\hfill
  \begin{subfigure}[t]{0.24\linewidth}\centering
    \includegraphics[width=\linewidth,height=0.19\textheight,keepaspectratio]{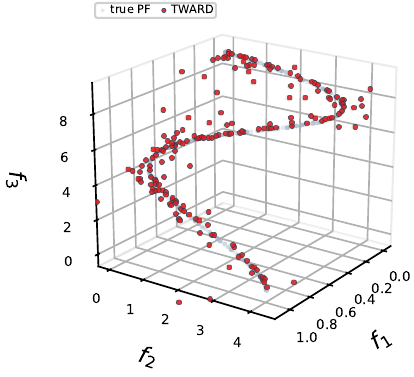}
    \caption{ZCAT14: TWARD ($0.067$)}\label{fig:front-zcat14-ours-evo}
  \end{subfigure}\hfill
  \begin{subfigure}[t]{0.24\linewidth}\centering
    \includegraphics[width=\linewidth,height=0.19\textheight,keepaspectratio]{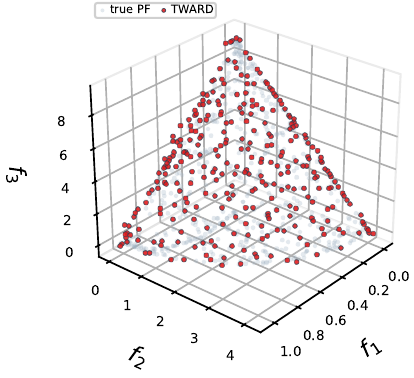}
    \caption{ZCAT1: TWARD ($0.137$)}\label{fig:front-zcat1-ours-evo}
  \end{subfigure}\hfill
  \begin{subfigure}[t]{0.24\linewidth}\centering
    \includegraphics[width=\linewidth,height=0.19\textheight,keepaspectratio]{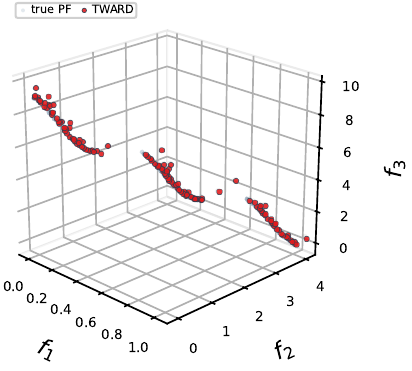}
    \caption{ZCAT15: TWARD ($0.040$)}\label{fig:front-zcat15-ours-evo}
  \end{subfigure}

  \caption{Best IGD on each geometry (rank~1). Circles for every method; colour $=$ identity.}
  \label{fig:fronts-rank1}
\end{figure}

\begin{figure}[H]
  \centering
  \begin{subfigure}[t]{0.24\linewidth}\centering
    \includegraphics[width=\linewidth,height=0.19\textheight,keepaspectratio]{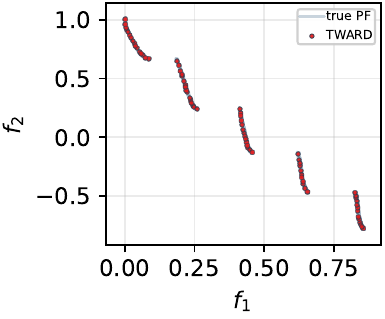}
    \caption{ZDT3: TWARD ($0.006$)}\label{fig:front-zdt3-ours-evo}
  \end{subfigure}\hfill
  \begin{subfigure}[t]{0.24\linewidth}\centering
    \includegraphics[width=\linewidth,height=0.19\textheight,keepaspectratio]{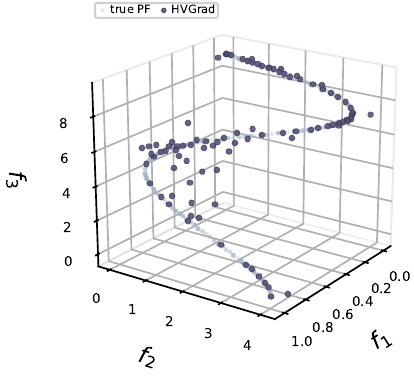}
    \caption{ZCAT14: HVGrad ($0.102$)}\label{fig:front-zcat14-HVGrad}
  \end{subfigure}\hfill
  \begin{subfigure}[t]{0.24\linewidth}\centering
    \includegraphics[width=\linewidth,height=0.19\textheight,keepaspectratio]{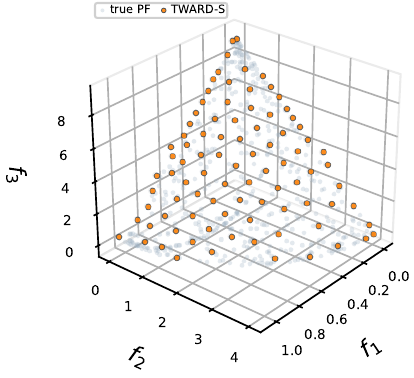}
    \caption{ZCAT1: TWARD-S ($0.218$)}\label{fig:front-zcat1-ours-solver}
  \end{subfigure}\hfill
  \begin{subfigure}[t]{0.24\linewidth}\centering
    \includegraphics[width=\linewidth,height=0.19\textheight,keepaspectratio]{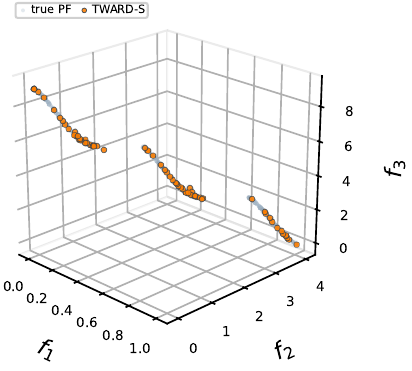}
    \caption{ZCAT15: TWARD-S ($0.072$)}\label{fig:front-zcat15-ours-solver}
  \end{subfigure}

  \caption{Runner-up IGD on the same geometries (rank~2).}
  \label{fig:fronts-rank2}
\end{figure}

Figures~\ref{fig:fronts-rank1} and~\ref{fig:fronts-rank2} collect the best and
second-best IGD panels across representative geometries (the main text shows the
matched top-four on DTLZ7 only).

\subsection{TWARD-S trajectories on ZDT3}
\label{app:paths}
\begin{figure}[h!]
  \centering
  \begin{subfigure}[t]{0.24\linewidth}\centering
    \includegraphics[width=\linewidth,height=0.15\textheight,keepaspectratio]{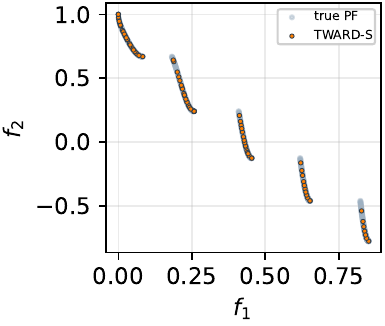}
    \caption{Final $F$ ($0.009$)}\label{fig:paths-zdt3-final}
  \end{subfigure}\hfill
  \begin{subfigure}[t]{0.24\linewidth}\centering
    \includegraphics[width=\linewidth,height=0.15\textheight,keepaspectratio]{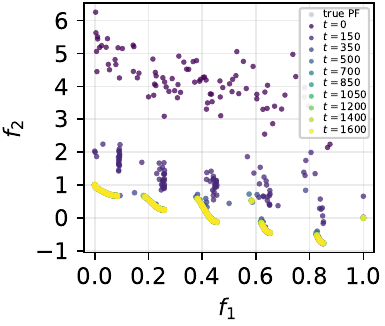}
    \caption{Descent}\label{fig:paths-zdt3-evo}
  \end{subfigure}\hfill
  \begin{subfigure}[t]{0.24\linewidth}\centering
    \includegraphics[width=\linewidth,height=0.15\textheight,keepaspectratio]{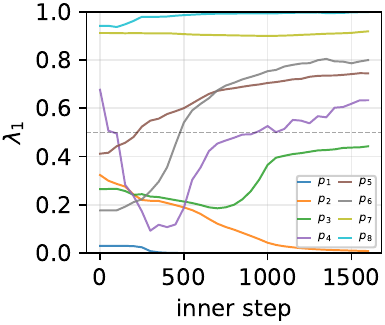}
    \caption{$\lambda_1$}\label{fig:paths-zdt3-lam}
  \end{subfigure}\hfill
  \begin{subfigure}[t]{0.24\linewidth}\centering
    \includegraphics[width=\linewidth,height=0.15\textheight,keepaspectratio]{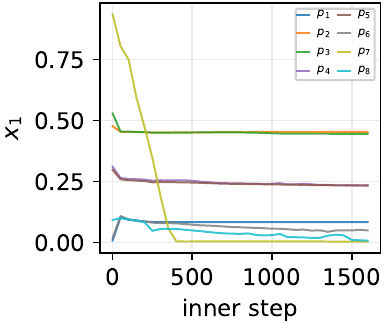}
    \caption{$x_1$}\label{fig:paths-zdt3-x}
  \end{subfigure}
  \caption{ZDT3 with TWARD-S only (no outer evolution).}
  \label{fig:paths-zdt3}
\end{figure}

With repulsion on and no outer evolution, TWARD-S already covers all five ZDT3
segments. Figure~\ref{fig:paths-zdt3} shows the final front, $F$-space descent
snapshots, and the separated $\lambda_1$ / $x_1$ time scales.

\clearpage

\subsection{More generations beyond the matched budget}
\label{app:more}
\begin{figure}[h!]
  \centering
  \begin{subfigure}[t]{0.24\linewidth}\centering
    \includegraphics[width=\linewidth]{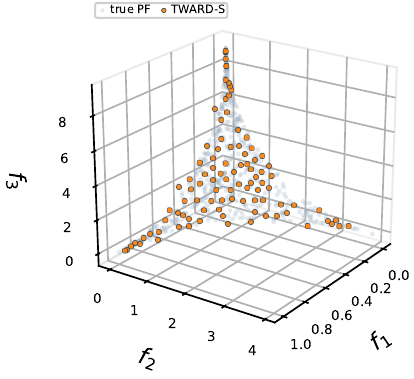}
    \caption{TWARD-S ($0.142$)}\label{fig:more-zcat2-solver}
  \end{subfigure}\hfill
  \begin{subfigure}[t]{0.24\linewidth}\centering
    \includegraphics[width=\linewidth]{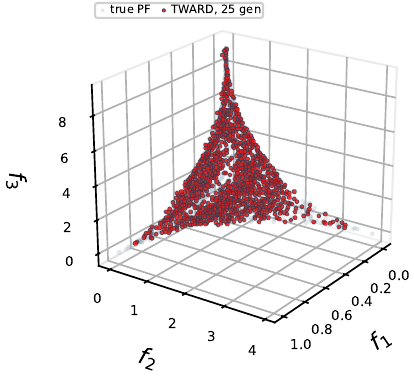}
    \caption{25 gen ($0.047$)}\label{fig:more-zcat2-evo25}
  \end{subfigure}\hfill
  \begin{subfigure}[t]{0.24\linewidth}\centering
    \includegraphics[width=\linewidth]{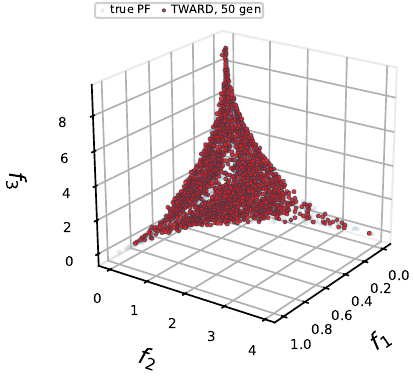}
    \caption{50 gen ($0.040$)}\label{fig:more-zcat2-evo50}
  \end{subfigure}\hfill
  \begin{subfigure}[t]{0.24\linewidth}\centering
    \includegraphics[width=\linewidth]{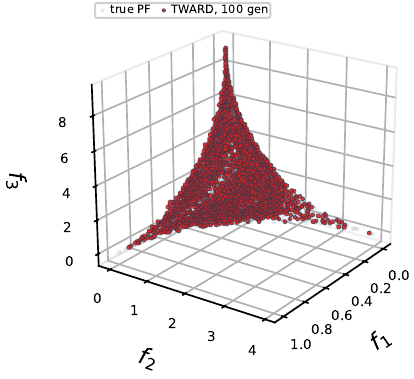}
    \caption{100 gen ($0.035$)}\label{fig:more-zcat2-evo100}
  \end{subfigure}
  \caption{ZCAT2: TWARD-S then TWARD at 25, 50, 100 generations (IGD in parentheses).}
  \label{fig:more-zcat2}
\end{figure}

\begin{figure}[h!]
  \centering
  \begin{subfigure}[t]{0.24\linewidth}\centering
    \includegraphics[width=\linewidth]{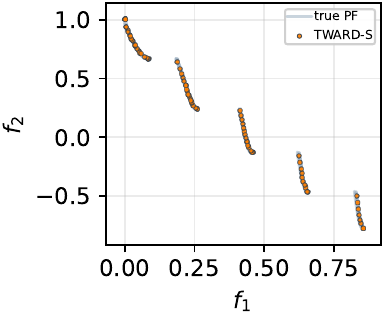}
    \caption{TWARD-S ($0.008$)}\label{fig:more-zdt3-solver}
  \end{subfigure}\hfill
  \begin{subfigure}[t]{0.24\linewidth}\centering
    \includegraphics[width=\linewidth]{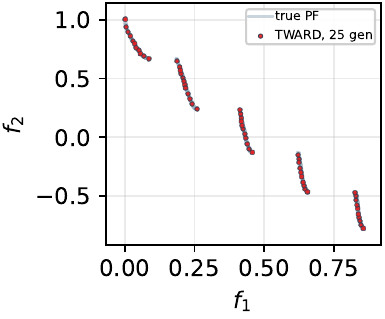}
    \caption{25 gen ($0.008$)}\label{fig:more-zdt3-evo25}
  \end{subfigure}\hfill
  \begin{subfigure}[t]{0.24\linewidth}\centering
    \includegraphics[width=\linewidth]{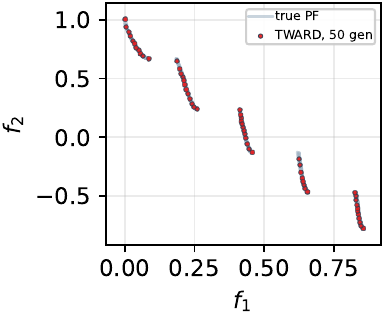}
    \caption{50 gen ($0.009$)}\label{fig:more-zdt3-evo50}
  \end{subfigure}\hfill
  \begin{subfigure}[t]{0.24\linewidth}\centering
    \includegraphics[width=\linewidth]{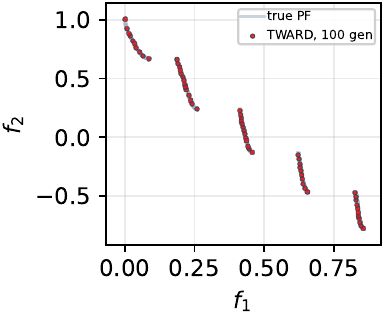}
    \caption{100 gen ($0.008$)}\label{fig:more-zdt3-evo100}
  \end{subfigure}
  \caption{ZDT3: TWARD-S then TWARD at 25, 50, 100 generations (IGD in parentheses).}
  \label{fig:more-zdt3}
\end{figure}

The main text shows DTLZ7 and WFG7 with TWARD-S then TWARD at
$G\in\{25,50,100\}$ (Figures~\ref{fig:more-archive-dtlz7}--\ref{fig:more-archive-wfg7}); the
tables remain at the matched $G{=}4$ budget.
Figures~\ref{fig:more-zcat2}--\ref{fig:more-zdt3} repeat the same protocol on
ZCAT2 and ZDT3 ($T_{\mathrm{in}}=400$). ZCAT2 keeps improving with $G$; on ZDT3
the solver is already near the floor, so further generations barely move IGD.

\subsection{More steps at fixed cardinality}
\label{app:ladder}
Table~\ref{tab:ladder} holds $N{=}100$ for every method and grows only the steps
per solution, $T\in\{100,400,1600\}$, so cost rises $16\times$ while cardinality
stays fixed. On ZDT3 several baselines improve with steps, and HVGrad passes
TWARD-S. On DTLZ7 every baseline is flat or worse except MOO-SVGD, which
improves from a level far above the rest.

\begin{table}[h]
\caption{IGD under a step ladder at $N{=}100$, seed~$0$. Baselines use step size
$0.01$. $^\dagger$TWARD-S in an earlier configuration. The table checks the
trend in $T$, not the tuned ranking of the main tables.}
\label{tab:ladder}
\begin{center}\small
\begin{tabular}{lcccccc}
\toprule
 & \multicolumn{3}{c}{DTLZ7} & \multicolumn{3}{c}{ZDT3} \\
\cmidrule(lr){2-4}\cmidrule(lr){5-7}
Method & $T{=}100$ & $400$ & $1600$ & $100$ & $400$ & $1600$ \\
\midrule
TWARD-S & $0.143$ & $0.210$ & $0.126$ & $0.021$ & $0.027$ & $0.028$ \\
HVGrad & $0.433$ & $0.476$ & $0.611$ & $0.028$ & $0.005$ & $0.017$ \\
MOO-SVGD & $1.334$ & $0.963$ & $0.869$ & $0.364$ & $0.121$ & $0.050$ \\
Agg-LS & $0.247$ & $0.207$ & $0.201$ & $0.058$ & $0.062$ & $0.062$ \\
Agg-Tche & $0.328$ & $0.284$ & $0.353$ & $0.255$ & $0.178$ & $0.170$ \\
Agg-SoftTche & $0.216$ & $0.229$ & $0.188$ & $0.124$ & $0.081$ & $0.075$ \\
Agg-PBI & $0.438$ & $0.444$ & $0.444$ & $0.063$ & $0.072$ & $0.072$ \\
EPO & $0.342$ & $0.375$ & $0.353$ & $0.206$ & $0.099$ & $0.121$ \\
PMGDA & $0.369$ & $0.375$ & $0.359$ & $0.255$ & $0.267$ & $0.275$ \\
PMTL & $0.283$ & $0.257$ & $0.288$ & $0.198$ & $0.201$ & $0.195$ \\
MGDA-UB & $1.527$ & $1.539$ & $1.539$ & $0.283$ & $1.051$ & $1.051$ \\
\bottomrule
\end{tabular}
\end{center}
\end{table}
\clearpage

\subsection{Full result tables}
\label{app:full-tables}
Tables~\ref{tab:res_zdt_dtlz}--\ref{tab:res_zcat} are in the main text.
Tables~\ref{tab:res_zdt_dtlz_full}--\ref{tab:res_zcat_full} repeat the comparison
over twelve methods. Every cell is mean$\pm$std over seeds $1$--$5$ at $N{=}100$,
$T{=}1600$.

\begin{table}[!htbp]
  \centering
  \scriptsize
  \setlength{\tabcolsep}{2.5pt}
  \resizebox{\textwidth}{!}{%
  \begin{tabular}{lcccccccccccc}
    \toprule
    Problem & \multicolumn{2}{c}{TWARD-S} & \multicolumn{2}{c}{TWARD} & \multicolumn{2}{c}{HVGrad} & \multicolumn{2}{c}{MOO-SVGD} & \multicolumn{2}{c}{soft-Tche} & \multicolumn{2}{c}{EPO} \\
    \cmidrule(lr){2-3} \cmidrule(lr){4-5} \cmidrule(lr){6-7} \cmidrule(lr){8-9} \cmidrule(lr){10-11} \cmidrule(lr){12-13}
     & IGD & HV & IGD & HV & IGD & HV & IGD & HV & IGD & HV & IGD & HV \\
    \midrule
    ZDT3 & \cellcolor[HTML]{C5CDD6}$0.010{\scriptstyle\,\pm0.000}$ & \cellcolor[HTML]{C5CDD6}$1.094{\scriptstyle\,\pm0.000}$ & \cellcolor[HTML]{E0B089}$0.010{\scriptstyle\,\pm0.001}$ & \cellcolor[HTML]{E0B089}$1.093{\scriptstyle\,\pm0.000}$ & \cellcolor[HTML]{F4D35E}$\mathbf{0.005}{\scriptstyle\,\pm0.000}$ & \cellcolor[HTML]{F4D35E}$\mathbf{1.096}{\scriptstyle\,\pm0.000}$ & $0.088{\scriptstyle\,\pm0.013}$ & $1.031{\scriptstyle\,\pm0.033}$ & $0.033{\scriptstyle\,\pm0.003}$ & $1.084{\scriptstyle\,\pm0.002}$ & $0.046{\scriptstyle\,\pm0.005}$ & $1.060{\scriptstyle\,\pm0.010}$ \\
    DTLZ2 & $0.055{\scriptstyle\,\pm0.001}$ & \cellcolor[HTML]{C5CDD6}$0.751{\scriptstyle\,\pm0.001}$ & \cellcolor[HTML]{F4D35E}$\mathbf{0.029}{\scriptstyle\,\pm0.001}$ & \cellcolor[HTML]{F4D35E}$\mathbf{0.779}{\scriptstyle\,\pm0.000}$ & $0.089{\scriptstyle\,\pm0.004}$ & $0.711{\scriptstyle\,\pm0.003}$ & $0.065{\scriptstyle\,\pm0.002}$ & \cellcolor[HTML]{E0B089}$0.735{\scriptstyle\,\pm0.002}$ & $0.060{\scriptstyle\,\pm0.001}$ & $0.715{\scriptstyle\,\pm0.002}$ & $0.055{\scriptstyle\,\pm0.000}$ & $0.682{\scriptstyle\,\pm0.001}$ \\
    DTLZ5 & \cellcolor[HTML]{F4D35E}$\mathbf{0.007}{\scriptstyle\,\pm0.000}$ & \cellcolor[HTML]{C5CDD6}$0.133{\scriptstyle\,\pm0.000}$ & \cellcolor[HTML]{C5CDD6}$0.007{\scriptstyle\,\pm0.001}$ & \cellcolor[HTML]{F4D35E}$\mathbf{0.133}{\scriptstyle\,\pm0.000}$ & $0.233{\scriptstyle\,\pm0.174}$ & $0.091{\scriptstyle\,\pm0.031}$ & $0.016{\scriptstyle\,\pm0.000}$ & $0.128{\scriptstyle\,\pm0.000}$ & \cellcolor[HTML]{E0B089}$0.009{\scriptstyle\,\pm0.001}$ & \cellcolor[HTML]{E0B089}$0.132{\scriptstyle\,\pm0.000}$ & $0.010{\scriptstyle\,\pm0.001}$ & $0.124{\scriptstyle\,\pm0.001}$ \\
    DTLZ6 & \cellcolor[HTML]{F4D35E}$\mathbf{0.008}{\scriptstyle\,\pm0.001}$ & \cellcolor[HTML]{F4D35E}$\mathbf{0.133}{\scriptstyle\,\pm0.000}$ & \cellcolor[HTML]{C5CDD6}$0.022{\scriptstyle\,\pm0.011}$ & \cellcolor[HTML]{C5CDD6}$0.125{\scriptstyle\,\pm0.006}$ & $3.234{\scriptstyle\,\pm0.003}$ & \cellcolor[HTML]{E0B089}$0.000{\scriptstyle\,\pm0.000}$ & $3.228{\scriptstyle\,\pm0.001}$ & \cellcolor[HTML]{E0B089}$0.000{\scriptstyle\,\pm0.000}$ & $3.165{\scriptstyle\,\pm0.000}$ & \cellcolor[HTML]{E0B089}$0.000{\scriptstyle\,\pm0.000}$ & $3.174{\scriptstyle\,\pm0.003}$ & \cellcolor[HTML]{E0B089}$0.000{\scriptstyle\,\pm0.000}$ \\
    DTLZ7 & \cellcolor[HTML]{C5CDD6}$0.092{\scriptstyle\,\pm0.004}$ & \cellcolor[HTML]{C5CDD6}$1.402{\scriptstyle\,\pm0.004}$ & \cellcolor[HTML]{F4D35E}$\mathbf{0.090}{\scriptstyle\,\pm0.014}$ & \cellcolor[HTML]{F4D35E}$\mathbf{1.416}{\scriptstyle\,\pm0.009}$ & $0.296{\scriptstyle\,\pm0.034}$ & $1.010{\scriptstyle\,\pm0.079}$ & $0.281{\scriptstyle\,\pm0.028}$ & $0.995{\scriptstyle\,\pm0.017}$ & $0.235{\scriptstyle\,\pm0.019}$ & $1.248{\scriptstyle\,\pm0.024}$ & $0.360{\scriptstyle\,\pm0.035}$ & $0.871{\scriptstyle\,\pm0.027}$ \\
    \bottomrule
  \end{tabular}}
  \\[0.6em]
  \resizebox{\textwidth}{!}{%
  \begin{tabular}{lcccccccccccc}
    \toprule
    Problem & \multicolumn{2}{c}{PBI} & \multicolumn{2}{c}{PMGDA} & \multicolumn{2}{c}{MGDA-UB} & \multicolumn{2}{c}{Tche} & \multicolumn{2}{c}{LS} & \multicolumn{2}{c}{PMTL} \\
    \cmidrule(lr){2-3} \cmidrule(lr){4-5} \cmidrule(lr){6-7} \cmidrule(lr){8-9} \cmidrule(lr){10-11} \cmidrule(lr){12-13}
     & IGD & HV & IGD & HV & IGD & HV & IGD & HV & IGD & HV & IGD & HV \\
    \midrule
    ZDT3 & $0.061{\scriptstyle\,\pm0.010}$ & $1.060{\scriptstyle\,\pm0.011}$ & $0.085{\scriptstyle\,\pm0.023}$ & $1.007{\scriptstyle\,\pm0.027}$ & $0.153{\scriptstyle\,\pm0.009}$ & $0.834{\scriptstyle\,\pm0.036}$ & $0.036{\scriptstyle\,\pm0.004}$ & $1.074{\scriptstyle\,\pm0.002}$ & $0.052{\scriptstyle\,\pm0.005}$ & $1.076{\scriptstyle\,\pm0.002}$ & $0.282{\scriptstyle\,\pm0.036}$ & $0.819{\scriptstyle\,\pm0.033}$ \\
    DTLZ2 & \cellcolor[HTML]{E0B089}$0.054{\scriptstyle\,\pm0.000}$ & $0.690{\scriptstyle\,\pm0.008}$ & \cellcolor[HTML]{C5CDD6}$0.054{\scriptstyle\,\pm0.000}$ & $0.683{\scriptstyle\,\pm0.004}$ & $0.345{\scriptstyle\,\pm0.032}$ & $0.402{\scriptstyle\,\pm0.027}$ & $0.062{\scriptstyle\,\pm0.000}$ & $0.697{\scriptstyle\,\pm0.002}$ & $0.248{\scriptstyle\,\pm0.022}$ & $0.438{\scriptstyle\,\pm0.020}$ & $0.073{\scriptstyle\,\pm0.006}$ & $0.704{\scriptstyle\,\pm0.021}$ \\
    DTLZ5 & $0.013{\scriptstyle\,\pm0.000}$ & $0.131{\scriptstyle\,\pm0.000}$ & $0.018{\scriptstyle\,\pm0.002}$ & $0.128{\scriptstyle\,\pm0.001}$ & $0.135{\scriptstyle\,\pm0.040}$ & $0.095{\scriptstyle\,\pm0.008}$ & $0.009{\scriptstyle\,\pm0.000}$ & $0.125{\scriptstyle\,\pm0.000}$ & $0.137{\scriptstyle\,\pm0.010}$ & $0.081{\scriptstyle\,\pm0.001}$ & $0.039{\scriptstyle\,\pm0.005}$ & $0.119{\scriptstyle\,\pm0.002}$ \\
    DTLZ6 & $3.166{\scriptstyle\,\pm0.001}$ & \cellcolor[HTML]{E0B089}$0.000{\scriptstyle\,\pm0.000}$ & $3.288{\scriptstyle\,\pm0.000}$ & \cellcolor[HTML]{E0B089}$0.000{\scriptstyle\,\pm0.000}$ & $3.380{\scriptstyle\,\pm0.000}$ & \cellcolor[HTML]{E0B089}$0.000{\scriptstyle\,\pm0.000}$ & \cellcolor[HTML]{E0B089}$3.165{\scriptstyle\,\pm0.000}$ & \cellcolor[HTML]{E0B089}$0.000{\scriptstyle\,\pm0.000}$ & $3.380{\scriptstyle\,\pm0.000}$ & \cellcolor[HTML]{E0B089}$0.000{\scriptstyle\,\pm0.000}$ & $3.177{\scriptstyle\,\pm0.005}$ & \cellcolor[HTML]{E0B089}$0.000{\scriptstyle\,\pm0.000}$ \\
    DTLZ7 & \cellcolor[HTML]{E0B089}$0.223{\scriptstyle\,\pm0.014}$ & \cellcolor[HTML]{E0B089}$1.266{\scriptstyle\,\pm0.016}$ & $0.227{\scriptstyle\,\pm0.014}$ & $1.171{\scriptstyle\,\pm0.024}$ & $1.539{\scriptstyle\,\pm0.000}$ & $0.303{\scriptstyle\,\pm0.000}$ & $0.350{\scriptstyle\,\pm0.036}$ & $0.913{\scriptstyle\,\pm0.058}$ & $0.239{\scriptstyle\,\pm0.016}$ & $1.253{\scriptstyle\,\pm0.022}$ & $0.251{\scriptstyle\,\pm0.027}$ & $0.978{\scriptstyle\,\pm0.075}$ \\
    \bottomrule
  \end{tabular}}
  \caption{ZDT3/DTLZ, all methods (two blocks). Shading as in Table~\ref{tab:res_zdt_dtlz}.}
  \label{tab:res_zdt_dtlz_full}
\end{table}

\begin{table}[!htbp]
  \centering
  \scriptsize
  \setlength{\tabcolsep}{2.5pt}
  \resizebox{\textwidth}{!}{%
  \begin{tabular}{lcccccccccccc}
    \toprule
    Problem & \multicolumn{2}{c}{TWARD-S} & \multicolumn{2}{c}{TWARD} & \multicolumn{2}{c}{HVGrad} & \multicolumn{2}{c}{MOO-SVGD} & \multicolumn{2}{c}{soft-Tche} & \multicolumn{2}{c}{EPO} \\
    \cmidrule(lr){2-3} \cmidrule(lr){4-5} \cmidrule(lr){6-7} \cmidrule(lr){8-9} \cmidrule(lr){10-11} \cmidrule(lr){12-13}
     & IGD & HV & IGD & HV & IGD & HV & IGD & HV & IGD & HV & IGD & HV \\
    \midrule
    WFG1 & \cellcolor[HTML]{F4D35E}$\mathbf{1.514}{\scriptstyle\,\pm0.233}$ & \cellcolor[HTML]{F4D35E}$\mathbf{17.265}{\scriptstyle\,\pm4.082}$ & \cellcolor[HTML]{C5CDD6}$1.525{\scriptstyle\,\pm0.163}$ & \cellcolor[HTML]{C5CDD6}$17.083{\scriptstyle\,\pm2.960}$ & $1.704{\scriptstyle\,\pm0.003}$ & $10.167{\scriptstyle\,\pm0.080}$ & $2.086{\scriptstyle\,\pm0.414}$ & $5.357{\scriptstyle\,\pm4.374}$ & $1.709{\scriptstyle\,\pm0.004}$ & $9.969{\scriptstyle\,\pm0.087}$ & $1.693{\scriptstyle\,\pm0.002}$ & \cellcolor[HTML]{E0B089}$10.625{\scriptstyle\,\pm0.064}$ \\
    WFG2 & $0.467{\scriptstyle\,\pm0.082}$ & $54.982{\scriptstyle\,\pm3.365}$ & \cellcolor[HTML]{F4D35E}$\mathbf{0.287}{\scriptstyle\,\pm0.034}$ & \cellcolor[HTML]{C5CDD6}$59.011{\scriptstyle\,\pm0.265}$ & \cellcolor[HTML]{C5CDD6}$0.304{\scriptstyle\,\pm0.009}$ & \cellcolor[HTML]{F4D35E}$\mathbf{59.494}{\scriptstyle\,\pm0.057}$ & \cellcolor[HTML]{E0B089}$0.329{\scriptstyle\,\pm0.018}$ & \cellcolor[HTML]{E0B089}$58.539{\scriptstyle\,\pm0.208}$ & $0.373{\scriptstyle\,\pm0.044}$ & $58.174{\scriptstyle\,\pm0.390}$ & $0.486{\scriptstyle\,\pm0.072}$ & $55.860{\scriptstyle\,\pm0.472}$ \\
    WFG3 & \cellcolor[HTML]{F4D35E}$\mathbf{0.022}{\scriptstyle\,\pm0.001}$ & \cellcolor[HTML]{F4D35E}$\mathbf{6.646}{\scriptstyle\,\pm0.004}$ & \cellcolor[HTML]{C5CDD6}$0.035{\scriptstyle\,\pm0.006}$ & \cellcolor[HTML]{C5CDD6}$6.571{\scriptstyle\,\pm0.020}$ & \cellcolor[HTML]{E0B089}$0.043{\scriptstyle\,\pm0.003}$ & \cellcolor[HTML]{E0B089}$6.534{\scriptstyle\,\pm0.014}$ & $0.092{\scriptstyle\,\pm0.026}$ & $6.237{\scriptstyle\,\pm0.163}$ & $0.052{\scriptstyle\,\pm0.001}$ & $6.202{\scriptstyle\,\pm0.002}$ & $0.066{\scriptstyle\,\pm0.005}$ & $5.985{\scriptstyle\,\pm0.056}$ \\
    WFG4 & $0.640{\scriptstyle\,\pm0.092}$ & $21.245{\scriptstyle\,\pm0.536}$ & \cellcolor[HTML]{C5CDD6}$0.482{\scriptstyle\,\pm0.026}$ & \cellcolor[HTML]{C5CDD6}$24.529{\scriptstyle\,\pm0.417}$ & \cellcolor[HTML]{E0B089}$0.492{\scriptstyle\,\pm0.021}$ & $23.648{\scriptstyle\,\pm0.703}$ & \cellcolor[HTML]{F4D35E}$\mathbf{0.459}{\scriptstyle\,\pm0.022}$ & \cellcolor[HTML]{F4D35E}$\mathbf{25.418}{\scriptstyle\,\pm0.733}$ & $0.580{\scriptstyle\,\pm0.026}$ & $22.305{\scriptstyle\,\pm0.819}$ & $0.597{\scriptstyle\,\pm0.034}$ & $21.460{\scriptstyle\,\pm0.768}$ \\
    WFG5 & \cellcolor[HTML]{E0B089}$0.236{\scriptstyle\,\pm0.012}$ & \cellcolor[HTML]{C5CDD6}$30.240{\scriptstyle\,\pm0.200}$ & \cellcolor[HTML]{F4D35E}$\mathbf{0.215}{\scriptstyle\,\pm0.012}$ & \cellcolor[HTML]{F4D35E}$\mathbf{30.578}{\scriptstyle\,\pm0.466}$ & $0.310{\scriptstyle\,\pm0.017}$ & $29.017{\scriptstyle\,\pm0.023}$ & $0.418{\scriptstyle\,\pm0.056}$ & $26.685{\scriptstyle\,\pm0.746}$ & $0.245{\scriptstyle\,\pm0.005}$ & $29.012{\scriptstyle\,\pm0.411}$ & $0.240{\scriptstyle\,\pm0.006}$ & $28.552{\scriptstyle\,\pm0.350}$ \\
    WFG6 & \cellcolor[HTML]{E0B089}$0.220{\scriptstyle\,\pm0.004}$ & \cellcolor[HTML]{E0B089}$35.744{\scriptstyle\,\pm0.063}$ & \cellcolor[HTML]{F4D35E}$\mathbf{0.168}{\scriptstyle\,\pm0.001}$ & $34.907{\scriptstyle\,\pm0.079}$ & $0.293{\scriptstyle\,\pm0.009}$ & \cellcolor[HTML]{F4D35E}$\mathbf{36.094}{\scriptstyle\,\pm0.057}$ & \cellcolor[HTML]{C5CDD6}$0.202{\scriptstyle\,\pm0.003}$ & \cellcolor[HTML]{C5CDD6}$35.764{\scriptstyle\,\pm0.020}$ & $0.265{\scriptstyle\,\pm0.002}$ & $32.949{\scriptstyle\,\pm0.277}$ & $0.247{\scriptstyle\,\pm0.004}$ & $32.207{\scriptstyle\,\pm0.131}$ \\
    WFG7 & \cellcolor[HTML]{E0B089}$0.232{\scriptstyle\,\pm0.003}$ & \cellcolor[HTML]{E0B089}$35.908{\scriptstyle\,\pm0.054}$ & \cellcolor[HTML]{F4D35E}$\mathbf{0.160}{\scriptstyle\,\pm0.006}$ & \cellcolor[HTML]{F4D35E}$\mathbf{37.000}{\scriptstyle\,\pm0.057}$ & $0.317{\scriptstyle\,\pm0.008}$ & \cellcolor[HTML]{C5CDD6}$36.064{\scriptstyle\,\pm0.050}$ & \cellcolor[HTML]{C5CDD6}$0.211{\scriptstyle\,\pm0.002}$ & $35.717{\scriptstyle\,\pm0.080}$ & $0.260{\scriptstyle\,\pm0.004}$ & $32.726{\scriptstyle\,\pm0.305}$ & $0.249{\scriptstyle\,\pm0.007}$ & $32.187{\scriptstyle\,\pm0.178}$ \\
    WFG8 & $0.438{\scriptstyle\,\pm0.012}$ & \cellcolor[HTML]{E0B089}$27.863{\scriptstyle\,\pm0.450}$ & \cellcolor[HTML]{F4D35E}$\mathbf{0.313}{\scriptstyle\,\pm0.008}$ & \cellcolor[HTML]{F4D35E}$\mathbf{29.959}{\scriptstyle\,\pm0.156}$ & \cellcolor[HTML]{C5CDD6}$0.425{\scriptstyle\,\pm0.024}$ & \cellcolor[HTML]{C5CDD6}$29.066{\scriptstyle\,\pm0.526}$ & $0.439{\scriptstyle\,\pm0.039}$ & $26.273{\scriptstyle\,\pm0.784}$ & $0.462{\scriptstyle\,\pm0.013}$ & $24.472{\scriptstyle\,\pm0.487}$ & \cellcolor[HTML]{E0B089}$0.426{\scriptstyle\,\pm0.017}$ & $25.321{\scriptstyle\,\pm0.303}$ \\

    \bottomrule
  \end{tabular}}
  \\[0.6em]
  \resizebox{\textwidth}{!}{%
  \begin{tabular}{lcccccccccccc}
    \toprule
    Problem & \multicolumn{2}{c}{PBI} & \multicolumn{2}{c}{PMGDA} & \multicolumn{2}{c}{MGDA-UB} & \multicolumn{2}{c}{Tche} & \multicolumn{2}{c}{LS} & \multicolumn{2}{c}{PMTL} \\
    \cmidrule(lr){2-3} \cmidrule(lr){4-5} \cmidrule(lr){6-7} \cmidrule(lr){8-9} \cmidrule(lr){10-11} \cmidrule(lr){12-13}
     & IGD & HV & IGD & HV & IGD & HV & IGD & HV & IGD & HV & IGD & HV \\
    \midrule
    WFG1 & \cellcolor[HTML]{E0B089}$1.687{\scriptstyle\,\pm0.003}$ & $10.607{\scriptstyle\,\pm0.119}$ & $1.751{\scriptstyle\,\pm0.028}$ & $8.674{\scriptstyle\,\pm1.204}$ & $1.790{\scriptstyle\,\pm0.027}$ & $8.818{\scriptstyle\,\pm0.385}$ & $1.728{\scriptstyle\,\pm0.005}$ & $9.720{\scriptstyle\,\pm0.130}$ & $1.708{\scriptstyle\,\pm0.006}$ & $10.008{\scriptstyle\,\pm0.167}$ & $1.742{\scriptstyle\,\pm0.002}$ & $9.419{\scriptstyle\,\pm0.050}$ \\
    WFG2 & $0.400{\scriptstyle\,\pm0.023}$ & $56.655{\scriptstyle\,\pm0.252}$ & $0.384{\scriptstyle\,\pm0.036}$ & $54.699{\scriptstyle\,\pm0.511}$ & $0.724{\scriptstyle\,\pm0.081}$ & $51.285{\scriptstyle\,\pm0.867}$ & $0.355{\scriptstyle\,\pm0.017}$ & $57.931{\scriptstyle\,\pm0.140}$ & $0.360{\scriptstyle\,\pm0.024}$ & $58.218{\scriptstyle\,\pm0.122}$ & $0.581{\scriptstyle\,\pm0.010}$ & $53.038{\scriptstyle\,\pm0.681}$ \\
    WFG3 & $0.148{\scriptstyle\,\pm0.003}$ & $5.175{\scriptstyle\,\pm0.040}$ & $0.157{\scriptstyle\,\pm0.012}$ & $5.366{\scriptstyle\,\pm0.137}$ & $0.534{\scriptstyle\,\pm0.040}$ & $3.285{\scriptstyle\,\pm0.237}$ & $0.071{\scriptstyle\,\pm0.002}$ & $5.990{\scriptstyle\,\pm0.015}$ & $0.559{\scriptstyle\,\pm0.033}$ & $2.607{\scriptstyle\,\pm0.341}$ & $0.602{\scriptstyle\,\pm0.027}$ & $2.476{\scriptstyle\,\pm0.166}$ \\
    WFG4 & $0.591{\scriptstyle\,\pm0.051}$ & $22.164{\scriptstyle\,\pm1.483}$ & $0.493{\scriptstyle\,\pm0.028}$ & \cellcolor[HTML]{E0B089}$23.891{\scriptstyle\,\pm0.566}$ & $0.660{\scriptstyle\,\pm0.064}$ & $20.526{\scriptstyle\,\pm1.287}$ & $0.579{\scriptstyle\,\pm0.013}$ & $21.131{\scriptstyle\,\pm0.956}$ & $0.613{\scriptstyle\,\pm0.036}$ & $21.721{\scriptstyle\,\pm0.725}$ & $0.563{\scriptstyle\,\pm0.019}$ & $22.624{\scriptstyle\,\pm0.847}$ \\
    WFG5 & \cellcolor[HTML]{C5CDD6}$0.234{\scriptstyle\,\pm0.004}$ & \cellcolor[HTML]{E0B089}$29.045{\scriptstyle\,\pm0.243}$ & $0.255{\scriptstyle\,\pm0.004}$ & $28.434{\scriptstyle\,\pm0.361}$ & $0.538{\scriptstyle\,\pm0.110}$ & $26.265{\scriptstyle\,\pm1.550}$ & $0.257{\scriptstyle\,\pm0.007}$ & $28.680{\scriptstyle\,\pm0.309}$ & $0.616{\scriptstyle\,\pm0.069}$ & $24.110{\scriptstyle\,\pm0.421}$ & $0.359{\scriptstyle\,\pm0.010}$ & $27.457{\scriptstyle\,\pm0.345}$ \\
    WFG6 & $0.249{\scriptstyle\,\pm0.002}$ & $30.432{\scriptstyle\,\pm0.082}$ & $0.278{\scriptstyle\,\pm0.008}$ & $29.028{\scriptstyle\,\pm0.081}$ & $0.455{\scriptstyle\,\pm0.047}$ & $28.241{\scriptstyle\,\pm0.913}$ & $0.274{\scriptstyle\,\pm0.001}$ & $32.130{\scriptstyle\,\pm0.075}$ & $0.817{\scriptstyle\,\pm0.043}$ & $13.392{\scriptstyle\,\pm0.784}$ & $0.245{\scriptstyle\,\pm0.003}$ & $34.209{\scriptstyle\,\pm0.121}$ \\
    WFG7 & $0.282{\scriptstyle\,\pm0.017}$ & $31.396{\scriptstyle\,\pm0.251}$ & $0.233{\scriptstyle\,\pm0.005}$ & $32.584{\scriptstyle\,\pm0.421}$ & $0.541{\scriptstyle\,\pm0.089}$ & $29.041{\scriptstyle\,\pm1.346}$ & $0.268{\scriptstyle\,\pm0.006}$ & $32.437{\scriptstyle\,\pm0.149}$ & $0.787{\scriptstyle\,\pm0.024}$ & $15.477{\scriptstyle\,\pm0.898}$ & $0.763{\scriptstyle\,\pm0.057}$ & $18.535{\scriptstyle\,\pm0.660}$ \\
    WFG8 & $0.449{\scriptstyle\,\pm0.018}$ & $23.835{\scriptstyle\,\pm0.977}$ & $0.471{\scriptstyle\,\pm0.022}$ & $23.211{\scriptstyle\,\pm0.421}$ & $0.640{\scriptstyle\,\pm0.056}$ & $22.873{\scriptstyle\,\pm0.655}$ & $0.436{\scriptstyle\,\pm0.017}$ & $25.281{\scriptstyle\,\pm0.504}$ & $0.841{\scriptstyle\,\pm0.078}$ & $16.682{\scriptstyle\,\pm1.717}$ & $0.805{\scriptstyle\,\pm0.041}$ & $14.045{\scriptstyle\,\pm0.491}$ \\
    \bottomrule
  \end{tabular}}
  \caption{WFG, all methods (two blocks). Shading as in Table~\ref{tab:res_wfg}.}
  \label{tab:res_wfg_full}
\end{table}

\begin{table}[!htbp]
  \centering
  \scriptsize
  \setlength{\tabcolsep}{2.5pt}
  \resizebox{\textwidth}{!}{%
  \begin{tabular}{lcccccccccccc}
    \toprule
    Problem & \multicolumn{2}{c}{TWARD-S} & \multicolumn{2}{c}{TWARD} & \multicolumn{2}{c}{HVGrad} & \multicolumn{2}{c}{MOO-SVGD} & \multicolumn{2}{c}{soft-Tche} & \multicolumn{2}{c}{EPO} \\
    \cmidrule(lr){2-3} \cmidrule(lr){4-5} \cmidrule(lr){6-7} \cmidrule(lr){8-9} \cmidrule(lr){10-11} \cmidrule(lr){12-13}
     & IGD & HV & IGD & HV & IGD & HV & IGD & HV & IGD & HV & IGD & HV \\
    \midrule
    ZCAT1 & \cellcolor[HTML]{E0B089}$0.243{\scriptstyle\,\pm0.013}$ & \cellcolor[HTML]{E0B089}$36.003{\scriptstyle\,\pm0.212}$ & \cellcolor[HTML]{F4D35E}$\mathbf{0.178}{\scriptstyle\,\pm0.010}$ & \cellcolor[HTML]{F4D35E}$\mathbf{36.991}{\scriptstyle\,\pm0.099}$ & \cellcolor[HTML]{C5CDD6}$0.239{\scriptstyle\,\pm0.012}$ & \cellcolor[HTML]{C5CDD6}$36.767{\scriptstyle\,\pm0.122}$ & $0.581{\scriptstyle\,\pm0.052}$ & $31.968{\scriptstyle\,\pm0.673}$ & $0.280{\scriptstyle\,\pm0.010}$ & $35.600{\scriptstyle\,\pm0.176}$ & $0.687{\scriptstyle\,\pm0.071}$ & $24.539{\scriptstyle\,\pm0.875}$ \\
    ZCAT2 & \cellcolor[HTML]{E0B089}$0.180{\scriptstyle\,\pm0.006}$ & \cellcolor[HTML]{E0B089}$45.653{\scriptstyle\,\pm0.064}$ & \cellcolor[HTML]{F4D35E}$\mathbf{0.086}{\scriptstyle\,\pm0.003}$ & \cellcolor[HTML]{F4D35E}$\mathbf{45.863}{\scriptstyle\,\pm0.039}$ & \cellcolor[HTML]{C5CDD6}$0.162{\scriptstyle\,\pm0.012}$ & \cellcolor[HTML]{C5CDD6}$45.801{\scriptstyle\,\pm0.018}$ & $0.234{\scriptstyle\,\pm0.038}$ & $45.271{\scriptstyle\,\pm0.079}$ & $0.397{\scriptstyle\,\pm0.049}$ & $45.075{\scriptstyle\,\pm0.089}$ & $1.058{\scriptstyle\,\pm0.224}$ & $41.394{\scriptstyle\,\pm0.391}$ \\
    ZCAT3 & \cellcolor[HTML]{E0B089}$0.204{\scriptstyle\,\pm0.004}$ & \cellcolor[HTML]{E0B089}$23.657{\scriptstyle\,\pm0.025}$ & \cellcolor[HTML]{F4D35E}$\mathbf{0.130}{\scriptstyle\,\pm0.002}$ & \cellcolor[HTML]{F4D35E}$\mathbf{24.183}{\scriptstyle\,\pm0.029}$ & \cellcolor[HTML]{C5CDD6}$0.200{\scriptstyle\,\pm0.003}$ & \cellcolor[HTML]{C5CDD6}$23.722{\scriptstyle\,\pm0.079}$ & $0.284{\scriptstyle\,\pm0.025}$ & $22.196{\scriptstyle\,\pm0.266}$ & $0.349{\scriptstyle\,\pm0.024}$ & $18.846{\scriptstyle\,\pm0.535}$ & $0.448{\scriptstyle\,\pm0.002}$ & $18.527{\scriptstyle\,\pm0.154}$ \\
    ZCAT4 & \cellcolor[HTML]{E0B089}$0.252{\scriptstyle\,\pm0.008}$ & \cellcolor[HTML]{E0B089}$24.469{\scriptstyle\,\pm0.256}$ & \cellcolor[HTML]{F4D35E}$\mathbf{0.149}{\scriptstyle\,\pm0.004}$ & \cellcolor[HTML]{F4D35E}$\mathbf{25.904}{\scriptstyle\,\pm0.062}$ & \cellcolor[HTML]{C5CDD6}$0.213{\scriptstyle\,\pm0.010}$ & \cellcolor[HTML]{C5CDD6}$25.444{\scriptstyle\,\pm0.085}$ & $0.348{\scriptstyle\,\pm0.028}$ & $23.665{\scriptstyle\,\pm0.340}$ & $0.319{\scriptstyle\,\pm0.017}$ & $23.647{\scriptstyle\,\pm0.322}$ & $0.431{\scriptstyle\,\pm0.012}$ & $20.336{\scriptstyle\,\pm0.440}$ \\
    ZCAT5 & \cellcolor[HTML]{E0B089}$0.169{\scriptstyle\,\pm0.003}$ & $42.891{\scriptstyle\,\pm0.045}$ & \cellcolor[HTML]{F4D35E}$\mathbf{0.110}{\scriptstyle\,\pm0.005}$ & \cellcolor[HTML]{C5CDD6}$43.173{\scriptstyle\,\pm0.035}$ & \cellcolor[HTML]{C5CDD6}$0.154{\scriptstyle\,\pm0.007}$ & \cellcolor[HTML]{F4D35E}$\mathbf{43.208}{\scriptstyle\,\pm0.045}$ & $0.196{\scriptstyle\,\pm0.017}$ & \cellcolor[HTML]{E0B089}$43.063{\scriptstyle\,\pm0.081}$ & $0.257{\scriptstyle\,\pm0.020}$ & $42.146{\scriptstyle\,\pm0.230}$ & $0.495{\scriptstyle\,\pm0.050}$ & $37.774{\scriptstyle\,\pm0.538}$ \\
    ZCAT6 & \cellcolor[HTML]{C5CDD6}$0.235{\scriptstyle\,\pm0.014}$ & \cellcolor[HTML]{E0B089}$26.759{\scriptstyle\,\pm0.091}$ & \cellcolor[HTML]{F4D35E}$\mathbf{0.160}{\scriptstyle\,\pm0.011}$ & \cellcolor[HTML]{F4D35E}$\mathbf{27.747}{\scriptstyle\,\pm0.049}$ & \cellcolor[HTML]{E0B089}$0.247{\scriptstyle\,\pm0.028}$ & \cellcolor[HTML]{C5CDD6}$27.166{\scriptstyle\,\pm0.084}$ & $0.312{\scriptstyle\,\pm0.026}$ & $23.025{\scriptstyle\,\pm1.112}$ & $0.356{\scriptstyle\,\pm0.028}$ & $25.318{\scriptstyle\,\pm0.186}$ & $0.368{\scriptstyle\,\pm0.003}$ & $23.681{\scriptstyle\,\pm0.485}$ \\
    ZCAT7 & \cellcolor[HTML]{C5CDD6}$0.231{\scriptstyle\,\pm0.008}$ & \cellcolor[HTML]{E0B089}$25.044{\scriptstyle\,\pm0.260}$ & \cellcolor[HTML]{F4D35E}$\mathbf{0.148}{\scriptstyle\,\pm0.005}$ & \cellcolor[HTML]{C5CDD6}$25.898{\scriptstyle\,\pm0.068}$ & $0.378{\scriptstyle\,\pm0.017}$ & \cellcolor[HTML]{F4D35E}$\mathbf{25.911}{\scriptstyle\,\pm0.039}$ & \cellcolor[HTML]{E0B089}$0.322{\scriptstyle\,\pm0.010}$ & $24.655{\scriptstyle\,\pm0.279}$ & $0.386{\scriptstyle\,\pm0.029}$ & $22.413{\scriptstyle\,\pm0.101}$ & $0.372{\scriptstyle\,\pm0.017}$ & $19.727{\scriptstyle\,\pm0.304}$ \\
    ZCAT8 & \cellcolor[HTML]{C5CDD6}$0.235{\scriptstyle\,\pm0.017}$ & \cellcolor[HTML]{E0B089}$2.980{\scriptstyle\,\pm0.090}$ & \cellcolor[HTML]{F4D35E}$\mathbf{0.143}{\scriptstyle\,\pm0.013}$ & \cellcolor[HTML]{F4D35E}$\mathbf{3.298}{\scriptstyle\,\pm0.060}$ & $0.410{\scriptstyle\,\pm0.032}$ & $2.441{\scriptstyle\,\pm0.035}$ & \cellcolor[HTML]{E0B089}$0.240{\scriptstyle\,\pm0.030}$ & \cellcolor[HTML]{C5CDD6}$2.996{\scriptstyle\,\pm0.074}$ & $0.383{\scriptstyle\,\pm0.023}$ & $2.460{\scriptstyle\,\pm0.024}$ & $0.383{\scriptstyle\,\pm0.016}$ & $2.196{\scriptstyle\,\pm0.123}$ \\
    ZCAT9 & \cellcolor[HTML]{E0B089}$0.284{\scriptstyle\,\pm0.015}$ & \cellcolor[HTML]{E0B089}$13.144{\scriptstyle\,\pm0.150}$ & \cellcolor[HTML]{F4D35E}$\mathbf{0.209}{\scriptstyle\,\pm0.008}$ & \cellcolor[HTML]{C5CDD6}$13.187{\scriptstyle\,\pm0.081}$ & \cellcolor[HTML]{C5CDD6}$0.280{\scriptstyle\,\pm0.008}$ & \cellcolor[HTML]{F4D35E}$\mathbf{13.260}{\scriptstyle\,\pm0.070}$ & $0.429{\scriptstyle\,\pm0.062}$ & $11.335{\scriptstyle\,\pm0.459}$ & $0.416{\scriptstyle\,\pm0.023}$ & $12.353{\scriptstyle\,\pm0.191}$ & $0.501{\scriptstyle\,\pm0.041}$ & $10.364{\scriptstyle\,\pm0.596}$ \\
    ZCAT10 & \cellcolor[HTML]{C5CDD6}$0.119{\scriptstyle\,\pm0.003}$ & \cellcolor[HTML]{F4D35E}$\mathbf{6.041}{\scriptstyle\,\pm0.042}$ & \cellcolor[HTML]{F4D35E}$\mathbf{0.093}{\scriptstyle\,\pm0.002}$ & \cellcolor[HTML]{C5CDD6}$6.007{\scriptstyle\,\pm0.032}$ & \cellcolor[HTML]{E0B089}$0.143{\scriptstyle\,\pm0.005}$ & \cellcolor[HTML]{E0B089}$5.994{\scriptstyle\,\pm0.033}$ & $0.229{\scriptstyle\,\pm0.020}$ & $5.440{\scriptstyle\,\pm0.191}$ & $0.323{\scriptstyle\,\pm0.029}$ & $5.520{\scriptstyle\,\pm0.076}$ & $0.237{\scriptstyle\,\pm0.006}$ & $5.291{\scriptstyle\,\pm0.249}$ \\
    ZCAT11 & \cellcolor[HTML]{E0B089}$0.264{\scriptstyle\,\pm0.014}$ & \cellcolor[HTML]{E0B089}$23.436{\scriptstyle\,\pm0.150}$ & \cellcolor[HTML]{F4D35E}$\mathbf{0.186}{\scriptstyle\,\pm0.006}$ & \cellcolor[HTML]{F4D35E}$\mathbf{24.055}{\scriptstyle\,\pm0.106}$ & \cellcolor[HTML]{C5CDD6}$0.236{\scriptstyle\,\pm0.016}$ & \cellcolor[HTML]{C5CDD6}$24.051{\scriptstyle\,\pm0.313}$ & $0.329{\scriptstyle\,\pm0.035}$ & $22.767{\scriptstyle\,\pm0.573}$ & $0.431{\scriptstyle\,\pm0.023}$ & $21.898{\scriptstyle\,\pm0.384}$ & $0.532{\scriptstyle\,\pm0.030}$ & $19.277{\scriptstyle\,\pm0.988}$ \\
    ZCAT12 & \cellcolor[HTML]{E0B089}$0.236{\scriptstyle\,\pm0.005}$ & \cellcolor[HTML]{E0B089}$11.125{\scriptstyle\,\pm0.091}$ & \cellcolor[HTML]{F4D35E}$\mathbf{0.140}{\scriptstyle\,\pm0.006}$ & \cellcolor[HTML]{F4D35E}$\mathbf{11.724}{\scriptstyle\,\pm0.044}$ & \cellcolor[HTML]{C5CDD6}$0.213{\scriptstyle\,\pm0.006}$ & \cellcolor[HTML]{C5CDD6}$11.253{\scriptstyle\,\pm0.111}$ & $0.272{\scriptstyle\,\pm0.006}$ & $10.414{\scriptstyle\,\pm0.151}$ & $0.388{\scriptstyle\,\pm0.023}$ & $9.727{\scriptstyle\,\pm0.132}$ & $0.451{\scriptstyle\,\pm0.038}$ & $7.779{\scriptstyle\,\pm0.389}$ \\
    ZCAT13 & $0.353{\scriptstyle\,\pm0.053}$ & $29.336{\scriptstyle\,\pm0.797}$ & \cellcolor[HTML]{F4D35E}$\mathbf{0.157}{\scriptstyle\,\pm0.005}$ & \cellcolor[HTML]{C5CDD6}$31.366{\scriptstyle\,\pm0.072}$ & \cellcolor[HTML]{C5CDD6}$0.230{\scriptstyle\,\pm0.010}$ & \cellcolor[HTML]{F4D35E}$\mathbf{31.427}{\scriptstyle\,\pm0.042}$ & \cellcolor[HTML]{E0B089}$0.333{\scriptstyle\,\pm0.035}$ & \cellcolor[HTML]{E0B089}$29.625{\scriptstyle\,\pm0.479}$ & $0.511{\scriptstyle\,\pm0.081}$ & $26.466{\scriptstyle\,\pm0.653}$ & $0.834{\scriptstyle\,\pm0.036}$ & $25.544{\scriptstyle\,\pm0.734}$ \\
    ZCAT14 & $0.162{\scriptstyle\,\pm0.021}$ & \cellcolor[HTML]{E0B089}$17.406{\scriptstyle\,\pm0.078}$ & \cellcolor[HTML]{C5CDD6}$0.103{\scriptstyle\,\pm0.004}$ & $17.332{\scriptstyle\,\pm0.070}$ & \cellcolor[HTML]{F4D35E}$\mathbf{0.102}{\scriptstyle\,\pm0.015}$ & \cellcolor[HTML]{F4D35E}$\mathbf{17.636}{\scriptstyle\,\pm0.050}$ & $0.288{\scriptstyle\,\pm0.037}$ & $16.432{\scriptstyle\,\pm0.268}$ & \cellcolor[HTML]{E0B089}$0.126{\scriptstyle\,\pm0.009}$ & \cellcolor[HTML]{C5CDD6}$17.422{\scriptstyle\,\pm0.092}$ & $0.258{\scriptstyle\,\pm0.022}$ & $16.158{\scriptstyle\,\pm0.196}$ \\
    ZCAT15 & \cellcolor[HTML]{C5CDD6}$0.066{\scriptstyle\,\pm0.007}$ & \cellcolor[HTML]{F4D35E}$\mathbf{21.521}{\scriptstyle\,\pm0.102}$ & \cellcolor[HTML]{F4D35E}$\mathbf{0.062}{\scriptstyle\,\pm0.006}$ & \cellcolor[HTML]{C5CDD6}$21.449{\scriptstyle\,\pm0.047}$ & \cellcolor[HTML]{E0B089}$0.111{\scriptstyle\,\pm0.020}$ & \cellcolor[HTML]{E0B089}$21.348{\scriptstyle\,\pm0.286}$ & $0.237{\scriptstyle\,\pm0.048}$ & $20.382{\scriptstyle\,\pm0.247}$ & $0.143{\scriptstyle\,\pm0.022}$ & $21.116{\scriptstyle\,\pm0.110}$ & $0.263{\scriptstyle\,\pm0.037}$ & $19.449{\scriptstyle\,\pm0.397}$ \\
    ZCAT16 & \cellcolor[HTML]{C5CDD6}$0.201{\scriptstyle\,\pm0.032}$ & \cellcolor[HTML]{C5CDD6}$20.305{\scriptstyle\,\pm0.109}$ & \cellcolor[HTML]{F4D35E}$\mathbf{0.130}{\scriptstyle\,\pm0.015}$ & \cellcolor[HTML]{F4D35E}$\mathbf{20.583}{\scriptstyle\,\pm0.022}$ & \cellcolor[HTML]{E0B089}$0.238{\scriptstyle\,\pm0.080}$ & \cellcolor[HTML]{E0B089}$20.144{\scriptstyle\,\pm0.410}$ & $0.317{\scriptstyle\,\pm0.055}$ & $19.935{\scriptstyle\,\pm0.144}$ & $0.316{\scriptstyle\,\pm0.034}$ & $19.466{\scriptstyle\,\pm0.283}$ & $0.413{\scriptstyle\,\pm0.026}$ & $18.135{\scriptstyle\,\pm0.190}$ \\
    ZCAT17 & $0.242{\scriptstyle\,\pm0.023}$ & $42.506{\scriptstyle\,\pm0.081}$ & \cellcolor[HTML]{E0B089}$0.229{\scriptstyle\,\pm0.142}$ & \cellcolor[HTML]{F4D35E}$\mathbf{43.215}{\scriptstyle\,\pm0.339}$ & \cellcolor[HTML]{F4D35E}$\mathbf{0.203}{\scriptstyle\,\pm0.019}$ & \cellcolor[HTML]{E0B089}$42.806{\scriptstyle\,\pm0.201}$ & \cellcolor[HTML]{C5CDD6}$0.213{\scriptstyle\,\pm0.021}$ & $42.410{\scriptstyle\,\pm0.420}$ & $0.259{\scriptstyle\,\pm0.019}$ & $42.805{\scriptstyle\,\pm0.125}$ & $0.382{\scriptstyle\,\pm0.036}$ & $40.867{\scriptstyle\,\pm0.458}$ \\
    ZCAT18 & $0.268{\scriptstyle\,\pm0.032}$ & $23.938{\scriptstyle\,\pm0.780}$ & \cellcolor[HTML]{F4D35E}$\mathbf{0.126}{\scriptstyle\,\pm0.005}$ & \cellcolor[HTML]{C5CDD6}$26.223{\scriptstyle\,\pm0.045}$ & \cellcolor[HTML]{C5CDD6}$0.172{\scriptstyle\,\pm0.009}$ & \cellcolor[HTML]{F4D35E}$\mathbf{26.238}{\scriptstyle\,\pm0.094}$ & $0.239{\scriptstyle\,\pm0.015}$ & \cellcolor[HTML]{E0B089}$25.568{\scriptstyle\,\pm0.215}$ & $0.288{\scriptstyle\,\pm0.026}$ & $24.884{\scriptstyle\,\pm0.184}$ & $0.345{\scriptstyle\,\pm0.045}$ & $21.712{\scriptstyle\,\pm1.025}$ \\
    ZCAT19 & \cellcolor[HTML]{E0B089}$0.197{\scriptstyle\,\pm0.015}$ & $23.054{\scriptstyle\,\pm0.132}$ & \cellcolor[HTML]{F4D35E}$\mathbf{0.127}{\scriptstyle\,\pm0.006}$ & \cellcolor[HTML]{F4D35E}$\mathbf{24.004}{\scriptstyle\,\pm0.097}$ & \cellcolor[HTML]{C5CDD6}$0.180{\scriptstyle\,\pm0.027}$ & \cellcolor[HTML]{C5CDD6}$23.667{\scriptstyle\,\pm0.208}$ & $0.353{\scriptstyle\,\pm0.039}$ & $21.824{\scriptstyle\,\pm0.195}$ & $0.204{\scriptstyle\,\pm0.018}$ & \cellcolor[HTML]{E0B089}$23.090{\scriptstyle\,\pm0.165}$ & $0.316{\scriptstyle\,\pm0.035}$ & $19.618{\scriptstyle\,\pm0.630}$ \\
    ZCAT20 & $0.326{\scriptstyle\,\pm0.132}$ & $23.440{\scriptstyle\,\pm0.128}$ & \cellcolor[HTML]{F4D35E}$\mathbf{0.161}{\scriptstyle\,\pm0.008}$ & \cellcolor[HTML]{E0B089}$24.400{\scriptstyle\,\pm0.181}$ & \cellcolor[HTML]{C5CDD6}$0.191{\scriptstyle\,\pm0.010}$ & \cellcolor[HTML]{F4D35E}$\mathbf{24.495}{\scriptstyle\,\pm0.161}$ & \cellcolor[HTML]{E0B089}$0.227{\scriptstyle\,\pm0.036}$ & \cellcolor[HTML]{C5CDD6}$24.473{\scriptstyle\,\pm0.299}$ & $0.456{\scriptstyle\,\pm0.086}$ & $23.873{\scriptstyle\,\pm0.177}$ & $0.403{\scriptstyle\,\pm0.024}$ & $18.741{\scriptstyle\,\pm0.821}$ \\
    \bottomrule
  \end{tabular}}
  \\[0.6em]
  \resizebox{\textwidth}{!}{%
  \begin{tabular}{lcccccccccccc}
    \toprule
    Problem & \multicolumn{2}{c}{PBI} & \multicolumn{2}{c}{PMGDA} & \multicolumn{2}{c}{MGDA-UB} & \multicolumn{2}{c}{Tche} & \multicolumn{2}{c}{LS} & \multicolumn{2}{c}{PMTL} \\
    \cmidrule(lr){2-3} \cmidrule(lr){4-5} \cmidrule(lr){6-7} \cmidrule(lr){8-9} \cmidrule(lr){10-11} \cmidrule(lr){12-13}
     & IGD & HV & IGD & HV & IGD & HV & IGD & HV & IGD & HV & IGD & HV \\
    \midrule
    ZCAT1 & $1.000{\scriptstyle\,\pm0.033}$ & $25.135{\scriptstyle\,\pm0.470}$ & $0.487{\scriptstyle\,\pm0.083}$ & $29.539{\scriptstyle\,\pm0.273}$ & $0.679{\scriptstyle\,\pm0.091}$ & $30.423{\scriptstyle\,\pm0.981}$ & $0.646{\scriptstyle\,\pm0.045}$ & $29.182{\scriptstyle\,\pm0.636}$ & $0.485{\scriptstyle\,\pm0.035}$ & $33.134{\scriptstyle\,\pm0.486}$ & $2.410{\scriptstyle\,\pm0.065}$ & $0.000{\scriptstyle\,\pm0.000}$ \\
    ZCAT2 & $0.383{\scriptstyle\,\pm0.059}$ & $45.097{\scriptstyle\,\pm0.114}$ & $0.606{\scriptstyle\,\pm0.067}$ & $40.877{\scriptstyle\,\pm0.651}$ & $0.290{\scriptstyle\,\pm0.046}$ & $44.538{\scriptstyle\,\pm0.344}$ & $1.700{\scriptstyle\,\pm0.099}$ & $41.725{\scriptstyle\,\pm0.198}$ & $0.727{\scriptstyle\,\pm0.274}$ & $44.505{\scriptstyle\,\pm0.195}$ & $3.139{\scriptstyle\,\pm0.154}$ & $0.000{\scriptstyle\,\pm0.000}$ \\
    ZCAT3 & $0.637{\scriptstyle\,\pm0.054}$ & $19.003{\scriptstyle\,\pm0.516}$ & $0.453{\scriptstyle\,\pm0.021}$ & $17.187{\scriptstyle\,\pm0.153}$ & $0.351{\scriptstyle\,\pm0.020}$ & $21.371{\scriptstyle\,\pm0.483}$ & $0.619{\scriptstyle\,\pm0.018}$ & $17.793{\scriptstyle\,\pm0.384}$ & $0.511{\scriptstyle\,\pm0.049}$ & $17.626{\scriptstyle\,\pm0.596}$ & $2.443{\scriptstyle\,\pm0.038}$ & $0.000{\scriptstyle\,\pm0.000}$ \\
    ZCAT4 & $0.535{\scriptstyle\,\pm0.042}$ & $21.549{\scriptstyle\,\pm0.285}$ & $0.440{\scriptstyle\,\pm0.032}$ & $19.148{\scriptstyle\,\pm0.670}$ & $0.373{\scriptstyle\,\pm0.031}$ & $23.475{\scriptstyle\,\pm0.309}$ & $0.740{\scriptstyle\,\pm0.076}$ & $10.786{\scriptstyle\,\pm1.194}$ & $0.552{\scriptstyle\,\pm0.057}$ & $21.565{\scriptstyle\,\pm0.602}$ & $3.532{\scriptstyle\,\pm0.239}$ & $0.000{\scriptstyle\,\pm0.000}$ \\
    ZCAT5 & $0.243{\scriptstyle\,\pm0.018}$ & $41.625{\scriptstyle\,\pm0.525}$ & $0.414{\scriptstyle\,\pm0.041}$ & $38.096{\scriptstyle\,\pm0.503}$ & $0.262{\scriptstyle\,\pm0.026}$ & $41.129{\scriptstyle\,\pm0.922}$ & $0.509{\scriptstyle\,\pm0.038}$ & $37.974{\scriptstyle\,\pm0.831}$ & $0.216{\scriptstyle\,\pm0.022}$ & $41.928{\scriptstyle\,\pm0.530}$ & $2.582{\scriptstyle\,\pm0.145}$ & $0.000{\scriptstyle\,\pm0.000}$ \\
    ZCAT6 & $0.727{\scriptstyle\,\pm0.172}$ & $16.497{\scriptstyle\,\pm2.456}$ & $0.383{\scriptstyle\,\pm0.016}$ & $24.022{\scriptstyle\,\pm0.240}$ & $0.459{\scriptstyle\,\pm0.084}$ & $19.620{\scriptstyle\,\pm2.659}$ & $0.489{\scriptstyle\,\pm0.062}$ & $20.228{\scriptstyle\,\pm0.543}$ & $0.811{\scriptstyle\,\pm0.160}$ & $13.545{\scriptstyle\,\pm2.531}$ & $2.776{\scriptstyle\,\pm0.098}$ & $0.000{\scriptstyle\,\pm0.000}$ \\
    ZCAT7 & $0.482{\scriptstyle\,\pm0.034}$ & $23.685{\scriptstyle\,\pm0.283}$ & $0.707{\scriptstyle\,\pm0.042}$ & $20.127{\scriptstyle\,\pm0.490}$ & $0.332{\scriptstyle\,\pm0.037}$ & $24.169{\scriptstyle\,\pm0.362}$ & $0.505{\scriptstyle\,\pm0.026}$ & $17.782{\scriptstyle\,\pm0.293}$ & $0.509{\scriptstyle\,\pm0.058}$ & $24.449{\scriptstyle\,\pm0.086}$ & $2.557{\scriptstyle\,\pm0.150}$ & $0.000{\scriptstyle\,\pm0.000}$ \\
    ZCAT8 & $0.432{\scriptstyle\,\pm0.010}$ & $2.014{\scriptstyle\,\pm0.044}$ & $0.376{\scriptstyle\,\pm0.042}$ & $2.235{\scriptstyle\,\pm0.082}$ & $0.291{\scriptstyle\,\pm0.023}$ & $2.365{\scriptstyle\,\pm0.111}$ & $0.625{\scriptstyle\,\pm0.031}$ & $1.165{\scriptstyle\,\pm0.117}$ & $0.633{\scriptstyle\,\pm0.129}$ & $1.820{\scriptstyle\,\pm0.193}$ & $2.595{\scriptstyle\,\pm0.113}$ & $0.000{\scriptstyle\,\pm0.000}$ \\
    ZCAT9 & $0.604{\scriptstyle\,\pm0.049}$ & $9.142{\scriptstyle\,\pm0.516}$ & $0.626{\scriptstyle\,\pm0.067}$ & $9.339{\scriptstyle\,\pm0.517}$ & $0.465{\scriptstyle\,\pm0.060}$ & $11.022{\scriptstyle\,\pm0.317}$ & $0.781{\scriptstyle\,\pm0.078}$ & $7.227{\scriptstyle\,\pm0.221}$ & $0.913{\scriptstyle\,\pm0.205}$ & $11.052{\scriptstyle\,\pm0.539}$ & $3.173{\scriptstyle\,\pm0.369}$ & $0.000{\scriptstyle\,\pm0.000}$ \\
    ZCAT10 & $0.274{\scriptstyle\,\pm0.046}$ & $5.562{\scriptstyle\,\pm0.042}$ & $0.288{\scriptstyle\,\pm0.036}$ & $5.447{\scriptstyle\,\pm0.105}$ & $0.237{\scriptstyle\,\pm0.021}$ & $5.318{\scriptstyle\,\pm0.218}$ & $0.666{\scriptstyle\,\pm0.100}$ & $3.260{\scriptstyle\,\pm0.323}$ & $0.277{\scriptstyle\,\pm0.034}$ & $5.563{\scriptstyle\,\pm0.053}$ & $2.622{\scriptstyle\,\pm0.142}$ & $0.000{\scriptstyle\,\pm0.000}$ \\
    ZCAT11 & $0.480{\scriptstyle\,\pm0.028}$ & $22.037{\scriptstyle\,\pm0.346}$ & $0.445{\scriptstyle\,\pm0.037}$ & $19.944{\scriptstyle\,\pm0.603}$ & $0.456{\scriptstyle\,\pm0.008}$ & $20.478{\scriptstyle\,\pm0.157}$ & $0.734{\scriptstyle\,\pm0.072}$ & $15.392{\scriptstyle\,\pm0.546}$ & $0.449{\scriptstyle\,\pm0.029}$ & $22.208{\scriptstyle\,\pm0.281}$ & $2.551{\scriptstyle\,\pm0.101}$ & $0.002{\scriptstyle\,\pm0.005}$ \\
    ZCAT12 & $0.503{\scriptstyle\,\pm0.036}$ & $9.588{\scriptstyle\,\pm0.107}$ & $0.388{\scriptstyle\,\pm0.027}$ & $9.113{\scriptstyle\,\pm0.105}$ & $0.295{\scriptstyle\,\pm0.024}$ & $10.136{\scriptstyle\,\pm0.301}$ & $0.640{\scriptstyle\,\pm0.066}$ & $6.080{\scriptstyle\,\pm0.629}$ & $0.453{\scriptstyle\,\pm0.040}$ & $9.699{\scriptstyle\,\pm0.125}$ & $2.507{\scriptstyle\,\pm0.104}$ & $0.000{\scriptstyle\,\pm0.000}$ \\
    ZCAT13 & $0.710{\scriptstyle\,\pm0.019}$ & $28.961{\scriptstyle\,\pm0.159}$ & $0.398{\scriptstyle\,\pm0.021}$ & $27.966{\scriptstyle\,\pm0.351}$ & $0.490{\scriptstyle\,\pm0.045}$ & $27.157{\scriptstyle\,\pm0.814}$ & $0.853{\scriptstyle\,\pm0.082}$ & $21.605{\scriptstyle\,\pm0.636}$ & $0.725{\scriptstyle\,\pm0.026}$ & $29.387{\scriptstyle\,\pm0.127}$ & $2.588{\scriptstyle\,\pm0.185}$ & $0.000{\scriptstyle\,\pm0.000}$ \\
    ZCAT14 & $0.135{\scriptstyle\,\pm0.017}$ & $17.237{\scriptstyle\,\pm0.138}$ & $0.357{\scriptstyle\,\pm0.031}$ & $14.989{\scriptstyle\,\pm0.286}$ & $0.261{\scriptstyle\,\pm0.030}$ & $16.590{\scriptstyle\,\pm0.181}$ & $0.797{\scriptstyle\,\pm0.103}$ & $11.210{\scriptstyle\,\pm0.643}$ & $0.132{\scriptstyle\,\pm0.033}$ & $17.320{\scriptstyle\,\pm0.125}$ & $3.079{\scriptstyle\,\pm0.190}$ & $0.000{\scriptstyle\,\pm0.000}$ \\
    ZCAT15 & $0.252{\scriptstyle\,\pm0.054}$ & $20.527{\scriptstyle\,\pm0.200}$ & $0.279{\scriptstyle\,\pm0.029}$ & $19.010{\scriptstyle\,\pm0.228}$ & $0.185{\scriptstyle\,\pm0.032}$ & $21.044{\scriptstyle\,\pm0.136}$ & $0.711{\scriptstyle\,\pm0.091}$ & $11.877{\scriptstyle\,\pm0.989}$ & $0.194{\scriptstyle\,\pm0.032}$ & $20.993{\scriptstyle\,\pm0.080}$ & $3.231{\scriptstyle\,\pm0.248}$ & $0.000{\scriptstyle\,\pm0.000}$ \\
    ZCAT16 & $0.400{\scriptstyle\,\pm0.071}$ & $19.707{\scriptstyle\,\pm0.186}$ & $0.506{\scriptstyle\,\pm0.059}$ & $16.971{\scriptstyle\,\pm0.715}$ & $0.329{\scriptstyle\,\pm0.056}$ & $19.884{\scriptstyle\,\pm0.132}$ & $1.000{\scriptstyle\,\pm0.084}$ & $11.151{\scriptstyle\,\pm1.888}$ & $0.488{\scriptstyle\,\pm0.044}$ & $19.498{\scriptstyle\,\pm0.107}$ & $3.236{\scriptstyle\,\pm0.285}$ & $0.000{\scriptstyle\,\pm0.000}$ \\
    ZCAT17 & $0.315{\scriptstyle\,\pm0.037}$ & $42.434{\scriptstyle\,\pm0.142}$ & $0.395{\scriptstyle\,\pm0.047}$ & $38.913{\scriptstyle\,\pm1.242}$ & $0.461{\scriptstyle\,\pm0.030}$ & $42.300{\scriptstyle\,\pm0.203}$ & $0.508{\scriptstyle\,\pm0.066}$ & $36.575{\scriptstyle\,\pm0.633}$ & $0.247{\scriptstyle\,\pm0.012}$ & \cellcolor[HTML]{C5CDD6}$42.879{\scriptstyle\,\pm0.188}$ & $2.045{\scriptstyle\,\pm0.187}$ & $0.010{\scriptstyle\,\pm0.021}$ \\
    ZCAT18 & $0.270{\scriptstyle\,\pm0.018}$ & $24.873{\scriptstyle\,\pm0.311}$ & $0.345{\scriptstyle\,\pm0.031}$ & $22.586{\scriptstyle\,\pm0.338}$ & \cellcolor[HTML]{E0B089}$0.227{\scriptstyle\,\pm0.016}$ & $25.022{\scriptstyle\,\pm0.266}$ & $0.553{\scriptstyle\,\pm0.060}$ & $17.080{\scriptstyle\,\pm0.267}$ & $0.273{\scriptstyle\,\pm0.019}$ & $24.690{\scriptstyle\,\pm0.420}$ & $3.075{\scriptstyle\,\pm0.105}$ & $0.000{\scriptstyle\,\pm0.000}$ \\
    ZCAT19 & $0.242{\scriptstyle\,\pm0.023}$ & $22.766{\scriptstyle\,\pm0.312}$ & $0.341{\scriptstyle\,\pm0.048}$ & $20.994{\scriptstyle\,\pm0.223}$ & $0.312{\scriptstyle\,\pm0.034}$ & $22.094{\scriptstyle\,\pm0.361}$ & $0.550{\scriptstyle\,\pm0.053}$ & $14.623{\scriptstyle\,\pm0.477}$ & $0.205{\scriptstyle\,\pm0.014}$ & $23.031{\scriptstyle\,\pm0.170}$ & $2.430{\scriptstyle\,\pm0.344}$ & $0.217{\scriptstyle\,\pm0.434}$ \\
    ZCAT20 & $0.637{\scriptstyle\,\pm0.156}$ & $22.330{\scriptstyle\,\pm0.489}$ & $0.640{\scriptstyle\,\pm0.183}$ & $19.662{\scriptstyle\,\pm0.536}$ & $0.238{\scriptstyle\,\pm0.018}$ & $23.579{\scriptstyle\,\pm0.188}$ & $0.424{\scriptstyle\,\pm0.047}$ & $17.448{\scriptstyle\,\pm0.621}$ & $0.655{\scriptstyle\,\pm0.112}$ & $23.199{\scriptstyle\,\pm0.333}$ & $2.364{\scriptstyle\,\pm0.570}$ & $0.316{\scriptstyle\,\pm0.631}$ \\
    \bottomrule
  \end{tabular}}
  \caption{ZCAT, all methods (two blocks). Shading as in Table~\ref{tab:res_zcat}.}
  \label{tab:res_zcat_full}
\end{table}

\subsection{UCI Adult accuracy--fairness fronts}
\label{app:adult}
\begin{figure}[h!]
  \centering
  \includegraphics[width=\linewidth]{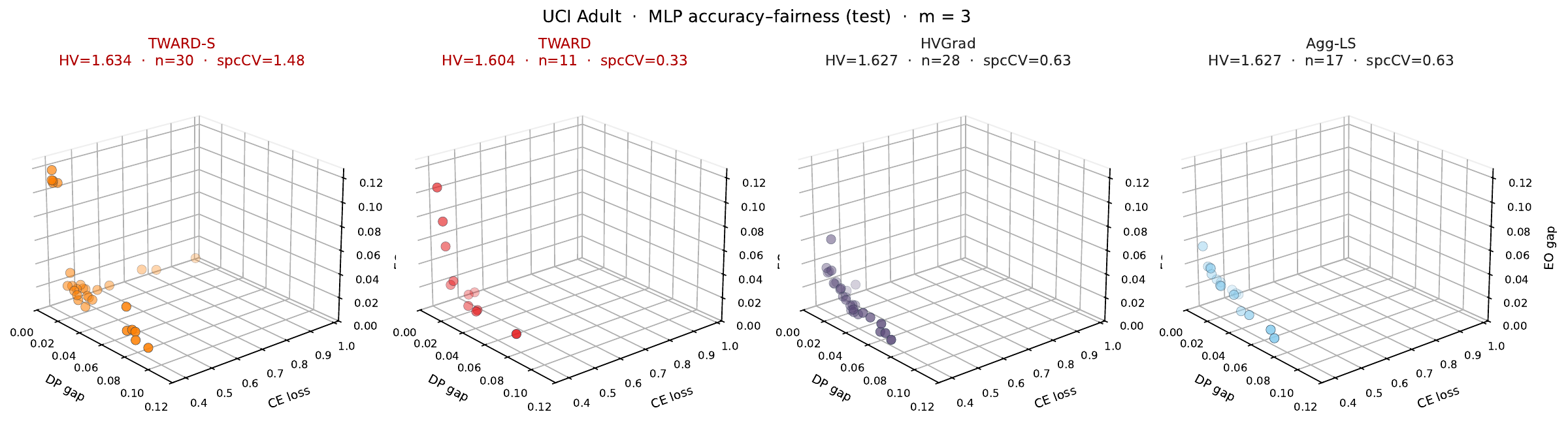}
  \caption{UCI Adult, $m{=}3$: test accuracy--fairness fronts}
  \label{fig:adult}
\end{figure}

TWARD-S and TWARD use the $\kappa$-restore default. The baselines use 48
preference rays and 200 Adam steps. Figure~\ref{fig:adult} shows the test fronts
behind Table~\ref{tab:fairness} (Section~\ref{sec:exp:fair}). Axes are
demographic-parity gap, cross-entropy and equalized-odds gap (all minimised).

\FloatBarrier
\section{Additional analyses and experiments}
\label{app:revision}

Unless stated otherwise, the experiments in this appendix use the problems,
reference fronts, tuned configurations and held-out seeds 1--5 of
Section~\ref{sec:exp}, at the matched budget of 160k Jacobians.

\FloatBarrier
\subsection{Accuracy of the weight update on curved and degenerate fronts}
\label{app:lift-error}

The lift~\eqref{eq:dlamdF} holds the front normal fixed. Here we bound its error
when the normal turns, and measure it. Take one particle converged under the
weights $\lambda$, with scaled objectives $g=(F-z)/s$ and softmax weights $\pi$
\eqref{eq:stch-grad}. The repulsion asks for the move $v=\hat r/s$. The lift sets
$\log\lambda'=\log\lambda-v/\tau$, and after $x$ converges again under $\lambda'$
the particle has moved by $g'-g$. We work to first order in $v$. At a converged
point $\sum_i\pi_i\nabla g_i(x)=0$, so $\pi^\top(g'-g)=0$, i.e.\ the particle moves
only along the front, whose normal is $\pi$. On a flat patch
Section~\ref{sec:method-tts} gives $g'-g=Pv$ with $P=I-\mathbf 1\pi^\top$. For a
curved front, \eqref{eq:softmax-inverse} can be rewritten as
$g=-\tau\log\lambda+\tau\log\pi+\tau\log Z\,\mathbf 1$. Writing this at both
converged points, subtracting, and applying $P$, which removes the part along
$\mathbf 1$ and leaves $g'-g$ unchanged, gives
\begin{equation}
\label{eq:move-app}
g'-g=Pv+\tau P(\log\pi'-\log\pi).
\end{equation}
On a flat patch $\pi'=\pi$ and the move is exactly $Pv$. On a curved front the last
term is the whole error, and it appears only because the normal turns. If $\alpha$
is the rate at which the normal turns, $\norm{P(\log\pi'-\log\pi)}\le\alpha\norm{g'-g}$,
so whenever $\tau\alpha<1$,
\begin{equation}
\label{eq:lift-bound}
\frac{\norm{g'-g-Pv}}{\norm{Pv}}\ \le\ \frac{\tau\alpha}{1-\tau\alpha}.
\end{equation}
The error does not depend on $v$, so smaller steps do not reduce it. This assumes
that $x$ converges again to the nearby point, and it holds inside each component
of a disconnected front. A particle at the edge of a component that is pushed
outwards stays there or jumps to another component, and the outer loop covers this
with new genomes. On degenerate fronts $\alpha$ is not defined, but the particle
still moves only along the front. The error of the lift changes where a point
ends on the front, not whether it is stationary, since every archived point
passes the convergence test.

\begin{figure}[h!]
\centering
\includegraphics[width=\linewidth]{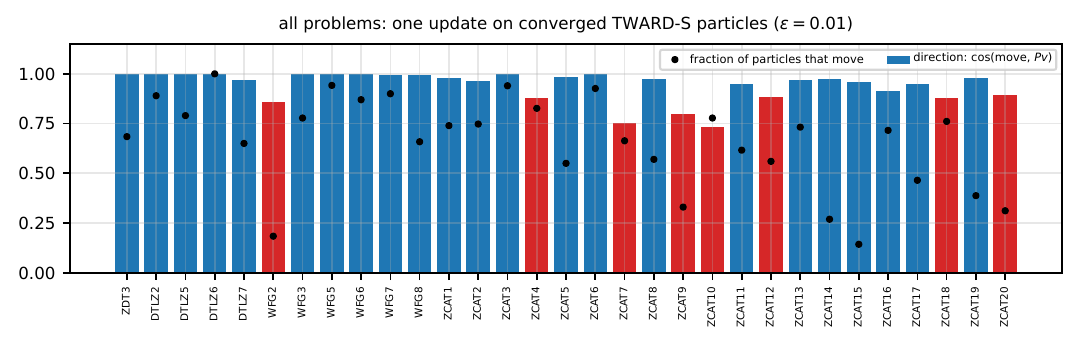}
\caption{One weight update on converged TWARD-S particles, step size 0.01. Bars:
median cosine between the actual move $g'-g$ and the predicted move $Pv$ (red:
below 0.9).}
\label{fig:lift-error}
\end{figure}

To measure the error we apply one update with step size 0.01 to converged TWARD-S
particles of all 33 problems, let them converge again, and compare the actual move
$g'-g$ with the predicted move $Pv$ (Figure~\ref{fig:lift-error},
Table~\ref{tab:lift-error}). Over all problems the median cosine is 0.97. It is
below 0.9 only on problems tuned with $\tau\ge0.5$ or with sharp curvature, where
$\tau\alpha$ is large and \eqref{eq:lift-bound} gives no guarantee. Particles that
do not move sit at the edge of the front or of a component (e.g.\ DTLZ7), or
belong to problems tuned with $\tau\ge0.5$. Halving or doubling the step leaves
the error unchanged, as \eqref{eq:lift-bound} predicts. On the degenerate fronts
DTLZ5, DTLZ6 and WFG3 the particles move almost exactly in the predicted
direction, since the repulsion acts between neighbours on the same curve. The lift
does not explain the gaps of TWARD on WFG1 and WFG3. On WFG3 it is as accurate as
elsewhere, and on WFG1 no TWARD-S particle passes the convergence test even before
the update.

\begin{table}[h!]
\centering\small
\caption{Actual vs.\ predicted move at step size 0.01 (converged particles, cosine
over the particles that move).}
\label{tab:lift-error}
\begin{tabular}{llccc}
\toprule
Problem & Front & cos$(g'-g,\,Pv)$ & $\norm{g'-g}/\norm{Pv}$ & particles not moving\\
\midrule
DTLZ2 & concave & 0.998 & 1.12 & 11\%\\
DTLZ5 & degenerate & 1.000 & 1.09 & 21\%\\
DTLZ6 & degenerate & 1.000 & 1.11 & 0\%\\
DTLZ7 & disconnected & 0.971 & 0.34 & 35\%\\
WFG3 & degenerate & 1.000 & 1.00 & 22\%\\
WFG7 & concave & 0.995 & 1.07 & 10\%\\
ZCAT3 & curved Pareto set & 1.000 & 1.00 & 6\%\\
\bottomrule
\end{tabular}
\end{table}

\FloatBarrier
\subsection{The coupled two-time-scale dynamics}
\label{app:tracking}

Choosing the weights is a bilevel problem. The outer problem places the weights so
that their solutions spread over the front (repulsion,~\eqref{eq:repulse}), and the
inner problem finds those solutions, $x^*(\lambda)\in\argmin_x S_{\lambda,\tau}(x)$.
The outer update only makes sense on converged points, since a point lies on the
front only once its inner problem is solved. A bilevel loop (solve every inner
problem, then update the weights, repeat) is exact but needs a full inner solve per
weight update. Two time scales replace it with a single loop.

Theorem~\ref{thm:iter} holds with the weights frozen. The two-time-scale theorem
\citep{Borkar1997}, \citep[Ch.~6]{Borkar2009} states that the single loop follows
the bilevel loop as $\eta_\lambda/\eta_x\to0$. Intuitively, if the weights move
slowly relative to $x$, then between two weight updates the particles have many
steps to catch the current solutions $x^*(\lambda)$, so when the repulsion is
evaluated they are already close to the points a bilevel loop would have used. What
is left is the lag at the fixed ratio we use, i.e.\ how far $x_n$ is from
$x^*(\lambda_n)$, the solution for its current weights. If the inner minimiser is
non-degenerate ($\nabla^2_xS_{\lambda,\tau}\succeq\mu I$, the only new assumption on
the problem) and the weight step is bounded (\eqref{eq:gtilde} divides the
repulsion by $\bar r$), each $x$-step contracts the distance to the current
$x^*(\lambda)$ while that target moves by at most $c\,\eta_\lambda$ per step, so the
distance settles at
\begin{equation}
\label{eq:lag-app}
\norm{x_n-x^*(\lambda_n)}\ \le\ \frac{c}{\mu}\,\frac{\eta_\lambda}{\eta_x}.
\end{equation}
The weights follow the bilevel loop to the same order. The bound holds for any
weight motion of bounded speed, so adapting the weights continuously through the
repulsion does not destabilise the fast scale. The result is local. It says
nothing where $x^*(\lambda)$ jumps, which is where the outer loop acts, and it does
not show that the weights converge. It holds for gradient descent, not for Adam,
and it does not cover the running scale $s$ or the outer loop. For Adam we rely on
the measurements below and on the convergence test, which checks the tolerance of
Theorem~\ref{thm:iter} on every returned point.

\begin{figure}[h!]
\centering
\includegraphics[width=0.85\linewidth]{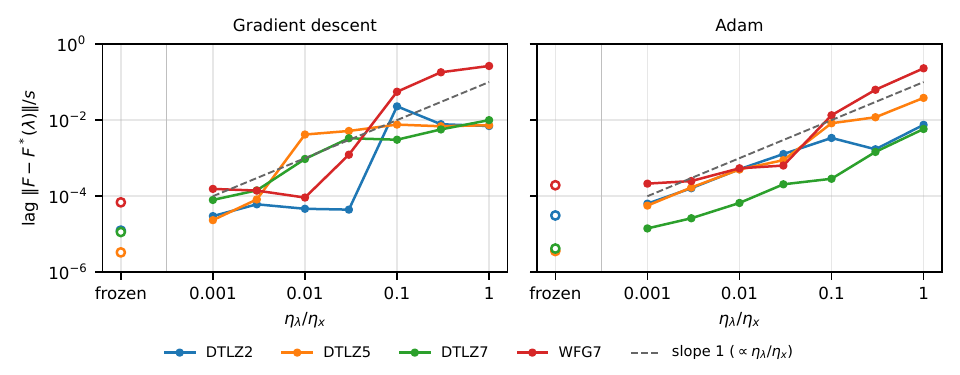}
\caption{Lag between each TWARD-S particle and the solution for its final weights,
median over 5 seeds. Open circles: frozen weights. Particles pinned at the box
bounds are excluded, since their lag is zero for a reason unrelated to tracking.}
\label{fig:tracking}
\end{figure}

Figure~\ref{fig:tracking} measures the lag. We run TWARD-S with
$\eta_\lambda/\eta_x$ from $10^{-3}$ to 1, then freeze the final weights and solve
for $x$ again. Gradient descent (step 0.3, 25{,}600 steps) and Adam (tuned step,
1{,}600 steps) both reach the solver's floor with frozen weights. As the ratio
grows the lag rises by two to four orders of magnitude, close to proportionally to
$\eta_\lambda/\eta_x$ for Adam, as \eqref{eq:lag-app} predicts, and with more scatter
for gradient descent. ZCAT2 is left out because its inner problem is nearly flat
along the front ($\mu\approx0$, the case excluded above), and there the lag stays
near 0.05 even with frozen weights.

\FloatBarrier
\subsection{Component ablation at matched cost}
\label{app:ablation-cost}

\begin{figure}[h!]
\centering
\includegraphics[width=0.75\linewidth]{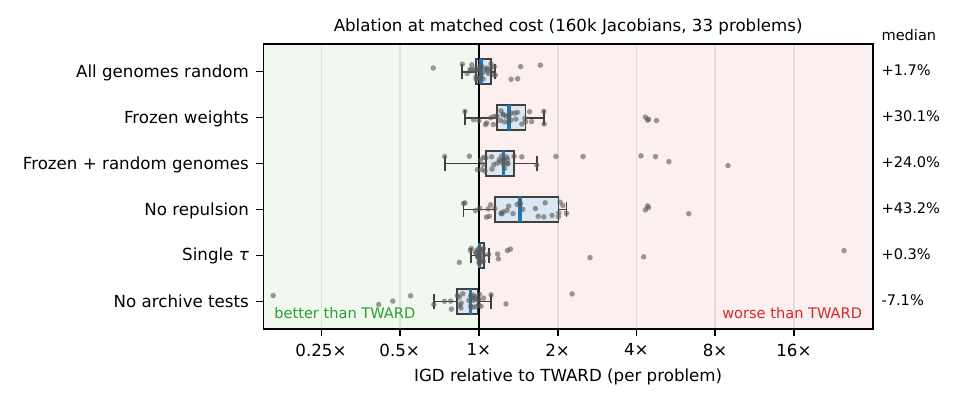}
\caption{IGD of each variant relative to TWARD over the 33 problems.}
\label{fig:ablation-cost}
\end{figure}

Table~\ref{tab:ablation-cost} and Figure~\ref{fig:ablation-cost} change one
component of TWARD at a time on all 33 problems at the same cost (160k Jacobians).
Adaptive weights and repulsion give most of the gain, and frozen weights are the
slow limit of the two time scales (the fast limit is in
Appendix~\ref{app:default}). A single $\tau$ is neutral on most problems but fails
on some, e.g.\ ZDT3 ($0.010\to0.256$). Removing the convergence and spacing tests
archives every child. IGD then falls by 7\%, mostly because more points are
returned and IGD does not penalise points that fail the stationarity test. On a
few problems it is worse (WFG1, ZCAT17). For the outer loop, each generation
already draws a share of its children at random and breeds the rest from the
archive. Drawing all of them at random (random restarts with the same solver and
archive) changes little, while the same random restarts with frozen weights are
far worse, so the gain comes from the weight adaptation rather than from the
restarts.

\begin{table}[h!]
\centering\small
\caption{Ablation at matched cost (160k Jacobians), 33 problems $\times$ 5 seeds.
Change of the median IGD with respect to TWARD, number of problems more than 5\%
worse or better, and Wilcoxon signed-rank $p$ across problems.}
\label{tab:ablation-cost}
\begin{tabular}{lcccc}
\toprule
Variant (one change w.r.t.\ TWARD) & median IGD change & worse $>5\%$ & better $>5\%$ & $p$\\
\midrule
All genomes random (random restarts) & $+1.7\%$ & 13 & 6 & 0.10\\
Frozen weights ($\eta_\lambda=0$) & $+30\%$ & 30 & 1 & $4\times10^{-8}$\\
Frozen weights and random genomes & $+24\%$ & 26 & 2 & $6\times10^{-8}$\\
No repulsion ($\gamma=0$) & $+43\%$ & 29 & 2 & $5\times10^{-8}$\\
Single $\tau$ & $+0.3\%$ & 8 & 3 & 0.11\\
No archive tests & $-7.1\%$ & 3 & 20 & 0.001\\
\bottomrule
\end{tabular}
\end{table}

\FloatBarrier
\subsection{When does the outer loop help?}
\label{app:outer-loop}

TWARD spends its budget on many short trajectories with restarts, while TWARD-S and
the baselines run one long trajectory per ray. This choice is deliberate.
Appendix~\ref{app:ladder} shows that, at fixed cardinality, more steps per
trajectory mostly refine regions already found, while restarts with new genomes
reach new ones. The outer loop therefore helps when finding new regions is the
bottleneck, on curved Pareto sets (ZCAT) and, given enough generations, on
disconnected fronts (on DTLZ7 the IGD falls from 0.090 at $G=4$ to 0.036 at $G=25$,
with all four patches covered, Section~\ref{sec:exp:more}). It helps less when the
front is connected and degenerate or strongly biased (DTLZ6, WFG3). There
convergence is the bottleneck, and the longer trajectories of TWARD-S refine better
than many short restarts. HVGrad ascends the hypervolume directly and is strongest
on the two-objective ZDT3. At the matched budget TWARD improves on TWARD-S on 27 of
33 problems.

\FloatBarrier
\subsection{Default configuration and sensitivity}
\label{app:default}

\paragraph{Default configuration.} For each hyperparameter we take the median of
its tuned values over the 33 problems: $\tau\in\{0.2,0.7\}$, $\gamma=7.5$,
$h=0.35$, $\eta_x=0.05$, $\eta_\lambda=0.005$, $\kappa=0.5$, $\rho=0.01$. Leaving any
single problem out changes only the smallest temperature (0.2 to 0.25), so the
default is not fitted to the problem it is tested on. Run unchanged on all 33
problems, it raises the median IGD by 18\% relative to per-problem tuning, stays
within 25\% on 20 problems, and still beats the best tuned baseline on 18. It
transfers to WFG ($+26\%$) and ZCAT ($+15\%$) but not to ZDT3 and DTLZ2/5/6, whose
tuned step sizes and temperatures are much smaller (on DTLZ6 no run converges).

\paragraph{One-at-a-time sweeps.} On DTLZ2, DTLZ5, DTLZ7, WFG7 and ZCAT2, $\gamma$ is
forgiving (at most 40\% change in IGD within a factor of 2), while $h$ and the
$\tau$ ladder cost far more when too small than when too large. Halving them costs
up to 92\% and $5\times$, doubling them at most 32\% and 36\%. We therefore
recommend starting from the default and tuning only the $\tau$ ladder and the step
sizes, erring towards larger $\tau$ and $h$. Both $h$ and the spacing radius $r$ act
on normalised objectives, so they need no rescaling across problems.

\begin{figure}[h!]
\centering
\includegraphics[width=0.75\linewidth]{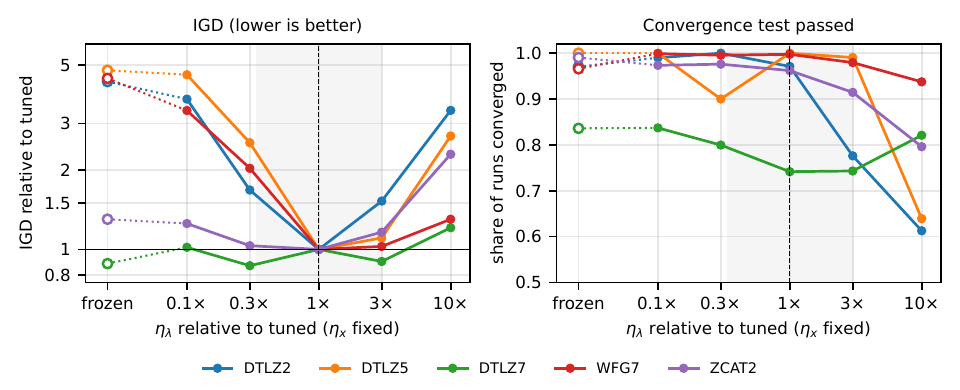}
\caption{Scaling $\eta_\lambda$ with $\eta_x$ fixed. Left: IGD relative to the tuned
value. Right: share of runs that pass the convergence test.}
\label{fig:eta}
\end{figure}

\paragraph{Ratio of the step sizes.} We scale $\eta_\lambda$ from $0.1\times$ to
$10\times$ its tuned value with $\eta_x$ fixed (Figure~\ref{fig:eta}). Within a
factor of 3, IGD changes by at most 16\% on DTLZ7 and ZCAT2 and by up to $2.5\times$
on DTLZ2, DTLZ5 and WFG7. Further out, the weights either barely move (IGD
approaches the frozen-weight result) or move too fast for $x$ to converge (on DTLZ2,
61\% instead of 97\% of runs pass the convergence test). The separation of time
scales is kept by fixing the ratio $\eta_\lambda/\eta_x$ per problem
(Table~\ref{tab:tuned-configs}) and by dividing the repulsion by $\bar r$
\eqref{eq:gtilde}, so the weight step does not grow with it. Runs in which $x$ has
not converged are discarded by the convergence test.

\FloatBarrier
\subsection{Computational cost, memory and scaling}
\label{app:scaling}

The comparison in Section~\ref{sec:exp} counts Jacobian evaluations, which assumes
that evaluating $f$ and its Jacobian is the main cost per step. The repulsion
($O(N^2m)$ per step), the weight update ($O(Nm)$), breeding ($O(m)$ per child) and
the archive tests ($O(|\mathcal A|m)$ per child) do not evaluate $f$ or its
Jacobian, and their cost does not depend on the decision dimension $d$. The
Jacobian count therefore reflects the total cost better as Jacobians become more
expensive.

\begin{figure}[h!]
\centering
\includegraphics[width=0.9\linewidth]{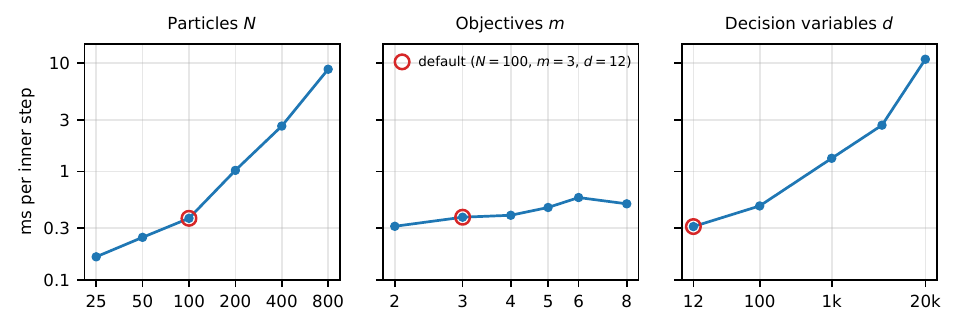}
\caption{Time per inner step on DTLZ2 (one CPU thread), varying one of $N$, $m$,
$d$ from the default.}
\label{fig:scaling}
\end{figure}

On the same machine a full TWARD run takes a median of 19\,s per problem (8--47\,s),
against 10 to 19 minutes for the LibMOON baselines. The implementations differ
(JAX vs.\ PyTorch), so this is a practical cost, not an algorithmic speed-up.
Figure~\ref{fig:scaling} varies $N$, $m$ and $d$ one at a time on DTLZ2. The time
per step grows sublinearly in $N$ up to our $N=100$ and faster beyond, since the
repulsion costs $O(N^2m)$. It grows about linearly in $d$ once $d\gtrsim1000$, where
the Jacobian dominates, and only mildly in $m$. Memory is $O(Nmd+N^2)$ per step for
the Jacobians and the kernel, plus $O(|\mathcal A|(d+m))$ for the archive.

\FloatBarrier
\subsection{Statistical tests}
\label{app:stats}

Table~\ref{tab:ranksum} compares, on each problem, the better of our two variants
with the best baseline by a two-sided Wilcoxon rank-sum test over the 5 seeds. One
of our variants has the lower mean IGD on 27 of 33 problems, and is significantly
better at the 5\% level on 25 and significantly worse on two (ZDT3 vs.\ HVGrad,
WFG4 vs.\ MOO-SVGD). Of the six problems where a baseline has the lower mean, HVGrad
is ahead on ZDT3, WFG2, ZCAT14 and ZCAT17, MOO-SVGD on WFG4, and Agg-PBI on WFG5 by
0.001. On WFG1 and WFG3 both TWARD and TWARD-S are ahead of every baseline, and the
gap is between our two variants (Appendix~\ref{app:outer-loop}). DTLZ1 and DTLZ3 do
not discriminate between gradient methods and are reported separately
(Appendix~\ref{app:multimodal}).

\begin{table}[h!]
\centering\footnotesize
\caption{Two-sided Wilcoxon rank-sum tests over 5 seeds between our best variant and the best baseline on each problem, at the matched budget of 160k Jacobians (mean IGD). $+$/$-$: ours significantly better/worse at the 5\% level, $=$: no significant difference. With 5 seeds per group the smallest attainable $p$ is 0.008.}
\label{tab:ranksum}
\begin{tabular}{llcllcc}
\toprule
Problem & Ours & IGD & Best baseline & IGD & $p$ & \\
\midrule
ZDT3 & TWARD-S & 0.010 & HVGrad & 0.005 & 0.008 & $-$ \\
DTLZ2 & TWARD & 0.032 & PMGDA & 0.054 & 0.008 & $+$ \\
DTLZ5 & TWARD-S & 0.007 & Agg-SoftTche & 0.009 & 0.008 & $+$ \\
DTLZ6 & TWARD-S & 0.008 & Agg-Tche & 3.165 & 0.008 & $+$ \\
DTLZ7 & TWARD-S & 0.092 & Agg-PBI & 0.223 & 0.008 & $+$ \\
WFG1 & TWARD & 1.510 & Agg-PBI & 1.687 & 0.151 & $=$ \\
WFG2 & TWARD & 0.339 & HVGrad & 0.304 & 0.690 & $=$ \\
WFG3 & TWARD-S & 0.022 & HVGrad & 0.043 & 0.008 & $+$ \\
WFG4 & TWARD & 0.501 & MOO-SVGD & 0.459 & 0.008 & $-$ \\
WFG5 & TWARD & 0.235 & Agg-PBI & 0.234 & 0.690 & $=$ \\
WFG6 & TWARD & 0.180 & MOO-SVGD & 0.202 & 0.008 & $+$ \\
WFG7 & TWARD & 0.177 & MOO-SVGD & 0.211 & 0.008 & $+$ \\
WFG8 & TWARD & 0.330 & HVGrad & 0.425 & 0.008 & $+$ \\
ZCAT1 & TWARD & 0.190 & HVGrad & 0.239 & 0.008 & $+$ \\
ZCAT2 & TWARD & 0.093 & HVGrad & 0.162 & 0.008 & $+$ \\
ZCAT3 & TWARD & 0.140 & HVGrad & 0.200 & 0.008 & $+$ \\
ZCAT4 & TWARD & 0.164 & HVGrad & 0.213 & 0.008 & $+$ \\
ZCAT5 & TWARD & 0.122 & HVGrad & 0.154 & 0.008 & $+$ \\
ZCAT6 & TWARD & 0.174 & HVGrad & 0.247 & 0.008 & $+$ \\
ZCAT7 & TWARD & 0.161 & MOO-SVGD & 0.322 & 0.008 & $+$ \\
ZCAT8 & TWARD & 0.150 & MOO-SVGD & 0.240 & 0.008 & $+$ \\
ZCAT9 & TWARD & 0.224 & HVGrad & 0.280 & 0.008 & $+$ \\
ZCAT10 & TWARD & 0.105 & HVGrad & 0.143 & 0.008 & $+$ \\
ZCAT11 & TWARD & 0.199 & HVGrad & 0.236 & 0.008 & $+$ \\
ZCAT12 & TWARD & 0.151 & HVGrad & 0.213 & 0.008 & $+$ \\
ZCAT13 & TWARD & 0.167 & HVGrad & 0.230 & 0.008 & $+$ \\
ZCAT14 & TWARD & 0.112 & HVGrad & 0.102 & 0.151 & $=$ \\
ZCAT15 & TWARD-S & 0.066 & HVGrad & 0.111 & 0.008 & $+$ \\
ZCAT16 & TWARD & 0.144 & HVGrad & 0.238 & 0.032 & $+$ \\
ZCAT17 & TWARD & 0.230 & HVGrad & 0.203 & 0.151 & $=$ \\
ZCAT18 & TWARD & 0.136 & HVGrad & 0.172 & 0.008 & $+$ \\
ZCAT19 & TWARD & 0.142 & HVGrad & 0.180 & 0.056 & $=$ \\
ZCAT20 & TWARD & 0.169 & HVGrad & 0.191 & 0.032 & $+$ \\
\midrule
\multicolumn{7}{l}{Ours better on 25, worse on 2, no significant difference on 6.}\\
\bottomrule
\end{tabular}
\end{table}

\FloatBarrier
\subsection{Comparison with EMO weight adaptation}
\label{app:emo}

Weight adaptation makes decomposition-based MOEAs work well on disconnected,
degenerate and inverted fronts \citep{Qi2014AWA,Li2019AdaW,Han2025ATM}. We ran
MOEA/D \citep{ZhangLi2007}, MOEA/D-AWA \citep{Qi2014AWA}, NSGA-III
\citep{DebJain2014} and RVEA \citep{Cheng2016RVEA} on our 33 problems and on DTLZ4
and WFG9, with the standard settings of the original papers and 100k function
evaluations (Table~\ref{tab:emo}). NSGA-III and RVEA are the pymoo implementations
\citep{Blank2020pymoo}. The budgets are not directly comparable, since a Jacobian
costs more than a function evaluation but also gives first-order information.
MOEA/D, NSGA-III and RVEA do not adapt their weights, and MOEA/D-AWA spaces its
solutions less evenly on irregular fronts than more recent weight adaptation methods
such as AdaW and ATM-MOEA/D \citep{Li2019AdaW,Han2025ATM}, which we did not run. The
table is therefore a comparison with standard EMO baselines and not with the state of
the art in weight adaptation. All methods are scored against the same reference
fronts, and IGD values from other papers are not comparable with ours, since they
depend on the reference set and on the size of the solution set.

By mean IGD the EMO methods are best on 7 of these 35 problems (ZDT3, DTLZ4, WFG1,
WFG2, WFG4, WFG5, WFG9). Since IGD favours larger sets, we also subsample the TWARD
archive to 105 points, the size of the MOEA/D-AWA population. The EMO methods are
then best on 9 problems (DTLZ2 and WFG7 are added). On the 20
ZCAT problems, whose Pareto sets are curved in a 30-dimensional decision space, our
IGD is 1.5--7.7$\times$ lower on every instance, with or without subsampling. On
DTLZ7, MOEA/D-AWA has a lower median IGD than we do (0.059 against our 0.087). Its
mean in Table~\ref{tab:emo} is 0.264, because it fails on some seeds, so by mean IGD
TWARD-S is best on that row. The advantage of our
method is that it brings weight adaptation to gradient-based MOO. Its evolutionary
search acts only on the $m$-dimensional genome $(\lambda,\tau)$ and not on $x$, so
its cost does not depend on $d$, and every returned point is certified
$\varepsilon$-stationary.

\paragraph{AWA breeding rule.} The outer loop does not depend on how new genomes are
proposed, so we replaced our breeding step with the rule MOEA/D-AWA uses to add
weights: new genomes are placed near the archive points with the largest gaps to
their neighbours. Our spacing test already removes crowded points, as AWA does, so
we kept it. With the same solver, archive and budget (last two columns of
Table~\ref{tab:emo}), the two rules give similar IGD. AWA is lower by more than 3\%
on 13 problems, within 3\% on 10 and higher by more than 3\% on 12. It is better on
15 of the 20 ZCAT problems and worse on the degenerate fronts DTLZ5, DTLZ6 and
WFG3, where the gap to the nearest neighbours is a poor measure of sparsity. A
Wilcoxon signed-rank test over the 35 problems gives $p=0.62$, so neither rule is
better overall.

\begin{table}[h!]
\centering\scriptsize\setlength{\tabcolsep}{3.5pt}
\caption{Mean IGD over 5 seeds against EMO algorithms (100k function evaluations each) and with the AWA breeding rule. TWARD and TWARD-S are the runs of Tables~\ref{tab:res_zdt_dtlz}--\ref{tab:res_zcat}. The column TWARD (105) subsamples the TWARD archive to 105 points, the size of the MOEA/D-AWA population. Bold: best of TWARD, TWARD-S and the four EMO methods. The last two columns compare our breeding step with the AWA rule, with the same solver, archive and budget.}
\label{tab:emo}
\begin{tabular}{l ccc cccc cc}
\toprule
 & \multicolumn{3}{c}{Ours} & \multicolumn{4}{c}{EMO} & \multicolumn{2}{c}{TWARD breeding}\\
\cmidrule(lr){2-4}\cmidrule(lr){5-8}\cmidrule(lr){9-10}
Problem & TWARD & TWARD (105) & TWARD-S & MOEA/D & MOEA/D-AWA & NSGA-III & RVEA & ours & AWA\\
\midrule
ZDT3 & 0.010 & 0.010 & 0.009 & 0.009 & \textbf{0.005} & 0.006 & 0.007 & 0.010 & 0.010 \\
DTLZ2 & \textbf{0.029} & 0.051 & 0.055 & 0.049 & 0.050 & 0.049 & 0.048 & 0.028 & 0.032 \\
DTLZ5 & 0.007 & 0.007 & \textbf{0.007} & 0.018 & 0.018 & 0.043 & 0.067 & 0.006 & 0.008 \\
DTLZ6 & 0.022 & 0.022 & \textbf{0.008} & 0.018 & 0.018 & 0.088 & 0.209 & 0.024 & 0.039 \\
DTLZ7 & 0.090 & 0.091 & \textbf{0.089} & 0.309 & 0.264 & 0.141 & 0.101 & 0.091 & 0.096 \\
WFG1 & 1.524 & 1.524 & 1.514 & 1.101 & 1.197 & \textbf{0.951} & 0.982 & 1.516 & 1.415 \\
WFG2 & 0.267 & 0.271 & 0.458 & 0.276 & \textbf{0.156} & 0.300 & 0.241 & 0.300 & 0.320 \\
WFG3 & 0.035 & 0.061 & \textbf{0.022} & 0.087 & 0.060 & 0.137 & 0.189 & 0.033 & 0.043 \\
WFG4 & 0.485 & 0.490 & 0.640 & 0.301 & 0.217 & \textbf{0.196} & 0.204 & 0.475 & 0.461 \\
WFG5 & 0.220 & 0.258 & 0.235 & 0.282 & \textbf{0.211} & 0.212 & 0.213 & 0.221 & 0.228 \\
WFG6 & \textbf{0.168} & 0.236 & 0.222 & 0.297 & 0.240 & 0.225 & 0.236 & 0.171 & 0.173 \\
WFG7 & \textbf{0.165} & 0.226 & 0.235 & 0.272 & 0.204 & 0.198 & 0.202 & 0.158 & 0.164 \\
WFG8 & \textbf{0.315} & 0.343 & 0.418 & 0.414 & 0.370 & 0.376 & 0.408 & 0.309 & 0.320 \\
ZCAT1 & \textbf{0.178} & 0.229 & 0.238 & 0.928 & 0.814 & 0.601 & 0.725 & 0.175 & 0.157 \\
ZCAT2 & \textbf{0.086} & 0.140 & 0.176 & 1.280 & 0.576 & 0.487 & 0.587 & 0.085 & 0.081 \\
ZCAT3 & \textbf{0.130} & 0.205 & 0.204 & 0.587 & 0.509 & 0.390 & 0.527 & 0.133 & 0.129 \\
ZCAT4 & \textbf{0.149} & 0.207 & 0.251 & 0.714 & 0.721 & 0.547 & 0.738 & 0.147 & 0.149 \\
ZCAT5 & \textbf{0.111} & 0.148 & 0.166 & 0.395 & 0.287 & 0.403 & 0.425 & 0.116 & 0.111 \\
ZCAT6 & \textbf{0.160} & 0.209 & 0.230 & 0.996 & 0.442 & 0.371 & 0.483 & 0.158 & 0.140 \\
ZCAT7 & \textbf{0.148} & 0.205 & 0.216 & 0.615 & 0.587 & 0.522 & 0.754 & 0.150 & 0.147 \\
ZCAT8 & \textbf{0.143} & 0.167 & 0.230 & 0.659 & 0.555 & 0.511 & 0.875 & 0.144 & 0.156 \\
ZCAT9 & \textbf{0.209} & 0.237 & 0.276 & 1.208 & 0.870 & 0.604 & 0.730 & 0.205 & 0.210 \\
ZCAT10 & \textbf{0.093} & 0.121 & 0.118 & 0.727 & 0.521 & 0.563 & 0.949 & 0.098 & 0.107 \\
ZCAT11 & \textbf{0.186} & 0.239 & 0.264 & 0.738 & 0.705 & 0.486 & 0.617 & 0.185 & 0.175 \\
ZCAT12 & \textbf{0.140} & 0.207 & 0.233 & 0.588 & 0.510 & 0.439 & 0.495 & 0.139 & 0.138 \\
ZCAT13 & \textbf{0.157} & 0.228 & 0.351 & 0.735 & 0.538 & 0.536 & 0.685 & 0.155 & 0.148 \\
ZCAT14 & \textbf{0.103} & 0.105 & 0.158 & 1.254 & 0.756 & 0.604 & 0.875 & 0.099 & 0.096 \\
ZCAT15 & \textbf{0.062} & 0.062 & 0.066 & 0.803 & 0.777 & 0.482 & 1.325 & 0.070 & 0.061 \\
ZCAT16 & \textbf{0.130} & 0.135 & 0.186 & 1.051 & 0.976 & 0.750 & 1.099 & 0.135 & 0.102 \\
ZCAT17 & \textbf{0.229} & 0.242 & 0.241 & 0.497 & 0.384 & 0.439 & 0.361 & 0.239 & 0.323 \\
ZCAT18 & \textbf{0.126} & 0.170 & 0.253 & 0.692 & 0.625 & 0.513 & 0.634 & 0.128 & 0.125 \\
ZCAT19 & \textbf{0.127} & 0.151 & 0.196 & 0.545 & 0.547 & 0.449 & 0.653 & 0.133 & 0.123 \\
ZCAT20 & \textbf{0.161} & 0.193 & 0.264 & 0.653 & 0.610 & 0.576 & 0.692 & 0.171 & 0.165 \\
\bottomrule
\end{tabular}
\end{table}

\FloatBarrier
\subsection{Size of the archive and dominated replacements}
\label{app:archive}

The archive has no hard cap, but its size is bounded by the spacing radius $r$.
A child that passes the convergence test is added only if no archived point lies
within distance $r$ of it in range-normalised objective space. Otherwise it
replaces those points if it is more stationary than all of them, and is discarded if
not (Section~\ref{sec:evo_gate}). Archived points are therefore always at least $r$
apart, so the archive holds at most as many points as fit on the front at that
spacing, of order $(1/r)^{m-1}$. A larger $r$ gives a smaller archive and a smaller
$r$ a denser one (Appendix~\ref{app:spacing-gate}). Since a share of every
generation is drawn at random, any region farther than $r$ from the archive
receives a new point with positive probability in each generation. We have no
coverage guarantee beyond this.

Because replacement is decided by stationarity and not by dominance, a child can
replace a point that dominates it. We measured how often this happens on all
problems. On average 2.2 of the 24 replacements per run remove a point that
dominates its replacement, and 0.9\% of the returned points are dominated by a
point removed earlier. An optional dominance guard, under which a child may not
replace a point that dominates it, removes this at no cost in IGD (median change
$-0.5\%$). All reported indicators use the non-dominated subset of the archive.

\section{Preference alignment of a language model}
\label{app:llm}

The benchmarks of Section~\ref{sec:exp} have at most $d=5185$ decision variables and
$m=3$ objectives, with exact gradients. In this section, we present a larger multi-objective optimisation problem: a population of LoRA adapters on a frozen
language model ($d\approx2.2\times10^{6}$ per particle), $m=5$ objectives, and
mini-batch gradients.

\subsection{Task and data}
\label{app:llm-data}

HelpSteer2 \citep{Wang2024HelpSteer2} contains prompts with two candidate responses
each, and every response carries human scores from 0 to 4 on five attributes:
helpfulness, correctness, coherence, complexity and verbosity. We group rows that
share a prompt into response pairs $(A,B)$ and, for each attribute $i$, define the
label
\begin{equation}
\label{eq:llm-label}
y_i=\mathrm{sign}\big(d_i\,(a_i(A)-a_i(B))\big)\in\{-1,0,+1\},
\end{equation}
where $a_i$ is the human score and $d_i$ the preferred direction. We take $d_i=+1$
for helpfulness, correctness, coherence and complexity, and $d_i=-1$ for verbosity,
so the fifth objective rewards concision. A pair with $y_i=0$ is a tie and is not
used for attribute $i$.

The official training split gives 10{,}162 pairs. We hold out 1{,}000 of them for
tuning and 1{,}000 for testing, chosen once with a fixed seed, and train on the
remaining 8{,}162. The test set is the 519 pairs of the official validation split
together with the 1{,}000 held-out pairs, 1{,}519 in total. Training batches are
drawn from the 7{,}335 training pairs that are informative for at least one
attribute. All methods see the same batches at the same step.

\begin{figure}[h!]
  \centering
  \includegraphics[width=0.78\linewidth]{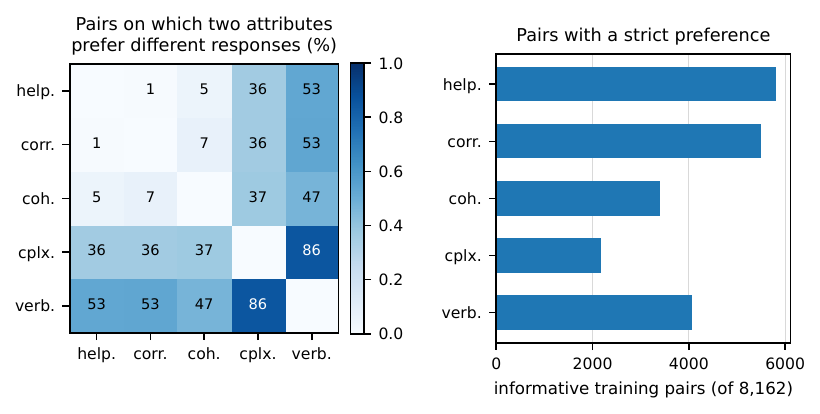}
  \caption{HelpSteer2 training pairs. Left: share of pairs, among those informative
  for both attributes, on which the two attributes prefer different responses.
  Right: number of pairs with a strict preference for each attribute.}
  \label{fig:llm-conflict}
\end{figure}

Figure~\ref{fig:llm-conflict} shows how the five attributes conflict. Helpfulness,
correctness and coherence disagree on a relatively small subset of the dataset (approximately $7\%$ of the pairs on which both are
informative), so they behave almost as one objective. Verbosity disagrees with each
of them on about half the pairs, and complexity on about $36\%$. Complexity and
concision disagree on $86\%$. The front is therefore low-dimensional inside
$\R^5$, with one direction for the quality group, one for concision and one for
complexity. This is somewhat analogous to the degenerate front setting experienced for DTLZ5 and DTLZ6, but with the added challenge of noisy
gradients.

\subsection{Model and objectives}
\label{app:llm-objective}

The base model is Qwen2.5-0.5B-Instruct \citep{Qwen2025}, frozen, in bfloat16. Each
particle is one LoRA adapter \citep{Hu2022LoRA} of rank 16 and scale $\alpha=32$ on
the query, key, value and output projections of every attention layer, which is
$d=2{,}162{,}688$ trainable parameters per particle. All $N$ adapters share one
copy of the base model, and each sequence in a batch selects its adapter. Adapters
start at zero, so every particle starts at the base model. Prompts are formatted
with the model's chat template and sequences are truncated at 1{,}024 tokens. The
median training batch has 510 tokens per sequence.

Let $\pi_x$ be the model with adapter $x$ and $\pi_{0}$ the base model. For a
response $R$ to a prompt $q$ with $|R|$ tokens, write
$\ell_x(R)=\tfrac{1}{|R|}\log\big(\pi_x(R\mid q)/\pi_0(R\mid q)\big)$ and
$\Delta_x=\ell_x(A)-\ell_x(B)$. The objective for attribute $i$ is a preference loss
of the form used by DPO \citep{Rafailov2023DPO},
\begin{equation}
\label{eq:llm-loss}
f_i(x)=\frac{\sum_{p}\abs{y_i^{p}}\,\log\!\big(1+\exp(-\beta\,y_i^{p}\,\Delta_x^{p})\big)}
            {\sum_{p}\abs{y_i^{p}}},\qquad \beta=2,
\end{equation}
where $p$ runs over pairs. Every $f_i$ equals $\log2$ at the base model. The five
losses share one forward pass and differ only in their labels.

\paragraph{Length normalisation.}
The division by $|R|$ in $\ell_x$ follows SimPO \citep{Meng2024SimPO} and is not standard in
DPO. With summed log-ratios the concision objective can be minimised by lowering
the likelihood of every long response, and in a pilot the adapter trained on
verbosity alone reached losses of 7 to 14 on the other four attributes, which then
set the scale of every axis. Per-token ratios remove mitigate this effect, but note that per-token
ratios are about 300 times smaller than summed ones, which is why $\beta$ must be set to $2$ and
not the typical value of $0.1$.

\paragraph{Normalisation.}
The reference point $z$ and the scale $s$ of \eqref{eq:stch} are fixed before any
method is run. We train five \emph{anchors}, one adapter per attribute, each
minimising a single $f_i$ for 900 steps (one epoch at 8 pairs per batch) with
learning rate $10^{-4}$. On the tuning split, $z_i$ is the smallest value of $f_i$
over the anchors and $s_i=\log2-z_i$ is the distance from the base model to it
(Table~\ref{tab:llm-norm}). All results are reported in the normalised losses
$u_i=(f_i-z_i)/s_i$, so that the base model is at $u=\mathbf 1$ and the best
single-attribute specialist is at $u_i=0$. A test value can be slightly negative
because $z$ comes from the tuning split.

\begin{table}[h!]
\centering\footnotesize
\caption{Normalisation constants (tuning split) and the anchors. ``Own accuracy'' is
the share of informative test pairs on which the anchor for that attribute prefers
the labelled response. The base model scores between 0.47 and 0.52.}
\label{tab:llm-norm}
\begin{tabular}{lccccc}
\toprule
 & helpfulness & correctness & coherence & complexity & verbosity\\
\midrule
$z_i$ & 0.593 & 0.584 & 0.618 & 0.544 & 0.301\\
$s_i=\log 2-z_i$ & 0.100 & 0.110 & 0.075 & 0.150 & 0.391\\
Own accuracy of the anchor (test) & 0.69 & 0.68 & 0.67 & 0.81 & 0.94\\
Informative test pairs (of 1{,}519) & 1{,}076 & 1{,}008 & 590 & 395 & 761\\
\bottomrule
\end{tabular}
\end{table}

The anchors show that the objectives conflict. On the test split the verbosity
anchor has normalised losses between 36 and 53 on the four other attributes, and the
complexity anchor is at 12 on verbosity. Each of the five anchors is worse than the
base model on at least one other attribute by more than two bootstrap standard
errors.

\paragraph{Loss estimates.}
The softmax weights $\pi_k$ of \eqref{eq:stch-grad} and the repulsion
\eqref{eq:repulse} need the current losses $F_k$, and a batch of 16 pairs is too
noisy for this: the standard deviation of one pair's loss is about $0.4$ nats,
while $s_i$ is about $0.1$. Every method that uses loss values (TWARD-S, both
Tchebycheff forms, EPO and HVGrad) therefore reads them from an exponential moving
average of its own batch losses with decay $0.98$, started at $\log 2$. An attribute
with no informative pair in a batch keeps its previous value. The average costs no
extra evaluation.

\subsection{Methods}
\label{app:llm-methods}

All methods train $N$ adapters jointly with one Adam optimiser state per adapter
\citep{kingma2015adam} using default moments, no weight decay, and the gradient of each
adapter clipped to norm 1.

\paragraph{TWARD-S.} Algorithm~\ref{alg:tts} is implemented with a single $\tau$ using Adam as discussed before. The fast step uses one backward pass per sequence, with the
per-pair losses weighted by $\pi_{k,i}/s_i$. The slow step
\eqref{eq:lambda-update}--\eqref{eq:gtilde} runs every $10$ fast steps on the
smoothed losses, with the bandwidth $h^2$ of \eqref{eq:repulse} set to a multiple
$c_h$ of the median squared distance between standardised particles, and weights
clipped below at $10^{-3}$. Initial weights are $\log\lambda_k=-\rho_k/\tau$ with
$\rho_k\sim\mathrm{Unif}[0,1]^m$, renormalised, which spreads the adaptive
reference points $\bar z(\lambda_k)$ over one unit of each normalised axis.   We don't evaluate the full outer loop version of \textbf{TWARD} as we do not anticipate the formation of disconnected fronts in this setting.

\paragraph{Baselines.} Four scalarisations with fixed preferences, one with adapted
preferences, and two methods that use the Jacobian.
\begin{itemize}
\item \emph{Agg-LS}, linear scalarisation $\sum_i\lambda_iu_i$, and \emph{Agg-Tche},
weighted Tchebycheff $\max_i\lambda_iu_i$ \citep{miettinen1999}, whose active
objective is chosen from the smoothed losses.
\item \emph{soft-Tche}, the smooth Tchebycheff of \citet{Lin2024STCH},
$\mu\log\sum_i\exp(\lambda_iu_i/\mu)$, with the weights inside the exponent.
\item \emph{soft-Tche + rep.}, the same scalarisation with its preferences moved by
the repulsion \eqref{eq:repulse} through the same normalised step as TWARD-S,
$\log\lambda_k\leftarrow\log\lambda_k-\eta_\lambda\gamma\,(\hat r_k/s)/\bar r$,
every 10 steps. It has no factor $1/\tau$ and no centering. This baseline separates
the repulsion from the scalarisation.
\item \emph{EPO} \citep{Mahapatra2020EPO}, with the linear programme of the authors
solved per particle from the Gram matrix of the five normalised gradients, and
\emph{HVGrad} \citep{Deist2021HVGrad}, which follows the exact hypervolume gradient
at reference point 2 with per-objective gradient normalisation and non-dominated
sorting for dominated particles.
\end{itemize}
The fixed preferences are the Das--Dennis design \citep{DasDennis1997}. For $m=5$
it has 15 points at two divisions (the five vertices and the ten edge midpoints) and
35 at three, which fixes the population sizes used below. EPO requires positive
preferences, so zeros are replaced by $0.02$. Note that we have used our re-implementations of EPO and HVGrad, because the LibMOON solvers used in Section~\ref{sec:exp} loop
over particles and are not able to share a model between them.

\subsection{Budget and protocol}
\label{app:llm-protocol}

\paragraph{Budget.} A
scalarised method spends $N\times T\times 32$ units (i.e. one backward pass through one sequence ) for $T$ steps at 16 pairs per
batch. EPO and HVGrad need one gradient per objective and are charged $m=5$ units
per sequence. The main comparison uses $N=15$ and a budget of $72{,}000$ units,
which is $T=150$ steps for the scalarised methods (one third of an epoch) and
$T=30$ for EPO and HVGrad. The slow step of TWARD-S and of soft-Tche + rep.\ uses no
evaluation and costs nothing in terms of backward passes. We do not count scoring on the tuning and test splits towards the compute-matched budget.

\paragraph{Tuning.} Each method is tuned by random search on the tuning split, with
ranges fixed before the first trial (Table~\ref{tab:llm-hparams}). A trial uses 12
adapters, 112 steps and seed 0, and is scored by the hypervolume of the 12 tuning
losses at reference point 2. TWARD-S, Agg-LS, soft-Tche + rep., EPO and HVGrad
received 12 trials. Agg-Tche and soft-Tche received 6, because they have one and two
parameters. The selected configuration is then run on seeds 1 to 3 at the full
budget.

\begin{table}[h!]
\centering\footnotesize
\caption{Search ranges (log-uniform unless stated) and selected values. $c_h$ is the
bandwidth multiple, $\mu$ the smoothing of soft-Tche. ``HV'' is the tuning
hypervolume of the selected trial.}
\label{tab:llm-hparams}
\begin{tabular}{llcl}
\toprule
Method & Trials & HV & Selected (range)\\
\midrule
TWARD-S & 12 & 5.70 & $\eta_x{=}1.24{\times}10^{-4}$, $\tau{=}0.24$ $(0.1,1)$, $\gamma{=}9.9$ $(0.3,10)$,\\
 & & & $c_h{=}3.8$ $(0.25,4)$, $\kappa{=}0.69$ (uniform on $[0,1]$), $\eta_\lambda{=}0.091$ $(0.01,0.3)$\\
Agg-Tche & 6 & 4.71 & $\eta_x{=}1.30{\times}10^{-4}$\\
Agg-LS & 12 & 4.60 & $\eta_x{=}1.05{\times}10^{-4}$\\
soft-Tche & 6 & 4.42 & $\eta_x{=}1.21{\times}10^{-4}$, $\mu{=}0.29$ $(0.01,1)$\\
soft-Tche + rep. & 12 & 4.16 & $\eta_x{=}1.30{\times}10^{-4}$, $\mu{=}0.035$, $\gamma{=}0.35$ $(0.3,10)$,\\
 & & & $c_h{=}0.26$ $(0.25,4)$, $\eta_\lambda{=}0.16$ $(0.01,0.3)$\\
EPO & 12 & 3.48 & $\eta_x{=}1.21{\times}10^{-4}$\\
HVGrad & 12 & 2.43 & $\eta_x{=}5.6{\times}10^{-5}$\\
\bottomrule
\multicolumn{4}{l}{\scriptsize $\eta_x$ is searched in $(3{\times}10^{-5},3{\times}10^{-4})$ for every method.}
\end{tabular}
\end{table}

\paragraph{Scoring.} Each of the 15 returned adapters is evaluated on all 1{,}519
test pairs. We report the hypervolume of the 15 normalised loss vectors at reference
point $2\cdot\mathbf 1$, the number of solutions inside the reference box
$\{u<2\}$, the number of non-dominated solutions, the coefficient of variation of
nearest-neighbour distances (spacing CV), and IGD$^+$ to the pooled front, which is
the non-dominated union of all returned sets and the anchors restricted to the
reference box (102 points). Since $u=\mathbf 1$ is the base model, a solution
inside the box is worse than the base model by at most one
base-model-to-specialist unit on every attribute.
For significance we use a paired bootstrap: the test pairs are resampled $1000$
times, both methods are re-scored on the same resample for each seed, and we report
the $95\%$ percentile interval of the hypervolume difference pooled over the three
seeds.

Tuning, training and evaluation, for every baseline, ran on one A100 (80\,GB).

\subsection{Results}
\label{app:llm-results}

The results are presented in Table~\ref{tab:llm} and Figure~\ref{fig:llm-indicators}.
We see that TWARD-S has the highest mean test hypervolume, $5.61$ against $4.69$ for soft-Tche,
the best baseline. The paired bootstrap separates TWARD-S from Agg-LS, EPO and
HVGrad. Against Agg-Tche, soft-Tche and soft-Tche + rep.\ the interval contains
zero, so three seeds do not separate TWARD-S from the Tchebycheff family.

\begin{table}[h!]
\centering\footnotesize
\caption{Preference alignment of Qwen2.5-0.5B-Instruct on HelpSteer2, $m=5$,
$N=15$ adapters, $72{,}000$ backward passes, test split, mean $\pm$ standard
deviation over 3 seeds. ``In box'' and ND are counts out of 15. The last column is
the $95\%$ paired-bootstrap interval of HV(TWARD-S) $-$ HV(method), $^*$ if it
excludes zero.}
\label{tab:llm}
\setlength{\tabcolsep}{4pt}
\begin{tabular}{lcccccc}
\toprule
Method & HV\,$\uparrow$ & In box\,$\uparrow$ & Spacing CV\,$\downarrow$ & IGD$^+$\,$\downarrow$ & ND & HV difference\\
\midrule
TWARD-S & $\mathbf{5.61}\pm0.78$ & 13.3 & $\mathbf{0.53}$ & $\mathbf{0.192}\pm0.052$ & 14.0 & --\\
soft-Tche & $4.69\pm0.19$ & 8.7 & 2.88 & $0.232\pm0.041$ & 12.3 & $[-0.42,\,2.53]$\\
Agg-LS & $4.38\pm0.57$ & 9.0 & 3.05 & $0.225\pm0.040$ & 14.0 & $[0.07,\,2.50]^*$\\
soft-Tche + rep. & $4.23\pm0.45$ & 7.3 & 2.25 & $0.274\pm0.068$ & 12.3 & $[-0.11,\,3.11]$\\
Agg-Tche & $4.02\pm0.94$ & 8.0 & 2.94 & $0.274\pm0.083$ & 12.0 & $[-0.20,\,3.25]$\\
EPO & $2.72\pm0.49$ & 11.7 & 1.72 & $0.553\pm0.101$ & 12.7 & $[0.67,\,6.01]^*$\\
HVGrad & $1.91\pm0.07$ & $\mathbf{15.0}$ & 1.61 & $0.726\pm0.026$ & 13.0 & $[1.72,\,6.51]^*$\\
\bottomrule
\end{tabular}
\end{table}

\begin{figure}[h!]
  \centering
  \includegraphics[width=\linewidth]{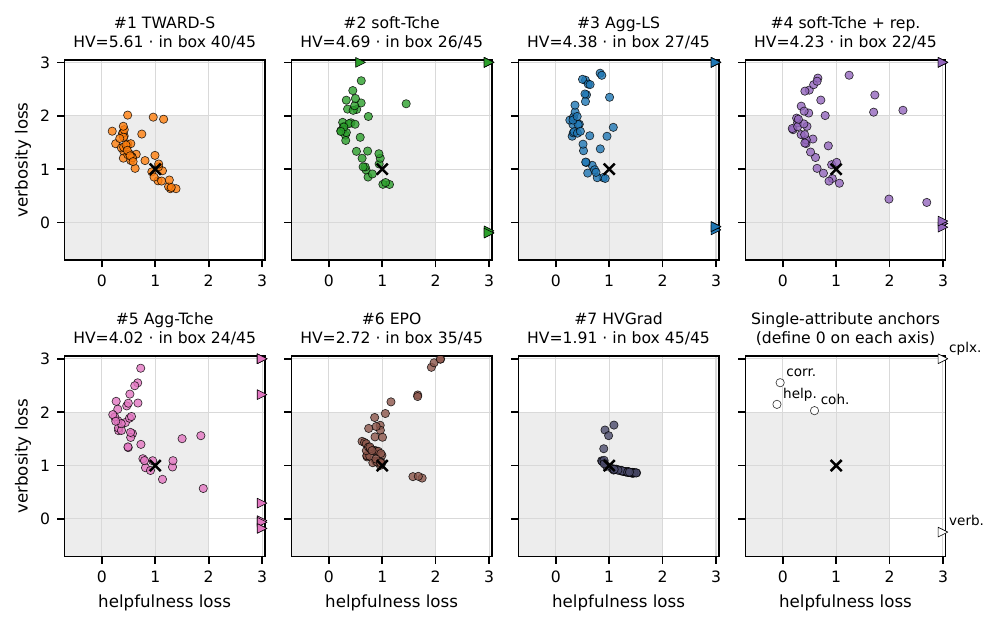}\\[4pt]
  \includegraphics[width=\linewidth]{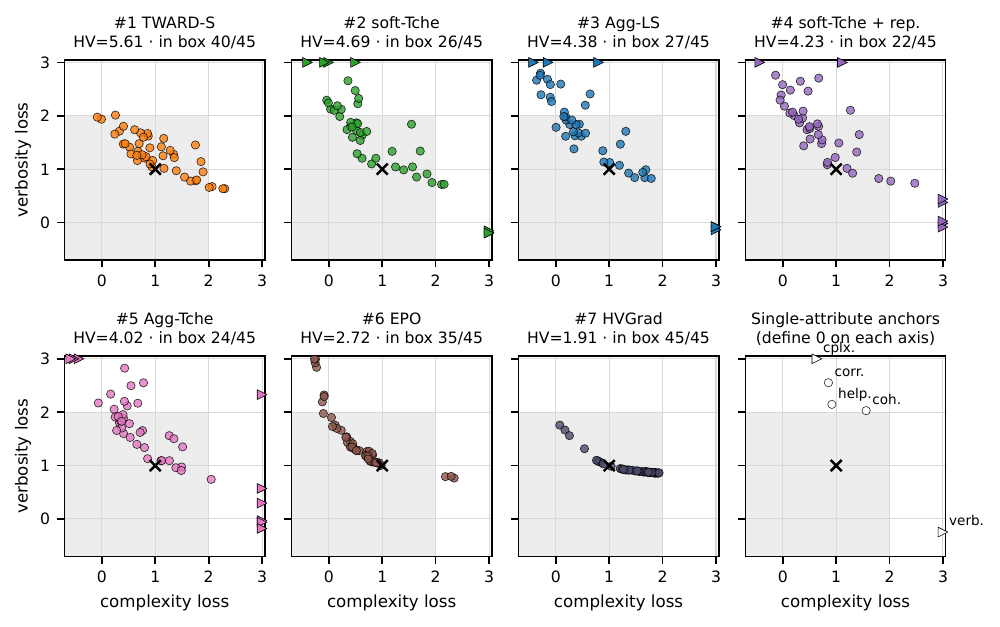}
  \caption{Test solutions of all three seeds, 45 per method, projected on
  helpfulness against verbosity (top two rows) and complexity against verbosity
  (bottom two rows), in normalised loss, ranked by hypervolume. Lower left is
  better. The cross is the base model, the shaded square the projection of the
  reference box, and triangles are solutions beyond 3 on one of the two axes, drawn
  at the edge. The last panel shows the five anchors that define the origin. A
  point inside the shaded square can still be outside the box on one of the three
  attributes not shown. The counts in the titles use all five.}
  \label{fig:llm-fronts}
\end{figure}

\begin{figure}[h!]
  \centering
  \includegraphics[width=\linewidth]{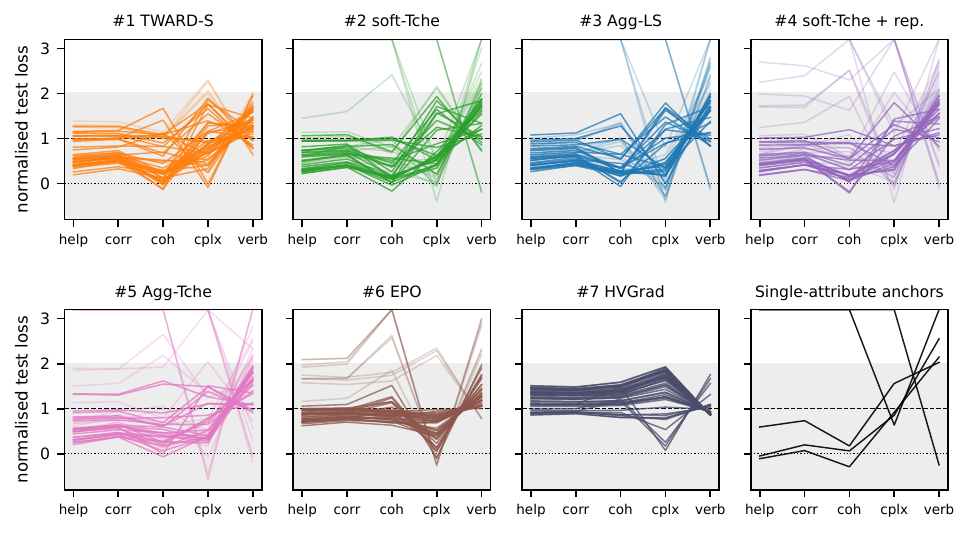}
  \caption{The same solutions on all five attributes. Each line is one adapter.
  Faint lines are solutions outside the reference box (shaded). The dashed line is
  the base model and the dotted line the best single-attribute anchor.}
  \label{fig:llm-parallel}
\end{figure}

The indicators are in Figure~\ref{fig:llm-indicators}.
The clearer difference is in where the solutions lie
(Figures~\ref{fig:llm-fronts} and~\ref{fig:llm-parallel}). TWARD-S keeps 12, 13 and
15 of its 15 solutions inside the reference box on the three seeds, and its largest
normalised loss on any attribute over all 45 solutions is $2.3$. The four
scalarisation baselines keep 4 to 11 inside, and their worst solutions reach
normalised losses of 10 to 70. These are the particles whose preference is
concentrated on verbosity or complexity. They reproduce the behaviour of the
corresponding anchor, which improves one attribute far beyond the range of the
others. Such a solution lies outside the box and adds nothing to the hypervolume. Under
TWARD-S the softmax weight $\pi_{k,i}$ of \eqref{eq:stch-grad} decreases as the
loss on attribute $i$ falls relative to the others, so a particle does not continue
to descend one objective alone. The spacing CV
is $0.53$ for TWARD-S against $2.2$ to $3.1$ for the scalarisation baselines, for
the same reason: their distant solutions are far from every neighbour.

HVGrad keeps all solutions inside the box but they remain close to the base model,
and EPO moves further on the quality attributes without covering the
concision--complexity trade-off.

\begin{figure}[h!]
  \centering
  \includegraphics[width=\linewidth]{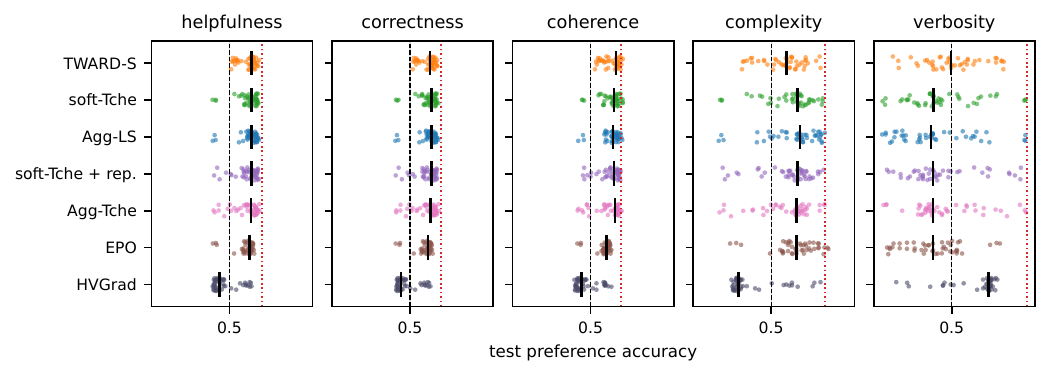}
  \caption{Test preference accuracy of the 45 solutions per method on each
  attribute. Black bars are medians. The dashed line is the base model and the
  dotted red line the anchor trained on that attribute alone.}
  \label{fig:llm-accuracy}
\end{figure}

\paragraph{Preference accuracy.} Figure~\ref{fig:llm-accuracy} reports the share of
informative test pairs on which an adapter assigns the higher length-normalised
likelihood ratio to the labelled response. The base model is at $0.5$. On the three
quality attributes every scalarisation reaches a median of about $0.63$, close to
the anchors ($0.67$ to $0.69$), but only TWARD-S keeps all 45 solutions above
$0.5$ on helpfulness, correctness and coherence. On verbosity its solutions span
$0.16$ to $0.80$, and those of the baselines $0.10$ to $0.93$. The baselines
therefore reach more extreme concision, at the price of quality accuracies down to
$0.40$. Whether those extreme solutions are useful depends on the application, and
the hypervolume at reference point 2 does not reward them.

\paragraph{Repulsion alone does not explain the difference.} Adding the repulsion
to soft-Tche lowers its hypervolume from $4.69$ to $4.23$, and the search selected
the weakest repulsion and the smallest bandwidth in its ranges for this variant
(Table~\ref{tab:llm-hparams}), while for TWARD-S it selected values near the upper
end of both. This is consistent with the argument of
Section~\ref{sec:method-tts}: for the scalarisation \eqref{eq:stch} a displacement
in objective space maps to a step in $\log\lambda$ through the constant factor
$1/(\tau s)$, whereas for soft-Tche the corresponding factor depends on the position
of each particle.

\begin{figure}[h!]
  \centering
  \includegraphics[width=\linewidth]{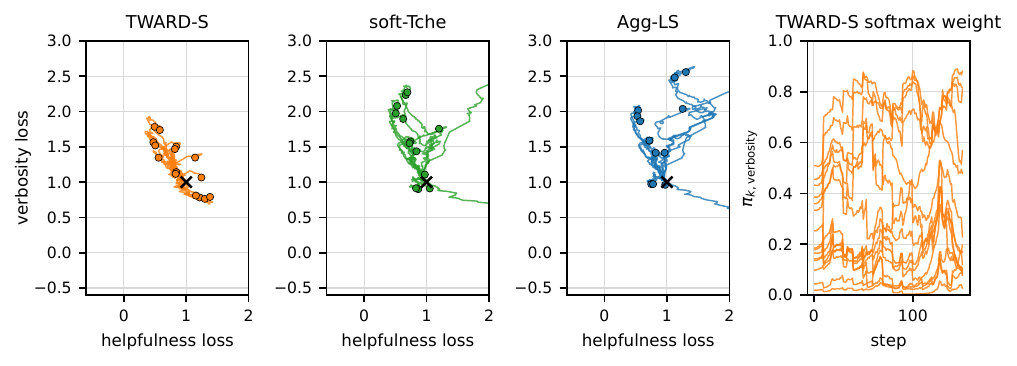}
  \caption{Training dynamics, seed 1, $N=15$. First three panels: paths of the
  smoothed training losses of the 15 particles in normalised helpfulness and
  verbosity loss, from the base model (cross) to the final step (dots). Right:
  the softmax weight $\pi_{k,i}$ on verbosity for each TWARD-S particle.}
  \label{fig:llm-dynamics}
\end{figure}

\paragraph{Dynamics.} Figure~\ref{fig:llm-dynamics} shows one seed. The smoothed
training losses of TWARD-S stay on a band along the helpfulness--verbosity
trade-off and spread along it, while under soft-Tche and Agg-LS a few particles
leave the plotted region. The softmax weight on
verbosity differs between particles from the first step, through the initial
weights, and continues to move throughout the run.

\subsection{Behaviour of the generated answers}
\label{app:llm-behaviour}

The losses \eqref{eq:llm-loss} measure how an adapter ranks two given responses.  To further check that the fronts correspond to different behaviour we
generated answers from every adapter of the $21$ runs in Table~\ref{tab:llm}, from the
five anchors and from the base model, on $64$ test prompts whose text does not occur
in the training or tuning split (at most $400$ prompt tokens, chosen with a fixed seed).
We use greedy decoding with at most $512$ new tokens, which gives $21952$ answers.

\paragraph{Measures.}
The five attributes are rated through LLM-as-a-judge, using  Qwen2.5-7B-Instruct used as the judge: for each
answer and attribute it is given the conversation, the answer and the HelpSteer2
definition of the attribute, and the score is the expectation of its next-token
distribution over the digits 0 to 4. We validated the judge on $1000$ human-rated
test responses (Table~\ref{tab:llm-judge}).  On
the pairs where the annotators have a strict preference it picks the preferred
response in $63\%$ to $81\%$ of cases. We
 report only differences between an adapter's answer and the base model's
answer to the same prompt, averaged over the $64$ prompts.  Each adapter is
 compared with the base-model answers generated in the same batches. The
base model's mean length varies by $1.7$ tokens and its mean judged scores by at most
$0.016$ between generation runs, which bounds this source of noise.

\begin{table}[h!]
\centering\footnotesize
\caption{Agreement of the judge with the HelpSteer2 annotators on 500 test pairs
(1{,}000 responses). ``Pairs'' is the share of pairs with a strict human preference
on which the judge prefers the same response.}
\label{tab:llm-judge}
\begin{tabular}{lccccc}
\toprule
 & helpfulness & correctness & coherence & complexity & verbosity\\
\midrule
Spearman with human score & 0.32 & 0.35 & 0.17 & 0.28 & 0.35\\
Pairs (number of pairs) & 0.66 (337) & 0.63 (323) & 0.69 (194) & 0.72 (138) & 0.81 (247)\\
\bottomrule
\multicolumn{6}{l}{\scriptsize Response length has Spearman 0.50 with the human verbosity score.}
\end{tabular}
\end{table}

\begin{figure}[h!]
  \centering
  \includegraphics[width=\linewidth]{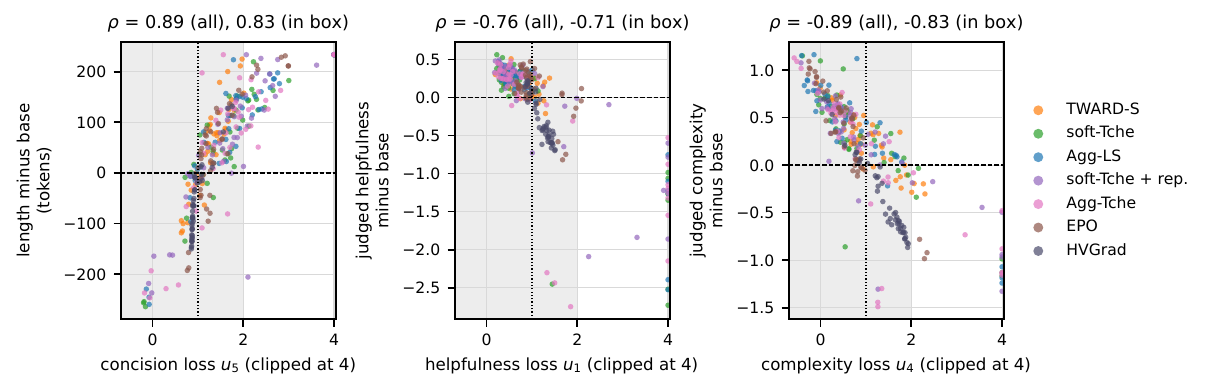}
  \caption{Test loss against generated behaviour for all 315 adapters of
  Table~\ref{tab:llm}. Changes are relative to the base model's answer to the same
  prompt, averaged over 64 held-out prompts. The shaded band is the reference box
  on that axis and the dotted line the base model. $\rho$ is Spearman's rank
  correlation over all adapters and over those inside the box on all five
  attributes.}
  \label{fig:llm-behaviour-loss}
\end{figure}

Across all $315$ adapters the normalised
concision loss has a rank correlation of $0.89$ with the change in answer length
and $0.80$ with the change in judged verbosity. Each of the other four judged
attributes changes with its own loss, with correlations from $-0.67$ (coherence)
to $-0.89$ (complexity) (Figure~\ref{fig:llm-behaviour-loss}). Inside the
reference box the correlations are $0.83$ for length, $0.77$ for judged verbosity
and $-0.56$ to $-0.83$ for the other four, so they are not produced only by the
extreme adapters.
An adapter's position on the loss front therefore corresponds to how it writes:
adapters with low concision loss give shorter answers, and adapters with low
complexity loss give answers the judge rates as more complex.

 The $96$ adapters outside
the reference box are judged $0.39$ less helpful than the base model on average,
and $34\%$ of them by more than $0.5$. The $219$ inside are judged $0.12$ more
helpful, and $7\%$ of them are more than $0.5$ less helpful. Outside the box,
$55\%$ of answers reach the $512$-token limit, against $31\%$ inside. The anchors show
the extremes. The complexity anchor reaches the limit on every prompt and is judged
$2.7$ to $2.9$ points worse on helpfulness, correctness and coherence: its answers
are strings of rare and invented words that do not address the prompt. The verbosity anchor shortens answers by $145$
tokens and loses $1.1$ to $1.3$ points on the same three attributes. The
helpfulness and correctness anchors write longer answers that the judge rates
slightly less helpful than the base model's ($-0.35$ and $-0.60$), so a lower
preference loss on an attribute does not by itself make the generated text better
on that attribute. Only the coherence anchor improves all five judged attributes.
The reference box at $2$ therefore also separates, roughly, adapters that write
usable text from those that do not, which supports its use for the hypervolume.

\begin{figure}[H]
  \centering
  \includegraphics[width=0.92\linewidth]{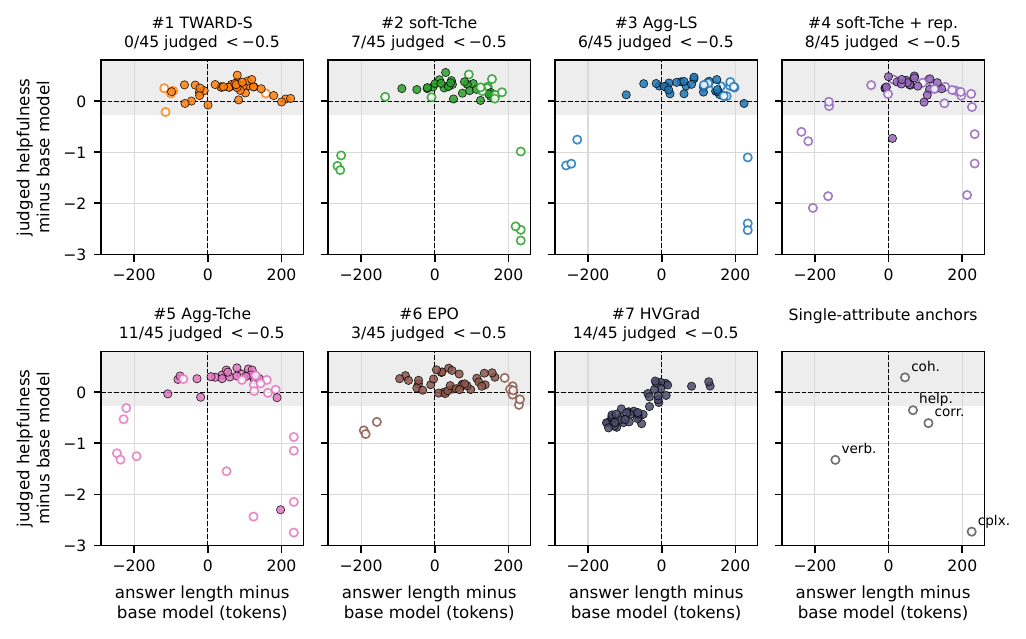}
  \caption{Generated answers on 64 held-out prompts, relative to the base model. Filled markers are adapters inside the reference box on all five losses, hollow markers are outside, and triangles are clipped at $-3$. The shaded band is a judged helpfulness drop of at most $0.25$. Counts in the titles are adapters judged more than $0.5$ less helpful than the base model.}
  \label{fig:llm-behaviour}
\end{figure}

\paragraph{Behavioural fronts.} Figure~\ref{fig:llm-behaviour} places every adapter
by the change in answer length and in judged helpfulness, the main trade-off of
the task. No TWARD-S adapter loses more than $0.21$ in judged helpfulness, while the
scalarisation baselines have 6 to 11 of 45 adapters that lose more than $0.5$, down
to $-2.75$, and HVGrad has 14. The baselines also reach further along the length
axis, to 264 tokens shorter than the base model against 118 for TWARD-S, but 12 of
the 13 baseline adapters that are more than 200 tokens shorter are judged more than
$0.5$ less helpful. Counting only adapters judged no more than $0.25$ less helpful, the
shortest answers per seed are 99 tokens shorter than the base model's on average for
TWARD-S, 81 to 83 for soft-Tche and Agg-Tche, 73 for soft-Tche + rep., 44 for
Agg-LS, 34 for EPO and 27 for HVGrad, with a large spread between seeds (for
TWARD-S 63 to 118). In behaviour as in loss, TWARD-S spends all its adapters on the
part of the front where quality is kept, and the baselines spend several on
solutions far beyond it. HVGrad's adapters are shorter than the base model's on
average and judged worse, with the highest share of repeated 4-grams of all methods
($0.145$ against $0.040$ to $0.094$).

\subsection{Sensitivity to tuning}
\label{app:llm-tuning}

\begin{figure}[H]
  \centering
  \includegraphics[width=0.8\linewidth]{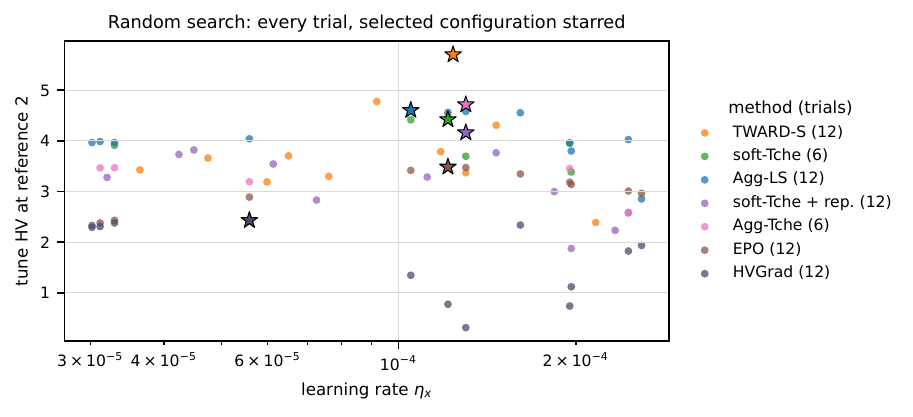}
  \caption{Random search on the tuning split (12 adapters, 112 steps). Each dot is
  one trial. For methods with more than one parameter the other parameters vary
  between dots.}
  \label{fig:llm-tuning}
\end{figure}

Figure~\ref{fig:llm-tuning} shows each tuning trial with its associated  learning rate.
The scalarisation baselines are best near $\eta_x=1.2\times10^{-4}$ and degrade
above it, where the particles weighted towards verbosity and complexity diverge
from the others. TWARD-S has the best trial ($5.70$) but also the widest spread
($2.39$ to $5.70$) because six parameters are searched in 12 trials. Its selected
$\gamma$ and bandwidth multiple lie at the upper edge of their ranges. The ranges
were fixed in advance and we did not widen them, so a better configuration may
exist outside. HVGrad is erratic in the learning rate, with tuning hypervolumes
between $0.31$ and $2.43$ and no trend, which may reflect the method at 23 steps or
our implementation.

\end{document}